%% file: gamma_journal.tex
\documentclass[11pt,letterpaper]{article}

\input{tex/preamble}
\input{tex/macros}

\title{What Is Language? An Algebraic Approach to Its Geometry}
\newcommand{\papertitle}{What Is Language?}
\newcommand{\papersubtitle}{An Algebraic Approach to Its Geometry}
\author{Emmanuel Roche}
\date{8 December 2026}
\newcommand{\authoremail}{\href{mailto:roche@clover.ai}{roche@clover.ai}}

\begin{document}

\maketitle

\input{sections/00_abstract}
\clearpage

\tableofcontents
\clearpage

\input{sections/01_introduction}

\input{sections/01_intellectual_foundations}
\input{sections/01_language_laws}
\input{sections/02_gamma_spaces}

\input{sections/03_simple_transformations}
\input{sections/04_finite_state_transducers_bimachines}
\input{sections/05_polymagmas_multidimensional_gamma_spaces}
\input{sections/06_chaotic_propagation_certainty}
\input{sections/07_tplus_transformations}
\input{sections/08_equations}
\input{sections/09_rewriting_transformations}
\input{sections/10_model_graphs}
\input{sections/11_graph_rewriting}
\input{sections/12_recognition_meaning_propositions}
\input{sections/13_L3_decomposition}

\input{sections/14_L4_questions}
\input{sections/15_implication_context}

\input{sections/15a_syntactic_model_extension}
\input{sections/16_L5_contextual_reconstruction}

\input{sections/17_future_directions}

\input{sections/18_language_laws_revisited}

\input{sections/19_conclusions}

\section*{Use of AI}
\phantomsection
\addcontentsline{toc}{section}{Use of AI}
We used ChatGPT (up to 6.2 Astra) in the final stages of writing this document to improve style and grammar, validate pseudocode against the author's handwritten C code, and validate traces against that same code. In addition, all the definitions have been validated against the same C code. ChatGPT adapted some definitions in the appendices to more closely reflect the C structures in that same code. More generally, using that handwritten C code as the source of truth, ChatGPT helped point out typos and insufficiently defined parameters. Most figures were hand-drawn using custom desktop applications designed with ChatGPT's help. ChatGPT also helped verify the consistency between the figures and their descriptions.

\section*{Acknowledgments}
\phantomsection
\addcontentsline{toc}{section}{Acknowledgments}
I want to thank Yves Schabes and Mehryar Mohri for years of stimulating discussion on all aspects of language. I would also like to thank Andras Kornai for discussions on earlier versions of this document.

\section*{Special Acknowledgments}
\phantomsection
\addcontentsline{toc}{section}{Special Acknowledgments}
Finally, I am grateful to my wife, Jie, for her support and patience throughout this decade-long project.


\clearpage
\appendix
\input{sections/appendix_gamma_space_monoid}
\clearpage
\input{sections/appendix_positional_relations}
\clearpage
\input{sections/appendix_gamma_space_relation_graphs}
\clearpage
\input{sections/appendix_gamma_space_order}
\clearpage
\input{sections/appendix_gamma_regex}
\clearpage
\input{sections/appendix_simple_gamma_transformations}
\clearpage
\input{sections/appendix_fixed_point_saturation}
\clearpage
\input{sections/appendix_fst_application}
\clearpage
\input{sections/appendix_polymagmas_multidimensional_gamma_spaces}
\clearpage
\input{sections/appendix_complete_small_natural_language_example}
\clearpage
\input{sections/appendix_complete_formal_language_example}
\clearpage
\input{sections/appendix_certainty_aware_transformations}
\clearpage
\input{sections/appendix_tplus_transformations}
\clearpage
\input{sections/appendix_equations}
\clearpage
\input{sections/appendix_rewriting_transformations}
\clearpage
\input{sections/appendix_graph_rewriting}
\clearpage
\input{sections/appendix_L2}
\clearpage
\input{sections/appendix_L3}
\clearpage
\input{sections/appendix_L4}

\clearpage
\bibliographystyle{plainnat}
\bibliography{bib/references}

\end{document}

%% file: tex/preamble.tex
\usepackage[T1]{fontenc}
\usepackage[utf8]{inputenc}
\usepackage{newtxtext}
\usepackage{amsmath,amssymb,amsthm}
\usepackage{newtxmath}
\usepackage{mathtools}
\usepackage[final]{microtype}

\usepackage[
  top=1in,
  bottom=1in,
  inner=1.05in,
  outer=1.05in,
  headheight=14pt,
  headsep=0.25in
]{geometry}

\usepackage{graphicx}
\usepackage{tikz}
\usetikzlibrary{arrows.meta}
\usepackage[framemethod=tikz]{mdframed}
\usepackage{placeins}
\usepackage{needspace}
\usepackage{verbatimbox}
\usepackage{booktabs}
\usepackage{tabularx}
\usepackage{mathrsfs}
\usepackage{caption}
\usepackage{enumitem}
\usepackage[ruled,vlined]{algorithm2e}
\usepackage[numbers,sort&compress]{natbib}
\usepackage{xcolor}
\usepackage{titlesec}
\usepackage{fancyhdr}
\usepackage[hidelinks]{hyperref}

\graphicspath{{figures/}{figures/part2/}{figures/part3/}}
\setlist{nosep}

\definecolor{JournalGray}{gray}{0.30}

\titleformat{\section}
  {\centering\large\bfseries}
  {\thesection.}
  {0.65em}
  {}
\titlespacing*{\section}{0pt}{2.2ex plus 0.6ex minus 0.2ex}{1.25ex}

\titleformat{\subsection}
  {\normalsize\bfseries}
  {\thesubsection}
  {0.65em}
  {}
\titlespacing*{\subsection}{0pt}{1.8ex plus 0.4ex minus 0.2ex}{0.8ex}

\makeatletter
\renewcommand{\maketitle}{%
  \thispagestyle{fancy}%
  \begin{center}
    \vspace*{1.35em}
    {\LARGE\bfseries\MakeUppercase{\papertitle}\par}
    \vspace{0.35em}
    {\Large\bfseries\MakeUppercase{\papersubtitle}\par}
    \vspace{2.2em}
    {\large\textsc{\@author}\par}
    \vspace{0.45em}
    {\normalsize\authoremail\par}
    \vspace{0.35em}
    {\small\itshape\@date\par}
  \end{center}
  \vspace{2.0em}
}
\makeatother

\renewenvironment{abstract}
  {\par\noindent\textbf{Abstract.}\ \ignorespaces}
  {\par\vspace{1.0em}}

\newcommand{\keywords}[1]{%
  \par\noindent\textbf{Key words:} #1\par
  \vspace{1.8em}
}

\newtheorem{definition}{Definition}[section]
\newtheorem{proposition}[definition]{Proposition}

\newtheorem{corollary}[definition]{Corollary}

\hypersetup{
  pdftitle={What Is Language? An Algebraic Approach to Its Geometry},
  pdfauthor={Emmanuel Roche},
  pdfsubject={An algebraic approach to the geometry of language},
  pdfkeywords={algebraic geometry of language, gamma-spaces, gamma-transformations, formal language theory}
}

%% file: tex/macros.tex
\newcommand{\Ranges}{\mathcal{R}\text{anges}}

\newcommand{\PosRel}{\text{POSREL}}
\newcommand{\PosOp}{\text{POSOP}}

\newcommand{\NextToRel}{\mathrel{\cdot}}
\newcommand{\JustAfterRel}{\mathrel{\mathord{\cdot}\mkern-2mu\mathord{-}}}
\newcommand{\FollowedByRel}{\mathrel{\mathord{\cdot}\mkern-2mu\mathord{*}}}
\newcommand{\AlignedRel}{\mathrel{\vert\vert}}
\newcommand{\StrictlyLargerRel}{\mathrel{>}}
\newcommand{\StrictlyLargerRightAlignedRel}{\mathrel{>\!\sim\!\!\vert}}
\newcommand{\StrictlyLargerLeftAlignedRel}{\mathrel{>\!\!\vert\!\!\sim}}
\newcommand{\StrictlyShorterRel}{\mathrel{<}}
\newcommand{\StrictlyShorterRightAlignedRel}{\mathrel{<\!\sim\!\!\vert}}
\newcommand{\StrictlyShorterLeftAlignedRel}{\mathrel{<\!\!\vert\!\!\sim}}
\newcommand{\LargerRel}{\mathrel{\geq}}
\newcommand{\LargerRightAlignedRel}{\mathrel{\geq\!\sim\!\!\vert}}
\newcommand{\LargerLeftAlignedRel}{\mathrel{\geq\!\!\vert\!\!\sim}}
\newcommand{\ShorterRel}{\mathrel{\leq}}
\newcommand{\ShorterRightAlignedRel}{\mathrel{\leq\!\sim\!\!\vert}}
\newcommand{\ShorterLeftAlignedRel}{\mathrel{\leq\!\!\vert\!\!\sim}}
\newcommand{\RightAlignedRel}{\mathrel{\sim\!\!\vert}}
\newcommand{\LeftAlignedRel}{\mathrel{\vert\!\!\sim}}
\newcommand{\CrossRel}{\mathrel{\times}}
\newcommand{\CrossFirstRel}{\mathrel{\mathord{\cdot}\mkern-2mu\mathord{\times}}}
\newcommand{\CrossNextRel}{\mathrel{\mathord{\times}\mkern-2mu\mathord{\cdot}}}

\DeclareRobustCommand{\Lgamma}[1]{\ensuremath{L^\gamma_{#1}}}

%% file: sections/00_abstract.tex
\begin{abstract}
We introduce the foundations for a formal theory of language organized in two parts: a geometry of possible languages and the principles of optimization, within the constraints of that geometry, through which particular languages are realized. This article develops the first aspect and leaves the second, namely optimization procedures, largely open.  Our starting hypothesis is that the ability to perceive abstract symbols superposed on a discrete sequence is fundamental to human language; fundamental and nearly sufficient.  We formalize this capacity using \(\gamma\)-spaces, which generalize strings in a free monoid by allowing superposition as well as concatenation. These spaces carry a natural partial order and support mappings we call \(\gamma\)-transformations. Using graph rewriting rules that can compare \(\gamma\)-spaces under this order and apply \(\gamma\)-transformations, we define a sequence of language classes and show how the same formalism can recognize sentences, decompose them, and use context to reconstruct implicit material. We show how learning under these constraints can be formulated as a search for a model of minimum description length that recognizes the observed sentences and preserves their assigned meaning classes.\end{abstract}

\keywords{geometry of language; \(\gamma\)-spaces; \(\gamma\)-transformations; formal language theory; computational linguistics}

%% file: sections/01_introduction.tex
\section{Introduction}
\label{sec:introduction}

Human languages, past and present, exhibit incredible diversity. Each one has its own sound system, morphology, syntax, and cultural conventions\footnote{Although the subject is fascinating, we leave
sign languages aside in the present discussion.}. Yet, languages, in some fundamental way never made fully explicit, also appear very similar. The word “language” expresses this commonality, with the understanding that this commonality may not be simply the intersection of the properties of all languages, but a singular object shared by all languages. That view, whether implicit or explicit, is that every specific language is an instantiation of that object. Starting in the 1950s, pioneers such as Zellig S. Harris began exploring whether it was possible to give a complete formal definition of that object, a definition expressed fully in the language of modern mathematics. In other words, Harris asserted that the question “What is language?” is both meaningful and answerable not only philosophically but also mathematically. One can even say that this question is meaningful because it is answerable. The title of his final book on language, “A theory of language and information: a mathematical approach,”~\cite{Harris1991TheoryLanguageInformation} uses the word “approach”, which can be read as acknowledging that this initial hope, while still alive, has not yet been fully realized.

We posit here something even stronger: the nature of language is not dictated primarily by the constraints of human biology, human genetics, or social constraints, but by an abstract structure common to all languages whose simplicity made its emergence unavoidable under a small set of constraints. To borrow an expression used by Simon Conway Morris in the context of evolutionary theory \citep{ConwayMorris2003,ConwayMorris2015}, language is a “convergence”: a solution reached through many evolutionary paths, probably because of the solution's simplicity and power. In other words, seeing language as a convergence is the view that language exists mathematically before it exists biologically.

While the importance of formalizing language was never really disputed, over time, as no fully satisfying formalization emerged, a gradual realization crept in that the endeavor might be either beyond our reach or fundamentally flawed. This last view culminated with the emergence of incredibly powerful large language models, especially since the large-scale deployments of the transformer architecture. From this perspective, if engineering solutions that largely dispensed with explicitly formulated linguistic grammars achieved overwhelmingly superior results on many language-processing tasks \citep{hinton2019turing}, was that not the ultimate proof that this earlier work had no value?

A deep tension has always permeated the formal study of language since Harris: the formalizations were either discrete, algebraic, often an extension of the study of formal languages, with rewriting rules being an early prototypical example of that effort \citep{Chomsky1956ThreeModels}, or mainly continuous, drawing on analytical techniques and the tools of probability theory and statistics. We take this tension not merely as an artifact of methodologies unfolding over decades, but as a reflection of the nature of language itself. The approach we propose here suggests that the modeling of language should have two parts: (1) an algebraic, discrete part and (2) an optimization part. Our guiding intuition is that learning within the algebraic constraints can be formulated naturally through smooth optimization.

This work lays the foundation for the first part only, namely the discrete algebraic part, which we could also call “a geometry of language”\footnote{We aim to avoid the term “algebraic geometry,” which, while literally appropriate, clashes with the branch of mathematics of the same name}. We use the term “geometry” or “geometry of language” to indicate that this algebraic part doesn’t define any language in its entirety; it can be viewed as a type of space, or a set of rigid constraints, within which later smooth optimization takes place to finalize a definition of language. This dichotomy is at the core of our approach.

The algebraic formalism presented here derives from the following hypothesis: as humans, our capacity for language is not derived solely from our ability to discretize sounds, that is, to transform continuous variations of air pressure into a sequence of distinct sound elements, but also from our ability to stack such signals, which can become abstract. We hypothesize that linguistic discretization and stacking are interdependent. Stacking is somewhat similar to our ability,  when we hear two voices, to pick out one easily, and sometimes both, except that the voices, or the signals, can be abstract. The simplest example of this type of superposition is our ability to hear a word like “Billy” on top of the sounds “bee” and “lee”. “Billy” is abstract. We will define precisely what we mean by stacking or superposition, two words we use informally in this introduction.

The algebraic development presented in this paper is organized into two main parts. Part I, Sections~\ref{sec:gamma-spaces} through~\ref{sec:rewriting-transformations}, will define the formalism of superposition through objects we call $\gamma$-spaces. It will establish the most important properties of $\gamma$-spaces, including a natural partial ordering and natural mappings between these objects. Part II, Sections~\ref{sec:model-graphs} through~\ref{sec:L5-contextual-reconstruction}, will describe language models of formal languages that increasingly approximate natural language. We describe these language models using graph rewriting rules on graphs whose vertices can be labeled with $\gamma$-spaces and whose edges can be labeled with $\gamma$-transformations. The rewriting rules, in turn, depend on the properties of these labels. These representations give rise to well-defined optimization problems through which their learnability can be investigated.

%% file: sections/01_intellectual_foundations.tex
\section{Intellectual Foundations, Lineage and Related Work}
\label{sec:intellectual-foundations}

The present work rests on two closely connected pillars: Zellig S. Harris's distributional and transformational framework, and its systematic empirical development by Maurice Gross and the lexicon--grammar tradition. Experience in natural language processing and observations about the capabilities and limitations of large language models provide two secondary points of reference. The subtitle of Harris's book, \emph{A Theory of Language and Information: A Mathematical Approach} \citep{Harris1991TheoryLanguageInformation}, points directly to not only the possibility, but the scientific necessity of achieving a completely formal representation of language. We inherit both this mathematical ambition and the central role of syntactic transformations. According to Harris, sentence structure should be understood through relations to other sentences, including relations between active and passive forms and the decomposition of complex sentences into more elementary ones \citep{Harris1965TransformationalTheory,Harris1991TheoryLanguageInformation}. This key insight and Harris’s final synthesis provide a key linguistic reference for the present work.

The present work is methodologically distinct from the Chomskian school of linguistics\footnote{As understood here, the Chomskian school of linguistics refers to the research program initiated by Noam Chomsky and developed in successive frameworks of generative grammar, including transformational-generative grammar, Government and Binding, and the Minimalist Program. Its foundational assumptions and methodological commitments are articulated, among others, in \cite{Chomsky1957SyntacticStructures}, \cite{Chomsky1965Aspects}, and \cite{Chomsky1995Minimalist}}. This distinction rests on the experimental observations Maurice Gross articulated in his critique of generative grammar, On the Failure of Generative Grammar, which he intended as a methodological intervention. Gross aimed not merely to challenge specific theoretical claims, but to disrupt prevailing formal practices and re-anchor linguistics in large-scale experimental description, which he argued had been largely abandoned \cite{Gross1979FailureGG}. Gross’s program, the lexicon-grammar, consists of large-scale, language-wide linguistic analysis \citep{Gross1975Methodes}. Each predicate, whether a verb, a predicate noun, an adjective, or an adverb, is analyzed based on the types of arguments it takes and the transformations that can be applied to it \citep{Gross1975SyntaxeVerbe,Gross1981SyntaxeNom,Gross1986SyntaxeAdverbe}. In that sense, it respects Harris's theoretical framework. A key finding is that predicate properties are highly lexicalized and cannot be generalized in any obvious way; hence the name, lexicon-grammar. While it appears purely experimental, it also reinforces formal consistency. The scope of the lexicon-grammar includes verbal constructions \citep*{BoonsGuilletLeclere1976StructurePhrasesSimples}, nominal predicates and support verbs \citep{GirySchneider1987PredicatsNominaux,Vives2004GrillePredicatsNominaux,BalibarMrabti1995NomsSentiment}, adjectival constructions \citep{Picabia1978ConstructionsAdjectivales,Meunier1999ConstructionAdjectivale,Laporte1997NomsAppropries}, coordination and subordination \citep{Piot1988CoordinationSubordination,LaFauci1988ConjonctionsFinales}, argument classes \citep{GastonGross1994ClassesObjets}, and fixed and multiword expressions \citep{Danlos1981ExpressionsFigees,GuenthnerBlanco2004MultiLexemic}. This collective descriptive effort extends across varieties of French \citep*{LamiroyLeclereKleinLabelle2003BFQS}, Italian \citep*{DAgostinoEliaVietri2004Italian}, Portuguese \citep*{EleuterioRanchhodFreireBaptista1995Portuguese,Vale2001ExpressoesCristalizadas}, Greek \citep{Kyriacopoulou1990DictionnairesGrecs}, Korean \citep{Nam1994ClassificationAdjectivaleCoreen}, English \citep{Machonis1997NeutralVerbs}, and Japanese \citep{Ogata1987FaireSuru}, alongside work on the interpretation and dissemination of the methodology \citep{Tsuruga2004TablesLexiqueGrammaire,Nakamura2002MauriceGross}. Its computational development encompasses electronic dictionaries \citep{Courtois1990DictionnairesMotsSimples}, multilingual resources for proper names \citep*{VitasKrstevMaurel2007Prolex}, local grammars \citep{Gross1997LocalGrammars}, and tools for lexical analysis, parsing, and the extraction of syntactic lexicons from descriptive tables \citep{Silberztein1993Intex,Roche1993These,ConstantTolone2010LGExtract}.

These linguistic foundations guide what the model must describe; the algebraic theory of formal languages, namely combinatorics on words \citep{Lothaire1997CombinatoricsWords}, provides a framework for formalization \citep{Gross1966ApplicationsGeometriques}. Approaches to defining families of formal languages, where each language is a subset of a free monoid, fall into three broad approaches. (1) The generative definition views a language as the set of strings produced by an explicit process; generative grammars belong to this category because the process is specified by rewriting rules. (2) states that a language is defined by a parser: it is the set of strings a given parser recognizes. It views a language as the set of strings recognized by an explicit procedure, a parser.  (3) A language is defined through algebraic constraints. It characterizes a language family as the least family satisfying a set of algebraic conditions. These categories are not exclusive.  For instance, the Kleene language family is first defined algebraically (category (3)), but a Kleene language can also be recognized by a finite-state automaton (category (2)), and such an automaton can be used to define a process (namely path enumeration) that generates the strings of that language. However, these categories offer different ways to approach the problem, and this monograph takes the approach of algebraic constraints (category (3)). In that respect, we follow the pioneering work of Marcel-Paul Schützenberger \citep{Schutzenberger1965FiniteMonoids}. The introduction to Tome V of his \emph{Œuvres complètes} summarizes this perspective clearly. Schützenberger repeatedly sought algebraic formulations of properties first observed in grammars, treating non-commutative objects, such as words, codes, grammars, and series, as natural objects of algebraic analysis \citep[p.~iv]{BerstelLascouxPerrin2009IntroductionTome5}. The present work is also grounded in Samuel Eilenberg's classic  \emph{Automata, Languages, and Machines} \cite{eilenberg:74}, which provides a  unified algebraic treatment of automata and formal languages, and clarifies  the relation between computability and constraint-based definition.

Alongside this algebraic lineage, compiler theory provided methods for computing syntactic representations from strings and grammars\citep{AhoUllman1972,Aho1986Compilers}. Grammar-based approaches to natural language processing likewise use explicit grammars to describe and analyze sentence structure \citep{Gazdar1985GPSG,Bresnan1982LFG,Shieber1986Unification,SchabesJoshi1990ParsingLTAG}. The Penn Treebank \citep{Marcus1993PennTreebank} provided the syntactically annotated data that Klein and Manning \citep{KleinManning2003} used to train and evaluate their statistical parser. This computational tradition provides useful experience with representations and algorithms; our algebraic definitions of language membership impose no requirement of efficient or terminating recognition.

Finite-state methods emerged naturally as computational practices were optimized. However, we take the view that, far from being mere implementation hacks, their prevalence reflects deep properties of language. For instance, \emph{Finite-State Language Processing} \citep{RocheSchabes1997} and \emph{Extended Finite State Models of Language} \citep{Kornai1999} bring together applications ranging from morphology and tagging to parsing and speech recognition. Applications of finite-state methods include tagging \citep{RocheSchabes1997POS}, parsing and grammar approximation \citep{Roche1997Parsing,Tapanainen1997,PereiraWright1997,Grefenstette1999LightParsing}, transduction and speech processing \citep{Mohri1997,Mohri1997FiniteStateTransducers,PereiraRiley1997,MohriPereiraRiley1999}, local grammars \citep{Gross1997LocalGrammars}, lexical analysis \citep{Silberztein1997}, and morphology and morphosyntax \citep{Koskenniemi1983,Koskenniemi1984,Karttunen1983,Karttunen1994,Karlsson1985,Beesley1996,BeesleyKarttunenGerman,YonaWintner2005}. Voutilainen's finite-state grammar of English illustrates how regular constraints on clause boundaries and syntactic functions can guide the analysis of a sentence \citep{KoskenniemiTapanainenVoutilainen1992,Voutilainen1997}. The author's 1993 dissertation used finite-state transducers to analyze French syntax \citep{Roche1993These}. In 1996, Steven Abney described a finite-state cascade for partial parsing in which each level builds phrases from the output of the preceding level \citep{Abney1996Cascades}. The author's experience in designing and testing finite-state parsing methods \citep{Roche1997Parsing} helped motivate the algebraic perspective developed here.

Beyond Harris's own program and Chomsky's early work, the mathematical representation of natural language has attracted sustained interest since the 1950s, whether addressing language as a whole or particular aspects of its structure and meaning (see \citet{Kornai2008MathematicalLinguistics} for an overview). Contributions concern grammatical composition \citep{Lambek1958SentenceStructure,Lambek1999TypeGrammar}; compositional meaning, quantification, and discourse \citep{Montague1970UniversalGrammar,montague1970english,montague1973ptq,Kamp1981TruthRepresentation}; graph representations of meaning \citep{Sowa1976ConceptualGraphs,BanarescuEtAl2013AMR}; and algebraic composition, vector representations, and sentence equations \citep{CoeckeSadrzadehClark2010Meaning,SadrzadehClarkCoecke2013RelativePronouns,CoeckeWang2021GrammarEquations}. To the best of our knowledge, these approaches differ substantially from the framework presented here.

Beyond these formal approaches, broader considerations constrain the natural language models we seek, even when the corresponding phenomena lie outside the scope of this article. Although we do not treat metaphor directly here, the phenomena explored by \citet{LakoffJohnson1980Metaphors} and \citet{FauconnierTurner2002WayWeThink} constitute a background constraint on the models we consider. Ultimately, a model of natural language should naturally account for metaphor and conceptual blending in its treatment of meaning.

Likewise, although we do not address language origins and evolution here, a model of natural language should be compatible with them. We find Everett's account of language emerging gradually through the cultural reuse and elaboration of existing cognitive and communicative capacities, without requiring a single mutation that introduces a specialized grammatical faculty, very convincing \citep{Everett2012,EVERETT2017133,Everett2017b}. Our work relies on the intuition that the set of necessary abilities is actually quite small and can be described formally.

Finally, large language models (LLMs) and deep learning bring us back to the relation between a mathematical account of language and successful language processing. The current view is that the “old” algebraic, procedural natural language processing, also recently called symbolic processing by contrast to the “new” deep learning approach, has become obsolete \citep{hinton2023cambridge,hinton2024romanes}. Geoffrey Hinton made that point in his Turing Award lecture, arguing that deep learning works better \citep{hinton2019turing}\footnote{Geoffrey Hinton did not hesitate to frame the neural turn in provocative terms.  In his 2019 Turing Award Lecture, he described the success of neural machine translation as “the last nail in the coffin of symbolic AI” (\cite{hinton2019turing}).  In subsequent public lectures, he characterized the preceding half-century of artificial intelligence as a “fifty-year error,” whereas large language models demonstrate incredible efficiency without operating on symbols in any classical sense \cite{hinton2023cambridge,hinton2024romanes}. He also compared investment in symbolic approaches to “funding research on gasoline engines” in the age of electric cars, arguing that intelligence doesn’t reside in symbols but in the continuous weights of neural networks. The Transformer marked a turning point in machine translation, achieving a new best result on English-to-German translation and a new single-model best on English-to-French translation \citep{Vaswani2017}. Yet technological dominance does not, by itself, resolve the question of the nature of language.  That neural architectures achieve remarkable linguistic competence without explicit symbol manipulation does not mean that language itself is not symbolic in some ways.  The engineering victory of deep learning, however decisive, leaves open the theoretical problem of what language is.}. We take a fundamentally different view: NLP and deep learning are two components of one problem. Better experimental results for LLMs do not negate the existence of a language model but implicitly assume that such a model is unnecessary for engineering solutions. However, we view architectures such as transformers \citep{Vaswani2017} as an optimization process within a trivial geometry, namely the attention mechanism. As mentioned earlier, we argue that the problem of language representation should be split into an algebraic part (the part we describe throughout this article) that defines a geometry, and an optimization part that applies within the constraints of the first part. Although we are not addressing this in the current work and it remains future work, deep learning fits naturally within this second part.

%% file: sections/01_language_laws.tex
\section{Language Laws: “What Is Language?” Is a Dual Problem}
\label{sec:language-laws}

Before we get to the core of our algebraic description, it is worth pausing to ask: assuming some completely formal representation of language exists, what characteristics should it have?

Certain obvious observations come to mind. For instance, a formalization of language should reflect the fact that any particular language can be learned by infants given the right environment; that language also has some discrete representation, as it is not simply continuous sound wave modulations; that language has the capacity and a natural tendency to evolve; that it is never completely static; that language can be ambiguous or not; that language is used by humans whose mental capacities are not infinite so the resources needed for language are also constrained; that language is also clearly about communication involving two persons making use of a very narrow channel, their speech, to transmit some form of information; that language reflects nearly all aspects of human life and in particular the culture in which it is used. These observations are by no means exhaustive, but, and this is one of the points we wish to make here, they are not all necessary to explain the nature of language. In other words, it would be valuable to organize these observations, these properties, into the core ones without which language is not language and the ones that are consequences of the first batch. For instance, the fact that languages are not static might be deducible from the fact that they are learnable; or not.

We call laws the core characteristics of language from which the others can be deduced.  A helpful comparison is the definition of the exponential function: it could be defined by the property of being equal to its derivative with value 1 at 0, or defined constructively as a power series. In that metaphor, we could think of language laws as the equivalent of the differential-equation definition, a definition that gives just enough constraint to specify that function completely. By contrast, the formal definition of language parallels the constructive definition. In that sense, we call the problem of language formalization dual: it consists of defining two equivalent formalizations.

For the exponential function, the equivalence between the two definitions we just mentioned is perfect and quite simple; here, however, formally defining the exact set of language laws lies well beyond our reach. Nonetheless, it is worth sketching what this set could look like for several reasons. First, it gives a general guiding intuition. It also helps pin down, on the one hand, which properties can be excluded from the core and, on the other hand, which property is constitutive, maybe unexpectedly, of the very nature of language. Most importantly, we hypothesize that formalizing language through this set of minimal characteristics is ultimately possible. 

We outline this set of laws within four broad categories. The first, which we could call the substrata laws, states what the necessary building blocks are. Informally, we see the following three substrata laws:

\begin{itemize}
\item First, addressing the fundamental discrete nature of language, we call the Free Monoid Law the fact that a finite set of elements of some alphabet (understood simply as a finite set, not as the known alphabet of a given language) can be combined through concatenation. 
\item The second law, which we could call the Word Law, states that the elements of the first alphabet can define a second set, called the set of words, through concatenation. The alphabet symbols have no meaning beyond being the letters of this second set\footnote{Ferdinand de Saussure’s arbitrariness of the linguistic sign concerns the relation between signifier and signified~\cite{Saussure1916Cours}. Charles Hockett’s “duality of patterning” more directly describes combining meaningless sound units into meaningful units~\cite{Hockett1960OriginSpeech}.}.
\item The third law, which we could call the Syntax Law, states that words, in turn, can be arranged in sequence while retaining their identity as linguistic units. Applying this last process recursively produces new sequences. This last point, which is hard to delineate now, will be revisited, along with the first two laws, toward the end of the article when the necessary concepts become available.\footnote{Berwick and Chomsky’s proposed “Merge” function comes very close to defining what this law looks like~\cite{BerwickChomsky2016WhyOnlyUs}. However, when we revisit these three laws at the end of the article, we will explain why we believe that “Merge” is not the most natural way to think about the emergence of syntax.}
\end{itemize}

The second category, which we could call the Box Laws, defines size limitations either of language as a whole or of some of its properties. It also consists of three laws:

\begin{itemize}
\item First, the Global Size Law states that, because human cognitive abilities are finite, the representation of language that any particular human holds must also be finite. This constraint concerns the stored representation, not the cardinality of the language it describes. This might sound obvious and maybe not particularly helpful. However, by including this property in the set of laws, we state something radically different from a mere observation. This law states that language is not defined unless it is limited; in other words, without that constraint, language doesn’t exist. Consider this metaphor: imagine a spider web within an open door frame. The door frame limits the size of the web but, more importantly, it provides the structure and the anchors that make that web possible. Similarly, the limits we place on language, including the next two laws, are key underlying reasons language can spring into existence. We consider this observation one of the important contributions of the present work.
\item Second, the Window Law states that the actual output of a language utterance is bounded in length. It simply states that humans are also limited in the length of the sentence they can produce. 
\item The third box law is less directly observable and probably less obvious; we call it the Bird Law. It states that the unit of memory is small. It says that the language representation referred to in the Global Size Law is a set whose elements are small, and that the cost of storing this set equals the sum of the costs of its individual elements. To help visualize this, imagine the set as individual sentences with no particular relation to each other. In particular, they are not part of another structure such as graphs, trees, or subsets, so storing this set is the same as storing each sentence. Naturally, this set could have structure derived from algebraic relations between these sentences, such as similarity relations, but these derived relations require no additional stored information. We used sentences to illustrate the idea; in reality, these elements are richer, and we revisit their nature toward the end of this article.
\end{itemize}

The next category, which we could call the Communication Laws, addresses the fact that language is a tool for communication.

\begin{itemize}
\item First, the Free Monoid Channel Law states that communication can happen through strings of a free monoid. In other words, you can communicate by producing a sequence of elements from a finite alphabet. This doesn’t mean communication is reduced to these kinds of sequences. For instance, someone uttering a meaningful sequence of words may add gestures or facial expressions; the latter, however, could be subtracted, and communication would still be possible.
\item Second, we hypothesize that we also need a Context Law to specify what is being communicated. Human language happens within the context of human interactions, so describing the nature of the channel is not enough; we also need to specify what type of information the locutor can emit and the receiver can reconstruct. We will leave it at this level of informality.
\end{itemize}

The final category contains only one law, the Learnability Law. It states something much stronger than that infants can learn their mother tongue; it states that they can do so with nothing more than what the preceding laws describe. In particular, it posits that no innate language-specific grammatical knowledge is necessary for such learning to occur. This question has long occupied linguists, and we will not enter the debate\footnote{Chomsky’s view of Universal Grammar as an innate ability for humans falls into that category~\cite{Chomsky1965Aspects}.}. We will only formulate two hypotheses. The first is that, although the current statement of this Learnability Law is extremely informal, a formalized version of it exists. In a later section, we will present a formal learning problem illustrating part of this law (see Section~\ref{sec:L1-learning}). The second hypothesis is that this learnability law provides the natural bridge between the algebraic geometry of language and the optimization processes whose outcomes are models of particular languages for a given locutor.

The set of laws matters also because of what it excludes. In particular, as we already noted, this set excludes language's ability to evolve, even from some proto-language. This deliberate omission states that this property, while important, doesn’t belong to the core characteristics. We hypothesize that it can be deduced from the core set. Likewise, we will not discuss any phenomena related to morphology, that is, the different forms of given words such as the tenses for verbs or the different forms of nouns, adjectives, and adverbs, a variability which depends heavily on the language family. 

%% file: sections/02_gamma_spaces.tex
\section{Gamma Spaces}
\label{sec:gamma-spaces}

\subsection{From Sequences to Superpositions}

\begin{figure}[htbp]
  \centering
  \includegraphics[width=3in]{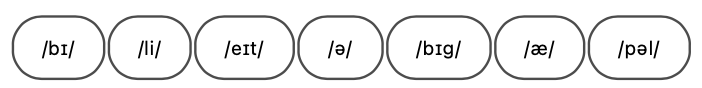}
  \caption{Seven schematic pronunciation units for \emph{Billy ate a big apple}.}
  \label{fig:gamma_intro_t1}
\end{figure}

Consider the short sentence {\em Billy ate a big apple}. The listener understands the sounds produced as a sequence of discrete sounds. Figure~\ref{fig:gamma_intro_t1} shows such a possible sequence. Note that this representation is not meant to be precise, nor does it define phonemes rigorously; it only conveys that a finite, somewhat small set of possible sound elements exists, and that these elements are concatenated to form an intelligible sequence. A wide variety of sound waves can produce each such element; however, somehow, we, as humans, can recognize them as a sequence of discrete elements.

\begin{figure}[htbp]
  \centering
  \includegraphics[width=3in]{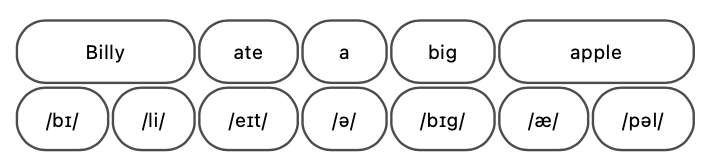}
  \caption{Adding five word blocks.}
  \label{fig:gamma_intro_t2}
\end{figure}

When we hear such a sequence, our consciousness seems to ignore it as a sequence of discrete elements. It seems to transform these sounds into a sequence of words immediately. Figure~\ref{fig:gamma_intro_t2} illustrates this. These words, however, are abstract. Although they derive from the original sounds, they exist only outside the purely physical realm of sound waves.

\begin{figure}[htbp]
  \centering
  \includegraphics[width=3in]{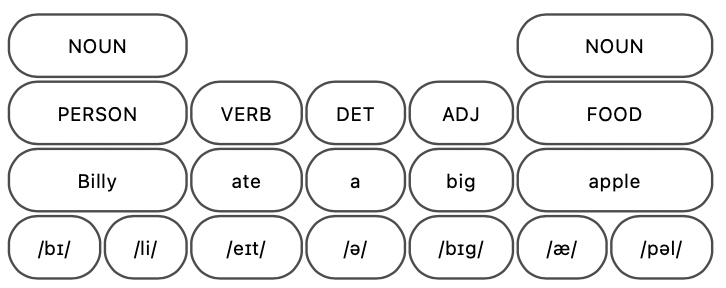}
  \caption{Adding five part-of-speech blocks.}
  \label{fig:gamma_intro_t4}
\end{figure}

If we, as humans, can superimpose abstract symbols on the original, why can't we take that process further? For instance, Figure~\ref{fig:gamma_intro_t4} shows what such symbols might look like. These symbols are abstract indeed, but so are the words “Billy” and “Apple”. This is the core of the view we present in this work: the capacity to superpose abstract symbols into one mental representation is necessary to explain our language. More surprisingly, this turns out to be nearly sufficient. We will call such structures $\gamma-$spaces. In some sense, $\gamma-$spaces are only a mild extension of strings, but they have very rich properties.

\begin{figure}[htbp]
  \centering
  \includegraphics[width=5in]{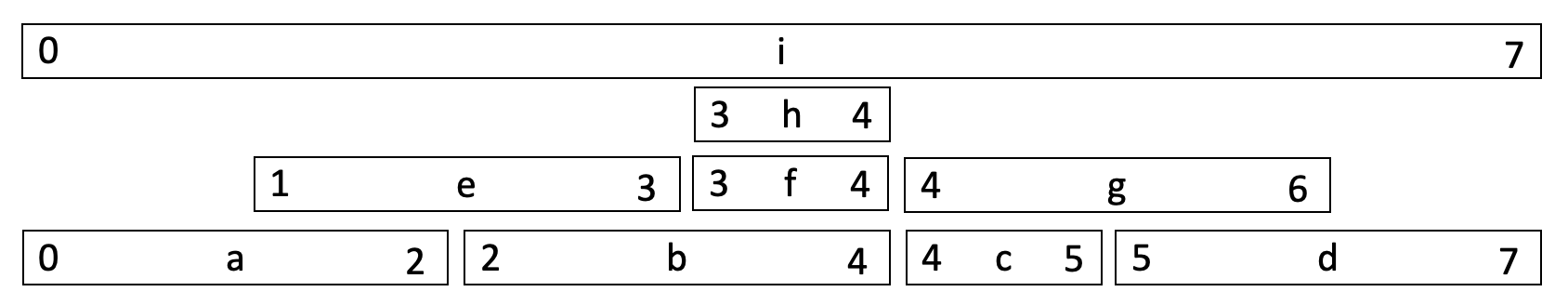}
  \caption{The \(\gamma\)-space \(g_1\) with overlapping blocks.}
  \label{fig:lspace2}
\end{figure}

Figure~\ref{fig:lspace2} shows another $\gamma-$space. A \(\gamma\)-space (we will define it formally later) is simply a set of blocks, where each block is a pair of range and label. We represent the blocks stacked on top of each other for readability, but the $ y$-axis is irrelevant to the definition.

\FloatBarrier

\subsection{Definitions}

Let's now proceed to the formal definition of $\gamma-$spaces: we define

\[
\Ranges := \{(s,e) \in \mathbb{Z}^2 \mid s < e\}
\]
to be the set of all valid ranges: pairs of integers whose start is strictly less than their end.

Given a finite alphabet \(\Sigma\), a \emph{block over \(\Sigma\)} is a triple \((s,\ell,e)\) such that \(\ell \in \Sigma\) and \((s,e) \in \Ranges\). We denote the set of all such blocks by

\[
\mathbb{L}(\Sigma)
:=
\{(s,\ell,e) \mid \ell \in \Sigma,\ (s,e) \in \Ranges\}.
\]

Equivalently, the block \((s,\ell,e)\) may be viewed as the label--range pair \((\ell,(s,e))\).

For any set \(X\), let

\[
\mathcal{P}_{\mathrm{fin}}(X)
:=
\{Y \subseteq X \mid Y \text{ is finite}\}
\]
denote the set of finite subsets of \(X\).

\begin{definition}[\(\gamma\)-space, \(\mathbb{G}(\Sigma)\)]
\label{def:gamma-space}
Given a finite alphabet \(\Sigma\), a \emph{\(\gamma\)-space over \(\Sigma\)} is a finite subset of \(\mathbb{L}(\Sigma)\). We denote the set of all \(\gamma\)-spaces over \(\Sigma\) by
\[
\mathbb{G}(\Sigma)
:=
\mathcal{P}_{\mathrm{fin}}(\mathbb{L}(\Sigma)).
\]
\end{definition}

In particular, the empty set is the empty \(\gamma\)-space over \(\Sigma\).

For a block \(b=(s,\ell,e)\), define the projections

\[
\begin{aligned}
\operatorname{start}(b) &:= s,
& \operatorname{label}(b) &:= \ell, \\
\operatorname{end}(b) &:= e,
& \operatorname{range}(b) &:= (s,e).
\end{aligned}
\]

When the three components are visually unambiguous, we abbreviate the block \((s,\ell,e)\) as \(s\ell e\); for example, \(4c5\) abbreviates \((4,c,5)\). This is typographical shorthand, not a general serialization of blocks.

The \(\gamma\)-space shown in Figure~\ref{fig:lspace2} is

\[
g_1 := \{(0,a,2),(2,b,4),(4,c,5),(5,d,7),(1,e,3),(3,f,4),(4,g,6),(3,h,4),(0,i,7)\}.
\]

Under the compact convention, the same \(\gamma\)-space is written as

\[
g_1 = \{0a2, 2b4, 4c5, 5d7, 1e3, 3f4, 4g6, 3h4, 0i7\}.
\]

Distinct blocks may have the same label because their endpoints are also part of their identity. For example, if \(a \in \Sigma\), then

\[
g' := \{(0,a,1),(1,a,2)\},
\qquad
g' \in \mathbb{G}(\Sigma).
\]

In compact notation, this is \(g' = \{0a1, 1a2\}\).

For a \(\gamma\)-space \(g \in \mathbb{G}(\Sigma)\), we also define, for convenience, its set of positions by

\[
\operatorname{pos}(g)
:=
\{\operatorname{start}(b) \mid b \in g\}
\cup
\{\operatorname{end}(b) \mid b \in g\}.
\]

In particular, \(\operatorname{pos}(\emptyset) = \emptyset\).

\subsection[Structural Equivalence and the
  \texorpdfstring{\(\gamma\)}{Gamma}-Space Monoid]
  {Structural Equivalence and the
  \texorpdfstring{\(\gamma\)}{Gamma}-Space Monoid}
\label{sec:gamma-space-monoid}

Two $\gamma$-spaces that differ only by a rescaling of their ranges are similar. We define this similarity in this section.

For a \(\gamma\)-space \(g \in \mathbb{G}(\Sigma)\) and a strictly increasing map
\(f\colon \operatorname{pos}(g) \to \mathbb{Z}\), define

\[
f_*(g)
:=
\{(f(s),\ell,f(e)) \mid (s,\ell,e) \in g\}.
\]

\begin{definition}[Structural equivalence; \(\mathcal{R}_s\)]
\label{def:structural-equivalence}
For \(g,h \in \mathbb{G}(\Sigma)\), write
\[
g \mathrel{\mathcal{R}_s} h
\]
if there is a strictly increasing bijection
\(f\colon \operatorname{pos}(g) \to \operatorname{pos}(h)\) such that
\(f_*(g)=h\).
\end{definition}

The relation \(\mathcal{R}_s\) is an equivalence relation: the identity map gives reflexivity, the inverse of a strictly increasing bijection gives symmetry, and composition gives transitivity. For \(g \in \mathbb{G}(\Sigma)\), write

\[
[g]_s
:=
\{h \in \mathbb{G}(\Sigma) \mid h \mathrel{\mathcal{R}_s} g\}
\]

for its structural-equivalence class. Thus
\(\mathbb{G}(\Sigma)/\mathcal{R}_s\) is the set of all such classes.

\begin{definition}[Canonical representative]
\label{def:canonical-representative}
Let \(g \in \mathbb{G}(\Sigma)\). If \(g=\emptyset\), set
\[
\operatorname{can}(g):=\emptyset.
\]
If \(g\ne\emptyset\), write
\[
\operatorname{pos}(g)=\{p_0<\cdots<p_{n-1}\},
\]
define the rank map \(\rho_g\colon\operatorname{pos}(g)\to\{0,\ldots,n-1\}\)
by \(\rho_g(p_i)=i\), and set
\[
\operatorname{can}(g):=(\rho_g)_*(g).
\]
We call \(\operatorname{can}(g)\) the canonical representative of \([g]_s\).
\end{definition}

For nonempty \(g\), the rank map is a strictly increasing bijection, so
\[
\operatorname{can}(g)\in[g]_s
\qquad\text{and}\qquad
\operatorname{pos}(\operatorname{can}(g))=\{0,\ldots,n-1\}.
\]

It is the unique member of \([g]_s\) with that position set, because the rank map is the unique strictly increasing bijection from \(\operatorname{pos}(g)\) to \(\{0,\ldots,n-1\}\). The empty class similarly has the unique canonical representative \(\emptyset\). Consequently,

\[
g\mathrel{\mathcal{R}_s}h
\quad\Longleftrightarrow\quad
\operatorname{can}(g)=\operatorname{can}(h).
\]
For instance, the \(\gamma\)-space \(g_1\) of Figure~\ref{fig:lspace2} already
has positions \(\{0,\ldots,7\}\), so \(\operatorname{can}(g_1)=g_1\).

For \(k\in\mathbb{Z}\) and \(g\in\mathbb{G}(\Sigma)\), define translation by
\[
\tau_k(g)
:=
\{(s+k,\ell,e+k)\mid(s,\ell,e)\in g\}.
\]
Define the canonical length of \(g\) by
\[
\lambda(g)
:=
\begin{cases}
0, & g=\emptyset,\\
|\operatorname{pos}(g)|-1, & g\ne\emptyset.
\end{cases}
\]
Structural equivalence preserves the number of positions, so \(\lambda(g)\)
depends only on \([g]_s\). For nonempty \(g\),
\[
\operatorname{pos}(\operatorname{can}(g))=\{0,\ldots,\lambda(g)\}.
\]

\begin{definition}[Concatenation of structural classes]
\label{def:gamma-space-concatenation}
For \([g]_s,[h]_s\in\mathbb{G}(\Sigma)/\mathcal{R}_s\), define
\[
[g]_s\cdot[h]_s
:=
\left[
\operatorname{can}(g)
\cup
\tau_{\lambda(g)}\bigl(\operatorname{can}(h)\bigr)
\right]_s.
\]
\end{definition}

The canonical representatives and \(\lambda(g)\) depend only on the two input classes, so this product is well defined. For nonempty \(g\) and \(h\), if \(m=\lambda(g)\) and \(n=\lambda(h)\), the representative inside the brackets is itself canonical, with position set

\[
\{0,\ldots,m\}\cup\{m,\ldots,m+n\}=\{0,\ldots,m+n\}.
\]
Thus the product joins the last position of the first representative to the
first position of the second. In particular,
\[
[\{(0,a,1)\}]_s\cdot[\{(0,b,1)\}]_s
=
[\{(0,a,1),(1,b,2)\}]_s.
\]

Because \(\operatorname{can}(\emptyset)=\emptyset\),
\(\lambda(\emptyset)=0\), and \(\tau_k(\emptyset)=\emptyset\), the product
formula gives
\[
[\emptyset]_s\cdot[g]_s=[g]_s
\qquad\text{and}\qquad
[g]_s\cdot[\emptyset]_s=[g]_s.
\]
Thus \([\emptyset]_s\) is a neutral element.

\begin{proposition}
\label{prop:gamma-space-monoid}
The operation \(\cdot\) is associative. Consequently,
\[
\bigl(\mathbb{G}(\Sigma)/\mathcal{R}_s,\cdot,[\emptyset]_s\bigr)
\]
is a monoid.
\end{proposition}

The proof is straightforward.

\begin{definition}[Indecomposable structural class]
\label{def:indecomposable-structural-class}
A class \([g]_s\ne[\emptyset]_s\) is \emph{indecomposable} if every
factorization
\[
[g]_s=[h]_s\cdot[k]_s
\]
has \([h]_s=[\emptyset]_s\) or \([k]_s=[\emptyset]_s\).
\end{definition}

We define
\[
\mathcal{A}_\Sigma
:=
\{[g]_s\mid[g]_s\text{ is indecomposable}\}.
\]

\begin{proposition}
\label{prop:gamma-space-free-monoid}
The monoid \(\mathbb{G}(\Sigma)/\mathcal{R}_s\) is free on the set
\(\mathcal{A}_\Sigma\). If \(\Sigma\ne\emptyset\), then
\(\mathcal{A}_\Sigma\) is infinite. Consequently, the monoid is not finitely
generated and is not isomorphic to \(\Delta^*\) for any finite alphabet
\(\Delta\).
\end{proposition}

The proof is given in Appendix~\ref{app:gamma-space-free-monoid}.

\input{sections/02_gamma_spaces_positional}

%% file: sections/02_gamma_spaces_positional.tex

\subsection{Positional Relations: The Structural Vocabulary of
  \texorpdfstring{\(\gamma\)}{Gamma}-Spaces}
\label{sec:positional-relations}

For strings, the only necessary relation between characters in a given string is whether a character falls immediately before or immediately after another. For blocks of $\gamma-$spaces, the relation between two blocks is more elaborate. Two blocks can be one after another, parallel, right-aligned, etc. These relations between the positions of two blocks are fundamental to defining mappings between sets of $\gamma-$spaces. In this section, we formally define these relations.

\begin{definition}[Positional relations on ranges; $\PosRel$]
\label{def:positional-relation}
For ranges \(x=(s_x,e_x)\) and \(y=(s_y,e_y)\), let
\[
E(x,y):=\{s_x,e_x,s_y,e_y\}.
\]
Given a strictly increasing map \(f:E(x,y)\to\mathbb Z\), define
\[
f_*(x):=(f(s_x),f(e_x)),
\qquad
f_*(y):=(f(s_y),f(e_y)).
\]
A relation \(\rho\subseteq\Ranges\times\Ranges\) is a
\emph{positional relation} if, for every \(x,y\in\Ranges\) and every such
map \(f\),
\[
\rho(x,y)
\quad\Longleftrightarrow\quad
\rho\bigl(f_*(x),f_*(y)\bigr),
\]
where \(\rho(x,y)\) means \((x,y)\in\rho\). We denote the set of all
positional relations by
\[
\PosRel
:=
\{\rho\subseteq\Ranges\times\Ranges
  \mid \rho\text{ is a positional relation}\}.
\]
\end{definition}

Equivalently, two ordered pairs of ranges are positionally equivalent when their four endpoints have the same strict order and equality pattern. A positional relation is precisely a union of the resulting equivalence classes.

Given \(\rho\in\PosRel\) and an alphabet \(\Sigma\), the canonical lift of
\(\rho\) to blocks over \(\Sigma\) is the relation
\(\rho^{\mathbb L}_{\Sigma}\) on \(\mathbb L(\Sigma)\) defined by
\[
\rho^{\mathbb L}_{\Sigma}(b_1,b_2)
\quad\Longleftrightarrow\quad
\rho\bigl(\operatorname{range}(b_1),
           \operatorname{range}(b_2)\bigr).
\]
Thus the labels of \(b_1\) and \(b_2\) play no role in its truth value. When
the intended lift is clear, we reuse the symbol \(\rho\) and write
\(b_1\,\rho\,b_2\) as shorthand for
\(\rho^{\mathbb L}_{\Sigma}(b_1,b_2)\).

Two ordered pairs of ranges have the same \emph{primitive order type} when
their corresponding endpoints have the same order and equality relations,
regardless of their numerical coordinates. Each type consists of all pairs
sharing one such pattern. We denote the set of these types by \(\mathcal T\).

For example, the pairs
\[
(x,y)=((1,4),(3,7)),\qquad
(x',y')=((10,30),(20,100))
\]
have the same primitive order type: their endpoints satisfy
\[
s_x<s_y<e_x<e_y,
\qquad
s_{x'}<s_{y'}<e_{x'}<e_{y'}.
\]
In each pair, the first range begins first, the two ranges overlap, and the
second range ends last. The lengths and coordinates differ, but the endpoint
pattern is the same.

This relation between ranges recalls James F. Allen's work on temporal intervals. Indeed, Allen's thirteen basic interval relations are precisely the primitive order types considered here; the following proposition specializes the resulting interval classification to integer ranges and to the invariance condition of Definition~\ref{def:positional-relation}~\cite[p.~835]{Allen1983TemporalIntervals}.

\begin{proposition}[Classification of positional relations]
\label{prop:number-positional-relations}
There are exactly \(13\) primitive order types, and there is a canonical
bijection
\[
\PosRel \cong \mathcal P(\mathcal T).
\]
Consequently,
\[
\lvert\PosRel\rvert=2^{13}=8{,}192.
\]
\end{proposition}

The proof is given in Appendix~\ref{app:positional-relations}.

Table~\ref{tab:named-positional-relations} lists the selected positional relations used below. These relations may be unions of primitive order types and need not be disjoint; \emph{larger} and \emph{shorter} denote containment rather than numerical span length.

\begin{table}[!t]
\centering
\small
\caption[Selected named positional relations]{Selected named positional
  relations used in this monograph. The catalog is illustrative rather than
  exhaustive; \(x=(s_x,e_x)\) is the first operand and \(y=(s_y,e_y)\) the
  second.}
\label{tab:named-positional-relations}
\begin{tabularx}{\textwidth}{@{}c >{\raggedright\arraybackslash}p{0.34\textwidth} >{\raggedright\arraybackslash}X@{}}
\toprule
Symbol & Name & Endpoint condition \\
\midrule
\multicolumn{3}{@{}l}{\textit{Adjacency and order}} \\
\(\NextToRel\) & next-to & \(e_x=s_y\) \\
\(\JustAfterRel\) & just-after & \(s_x=e_y\) \\
\(\FollowedByRel\) & followed-by & \(e_x\leq s_y\) \\
\addlinespace
\multicolumn{3}{@{}l}{\textit{Equality and endpoint alignment}} \\
\(\AlignedRel\) & aligned & \(s_x=s_y \land e_x=e_y\) \\
\(\RightAlignedRel\) & right-aligned & \(e_x=e_y\) \\
\(\LeftAlignedRel\) & left-aligned & \(s_x=s_y\) \\
\addlinespace
\multicolumn{3}{@{}l}{\textit{Containment}} \\
\(\StrictlyLargerRel\) & strictly larger
  & \(s_x\leq s_y \land e_y\leq e_x \land x\neq y\) \\
\(\StrictlyLargerRightAlignedRel\) & strictly larger and right-aligned
  & \(s_x<s_y \land e_x=e_y\) \\
\(\StrictlyLargerLeftAlignedRel\) & strictly larger and left-aligned
  & \(s_x=s_y \land e_y<e_x\) \\
\(\StrictlyShorterRel\) & strictly shorter
  & \(s_y\leq s_x \land e_x\leq e_y \land x\neq y\) \\
\(\StrictlyShorterRightAlignedRel\) & strictly shorter and right-aligned
  & \(s_y<s_x \land e_x=e_y\) \\
\(\StrictlyShorterLeftAlignedRel\) & strictly shorter and left-aligned
  & \(s_x=s_y \land e_x<e_y\) \\
\(\LargerRel\) & larger & \(s_x\leq s_y \land e_y\leq e_x\) \\
\(\LargerRightAlignedRel\) & larger and right-aligned
  & \(s_x\leq s_y \land e_x=e_y\) \\
\(\LargerLeftAlignedRel\) & larger and left-aligned
  & \(s_x=s_y \land e_y\leq e_x\) \\
\(\ShorterRel\) & shorter & \(s_y\leq s_x \land e_x\leq e_y\) \\
\(\ShorterRightAlignedRel\) & shorter and right-aligned
  & \(s_y\leq s_x \land e_x=e_y\) \\
\(\ShorterLeftAlignedRel\) & shorter and left-aligned
  & \(s_x=s_y \land e_x\leq e_y\) \\
\addlinespace
\multicolumn{3}{@{}l}{\textit{Crossing}} \\
\(\CrossRel\) & cross
  & \(s_x<s_y<e_x<e_y \lor s_y<s_x<e_y<e_x\) \\
\(\CrossFirstRel\) & cross-first & \(s_x<s_y<e_x<e_y\) \\
\(\CrossNextRel\) & cross-next & \(s_y<s_x<e_y<e_x\) \\
\bottomrule
\end{tabularx}
\end{table}
\FloatBarrier

In the \(\gamma\)-space \(g_1\) of Figure~\ref{fig:lspace2}, the following
true predicates use the canonical lift to blocks and are read from left to
right:

\begin{itemize}
\item \((3,f,4)\NextToRel(4,g,6)\)
\item \((3,f,4)\AlignedRel(3,h,4)\)
\item \((4,g,6)\StrictlyLargerLeftAlignedRel(4,c,5)\)
\end{itemize}

The first predicate also illustrates direction: its reversed ordered pair
satisfies \((4,g,6)\JustAfterRel(3,f,4)\), not
\((4,g,6)\NextToRel(3,f,4)\).
The second predicate holds despite the different labels \(f\) and \(h\)
because positional relations depend only on ranges. The third records strict
containment with a shared left endpoint.

For a direct illustration of positional invariance, let \(f\) be the strictly
increasing map on the relevant endpoints given by
\(f(3)=10\), \(f(4)=20\), and \(f(6)=40\). Then
\[
f_*(3,4)=(10,20),\qquad f_*(4,6)=(20,40),
\]
and \((10,20)\NextToRel(20,40)\), just as
\((3,4)\NextToRel(4,6)\).

\begin{figure}[htbp] 
  \centering
   \includegraphics[width=6in]{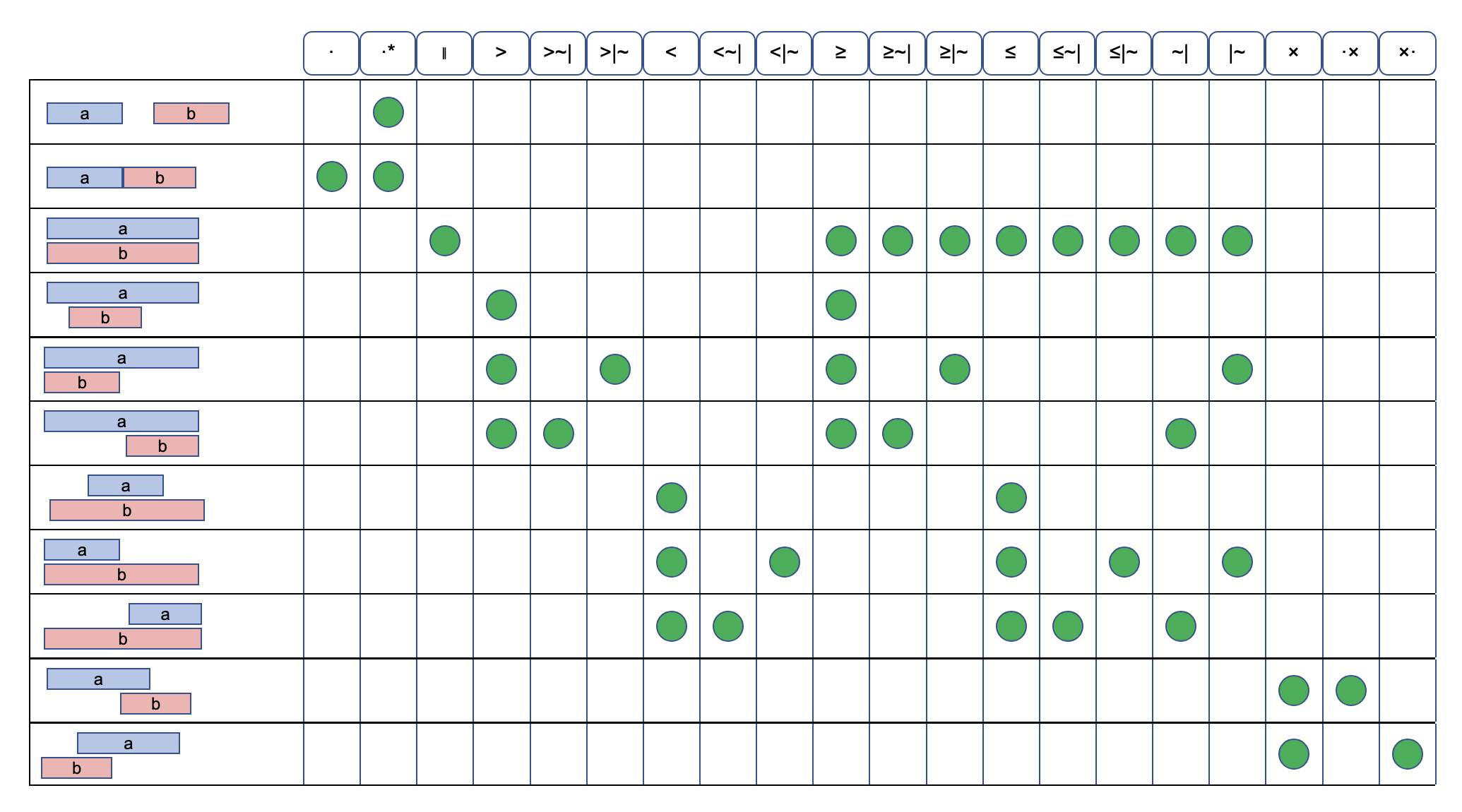}
   \caption{Truth matrix for selected positional relations.}
   \label{fig:opMatrix}
\end{figure}

Figure~\ref{fig:opMatrix} gives an illustrative truth matrix, not a complete
catalog. Each row depicts an ordered pair of ranges \((a,b)\), with the first
operand \(a\) in blue and the second operand \(b\) in pink. Only their
horizontal endpoints are formal; vertical placement is for readability. Each
column represents a selected named positional relation, and a green dot means
that the relation holds for that row's ordered pair. Multiple dots in one row are
expected because the named predicates intentionally overlap.

The matrix displays \(11\) of the \(13\) primitive order types and \(20\) of
the \(21\) named predicates in the shared catalog. It omits the two row
configurations in which \(a\) is strictly after \(b\) with a gap or is
\emph{just-after} \(b\), and it omits the \emph{just-after} column. These
choices keep the figure readable and do not restrict \(\PosRel\).

\subsection{\texorpdfstring{\(\gamma\)}{Gamma}-Spaces as
  Positional-Relation Graphs}
\label{sec:gamma-space-relation-graphs}

If we fix a signature  \(P\subseteq\PosRel\), a given \(\gamma\)-space  can be mapped into a directed graph whose vertices are labeled by the block labels and whose edges are labeled by the valid \(P\)-relations between blocks. This graph is a natural and convenient abstraction of \(\gamma\)-spaces.

\begin{figure}[htbp]
  \centering
  \includegraphics[width=5in]{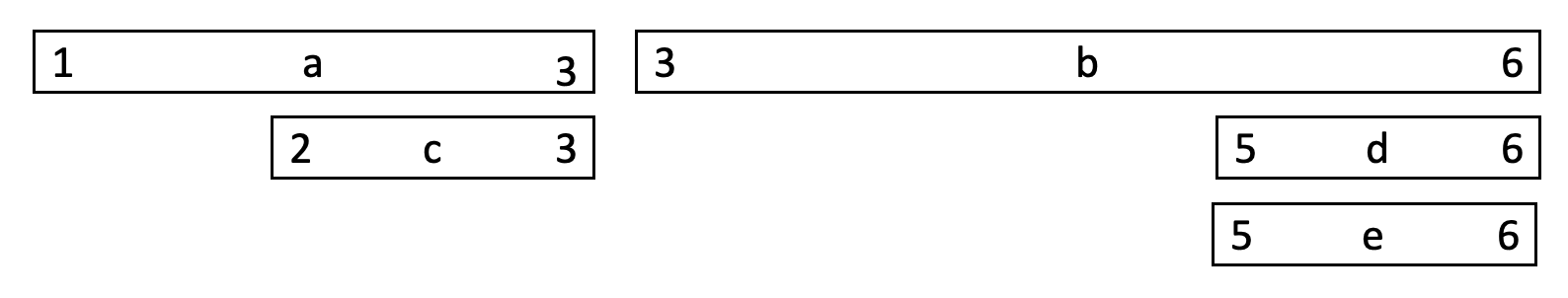}
  \caption{The running \(\gamma\)-space \(g_3\). Vertical placement separates
    overlapping or coextensive blocks and has no formal significance.}
  \label{fig:relation-graph-g3-space}
\end{figure}

As an example, consider the \(\gamma\)-space \(g_3\) in Figure~\ref{fig:relation-graph-g3-space}.

Select the following relation signature:

\[
P_1 := \{
  \NextToRel,\;
  \JustAfterRel,\;
  \AlignedRel,\;
  \StrictlyLargerRightAlignedRel,\;
  \StrictlyLargerLeftAlignedRel,\;
  \StrictlyShorterRightAlignedRel,\;
  \StrictlyShorterLeftAlignedRel
\}
\subseteq \PosRel.
\]

The symbols and endpoint conditions for these seven relations are given in
Table~\ref{tab:named-positional-relations}. This illustrative signature records
directed adjacency, coextensive alignment, and strict containment in which one
endpoint is shared. For this particular \(g_3\), neither of the two
left-aligned strict relations labels an edge, but both remain part of the
selected signature.

\begin{figure}[htbp]
  \centering
  \includegraphics[width=0.7\textwidth]{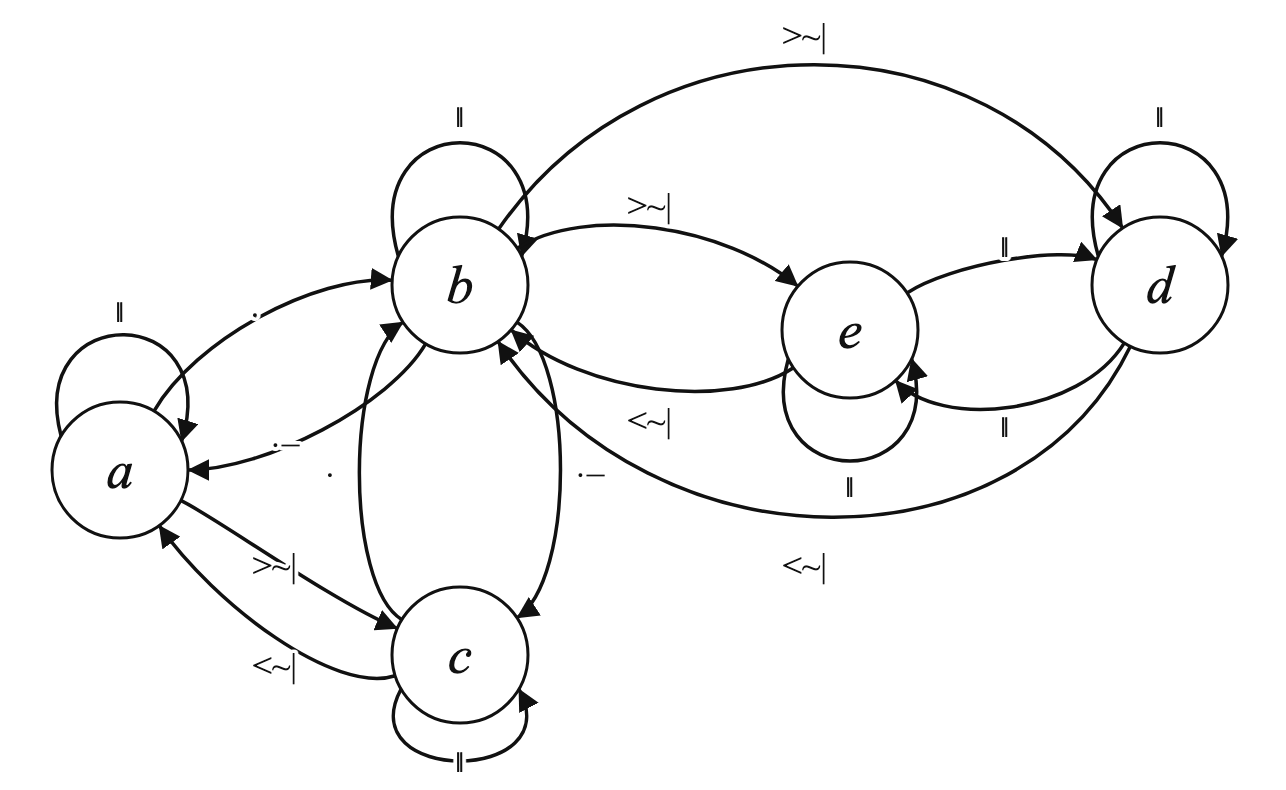}
  \caption{The directed \(P_1\)-relation graph \(\Gamma_{P_1}(g_3)\).
    Vertices bear block labels, and arrows bear positional-relation symbols.}
  \label{fig:relation-graph-g3}
\end{figure}

For \(g_3\) and \(P_1\), the graph \(\Gamma_{P_1}(g_3)\) has five vertices
and exactly 17 directed edges. It is shown in
Figure~\ref{fig:relation-graph-g3}. In the drawing, each vertex bears its block
label, each arrow points from the first operand to the second, and each edge is
labeled by the corresponding positional-relation symbol. The relation
\(\AlignedRel\) contributes a loop at every vertex and, because the distinct
blocks \(d\) and \(e\) are coextensive, also contributes the two edges
\(d\to e\) and \(e\to d\). In general, several differently labeled edges may
connect the same ordered pair when selected predicates overlap.

We can now define formally these graphs:

\begin{definition}[Directed positional-relation graph and isomorphism]
\label{def:directed-positional-relation-graph}
Fix an alphabet \(\Sigma\) and a set \(P\subseteq\PosRel\). A
\emph{directed \(P\)-relation graph over \(\Sigma\)} is a triple
\[
\Gamma=(V,E,\ell),
\]
where \(V\) is a finite set of vertices,
\(E\subseteq V\times P\times V\), and \(\ell\colon V\to\Sigma\) assigns a
block label to each vertex. Loops are allowed, and an ordered pair of vertices
may carry several edges with different relation labels.

Let \(\Gamma=(V,E,\ell)\) and
\(\Gamma'=(V',E',\ell')\) be directed \(P\)-relation graphs over \(\Sigma\).
An \emph{isomorphism} \(\varphi\colon\Gamma\to\Gamma'\) is a bijection
\(\varphi\colon V\to V'\) such that
\[
\ell'\bigl(\varphi(v)\bigr)=\ell(v)
\]
for every \(v\in V\), and, for all \(v_1,v_2\in V\) and \(\rho\in P\),
\[
(v_1,\rho,v_2)\in E
\quad\Longleftrightarrow\quad
\bigl(\varphi(v_1),\rho,\varphi(v_2)\bigr)\in E'.
\]
\end{definition}

\begin{definition}[Graph representation of a \(\gamma\)-space]
\label{def:gamma-space-graph-representation}
Let \(g\in\mathbb{G}(\Sigma)\) and \(P\subseteq\PosRel\). Define
\[
\ell_g\colon g\to\Sigma,
\qquad
\ell_g(b):=\operatorname{label}(b),
\]
and
\[
E_P(g)
:=
\{(b_1,\rho,b_2)\in g\times P\times g
  \mid b_1\,\rho\,b_2\}.
\]
The directed \(P\)-relation graph of \(g\) is
\[
\Gamma_P(g):=\bigl(g,E_P(g),\ell_g\bigr).
\]
Its isomorphism class \([\Gamma_P(g)]_{\cong}\) is called the
\emph{graph representation of \((g,P)\)}. Its members are the concrete graph
representatives of \((g,P)\).
\end{definition}

\begin{definition}[Graph equivalence relative to \(P\)]
\label{def:graph-equivalence-relative-to-p}
Let \(P\subseteq\PosRel\). For \(g,h\in\mathbb{G}(\Sigma)\), write
\[
g\cong_P h
\quad\Longleftrightarrow\quad
\Gamma_P(g)\cong\Gamma_P(h).
\]
For \(g\in\mathbb{G}(\Sigma)\), write
\[
[g]_P:=\{h\in\mathbb{G}(\Sigma)\mid h\cong_P g\}.
\]
\end{definition}

Identity maps, inverses, and compositions of label-preserving
\(P\)-relation-graph isomorphisms are again label-preserving
\(P\)-relation-graph isomorphisms. Hence
\(\cong_P\) is an equivalence relation, and its set of equivalence classes is
\[
\mathbb{G}(\Sigma)/{\cong_P}.
\]

\begin{proposition}[Structural equivalence refines graph equivalence]
\label{prop:structural-implies-graph-equivalence}
For every \(P\subseteq\PosRel\) and every
\(g,h\in\mathbb{G}(\Sigma)\),
\[
g\mathrel{\mathcal R_s}h
\quad\Longrightarrow\quad
g\cong_P h.
\]
For a restricted relation signature, the converse can fail.
\end{proposition}

The proof is given in Appendix~\ref{app:gamma-space-relation-graphs}.

\begin{figure}[htbp]
  \centering
  \includegraphics[width=4in]{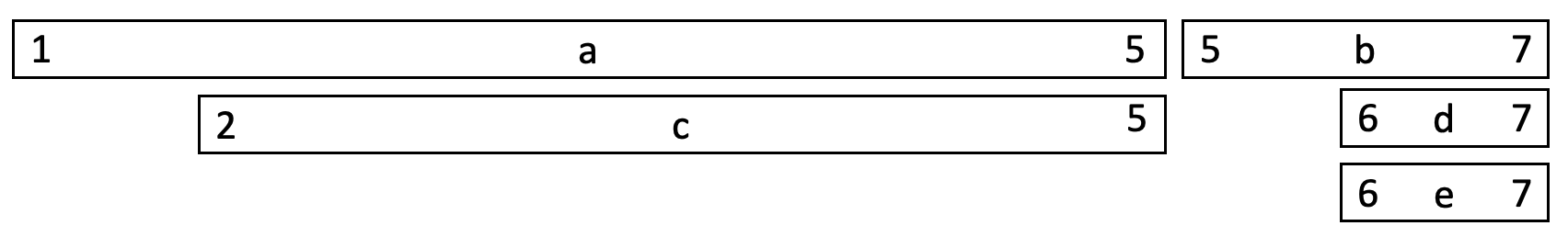}
  \caption{The \(\gamma\)-space \(g_4\), obtained from \(g_3\) by a
    strictly increasing renumbering of endpoints.}
  \label{fig:relation-graph-g4-space}
\end{figure}

The \(\gamma\)-spaces \(g_3\) in
Figure~\ref{fig:relation-graph-g3-space} and \(g_4\) in
Figure~\ref{fig:relation-graph-g4-space} illustrate the forward implication.

\FloatBarrier

The strictly increasing endpoint bijection
\(f\colon\{1,2,3,5,6\}\to\{1,2,5,6,7\}\)
is given by
\[
1\mapsto1,
\quad 2\mapsto2,
\quad 3\mapsto5,
\quad 5\mapsto6,
\quad 6\mapsto7.
\]
This bijection sends \(g_3\) to \(g_4\). Hence
\(g_3\mathrel{\mathcal R_s}g_4\), and consequently
\(g_3\cong_{P_1}g_4\).

\subsection{Positional Operators: From Conditions to Range Construction}
\label{sec:positional-operators}

We now move from relations to operators on blocks. Positional relations tell us whether an ordered pair of ranges has a given endpoint configuration, but the truth of such a relation does not specify a resulting range. A positional operator adds a chosen output rule to a positional domain. It is therefore a partial range-combination operation: it applies only to range pairs in that domain, and, when defined, returns a range. 

For example, the following are relation predicates:

\[
(2,3)\StrictlyShorterRightAlignedRel(1,3),
\qquad
(2,3)\NextToRel(3,4).
\]

The first predicate states that $(2,3)$ is strictly shorter and right-aligned
with $(1,3)$; the second states that $(2,3)$ is next-to $(3,4)$. Neither
predicate by itself determines an output. For the selected operators
$\mu_{\mathrm{shortR}}$ and $\mu_{\mathrm{next}}$ introduced below, we choose
the first operand as the result in the first example and the covering span as
the result in the second\footnote{$(2,3)=(2,3)\circ\![\mu_{\mathrm{shortR}}](1,3)$ should be read "first operand $(2,3)$ followed by operator $\circ\![\mu_{\mathrm{shortR}}]$ followed by second operand $(1,3)$. Also, $\mathrm{shortR}$ stands for "shorter than and right aligned with."}:

\[
(2,3)=(2,3)\circ\![\mu_{\mathrm{shortR}}](1,3),
\qquad
(2,4)=(2,3)\circ\![\mu_{\mathrm{next}}](3,4).
\]

Their domain relations are $\StrictlyShorterRightAlignedRel$ and
$\NextToRel$, respectively. These relations license the two input
configurations; the output rules belong to the selected operators themselves.

\begin{definition}[Positional operators on ranges; $\PosOp$]
\label{def:positional-operator}
Let
\[
\mu:\Ranges\times\Ranges\rightharpoonup\Ranges
\]
be a partial binary map. Its \emph{domain relation}
$\operatorname{rel}(\mu)\subseteq\Ranges\times\Ranges$ is defined by
\[
\operatorname{rel}(\mu)(x,y)
\quad\Longleftrightarrow\quad
\mu(x,y)\text{ is defined}.
\]
We call $\mu$ a \emph{positional operator} if it satisfies the following
conditions:
\begin{enumerate}
  \item $\operatorname{rel}(\mu)\in\PosRel$.
  \item It is \emph{endpoint-conservative}: if
    $\mu(x,y)=(s,e)$ is defined, then
    \[
    \{s,e\}\subseteq E(x,y).
    \]
  \item It is \emph{equivariant}: for every $x,y\in\Ranges$ and every
    strictly increasing map $f:E(x,y)\to\mathbb Z$, whenever $\mu(x,y)$ is
    defined,
    \[
    \mu\bigl(f_*(x),f_*(y)\bigr)
    =
    f_*\bigl(\mu(x,y)\bigr).
    \]
    The first condition ensures that the transformed input lies in the
    domain of $\mu$. If $\mu(x,y)=(s,e)$, endpoint conservation makes the
    right-hand side well defined by
    $f_*\bigl(\mu(x,y)\bigr):=(f(s),f(e))$.
\end{enumerate}

Fix a finite, nonempty set $\PosOp$ of positional operators. Distinct
operators in $\PosOp$ may have the same domain relation and different
output rules.
\end{definition}

The domain-relation assignment gives a map
\[
\operatorname{rel}:\PosOp\longrightarrow\PosRel,
\qquad
\mu\longmapsto\operatorname{rel}(\mu).
\]

This map need not be injective: two distinct selected operators may be
defined on exactly the same range pairs but return different ranges.
It need not be surjective either, since a positional relation need not be
the domain of any selected operator. The domain relation specifies where
an operator applies; its output rule specifies what it returns.

We use a distinct symbol for each operator in $\PosOp$, including operators
that share the same domain relation. We write
\[
x\circ\![\mu]y
\]
for the application $\mu(x,y)$. A familiar operator may use the symbol of
its domain relation: in operator position the symbol denotes the selected
function, whereas in relation position it denotes the predicate. Other
operators with the same domain use different symbols.

Two output policies suffice for the selected examples used here. Given
$\rho\in\PosRel$ and ranges $x=(s_x,e_x)$ and $y=(s_y,e_y)$, define
\[
\operatorname{first}_{\rho}(x,y):=x,
\qquad
\operatorname{cover}_{\rho}(x,y)
:=
\bigl(\min(s_x,s_y),\max(e_x,e_y)\bigr)
\]
whenever $\rho(x,y)$ holds, and leave both maps undefined otherwise.
The covering-span policy returns the smallest range containing both operands;
it combines their endpoints and does not concatenate words, labels, or
$\gamma$-space blocks. For example, $\operatorname{first}_{\NextToRel}$
and $\operatorname{cover}_{\NextToRel}$ have the same domain but satisfy
\[
\operatorname{first}_{\NextToRel}((1,3),(3,5))=(1,3),
\qquad
\operatorname{cover}_{\NextToRel}((1,3),(3,5))=(1,5).
\]
Both may belong to $\PosOp$ and are denoted by distinct symbols.
Table~\ref{tab:selected-positional-operators} records
representative instances from the selected family. Each row specifies the
partial function by giving both its domain relation and its output rule.

\begin{table}[htbp]
\centering
\small
\caption[Selected positional operators]{Selected positional operators used as
  recurring examples. The table is illustrative rather than an exhaustive
  enumeration of $\PosOp$; the output policy is part of the operator and is
  not determined by the associated relation.}
\label{tab:selected-positional-operators}
\begin{tabularx}{\textwidth}{@{}l c >{\raggedright\arraybackslash}X l@{}}
\toprule
Selected operator & Symbol & Domain relation and condition & Output \\
\midrule
$\mu_{\mathrm{next}}$ & $\NextToRel$
  & next-to: $e_x=s_y$ & $(s_x,e_y)$ \\
$\mu_{\mathrm{follow}}$ & $\FollowedByRel$
  & followed-by: $e_x\leq s_y$ & $(s_x,e_y)$ \\
$\mu_{\mathrm{align}}$ & $\AlignedRel$
  & aligned: $s_x=s_y\land e_x=e_y$ & $x$ \\
$\mu_{\mathrm{largeR}}$ & $\StrictlyLargerRightAlignedRel$
  & strictly larger and right-aligned: $s_x<s_y\land e_x=e_y$ & $x$ \\
$\mu_{\mathrm{shortR}}$ & $\StrictlyShorterRightAlignedRel$
  & strictly shorter and right-aligned: $s_y<s_x\land e_x=e_y$ & $x$ \\
\bottomrule
\end{tabularx}
\end{table}
\FloatBarrier

Thus, for example,
\[
\mu_{\mathrm{next}}=\operatorname{cover}_{\NextToRel},
\qquad
\mu_{\mathrm{shortR}}
=
\operatorname{first}_{\StrictlyShorterRightAlignedRel}.
\]

All displayed operators are positional: their domain relations belong to $\PosRel$; both output policies reuse input endpoints; and strictly increasing renumberings commute with first-operand selection and with minimum and maximum.

For an application of $\mu\in\PosOp$ whose left and right operands serialize
as $u$ and $v$, respectively, the prefix serialization is
\[
\bigl(\mu\;u\mathbin{\vert}v\bigr),
\]
where $\mu$ stands for the operator's symbol, treated as a single token.
For the selected operator $\mu_{\mathrm{shortR}}$, whose symbol is
$\StrictlyShorterRightAlignedRel$, this gives
\[
(\StrictlyShorterRightAlignedRel\;(2,3)\mathbin{\vert}(1,3)),
\]
while its formal application is
\[
(2,3)
=
(2,3)\circ\![\mu_{\mathrm{shortR}}](1,3).
\]

In the tree serializations defined later, the next-to token may be suppressed
and represented by juxtaposition.

\FloatBarrier

\newpage
\subsection{Partial Order of Gamma Spaces}
\label{sec:gamma-space-order}

\begin{figure}[!htbp]
  \centering
  \includegraphics[width=0.67\textwidth]{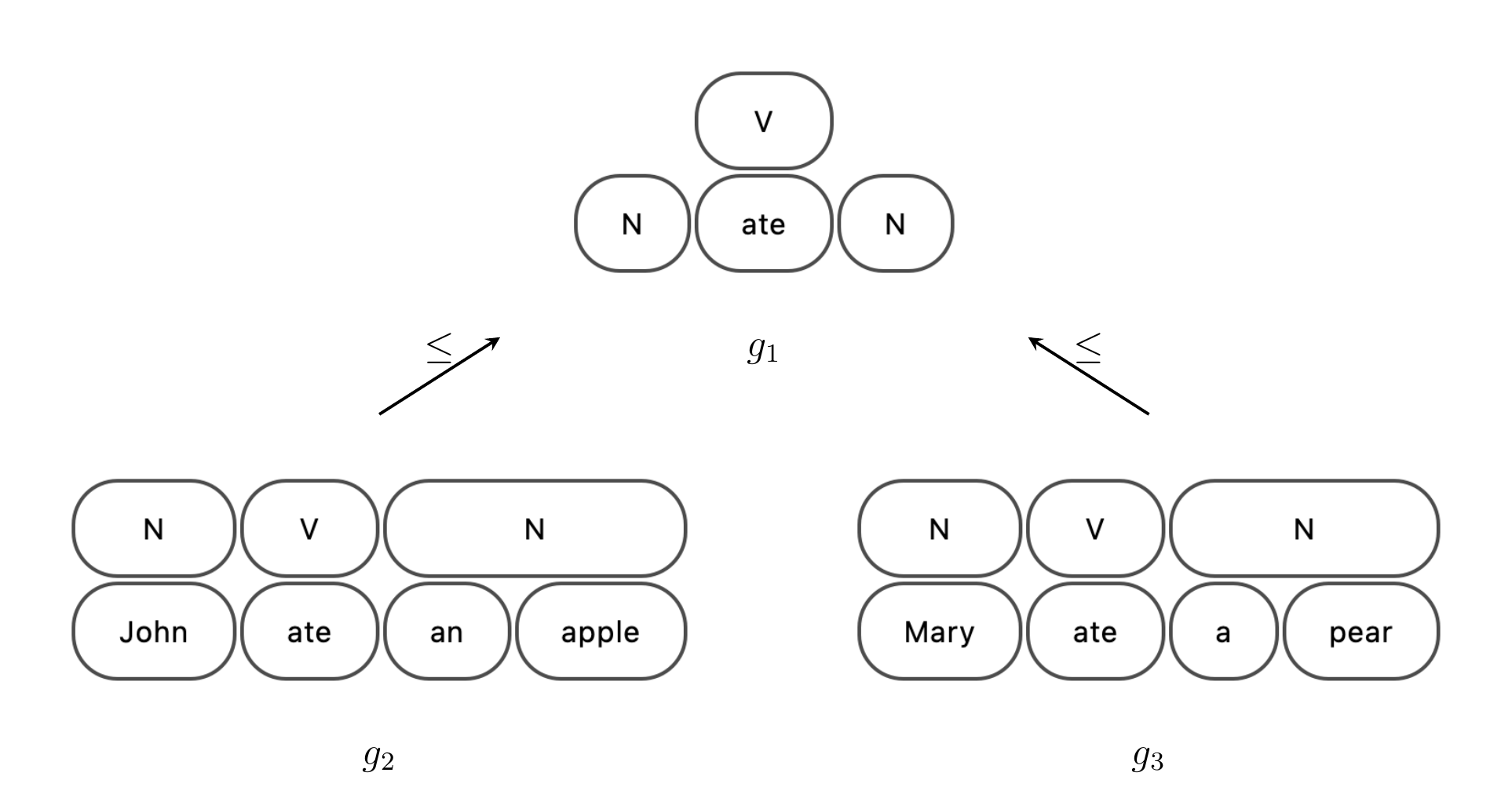}
  \caption{Illustration of the \(\gamma\)-space information preorder. Each of
    \(g_2\) and \(g_3\) contains an increasing copy of \(g_1\), so
    \(g_2\leq g_1\) and \(g_3\leq g_1\). Adding blocks therefore moves
    downward in the order.}
  \label{fig:gamma-space-information-order-example}
\end{figure}
\FloatBarrier

Later constructions compare a concrete \(\gamma\)-space with a structural pattern that may mention fewer blocks. The following order records this comparison. Informally, \(A\leq B\) means that \(A\) contains an order-preserving copy of \(B\), possibly together with additional blocks. Thus \(A\) is at least as informative, or at least as specific, as \(B\). Adding blocks moves downward in the order, whereas removing requirements moves upward toward more general \(\gamma\)-spaces. In particular, ordinary set inclusion is reversed: \(B\subseteq A\) implies \(A\leq B\).

\begin{definition}[Gamma-space information preorder]
\label{def:gamma-space-order}
For \(A,B\in\mathbb{G}(\Sigma)\), define
\[
A\leq B
\quad\Longleftrightarrow\quad
\begin{gathered}
\text{there is a strictly increasing injection }
f\colon\operatorname{pos}(B)\hookrightarrow\operatorname{pos}(A)\\
\text{such that }f_*(B)\subseteq A.
\end{gathered}
\]
We call \(f\) a \emph{witnessing increasing embedding}. When \(B=\emptyset\),
the unique empty map is such an embedding into every \(A\).
\end{definition}

\begin{proposition}[Preorder and quotient order]
\label{prop:gamma-space-order}
The relation \(\leq\) is a preorder on \(\mathbb{G}(\Sigma)\), is invariant
under structural equivalence in both arguments, and satisfies
\[
A\leq B\text{ and }B\leq A
\quad\Longleftrightarrow\quad
A\mathrel{\mathcal R_s}B.
\]
Consequently, the induced relation
\[
[A]_s\leq[B]_s
\quad\Longleftrightarrow\quad
A\leq B
\]
is a partial order on \(\mathbb{G}(\Sigma)/\mathcal R_s\). Its greatest
element is \([\emptyset]_s\).
\end{proposition}

The proof, which is straightforward, appears in Appendix~\ref{app:gamma-space-order} for completeness.

Canonical representatives remove irrelevant integer names, but they do not in general reduce the order test to literal set inclusion. Equivalently, the induced order on structural classes is defined in canonical form by

\[
[A]_s\leq[B]_s
\quad\Longleftrightarrow\quad
\begin{gathered}
\text{there is a strictly increasing injection }\\
i\colon
\operatorname{pos}\bigl(\operatorname{can}(B)\bigr)
\hookrightarrow
\operatorname{pos}\bigl(\operatorname{can}(A)\bigr)\\
\text{such that }
i_*\bigl(\operatorname{can}(B)\bigr)
\subseteq\operatorname{can}(A).
\end{gathered}
\]

The map \(i\) remains necessary because extra blocks in \(A\) may introduce new interior endpoints. For example, let

\[
B=\{(0,a,2)\},
\qquad
A=\{(0,a,2),(1,a,2)\}.
\]
Then \(A\leq B\), while \(A\) and \(B\) are not structurally equivalent, but
\[
\operatorname{can}(B)=\{(0,a,1)\}
\not\subseteq
\operatorname{can}(A)=A.
\]

The increasing map \(i(0)=0,\ i(1)=2\) supplies the required canonical embedding.

\begin{definition}[Strict order and principal down-sets]
\label{def:gamma-space-strict-order}
On structural classes, define
\[
[A]_s<[B]_s
\quad\Longleftrightarrow\quad
[A]_s\leq[B]_s\text{ and }[A]_s\neq[B]_s,
\]
and define the principal down-set generated by \([B]_s\) as
\[
\mathord{\downarrow}[B]_s
:=
\bigl\{[A]_s\in\mathbb{G}(\Sigma)/\mathcal R_s
  \mathrel{\big|}[A]_s\leq[B]_s\bigr\}.
\]

When no ambiguity arises, we suppress structural-class brackets and write
\(A\leq B\), \(A<B\), and \(\downarrow B\). With this convention,
\(A<B\) means \(A\leq B\) and \([A]_s\neq[B]_s\); equivalently, \(A\) and
\(B\) are not structurally equivalent.
\end{definition}

For a concrete example, consider

\[
g_1=\{(0,a,1),(1,b,2)\},
\qquad
g_2=\{(0,a,2),(2,b,3),(2,c,3)\}.
\]
The strictly increasing map
\[
f\colon\{0,1,2\}\longrightarrow\{0,2,3\},
\qquad
f(0)=0,\quad f(1)=2,\quad f(2)=3,
\]
satisfies
\[
f_*(g_1)
=\{(0,a,2),(2,b,3)\}
\subsetneq g_2.
\]

Therefore \(g_2<g_1\). This example displays all three directions at once:
\(g_2\) is lower in the order, larger by set inclusion after reindexing, and
more specific because it requires the additional \(c\)-block.

%% file: sections/03_simple_transformations.tex
\section{Simple Transformations on
  \texorpdfstring{\(\gamma\)}{Gamma}-Spaces}
\label{sec:simple-transformations}

We now turn to mappings on \(\gamma\)-spaces. Before introducing the transformations themselves, we describe their pattern language: basic \(r\)-expressions and finite collections of them, called \(\gamma\)-regexes.

\subsection{\texorpdfstring{\(\gamma\)}{Gamma}-Regex}
\label{sec:gamma-regex}

Consider the \(\gamma\)-space \(g_1\) in Figure~\ref{fig:regex-pattern1}. The shaded blocks form a pattern that we would like to recognize.

\begin{center}
  \centering
  \captionsetup{type=figure,hypcap=false}
  \includegraphics[width=5in]{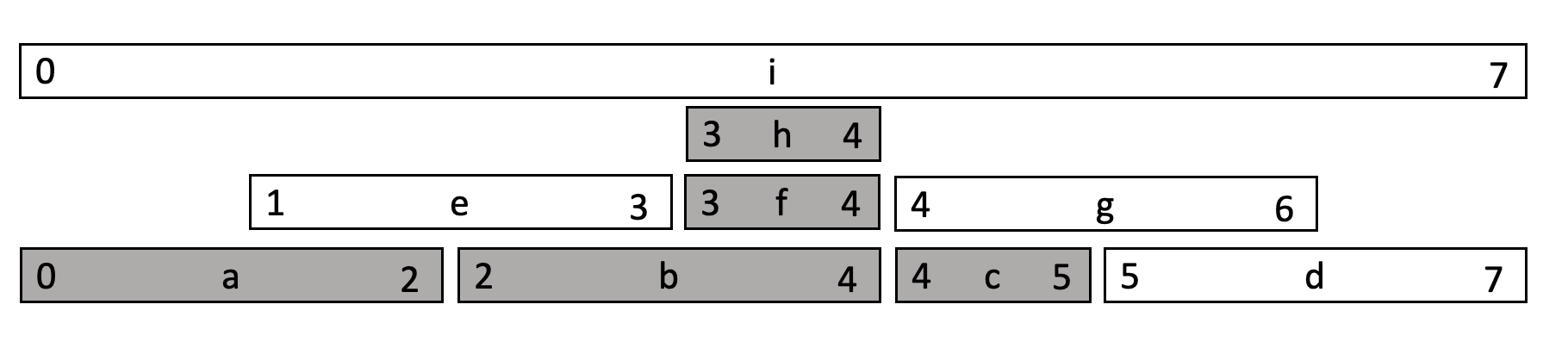}
  \caption{A pattern matched in the \(\gamma\)-space \(g_1\).}
  \label{fig:regex-pattern1}
\end{center}

In words, the pattern asks for an \(a\)-block next to a \(b\)-block; the \(b\)-block must be strictly larger than and right-aligned with two mutually aligned blocks labeled \(f\) and \(h\), and it must be next to a \(c\)-block. Using the positional operators of Section~\ref{sec:positional-relations}, we write this pattern as
\[
r_1
=
a\,
\bigl(>\!\sim\!\!\vert\; b
  \mathbin{\vert}
  (\vert\vert\; f\mathbin{\vert}h)\bigr)
\,c.
\]
Here juxtaposition denotes the next-to operator, while a vertical bar separates the operands of the other binary positional operators.

\begin{figure}[htbp]
  \centering
  \includegraphics[width=2in]{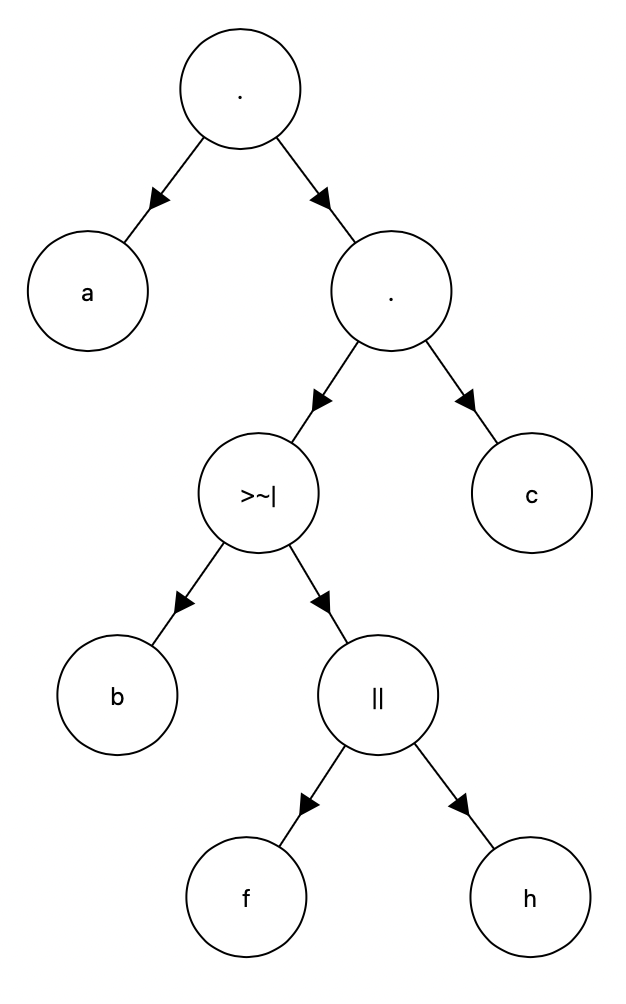}
  \caption{Tree representation of a basic \(r\)-expression.}
  \label{fig:tree-1-regex}
\end{figure}

The expression \(r_1\) serializes the tree in Figure~\ref{fig:tree-1-regex}; its dot-labeled nodes represent the next-to operator.

\clearpage

We define basic \(r\)-expressions through these tree representations. Each node of an \(r\)-tree, called an \emph{\(r\)-node}, is labeled either by a positional operator or by an alphabet symbol.

\begin{definition}[\(r\)-node]
\label{def:r-node}
An \emph{\(r\)-node} consists of:
\begin{itemize}
  \item a type in \(\mathcal T_{\mathrm{regex}}=\{\mathrm{leaf},\mathrm{posop}\}\);
  \item an operator \(\mathrm{pop}\in\PosOp\) when its type is \(\mathrm{posop}\); and
  \item a label in \(\Sigma\) if and only if its type is \(\mathrm{leaf}\).
\end{itemize}
\end{definition}

\begin{definition}[\(r\)-tree]
\label{def:r-tree}
An \emph{\(r\)-tree} is a finite rooted, ordered binary tree
\[
R=(V,E,r,\operatorname{left},\operatorname{right}),
\]
where \(V\) is a finite set of \(r\)-nodes, \(E\subseteq V\times V\) is the set of directed edges from parents to children, \(r\in V\) is the root, and the following constraints hold:
\begin{enumerate}
  \item Every node of type \(\mathrm{leaf}\) has no children.
  \item Every node \(n\) of type \(\mathrm{posop}\) has exactly two distinct children, denoted \(\operatorname{left}(n)\) and \(\operatorname{right}(n)\).
  \item For each node \(n\) of type \(\mathrm{posop}\), its outgoing edges are exactly
    \[
    (n,\operatorname{left}(n))
    \quad\text{and}\quad
    (n,\operatorname{right}(n)).
    \]
  \item Every node other than \(r\) has exactly one parent, and every node is reachable from \(r\).
\end{enumerate}
The order of the children determines the order of the operands: \(\operatorname{left}(n)\) supplies the first operand of \(n.\mathrm{pop}\), and \(\operatorname{right}(n)\) supplies the second.
\end{definition}

\begin{figure}[htbp] 
  \centering
  \includegraphics[width=5in]{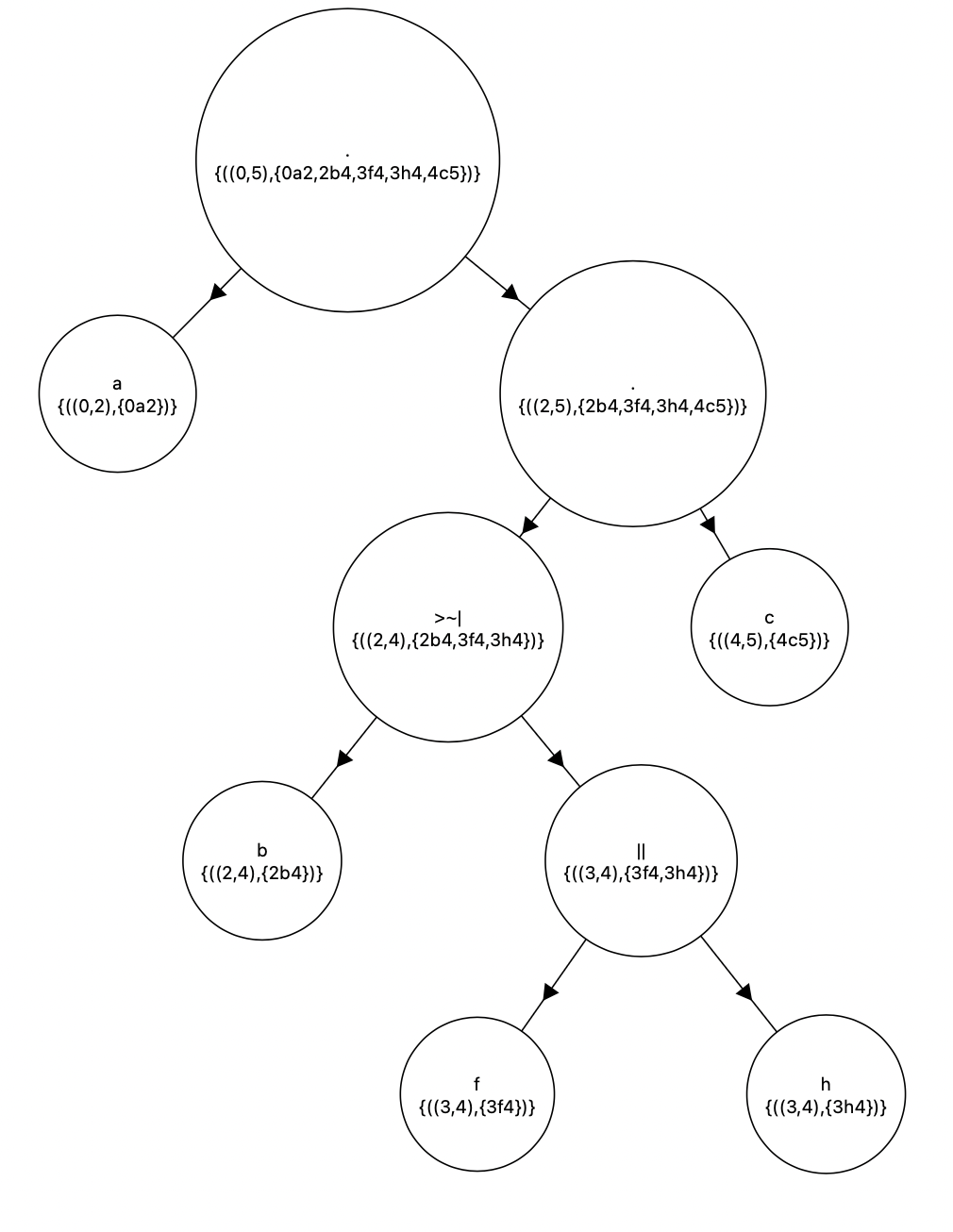}
  \caption{Matching the basic \(r\)-expression \(r_1\) to \(g_1\).}
  \label{fig:tree-3-regex}
\end{figure}

Matching is computed bottom-up. Each leaf is filled with the blocks carrying its label, and each internal node combines the information already computed for its two children whenever its positional operator is defined. Repeating this step up to the root fills in the match information shown in Figure~\ref{fig:tree-3-regex}; the information at the root is the match of the complete \(r\)-tree.

The formal definitions of matches, match sets, recursive matching, basic \(r\)-expressions, and \(\gamma\)-regexes are given in Appendix~\ref{app:gamma-regex}.

\FloatBarrier

\subsection{First Simple
  \texorpdfstring{\(\gamma\)}{Gamma}-Transformations:
  \texorpdfstring{\(\mathbb{T}_{\mathrm{reg0}}(\Sigma)\)}{T-reg0(Sigma)}}
\label{sec:simple-gamma-transformations}

\begin{figure}[htbp]
  \centering
  \includegraphics[width=5in]{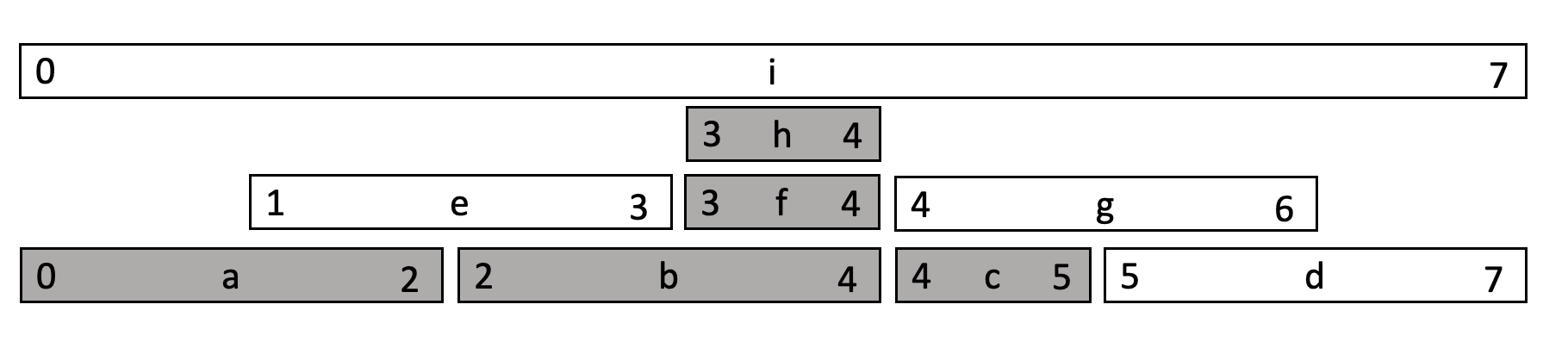}
  \includegraphics[width=5in]{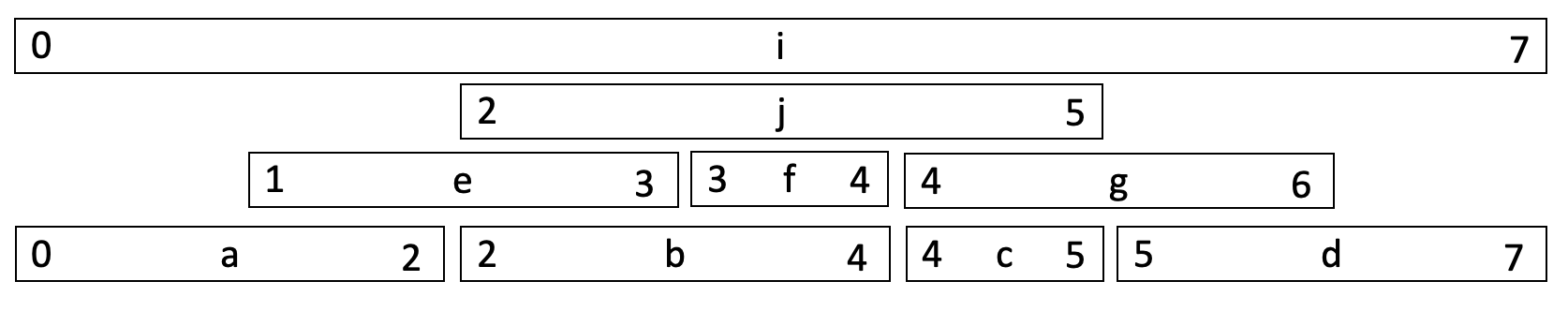}
  \caption{Mapping \(g_1\) to \(g_2\).}
  \label{fig:trans1}
\end{figure}

We are now ready to define a natural family of mappings between \(\gamma\)-spaces, which we call \emph{simple \(\gamma\)-transformations}. Like finite-state transductions, which define mappings on strings (or, more generally, on monoids) from finite-state patterns, simple \(\gamma\)-transformations act on a \(\gamma\)-space according to the patterns it contains. Consider again the match of \(r_1\) against \(g_1\) shown at the top of Figure~\ref{fig:trans1}. We want to map \(g_1\) to \(g_2\), displayed at the bottom of the same figure. The \(\gamma\)-space \(g_2\) is obtained by deleting the \(h\)-block and adding a \(j\)-block whose span is the concatenation of the spans of the \(b\)- and \(c\)-blocks.

As in the preceding subsection, we use a tree as the formal object and a linear serialization as notation for it. Using the t-tree serialization given in Appendix~\ref{app:simple-gamma-transformations}, we write this transformation pattern as the t-expression
\[
e_1
=
a\,
\bigl(+\;j\;
  \bigl(>\!\sim\!\!\vert\;b
    \mathbin{\vert}
    (\vert\vert\;f\mathbin{\vert}(-\;h))\bigr)
\bigr)
\,c.
\]

\begin{figure}[htbp]
  \centering
  \includegraphics[width=2.5in]{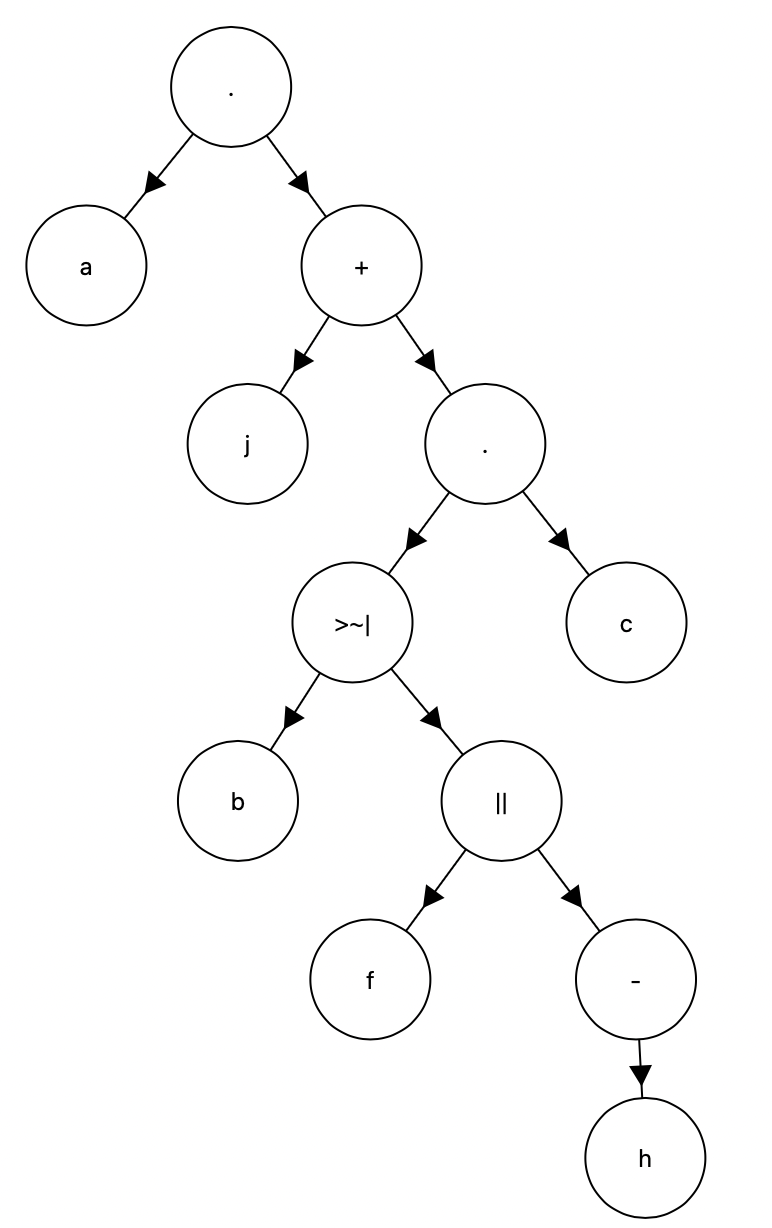}
  \caption{Tree representation \(t_1\) of the expression \(e_1\).}
  \label{fig:tree-2-t-tree}
\end{figure}

The underlying t-tree \(t_1\), whose serialization is \(e_1\), is shown in Figure~\ref{fig:tree-2-t-tree}. We now define t-trees and their transformation semantics recursively on the tree nodes.

\begin{figure}[htbp]
  \centering
  \includegraphics[width=5in]{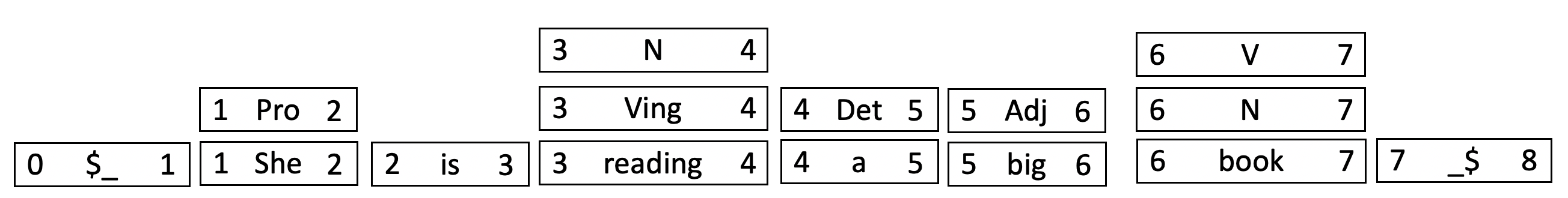}
  \includegraphics[width=5in]{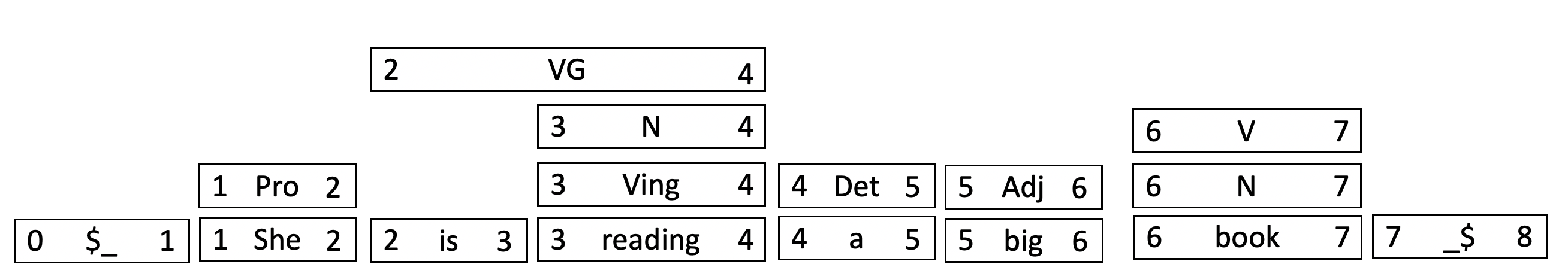}
  \includegraphics[width=5in]{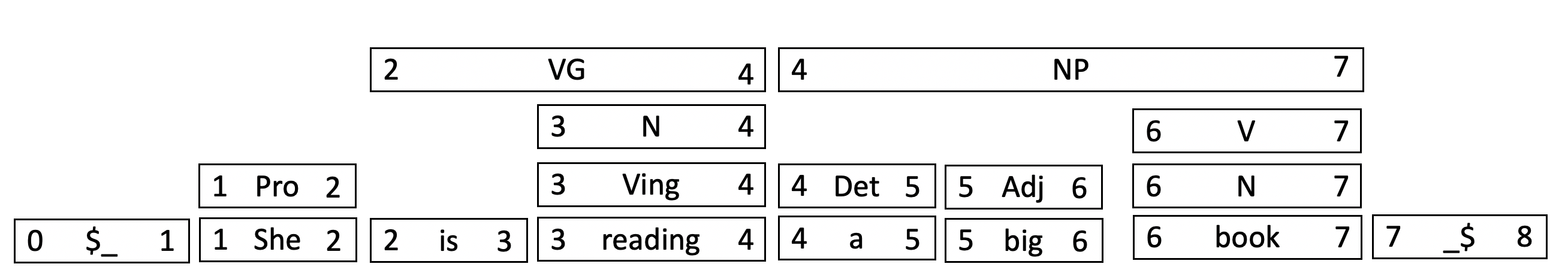}
  \includegraphics[width=5in]{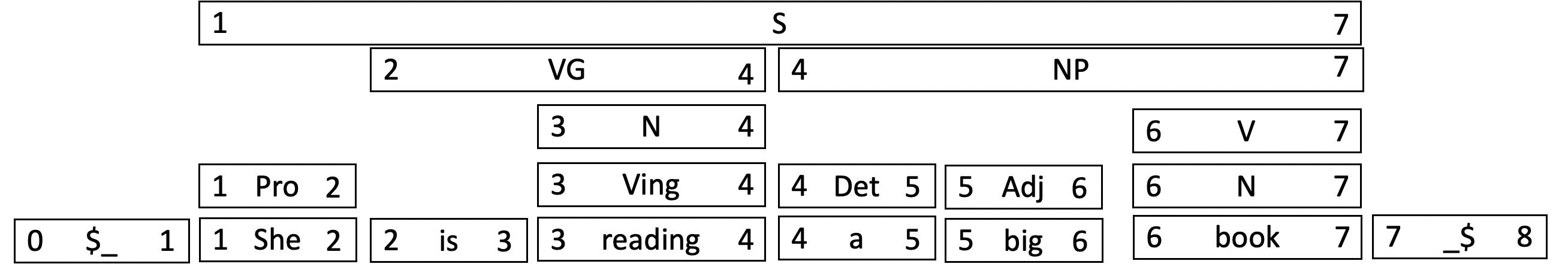}
  \caption{Example of parsing with simple \(\gamma\)-transformations.}
  \label{fig:parse-example}
\end{figure}

Before completing the formal definition, consider the parsing preview in Figure~\ref{fig:parse-example}. It shows four \(\gamma\)-spaces \(g_a\), \(g_b\), \(g_c\), and \(g_d\) from top to bottom. The input \(g_a\) represents \emph{She is reading a big book} after a dictionary lookup has added part-of-speech blocks.

The simple \(\gamma\)-transformation \(\tau_1\) takes \(g_a\) to \(g_b\) by adding the block \(\mathrm{VG}\); \(\tau_2\) takes \(g_b\) to \(g_c\) by adding \(\mathrm{NP}\); and \(\tau_3\) takes \(g_c\) to the final analysis \(g_d\) by adding \(\mathrm{S}\). Thus this bottom-up parse satisfies
\[
g_d=(\tau_3\circ\tau_2\circ\tau_1)(g_a).
\]

This example previews operations defined in the following subsections: parallel rule addition \(\oplus\), deletion-aware composition \(\circledast\), and fixed-point saturation \((\cdot)^\infty\). Using that later notation, let
\[
\tau_{\mathrm{rules}}:=\tau_1\oplus\tau_2\oplus\tau_3.
\]
The example can then be summarized as
\[
g_d=\tau_{\mathrm{rules}}^3(g_a)
=\tau_{\mathrm{rules}}^\infty(g_a),
\]
so \(\tau_{\mathrm{rules}}^\infty\) acts as the parser. The subscript “rules” distinguishes this combined simple \(\gamma\)-transformation from \(\tau_t\), the simple \(\gamma\)-transformation associated with a particular t-tree \(t\).

\clearpage

To define a t-tree, we first define a t-node analogously to an r-node.

\begin{definition}[t-node]
\label{def:t-node}
A \emph{t-node} \(n\) consists of:
\begin{itemize}
  \item a field \(n.\mathrm{type}\) in \(\mathcal T=\{\mathrm{plus},\mathrm{minus},\mathrm{leaf}, \mathrm{plusname},\mathrm{posop}\}\);
  \item a field \(n.\mathrm{pop}\in\PosOp\) if and only if \(n.\mathrm{type}=\mathrm{posop}\); and
  \item a field \(n.\mathrm{label}\in\Sigma\) if and only if \(n.\mathrm{type}\in \mathcal T_{\mathrm{labeled}} :=\{\mathrm{leaf},\mathrm{plusname}\}\).
\end{itemize}
\end{definition}

Thus \(n.\mathrm{type}\), \(n.\mathrm{pop}\), and \(n.\mathrm{label}\) denote the node's type, positional operator, and label, respectively, whenever the latter two fields are defined. T-trees consist of t-nodes arranged according to the following arity constraints.

\begin{definition}[t-tree]
\label{def:t-tree}
A \emph{t-tree} is a finite rooted, ordered tree
\[
t=(V,E,r,\operatorname{child}_1,\operatorname{child}_2),
\]
where \(V\) is a finite set of t-nodes, \(E\subseteq V\times V\) is the set of directed edges from parents to children, \(r\in V\) is the root, and
\[
\operatorname{child}_1,\operatorname{child}_2:V\rightharpoonup V
\]
are partial child functions. We write \(t.\mathrm{root}=r\). The following structural constraints hold:
\begin{enumerate}
  \item The root \(r\) has no parent. Every node other than \(r\) has exactly one parent, and every node is reachable from \(r\).
  \item If \(n.\mathrm{type}\in\{\mathrm{leaf},\mathrm{plusname}\}\), neither \(\operatorname{child}_1(n)\) nor \(\operatorname{child}_2(n)\) is defined.
  \item If \(n.\mathrm{type}=\mathrm{minus}\), \(\operatorname{child}_1(n)\) is defined and \(\operatorname{child}_2(n)\) is not. We call \(\operatorname{child}_1(n)\) its only child.
  \item If \(n.\mathrm{type}=\mathrm{plus}\), both child functions are defined and distinct, and \(\operatorname{child}_1(n).\mathrm{type}=\mathrm{plusname}\).
  \item If \(n.\mathrm{type}=\mathrm{posop}\), both child functions are defined and distinct. They supply the first and second operands of \(n.\mathrm{pop}\), respectively.
  \item Every node \(n\) with \(n.\mathrm{type}=\mathrm{plusname}\) is the first child of a parent \(p\) with \(p.\mathrm{type}=\mathrm{plus}\); that is, \(n=\operatorname{child}_1(p)\).
  \item The edges are exactly the defined child links:
    \[
    E=
    \left\{
    \left(n,\operatorname{child}_i(n)\right)
    \;\middle|\;
    n\in V,\ i\in\{1,2\},\
    \operatorname{child}_i(n)\text{ is defined}
    \right\}.
    \]
\end{enumerate}
\end{definition}

The t-tree serialization, the match records propagated from its nodes, and the complete recursive matching construction are given in Appendix~\ref{app:simple-gamma-transformations}.

\begin{figure}[htbp]
  \centering
  \includegraphics[width=5in]{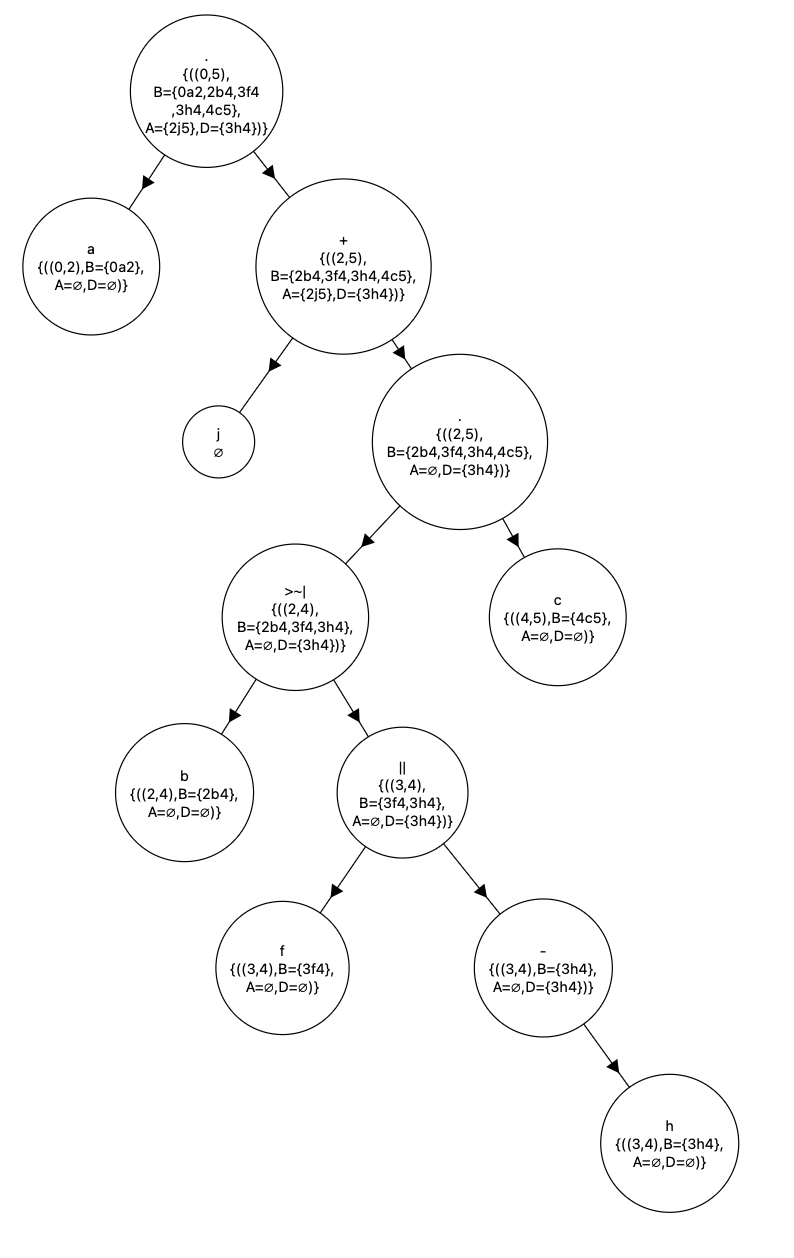}
  \caption{Computing the mapping on \(g_1\): step 7.}
  \label{fig:tree_4_map_compute_t7}
\end{figure}

As for \(\gamma\)-regexes, the match information for a t-tree is computed bottom-up, beginning at the leaves and combining the results at each parent. Figure~\ref{fig:tree_4_map_compute_t7} shows the completed computation for \(t_1\) on \(g_1\).

\FloatBarrier

At the root, the computation records the addition set \(A=\{2j5\}\) and the deletion set \(D=\{3h4\}\). Applying those two instructions to \(g_1\) produces \(g_2\).

\begin{definition}[Simple \(\gamma\)-transformation;
  \(\mathbb{T}_{\mathrm{reg0}}(\Sigma)\)]
\label{def:simple-gamma-mapping}
Given a t-tree \(t\) over \(\Sigma\), let
\[
\mathcal S_t(g):=\mathcal S(t.\mathrm{root},g)
\qquad\text{for }g\in\mathbb G(\Sigma).
\]
Here \(\mathcal S(n,g)\) is the match set computed at node \(n\) against
the input \(g\), defined recursively in
Appendix~\ref{app:simple-gamma-transformations},
Definition~\ref{def:t-tree-recursive-match}. Thus \(\mathcal S_t(g)\)
collects the matches at the root of \(t\); each match records a resulting
range, the matched input blocks, and the blocks to be added or deleted.
The associated \emph{simple \(\gamma\)-transformation} is the mapping
\[
\tau_t:\mathbb G(\Sigma)\longrightarrow\mathbb G(\Sigma)
\]
defined by
\[
\tau_t(g)
=
\left(
g\cup\bigcup_{m\in\mathcal S_t(g)}m.\mathrm A
\right)
\setminus
\bigcup_{m\in\mathcal S_t(g)}m.\mathrm D.
\]
All matches in \(\mathcal S_t(g)\) are computed against the original input \(g\), and all of their additions and deletions are applied simultaneously. Addition and deletion sets need not be disjoint. If a block is both added and deleted, deletion takes precedence, as expressed by the final set difference. If \(\mathcal S_t(g)=\emptyset\), both unions are empty and \(\tau_t(g)=g\).

The set of simple \(\gamma\)-transformations over \(\Sigma\) is
\[
\mathbb T_{\mathrm{reg0}}(\Sigma)
=
\left\{\tau_t\mid t\text{ is a t-tree over }\Sigma\right\}.
\]
\end{definition}

For any t-expression \(e=\operatorname{ser}_t(t)\) with a specified underlying t-tree \(t\), we write \(\tau_e:=\tau_t\). In particular, \(\tau_{e_1}(g_1)=\tau_{t_1}(g_1)=g_2\).

Although the definition is constructive and provides an algorithm, its purpose here is to define the transformation rather than to prescribe an efficient implementation. The next section will give a more efficient way to compute combinations of transformations.

\FloatBarrier

\subsection{Parallel Addition of Simple
  \texorpdfstring{\(\gamma\)}{Gamma}-Transformations:
  \texorpdfstring{\(\mathbb T_{\mathrm{reg}}(\Sigma)\)}{T-reg(Sigma)}}
\label{sec:parallel-addition}

Given two simple \(\gamma\)-transformations, we can define what it means to apply both of them in parallel. Let \(a,b,c,B,C\in\Sigma\), and let \(t_B\) and \(t_C\) be the t-trees represented by the following two t-expressions:
\[
e_B=\operatorname{ser}_t(t_B)=a\,(+\;B\;b),
\]
and
\[
e_C=\operatorname{ser}_t(t_C)=b\,(+\;C\;c).
\]

Let the input \(\gamma\)-space be
\[
g_3=\{(0,a,1),(1,b,2),(2,c,3)\}.
\]
In the fixed-width diagrams below, vertically aligned opening brackets represent identical start positions, and vertically aligned closing brackets represent identical end positions. Thus \(g_3\) is depicted as:

\begin{verbnobox}[\small]
[  a  ][  b  ][  c  ]
\end{verbnobox}

We have
\[
g_4=\tau_{e_B}(g_3)=g_3\cup\{(1,B,2)\},
\]
which is depicted as:

\begin{verbnobox}[\small]
       [  B  ]
[  a  ][  b  ][  c  ]
\end{verbnobox}

Similarly,
\[
g_5=\tau_{e_C}(g_3)=g_3\cup\{(2,C,3)\},
\]
which is depicted as:

\begin{verbnobox}[\small]
              [  C  ]
[  a  ][  b  ][  c  ]
\end{verbnobox}

We want to define the binary operation \(\oplus\) so that \((\tau_{e_B}\oplus\tau_{e_C})(g_3)\) is depicted as:

\begin{verbnobox}[\small]
       [  B  ][  C  ]
[  a  ][  b  ][  c  ]
\end{verbnobox}

Equivalently,
\[
(\tau_{e_B}\oplus\tau_{e_C})(g_3)
=g_3\cup\{(1,B,2),(2,C,3)\}.
\]

Parallel addition must also resolve conflicts: if one operand adds a block that another operand deletes, that block should be absent from the result. This leads to the following formal definition of \(\oplus\).

\begin{definition}[Parallel addition of transformations; \(\oplus\)]
\label{def:parallel-addition}
For any transformation \(\tau\colon\mathbb G(\Sigma)\to\mathbb G(\Sigma)\) and any \(g\in\mathbb G(\Sigma)\), define its net addition and deletion sets on \(g\) by
\[
\Delta^+_\tau(g):=\tau(g)\setminus g,
\qquad
\Delta^-_\tau(g):=g\setminus\tau(g).
\]

Given a nonempty finite sequence \((\tau_i)_{i=1}^{n}\) of transformations \(\tau_i\colon\mathbb G(\Sigma)\to\mathbb G(\Sigma)\), define their parallel addition by
\[
\left(\bigoplus_{i=1}^{n}\tau_i\right)(g)
:=
\left(
g\cup\bigcup_{i=1}^{n}\Delta^+_{\tau_i}(g)
\right)
\setminus
\bigcup_{i=1}^{n}\Delta^-_{\tau_i}(g).
\]

Every operand \(\tau_i\) is evaluated on the same original input \(g\), so no operand sees blocks produced by another operand. The net additions and deletions are then applied simultaneously. Addition and deletion sets need not be disjoint; if a block is both added and deleted, the final set difference makes deletion take precedence.

For two transformations \(\tau\) and \(\sigma\), the binary notation \(\tau\oplus\sigma\) denotes the \(n=2\) case with \(\tau_1=\tau\) and \(\tau_2=\sigma\).
\end{definition}

\begin{proposition}[Algebraic properties of parallel addition]
\label{prop:parallel-addition-properties}
On transformations \(\mathbb G(\Sigma)\to\mathbb G(\Sigma)\), the operation \(\oplus\) is commutative, associative, and idempotent. The identity transformation \(\operatorname{id}_{\mathbb G(\Sigma)}\), defined by \(\operatorname{id}_{\mathbb G(\Sigma)}(g)=g\), is its neutral element.
\end{proposition}

The verification is straightforward from Definition~\ref{def:parallel-addition}.

\begin{definition}[\(\gamma\)-regular transformations;
  \(\mathbb T_{\mathrm{reg}}(\Sigma)\)]
\label{def:gamma-regular-transformations}
Let \(\mathbb T_{\mathrm{reg0}}(\Sigma)\) be the set of simple \(\gamma\)-transformations. We define the following family of transformations \(\mathbb G(\Sigma)\to\mathbb G(\Sigma)\):
\[
\mathbb T_{\mathrm{reg}}(\Sigma)
:=
\left\{
\bigoplus_{i=1}^{n}\tau_i
\;\middle|\;
n\geq1,
\ \tau_i\in\mathbb T_{\mathrm{reg0}}(\Sigma)
\text{ for every }1\leq i\leq n
\right\}.
\]
Thus \(\mathbb T_{\mathrm{reg}}(\Sigma)\) consists of nonempty finite parallel additions of simple \(\gamma\)-transformations. The case \(n=1\) gives
\[
\mathbb T_{\mathrm{reg0}}(\Sigma)
\subseteq
\mathbb T_{\mathrm{reg}}(\Sigma).
\]
Elements of \(\mathbb T_{\mathrm{reg}}(\Sigma)\) are called \(\gamma\)-regular transformations.
\end{definition}

\FloatBarrier

\subsection{Deletion-Aware Composition:
  \texorpdfstring{\(\mathbb T_{\mathrm{reg+}}(\Sigma)\)}{T-reg+(Sigma)}}
\label{sec:deletion-aware-composition}

Parallel addition applies several transformations to the same input. Parsing also requires sequential stages, in which later transformations can use blocks added by earlier ones. We therefore define deletion-aware composition, which prevents a later stage from re-adding a block deleted by an earlier stage.

For instance, let \(a,b,c,d,B,C\in\Sigma\), and consider the input \(\gamma\)-space
\[
g_6=\{(0,a,1),(1,b,2),(2,c,3),(2,d,3)\}.
\]
Using the fixed-width alignment convention from the preceding subsection, \(g_6\) is depicted as:

\begin{verbnobox}[\small]
              [  d  ]
[  a  ][  b  ][  c  ]
\end{verbnobox}

Next, let \(t_3\) be the t-tree represented by the following t-expression:

\[
e_3=\operatorname{ser}_t(t_3)=a\,(+\;B\;b)\,(-\;d).
\]

Its application gives
\[
g_7=\tau_{e_3}(g_6)
=\bigl(g_6\cup\{(1,B,2)\}\bigr)\setminus\{(2,d,3)\},
\]
which is depicted as:

\begin{verbnobox}[\small]
       [  B  ]
[  a  ][  b  ][  c  ]
\end{verbnobox}

Now let \(t_4\) be the t-tree represented by the following t-expression:

\[
e_4=\operatorname{ser}_t(t_4)=a\,(+\;C\;B)\,(+\;d\;c).
\]

Ordinary composition produces
\[
g_8=\tau_{e_4}(g_7)
=(\tau_{e_4}\circ\tau_{e_3})(g_6)
=g_7\cup\{(1,C,2),(2,d,3)\},
\]
which is depicted as:

\begin{verbnobox}[\small]
       [  C  ]
       [  B  ][  d  ]
[  a  ][  b  ][  c  ]
\end{verbnobox}

The \(d\) block removed by \(e_3\) has been added back by \(e_4\). The intended deletion-aware result is instead
\[
g_9=g_7\cup\{(1,C,2)\},
\]
or, using the deletion-aware composition of Definition~\ref{def:deletion-aware-composition},
\[
g_9=(\tau_{e_4}\circledast\tau_{e_3})(g_6).
\]
This \(\gamma\)-space is depicted as:

\begin{verbnobox}[\small]
       [  C  ]
       [  B  ]
[  a  ][  b  ][  c  ]
\end{verbnobox}

Thus, \(C\) is added while \(d\) remains absent.

To record deletions across sequential stages, we use the following extended state space.

\begin{definition}[Extended \(\gamma\)-states;
  \(\mathbb G_{\mathrm{ext}}(\Sigma)\)]
\label{def:extended-gamma-state}
Using the finite-powerset notation \(\mathcal P_{\mathrm{fin}}\) established with \(\gamma\)-spaces, define
\[
\mathbb G_{\mathrm{ext}}(\Sigma)
:=
\left\{
(g,O)\in
\mathbb G(\Sigma)\times\mathcal P_{\mathrm{fin}}(\mathbb L(\Sigma))
\;\middle|\;
g\cap O=\emptyset
\right\}.
\]
The set \(O\) is called the \emph{deletion memory} (or \emph{tombstone set}). An ordinary input \(g\in\mathbb G(\Sigma)\) is initialized as \((g,\emptyset)\in\mathbb G_{\mathrm{ext}}(\Sigma)\), and the visible \(\gamma\)-space of a state is its first projection, \(\pi_1(g,O)=g\).
\end{definition}

\begin{definition}[Deletion-aware lift of a regular transformation]
\label{def:deletion-aware-lift}
For every \(\tau\in\mathbb T_{\mathrm{reg}}(\Sigma)\), define its deletion-aware lift \(\widehat{\tau}\colon\mathbb G_{\mathrm{ext}}(\Sigma) \to\mathbb G_{\mathrm{ext}}(\Sigma)\) by
\[
\widehat{\tau}(g,O)
:=
\left(
\tau(g)\setminus O,
O\cup\Delta^-_\tau(g)
\right),
\]
where \(\Delta^-_\tau(g)=g\setminus\tau(g)\) is the net deletion set defined in Definition~\ref{def:parallel-addition}.

This lift depends only on the action of \(\tau\). Its first component removes every block in the deletion memory \(O\), so a regular transformation cannot re-add a tombstoned block. Moreover, \(\tau(g)\setminus O\) is disjoint from both \(O\) and \(\Delta^-_\tau(g)\); hence \(\widehat{\tau}\) preserves the invariant defining \(\mathbb G_{\mathrm{ext}}(\Sigma)\). Finally, for every \(g\in\mathbb G(\Sigma)\),
\[
\pi_1\bigl(\widehat{\tau}(g,\emptyset)\bigr)=\tau(g).
\]
\end{definition}

No separate extension of \(\oplus\) is required. If
\[
\tau=\bigoplus_{i=1}^{n}\tau_i
\in\mathbb T_{\mathrm{reg}}(\Sigma),
\]
then its deletion-aware behavior is simply the canonical lift \(\widehat{\tau}\) from Definition~\ref{def:deletion-aware-lift}. Thus the extended semantics depends only on the resulting regular transformation, not on a particular family of t-trees representing it.

\begin{definition}[Deletion-aware composition; \(\circledast\)]
\label{def:deletion-aware-composition}
Let \(\sigma\) and \(\tau\) be transformations whose extended semantics \(\widehat{\sigma},\widehat{\tau}\colon \mathbb G_{\mathrm{ext}}(\Sigma)\to\mathbb G_{\mathrm{ext}}(\Sigma)\) have been defined. Their deletion-aware composition \(\sigma\circledast\tau\) retains the extended semantics
\[
\widehat{\sigma\circledast\tau}
:=
\widehat{\sigma}\circ\widehat{\tau},
\]
and its visible action on \(g\in\mathbb G(\Sigma)\) is
\[
(\sigma\circledast\tau)(g)
:=
\pi_1\!\left(
(\widehat{\sigma}\circ\widehat{\tau})(g,\emptyset)
\right).
\]
Thus the rightmost operand acts first. Because \(\circledast\) is represented by ordinary function composition on \(\mathbb G_{\mathrm{ext}}(\Sigma)\), it is associative. The extended semantics of a composite is always the composed extended mapping above; it must not be reconstructed from only the composite's visible action on \(\mathbb G(\Sigma)\).
\end{definition}

Returning to the worked example, the first stage records the deleted \(d\) block:
\[
\widehat{\tau_{e_3}}(g_6,\emptyset)
=
\bigl(g_7,\{(2,d,3)\}\bigr).
\]
The second stage adds \(C\) but cannot re-add the tombstoned \(d\) block, so
\[
(\widehat{\tau_{e_4}}\circ\widehat{\tau_{e_3}})
(g_6,\emptyset)
=
\bigl(g_9,\{(2,d,3)\}\bigr).
\]
Consequently,
\[
(\tau_{e_4}\circledast\tau_{e_3})(g_6)
=
\pi_1\!\left(
(\widehat{\tau_{e_4}}\circ\widehat{\tau_{e_3}})
(g_6,\emptyset)
\right)
=g_9.
\]

\begin{definition}[\(\gamma\)-Regular\({}^+\) Transformations;
  \(\mathbb T_{\mathrm{reg+}}(\Sigma)\)]
\label{def:gamma-regular-plus-transformations}
Let \(\mathbb T_{\mathrm{reg}}(\Sigma)\) be the set of \(\gamma\)-regular transformations. Define the set of nonempty finite deletion-aware sequences of regular stages by
\[
\mathbb T_{\mathrm{reg+}}(\Sigma)
:=
\left\{
\tau_k\circledast\cdots\circledast\tau_1
\;\middle|\;
k\geq 1,
\tau_i\in\mathbb T_{\mathrm{reg}}(\Sigma)
\text{ for every }1\leq i\leq k
\right\}.
\]
Each element \(\rho=\tau_k\circledast\cdots\circledast\tau_1\) is a transformation \(\mathbb G(\Sigma)\to\mathbb G(\Sigma)\) equipped with a retained extended mapping \(\widehat{\rho}\colon\mathbb G_{\mathrm{ext}}(\Sigma) \to\mathbb G_{\mathrm{ext}}(\Sigma)\), defined by
\[
\widehat{\rho}
:=
\widehat{\tau_k}\circ\cdots\circ\widehat{\tau_1}.
\]
Every stage \(\tau_i\) is itself a finite parallel addition of simple \(\gamma\)-transformations, since \(\tau_i\in\mathbb T_{\mathrm{reg}}(\Sigma)\); no additional closure under \(\oplus\) is required. The case \(k=1\) gives
\[
\mathbb T_{\mathrm{reg}}(\Sigma)
\subseteq
\mathbb T_{\mathrm{reg+}}(\Sigma).
\]
Elements of \(\mathbb T_{\mathrm{reg+}}(\Sigma)\) are called \(\gamma\)-regular\({}^+\) transformations.
\end{definition}

\FloatBarrier

\subsection{Fixed-Point Saturation:
  \texorpdfstring{\(\mathbb T_1(\Sigma)\)}{T1(Sigma)}}
\label{sec:fixed-point-saturation}

Most of the time, we will be interested in repeatedly applying the same \(\gamma\)-transformation until its retained extended state stops changing. The visible \(\gamma\)-space of the resulting fixed state can represent the output of a simple yet powerful parser. The following proposition guarantees that this iteration always reaches a fixed state.

\begin{proposition}
\label{prop:regular-plus-finite-saturation}
For every \(\tau\in\mathbb T_{\mathrm{reg+}}(\Sigma)\) and every extended state \((g_0,O_0)\in\mathbb G_{\mathrm{ext}}(\Sigma)\), the sequence defined by
\[
(g_{i+1},O_{i+1})=\widehat{\tau}(g_i,O_i)
\]
is eventually constant. If \((g_\star,O_\star)\) denotes its eventual value, then
\[
\widehat{\tau}(g_\star,O_\star)=(g_\star,O_\star).
\]
\end{proposition}

The proof, which is straightforward, is provided in Appendix~\ref{app:fixed-point-saturation} for completeness. It relies on the fact that deleted blocks cannot be added back and that only a finite number of blocks can be added.

Proposition~\ref{prop:regular-plus-finite-saturation} allows us to define both an eventual-state saturation and its visible projection.

\begin{definition}[Fixed-Point Saturations; \(\mathbb T_1(\Sigma)\)]
\label{def:T1-transformations}
Given \(\tau\in\mathbb T_{\mathrm{reg+}}(\Sigma)\) and \(x\in\mathbb G_{\mathrm{ext}}(\Sigma)\), Proposition~\ref{prop:regular-plus-finite-saturation} guarantees that there is an \(N\geq0\) such that
\[
\widehat{\tau}^{\,n}(x)
=
\widehat{\tau}^{\,N}(x)
\qquad\text{for every }n\geq N.
\]
Define the \emph{eventual-state saturation}
\[
\widehat{\tau}^{\,\infty}\colon
\mathbb G_{\mathrm{ext}}(\Sigma)
\to
\mathbb G_{\mathrm{ext}}(\Sigma)
\]
by
\[
\widehat{\tau}^{\,\infty}(x)
:=
\widehat{\tau}^{\,N}(x),
\]
where \(N\) is any sufficiently large index. This value is independent of that choice and is the eventual fixed state reached from \(x\); it need not be the only fixed point of \(\widehat{\tau}\). Since \(\widehat{\tau}^{\,\infty}(x)\) is fixed by \(\widehat{\tau}\), iteration from that state is constant, and hence
\[
\widehat{\tau}^{\,\infty}
\!\left(\widehat{\tau}^{\,\infty}(x)\right)
=
\widehat{\tau}^{\,\infty}(x).
\]
Thus eventual-state saturation is idempotent.

\Needspace{8\baselineskip}
\begin{samepage}
The corresponding \emph{visible saturation} is the transformation
\[
\tau^\infty\colon
\mathbb G(\Sigma)
\to
\mathbb G(\Sigma)
\]
defined by
\[
\tau^\infty(g)
:=
\pi_1\!\left(
\widehat{\tau}^{\,\infty}(g,\emptyset)
\right).
\]
\end{samepage}
This projection discards the final deletion memory. Consequently, the idempotence of \(\widehat{\tau}^{\,\infty}\) does not imply that the visible transformation \(\tau^\infty\) is idempotent.

We regard every element of \(\mathbb T_{\mathrm{reg+}}(\Sigma)\) through its visible action on \(\mathbb G(\Sigma)\). Define the following family of transformations \(\mathbb G(\Sigma)\to\mathbb G(\Sigma)\):
\[
\mathbb T_1(\Sigma)
=
\mathbb T_{\mathrm{reg+}}(\Sigma)
\;\cup\;
\left\{
\tau^\infty
\;\middle|\;
\tau\in\mathbb T_{\mathrm{reg+}}(\Sigma)
\right\}.
\]
Thus \(\mathbb T_1(\Sigma)\) contains every \(\gamma\)-regular\({}^+\) transformation and its visible fixed-point saturation. The retained extended mapping \(\widehat{\tau}\) remains available for every base transformation \(\tau\in\mathbb T_{\mathrm{reg+}}(\Sigma)\).
\end{definition}

Note that we have the inclusion chain
\[
\mathbb T_{\mathrm{reg0}}(\Sigma)
\subseteq
\mathbb T_{\mathrm{reg}}(\Sigma)
\subseteq
\mathbb T_{\mathrm{reg+}}(\Sigma)
\subseteq
\mathbb T_1(\Sigma).
\]

We refer collectively to members of these families as \(\gamma\)-transformations. Later sections enlarge this class.

\FloatBarrier

\subsection{\texorpdfstring{\(\gamma\)}{Gamma}-Transformations as Parsers}
\label{sec:gamma-transformations-as-parsers}

Let \(\Sigma_w\) be a finite input alphabet\footnote{'w' stands for 'words'}, and let \(\Sigma\) be a finite ambient label alphabet with \(\Sigma_w\subseteq\Sigma\). The alphabet \(\Sigma\) may also contain category and accepting labels used by \(\gamma\)-transformations. Reserve two distinct boundary labels
\[
\mathtt{\$\_},\mathtt{\_\$}
\in
\Sigma\setminus\Sigma_w.
\]
Input strings belong to \(\Sigma_w^+\), whereas the transformations that process their encodings belong to families over the ambient alphabet \(\Sigma\).

\begin{definition}[Boundary-augmented string encoding]
\label{def:boundary-augmented-string-encoding}
For a string \(s=w_1\cdots w_n\in\Sigma_w^+\), where \(n\geq1\), define
\[
g_s
:=
\left\{
(0,\mathtt{\$\_},1),
(n+1,\mathtt{\_\$},n+2)
\right\}
\cup
\left\{
(i,w_i,i+1)
\;\middle|\;
1\leq i\leq n
\right\}
\in\mathbb G(\Sigma).
\]
\end{definition}

If
\[
\operatorname{enc}(s)
:=
\left\{(i-1,w_i,i)\mid1\leq i\leq n\right\}
\]
denotes the ordinary string encoding, then the set of middle word blocks is \(\tau_1\bigl(\operatorname{enc}(s)\bigr)\). The translation makes room for the initial boundary block, and the final boundary block is appended at the other end. Thus \(g_s\) is a boundary-augmented string encoding. Since \(\operatorname{pos}(g_s)=\{0,\ldots,n+2\}\), it is also the canonical representative of its own structural-equivalence class \([g_s]_s\).

For instance, the boundary-augmented encoding of the string \(a b c\) is

\begin{verbnobox}[\small]
[ $_ ][  a  ][  b  ][  c  ][ _$ ]
\end{verbnobox}

\begin{definition}[Language recognized by a \(\gamma\)-transformation]
\label{def:recognized-language}
Let \(\tau\in\mathbb T_1(\Sigma)\), and let
\[
S
\in
\Sigma\setminus
\left(
\Sigma_w\cup\{\mathtt{\$\_},\mathtt{\_\$}\}
\right)
\]
be a designated \emph{accepting label}. Define the language recognized by \(\tau\) with accepting label \(S\) by
\[
L(\tau,S)
:=
\left\{
s=w_1\cdots w_n\in\Sigma_w^+
\;\middle|\;
(1,S,n+1)\in\tau(g_s)
\right\}.
\]
Thus acceptance requires an \(S\) block spanning the complete word sequence. The boundary blocks \((0,\mathtt{\$\_},1)\) and \((n+1,\mathtt{\_\$},n+2)\) may constrain a transformation but are not part of the accepting block's span.
\end{definition}

Figure~\ref{fig:parse-example} illustrates the same fixed-point span-building idea, but its input \(g_a\) has already been enriched with part-of-speech blocks by a dictionary lookup. To obtain a parser that starts directly from the raw encoding \(g_s\), the lexical-enrichment transformations must also be included in the rule system.

For a simpler self-contained example, consider the following context-free grammar\footnote{It generates four strings: \emph{John ate John}, \emph{John ate an apple}, \emph{an apple ate John}, and \emph{an apple ate an apple}. Only \emph{John ate an apple} is the intended natural example; this toy grammar does not encode subject/object selection restrictions.}:
\[
\begin{aligned}
\mathrm S &\to \mathrm{NP}\;\mathrm V\;\mathrm{NP} \\
\mathrm{NP} &\to \text{John} \\
\mathrm V &\to \text{ate} \\
\mathrm{NP} &\to \mathrm{Det}\;\mathrm N \\
\mathrm{Det} &\to \text{an} \\
\mathrm N &\to \text{apple}.
\end{aligned}
\]

The corresponding finite family of rule expressions is:
\[
\begin{aligned}
 (+\;\mathrm S\;\mathrm{NP}\;\mathrm V\;\mathrm{NP}) \\
 (+\;\mathrm{NP}\;\text{John}) \\
 (+\;\mathrm V\;\text{ate}) \\
 (+\;\mathrm{NP}\;\mathrm{Det}\;\mathrm N) \\
 (+\;\mathrm{Det}\;\text{an}) \\
 (+\;\mathrm N\;\text{apple}).
\end{aligned}
\]

Writing \(P\) for the displayed production set and \(\tau_p\) for the simple transformation associated with \(p\in P\), define the parallel rule transformation
\[
\rho_G
:=
\bigoplus_{p\in P}\tau_p
\in
\mathbb T_{\mathrm{reg}}(\Sigma)
\subseteq
\mathbb T_{\mathrm{reg+}}(\Sigma),
\]
and its saturated parser
\[
\tau_G
:=
\rho_G^\infty
\in
\mathbb T_1(\Sigma).
\]
It is straightforward to verify that the language generated by this example is \(L(\tau_G,S)\). Proposition~\ref{prop:cfg-gamma-parser} formalizes the corresponding construction for arbitrary context-free grammars.

\begin{proposition}
\label{prop:cfg-gamma-parser}
Let \(G=(N,\Sigma_w,P,S)\) be a context-free grammar, where \(N\cap\Sigma_w=\emptyset\) and \(S\in N\). Fix a finite ambient label alphabet \(\Sigma\) containing the terminals, the nonterminal labels, the reserved boundary labels, and any auxiliary nonterminal labels introduced by normalization, with the boundary labels distinct from the terminals and nonterminals. Then there exists \(\tau_G\in\mathbb T_1(\Sigma)\) such that
\[
L(\tau_G,S)
=
L(G)\cap\Sigma_w^+.
\]
Thus the construction recognizes the nonempty part of \(L(G)\). Recognizing \(\epsilon\) would require a separate empty-input encoding and acceptance convention.
\end{proposition}

The verification is straightforward: after normalization to Chomsky normal form for the nonempty part of the language, the productions become addition-only transformations that build constituent spans. Soundness and completeness follow by induction on saturation steps and parse-tree height, respectively; the details are omitted because parsing theory lies outside the main scope of this article.

The addition-only fixed-point saturation above mirrors classical bottom-up CKY-style chart parsing for context-free grammars \cite{Kasami1965,Younger1967,CockeSchwartz1970,AhoUllman1972}: both construct labeled spans and combine adjacent constituents. More broadly, it belongs to the family of chart-parsing methods. Earley parsing and other tabular parsers provide related, but not purely bottom-up, points of comparison \cite{Earley1970,NederhofSatta2004,ManningSchutze1999}. Our formalism packages the same span-building intuition in the \(\gamma\)-space setting. Later sections develop more expressive parsers based on \(\gamma\)-transformations; these parsers are not generally restricted to context-free structure.

%% file: sections/04_finite_state_transducers_bimachines.tex
\FloatBarrier

\section{\texorpdfstring{\(\gamma\)}{Gamma}-Transformations as Finite-State
  Transducers and Bimachines}
\label{sec:gamma-transformations-finite-state}

The constructive definitions of transformations we have given so far are not meant to be efficient. In this section, we turn to an alternative view of these transformations, one that adopts the efficient implementation characteristic of finite-state approaches. Although efficiency is interesting for its own sake, this finite-state representation matters mostly because it reflects the finite-state nature of large parts of language.

\subsection{Operational Overview and Running Example}
\label{sec:finite-state-operational-overview}

Recall the t-tree \(t_1\) and its serialized t-expression \(e_1=\operatorname{ser}_t(t_1)\) from Subsection~\ref{sec:simple-gamma-transformations}:
\[
e_1
=
a\,
\bigl(+\;j\;
  \bigl(>\!\sim\!\!\vert\;b
    \mathbin{\vert}
    (\vert\vert\;f\mathbin{\vert}(-\;h))\bigr)
\bigr)
\,c.
\]
Its associated simple transformation satisfies
\[
\tau_{e_1}(g_1)=\tau_{t_1}(g_1)=g_2,
\]
as shown in Figure~\ref{fig:trans1}.

\begin{figure}[htbp]
  \centering
  \includegraphics[width=\textwidth]{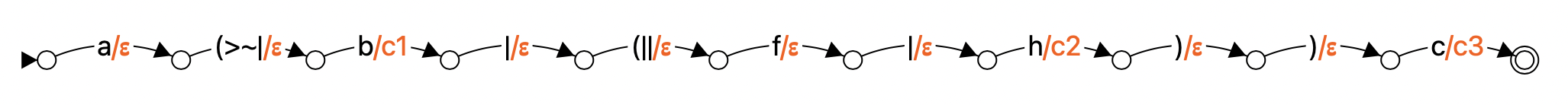}
  \caption{\(T_1\) compiled from \(t_1\).}
  \label{fig:fst1-1}
\end{figure}

We compile \(t_1\) (or, equivalently, its serialization \(e_1\)) into the finite-state transducer (FST) \(T_1\) of Figure~\ref{fig:fst1-1}.
For each nonconcatenative positional operator
\(\mu\in\PosOp\setminus\{\mathbin{\cdot}\}\), the left parenthesis
followed by its operator symbol forms a single opening compiler token,
written \(\mathtt{(}\mu\). We collect these tokens in
\[
\overline{\PosOp}
:=
\left\{
\mathtt{(}\mu
\mid \mu\in\PosOp\setminus\{\mathbin{\cdot}\}
\right\}.
\]
Thus the operator \(>\!\sim\!\vert\) used in \(e_1\) contributes the opening token \((\!>\!\sim\!\vert\). The serialized argument separator \(\vert\) and the closing token \(\mathtt{)}\) are also input tokens. We therefore use the finite tagged input-token alphabet
\[
\Omega_T
:=
\Sigma\sqcup\overline{\PosOp}\sqcup\{\vert,\mathtt{)}\}.
\]
Tokens from \(\Sigma\) consume input blocks. Tokens in \(\overline{\PosOp}\sqcup\{\vert,\mathtt{)}\}\) are structural: they update the matcher's control frames without consuming a block. Concatenation is represented by juxtaposition, while plus and minus nodes generate output code and contribute no input token.

Let \(C\) be the set of \(\gamma\)-VM bytecode instructions. Each instruction is a triple
\[
(\mathrm{opcode},\mathrm{arg}_1,\mathrm{arg}_2)\in C.
\]
Within an instruction triple, \(\epsilon\) marks an unused argument. A \emph{code segment} is a finite sequence of instructions, hence an element of \(C^*\); as an element of \(C^*\), \(\epsilon\) denotes the empty segment. The transition outputs of \(T_1\) are code segments. In this example, \(c_1,c_2,c_3\) name the three nonempty segments shown in Figure~\ref{fig:fst1-bytecode}, and each contains exactly one instruction.

\begin{figure}[htbp]
  \centering
  \begin{tabular}{|l|l|}
    \hline
    Code segment & Instruction sequence \\
    \hline\hline
    \(c_1\) &
      \(\langle(\mbox{START\_CREATE\_BLOCK},j,1)\rangle\) \\
    \(c_2\) &
      \(\langle(\mbox{DELETE\_BLOCK},\epsilon,\epsilon)\rangle\) \\
    \(c_3\) &
      \(\langle(\mbox{END\_CREATE\_BLOCK},1,\epsilon)\rangle\) \\
    \hline
  \end{tabular}
  \caption{Nonempty code segments of \(T_1\).}
  \label{fig:fst1-bytecode}
\end{figure}

The Trans-\(\gamma\) algorithm has two phases. Given a compiled transducer \(T\) and an input \(\gamma\)-space \(g\), the matching phase constructs an output FST \(B\). Each state of \(B\) pairs a state of \(T\) with a stack of matching frames. For a fixed finite collection of compiled t-expressions, the number of simultaneously open positional operators is bounded by their maximum nesting depth. On a fixed finite input \(g\), frame data range over a finite set of values determined by \(g\); the reachable state set of \(B\) is therefore finite.

Every accepting path of \(B\) represents a successful matching computation. Reading its nonempty outputs in path order yields a \(\gamma\)-VM program: an ordered sequence of pairs, each consisting of a matched block and a code segment. The second phase executes the programs generated by all accepting paths and accumulates their additions and deletions. In the running example, matching \(T_1\) against \(g_1\) produces one accepting path and hence the single program \(P_1\) in Figure~\ref{fig:fst-program-p1}. Because every nonempty segment used here contains one instruction, the table displays that instruction directly; both columns are part of \(P_1\).

\begin{figure}[htbp]
  \centering
  \begin{tabular}{|l|l|}
    \hline
    Matched block & Instruction \\
    \hline\hline
    \((2,b,4)\) & \((\mbox{START\_CREATE\_BLOCK},j,1)\) \\
    \((3,h,4)\) & \((\mbox{DELETE\_BLOCK},\epsilon,\epsilon)\) \\
    \((4,c,5)\) & \((\mbox{END\_CREATE\_BLOCK},1,\epsilon)\) \\
    \hline
  \end{tabular}
  \caption{The unique program \(P_1\) generated for \(g_1\).}
  \label{fig:fst-program-p1}
\end{figure}

The \(\gamma\)-VM initializes global addition and deletion sets \(A=D=\emptyset\). While executing each generated program, it also maintains a temporary table \(\mathsf{pending}\), keyed by creation ID and reset to empty at the start of that program. Each instruction occurrence is paired with a matched block \(b=(s,\ell,e)\) and has the following effect:

\begin{itemize}
  \item \((\mbox{START\_CREATE\_BLOCK},a,k)\) stores \(\mathsf{pending}[k]=(a,s)\).
  \item \((\mbox{END\_CREATE\_BLOCK},k,\epsilon)\) requires \(\mathsf{pending}[k]=(a,s_0)\), inserts \((s_0,a,e)\) into \(A\), and removes entry \(k\) from \(\mathsf{pending}\).
  \item \((\mbox{DELETE\_BLOCK},\epsilon,\epsilon)\) inserts the associated matched block \(b\) into \(D\).
\end{itemize}

Generated programs must be well formed: a creation ID may not be reused while it remains pending; every end instruction must refer to exactly one pending start; and the pending table must be empty when the program terminates. The sets \(A\) and \(D\) persist across all programs generated from the accepting paths of \(B\), but each program is interpreted against matched blocks from the original input \(g\).

For \(P_1\), the first row stores \(\mathsf{pending}[1]=(j,2)\). The second inserts \((3,h,4)\) into \(D\). The third uses the end position \(5\) of \((4,c,5)\) to complete \((2,j,5)\), inserts that block into \(A\), and clears the pending entry. Thus
\[
A=\{(2,j,5)\},
\qquad
D=\{(3,h,4)\}.
\]
After every generated program has been executed, the VM returns
\[
\operatorname{TransGamma}(T,g)
:=
(g\cup A)\setminus D.
\]
The final set difference gives deletion precedence, exactly as in Definition~\ref{def:simple-gamma-mapping}. Hence the intended implementation contract for every t-expression \(e=\operatorname{ser}_t(t)\) using the positional operators illustrated here, with compiled transducer \(T_e\), is
\[
\operatorname{TransGamma}(T_e,g)
=
\tau_e(g)
=
\tau_t(g).
\]
In particular,
\[
\operatorname{TransGamma}(T_{e_1},g_1)
=
\tau_{e_1}(g_1)
=
\tau_{t_1}(g_1)
=
g_2.
\]

Operationally, the compiled transformation and matcher generate edit programs for successful matches on \(g\), and the \(\gamma\)-VM executes those programs against the original input.

For t-expressions using the positional operators illustrated here, compilation into a finite-state transducer emitting \(\gamma\)-VM instructions follows a direct recursive construction on the t-tree. The formal compiler specification and its correctness verification fall outside the scope of this article and are omitted.

A detailed FST-application example and the corresponding Trans-\(\gamma\) pseudocode appear in Appendix~\ref{app:fst-application}, Subsections~\ref{app:fst-application-example} and~\ref{app:trans-gamma-algorithm}.

\subsection{\texorpdfstring{\(\gamma\)}{Gamma}-Space Transformations with
  Bimachines}
\label{sec:gamma-space-bimachines}

When larger sets of rules are compiled into a single FST, its nondeterminism can increase, making the runtime matcher less efficient: it may construct many states of \(B\) that are not coaccessible, meaning that no path from those states reaches a terminal state.

\begin{figure}[htbp]
  \centering
  \includegraphics[width=\linewidth]{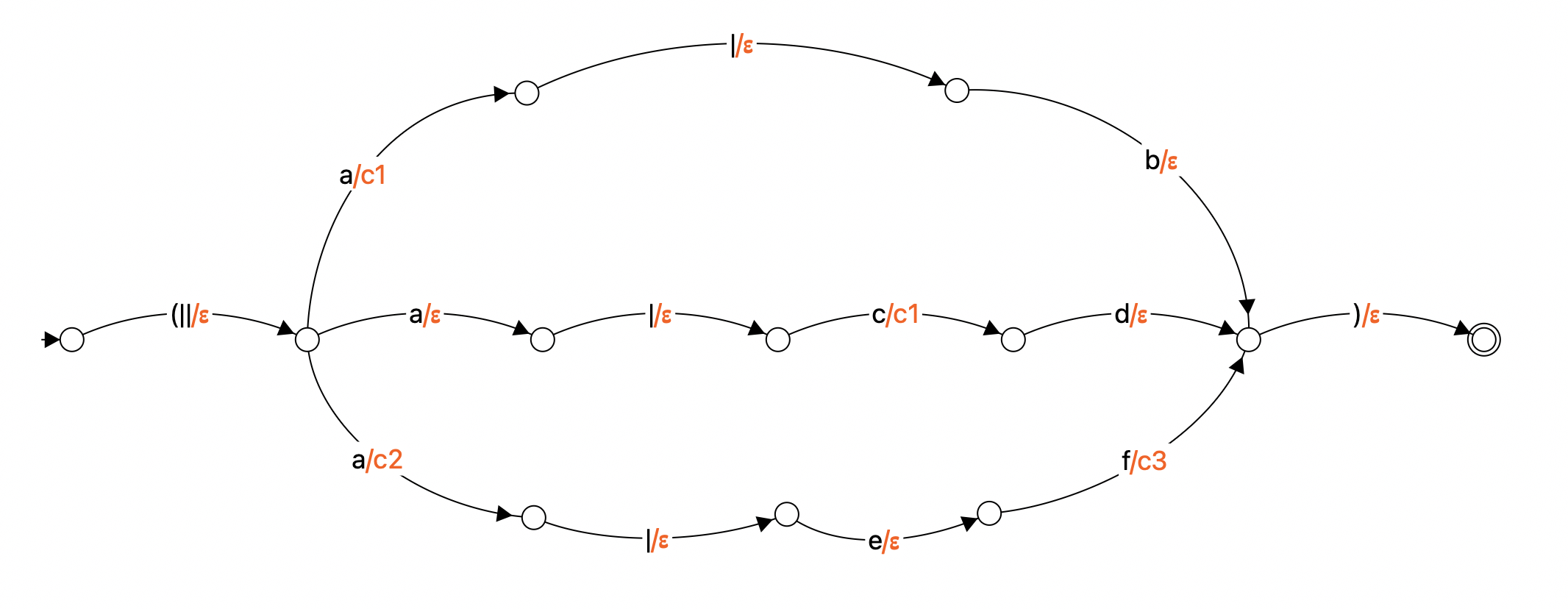}
  \caption{\(T_2\) representing \(t_2\).}
  \label{fig:t2_new}
\end{figure}

Consider the transformation \(t_2 = t_3 \cup t_4 \cup t_5\), where

\begin{align}
    t_3 &= (|| \, \mbox{a:-} \, | \, \mbox{b} \, )  \\
    t_4 &= (|| \, \mbox{a} \, | \, \mbox{c:-} \, \mbox{d} \, )  \\
    t_5 &= (+ \mbox{j} \, (|| \, \mbox{a} \, | \, \mbox{e} \, \mbox{f} \, ))
\end{align}

\(t_2\) can be represented by the FST \(T_2\) of Figure~\ref{fig:t2_new}. We have \(\widetilde{T_2}=\widetilde{t_2}\).

The code segments are as follows:

\begin{center}
\begin{tabular}{|l|l|}
\hline
Code Index & Code Segment \\
\hline
\(c_1\) & \((\mbox{DELETE\_BLOCK},\epsilon,\epsilon)\) \\
\(c_2\) & \((\mbox{START\_CREATE\_BLOCK},j,1)\) \\
\(c_3\) & \((\mbox{END\_CREATE\_BLOCK},1,\epsilon)\) \\
\hline
\end{tabular}
\end{center}

In the graph of \(T_2\), three transitions with input label \(a\) leave the second state from the left. The left context alone does not determine which transition can lead to an accepting path. This is a general limitation of processing a nondeterministic FST strictly from left to right. Bimachines restore symmetry between the two directions.\footnote{Bimachines were first introduced in~\cite{schutz:61} and described in more detail in~\cite{eilenberg:74,berstel:79}. For a description of bimachines in the context of language processing, see~\cite{rocheschabesintro:97}.}

\begin{figure}[htbp]
  \centering
  \includegraphics[width=6in]{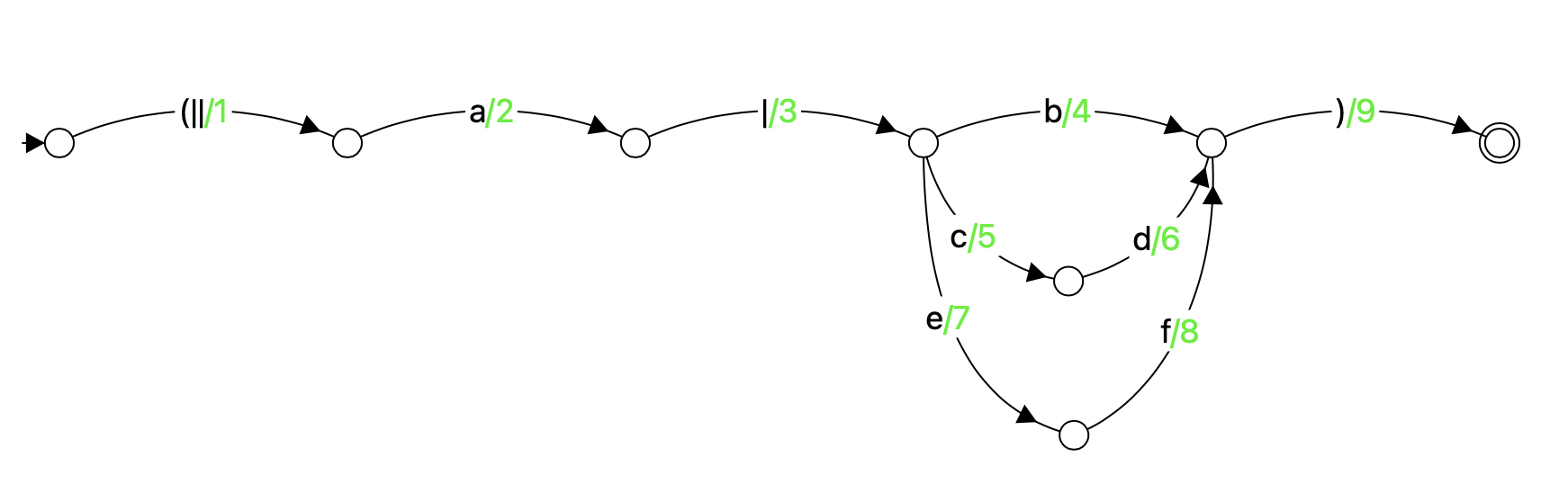}
  \caption{\(T_a\): FST representing the forward pass of the bimachine.}
  \label{fig:bi1_b_Ta}
\end{figure}

\begin{figure}[htbp]
  \centering
  \includegraphics[width=\linewidth]{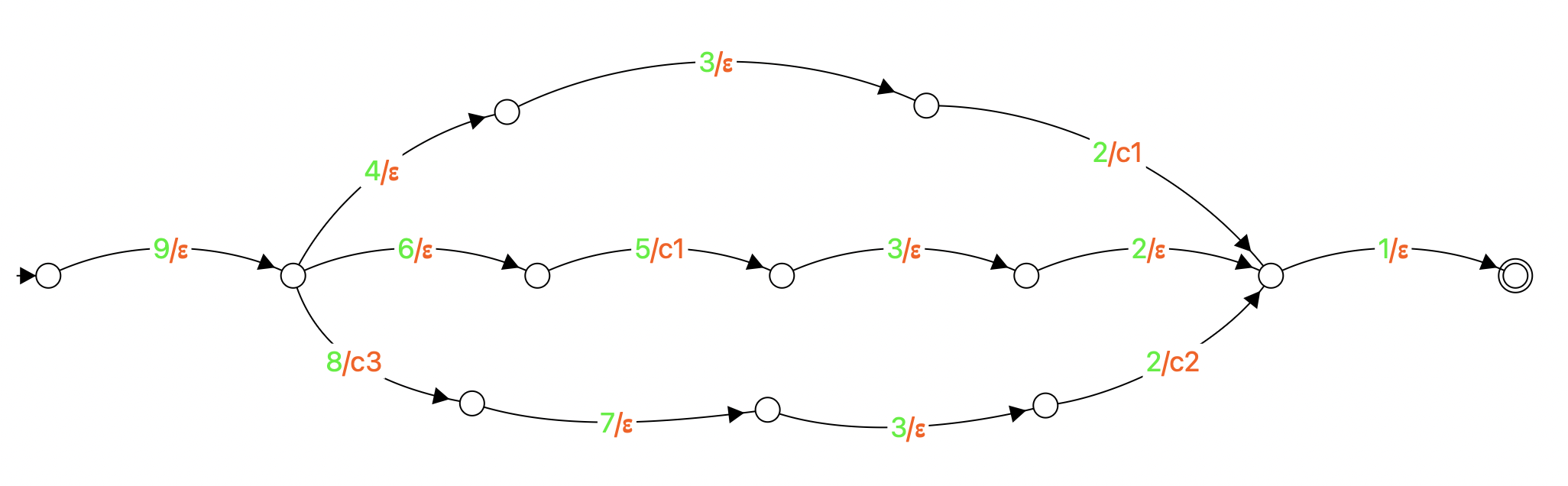}
  \caption{\(T_b\): FST representing the backward pass of the bimachine.}
  \label{fig:bi1_b_Tb}
\end{figure}

A bimachine combines information obtained by reading the input in both directions: a left automaton reads from left to right, a right automaton reads from right to left, and the output is selected using the left state, the current input symbol, and the right state. In the concrete two-pass implementation used here, it is convenient to encode this behavior with two FSTs. The forward FST \(T_a\) replaces each transition output by a unique numeric identifier. The backward FST \(T_b\) reads those identifiers in reverse order and supplies the corresponding code indices. Thus, \(T_2\) is represented by \(T_a\) of Figure~\ref{fig:bi1_b_Ta} and \(T_b\) of Figure~\ref{fig:bi1_b_Tb}.

Consider the \(\gamma\)-space \(S_3\):

\begin{center}
\includegraphics[width=1.5in]{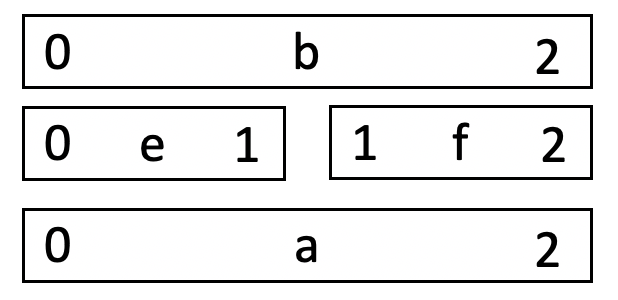}
\end{center}

\begin{figure}[htbp]
  \centering
  \includegraphics[width=5in]{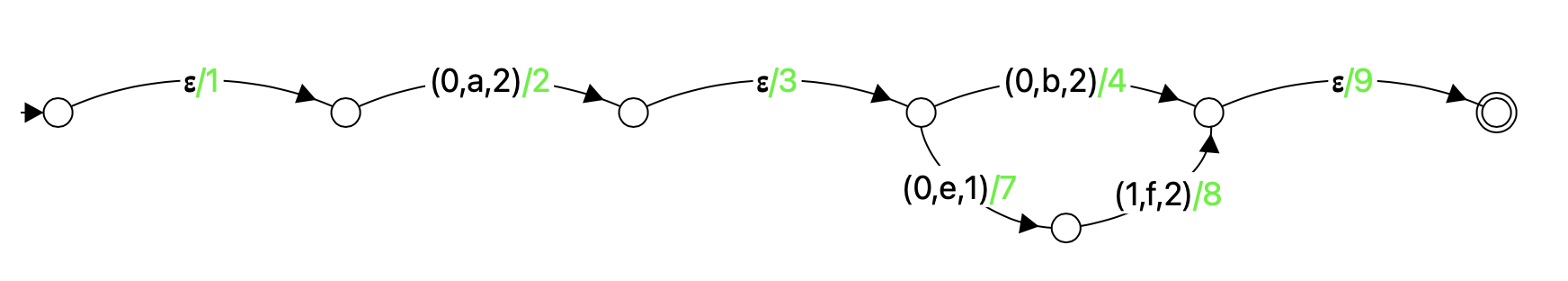}
  \caption{Output of the forward pass.}
  \label{fig:bi_ap_2}
\end{figure}

We first apply \(T_a\) as in the Trans-\(\gamma\) algorithm to produce the FST \(B_2\) of Figure~\ref{fig:bi_ap_2}.

Each transition of \(B_2\) stores the matched block (or \(\epsilon\)) as its input label and the transition identifier emitted by \(T_a\) as its output label. For \(S_3\), \(B_2\) retains exactly the paths corresponding to \(t_3\) and \(t_5\), with output sequences
\[
1,2,3,4,9
\qquad\text{and}\qquad
1,2,3,7,8,9.
\]

\begin{figure}[htbp]
  \centering
  \includegraphics[width=5in]{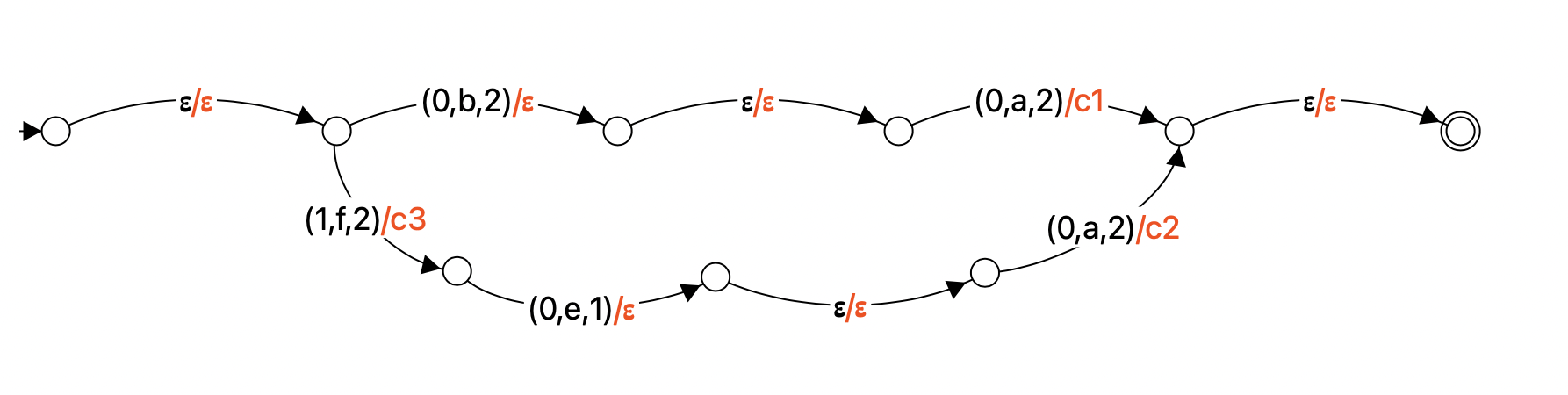}
  \caption{Output of the backward pass.}
  \label{fig:bi_ap_3}
\end{figure}

Reading \(B_2\) backward, from its terminal state toward its initial state, reverses these sequences:
\[
9,4,3,2,1
\qquad\text{and}\qquad
9,8,7,3,2,1.
\]
These are input paths of \(T_b\). In the intersection, each output identifier of \(B_2\) is matched with the same input identifier of \(T_b\). The resulting transition retains the matched block from \(B_2\) and receives its code index from \(T_b\), producing \(B_2'\) in Figure~\ref{fig:bi_ap_3}.

Because \(B_2'\) is constructed from right to left, its left-to-right orientation is opposite to the original match order. Reading each path from its terminal state back to its initial state restores that order and produces a program; transitions labeled \(\epsilon/\epsilon\) are ignored. In our example, this produces the two programs \(P'_1\) and \(P'_2\):

\begin{center}
\(P'_1\):
\begin{tabular}{|l|l|l|}
\hline
Matched block & Code Index & Code Segment \\
\hline
\((0,a,2)\) & \(c_1\) & \((\mbox{DELETE\_BLOCK},\epsilon,\epsilon)\) \\
\hline
\end{tabular}

\(P'_2\):
\begin{tabular}{|l|l|l|}
\hline
Matched block & Code Index & Code Segment \\
\hline
\((0,a,2)\) & \(c_2\) & \((\mbox{START\_CREATE\_BLOCK},j,1)\) \\
\((1,f,2)\) & \(c_3\) & \((\mbox{END\_CREATE\_BLOCK},1,\epsilon)\) \\
\hline
\end{tabular}
\end{center}

Finally, these two programs are applied to \(S_3\) to produce the output space \(S_4\):

\begin{center}
\includegraphics[width=1.5in]{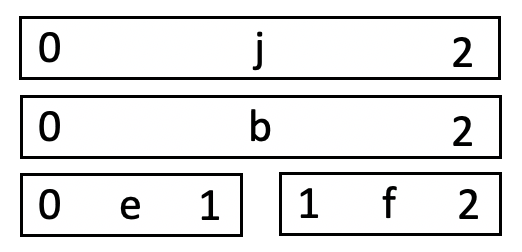}
\end{center}

Equivalently,
\[
S_4
=
\bigl(S_3\cup\{(0,j,2)\}\bigr)\setminus\{(0,a,2)\}
=
\{(0,j,2),(0,b,2),(0,e,1),(1,f,2)\}.
\]

%% file: sections/05_polymagmas_multidimensional_gamma_spaces.tex
\FloatBarrier

\section{Polymagmas and Multidimensional
  \texorpdfstring{\(\gamma\)}{Gamma}-Spaces}
\label{sec:polymagma-gamma-spaces}

\subsection{Polymagmas and Carrier-Valued
  \texorpdfstring{\(\gamma\)}{Gamma}-Spaces}
\label{sec:carrier-valued-gamma-spaces}

Ordinary \(\gamma\)-spaces combine two ingredients: finite labeled data over the carrier \(\Ranges\), and the chosen positional operations \(\PosOp\) used to combine ranges. This section separates those roles. For an arbitrary carrier \(R\), the carrier determines the admissible labeled data, while a chosen finite family of partial binary operations determines how trees and transformations may combine elements of \(R\). The later subsections obtain multidimensional and extended \(\gamma\)-spaces by changing the carrier and, when needed, choosing operations on it.

This construction fits within the general framework of partial algebras \citep[Chapter~2]{Gratzer1979UniversalAlgebra}. We use the term \emph{polymagma} for a carrier equipped with a finite, nonempty set of partial binary operations, with no imposed algebraic identities.

\begin{definition}[Polymagma]
\label{def:polymagma}
A \emph{polymagma} is a pair
\[
\mathscr M=(R,O),
\]
where \(R\) is a set and \(O\) is a finite nonempty set of partial binary operations on \(R\). Thus every \(\mu\in O\) is a partial function
\[
\mu:R\times R\rightharpoonup R.
\]
\end{definition}

Because \(O\) is a set of functions, its members are identified extensionally: two operations with the same graph are the same member of \(O\). No associativity, identity, or totality condition is imposed. We write
\[
\operatorname{car}(\mathscr M):=R,
\qquad
\operatorname{ops}(\mathscr M):=O.
\]

The ranges and positional operators of
Subsection~\ref{sec:positional-operators} give the motivating example:
\[
\mathscr M_{\mathrm{pos}}:=(\Ranges,\PosOp).
\]
This is a polymagma because \(\PosOp\) is a finite, nonempty set of partial
binary operations on \(\Ranges\). We call it the \emph{positional polymagma}.

We use a distinct symbol for each operation in \(O\), including operations
that share the same domain. In expressions and serializations, each operation
symbol is treated as a single token. A finite worked example is given in
Appendix~\ref{app:polymagma-multidimensional},
Subsection~\ref{app:toy-polymagma-example}.

\begin{definition}[Carrier-valued \(\gamma\)-space]
\label{def:polymagma-gamma-space}
Given a finite alphabet \(\Sigma\) and a set \(R\), a \emph{carrier-valued \(\gamma\)-space over \(\Sigma\) and \(R\)} is a finite set of pairs \((\ell,r)\in\Sigma\times R\). We denote the set of all such spaces by
\[
\mathbb{G}_{R}(\Sigma)
:=
\mathcal{P}_{\mathrm{fin}}(\Sigma\times R).
\]
\end{definition}

The carrier-valued \(\gamma\)-spaces depend only on \(R\). Choosing a polymagma \(\mathscr M=(R,O)\) additionally specifies the operations available to trees and transformations on these spaces. Different choices of \(O\) therefore leave the underlying data space unchanged but may change the available transformations.

Ordinary \(\gamma\)-space blocks are triples \((s,\ell,e)\), whereas carrier-valued blocks over \(\Ranges\) are pairs \((\ell,(s,e))\). The elementwise map
\[
\Phi_{\Sigma}:
\mathbb{G}(\Sigma)\longrightarrow\mathbb{G}_{\Ranges}(\Sigma),
\qquad
\Phi_{\Sigma}(g)
:=
\{(\ell,(s,e))\mid(s,\ell,e)\in g\},
\]
is a canonical bijection. In particular,
\[
\mathbb{G}(\Sigma)
\cong
\mathbb{G}_{\Ranges}(\Sigma).
\]
The bijection is determined solely by the two block representations; the chosen family \(\PosOp\) supplies the operations used by trees and transformations.

Let \(\mathscr M=(R,O)\) be a polymagma. An \emph{\(\mathscr M\)-t-tree} is obtained from a t-tree by labeling every operator node with an operation \(\mu\in O\) and replacing every range carried by a match with an element of \(R\). If its two child matches carry \(r_L,r_R\in R\), an operator node contributes a parent match precisely when \(\mu(r_L,r_R)\) is defined, in which case the parent carries that value. The leaf, addition, and deletion clauses are otherwise unchanged, with blocks written as pairs \((\ell,r)\in\Sigma\times R\).

Applying the earlier definitions of simple, \(\gamma\)-regular, and \(\gamma\)-regular\({}^+\) transformations with this match semantics defines families of transformations \(\mathbb{G}_{R}(\Sigma)\to\mathbb{G}_{R}(\Sigma)\) for every polymagma:
\[
\mathbb{T}_{\mu,\mathrm{reg0}}(\Sigma,\mathscr M)
\subseteq
\mathbb{T}_{\mu,\mathrm{reg}}(\Sigma,\mathscr M)
\subseteq
\mathbb{T}_{\mu,\mathrm{reg+}}(\Sigma,\mathscr M).
\]

For ordinary \(\gamma\)-spaces, positional operations reuse existing endpoints. A finite input therefore gives access to only finitely many ranges and, because \(\Sigma\) is finite, finitely many possible labeled blocks. Together with the deletion-memory semantics, this ensures that saturation eventually stops changing.

For an arbitrary polymagma, this finiteness can fail. For example, take \(R=\mathbb N\) and \(O=\{+\}\). Starting with the single value \(1\), repeated applications of the operation can generate infinitely many values. A finite input and finitely many operations do not imply finitely many obtainable values. The following condition ensures that finitely many initial carrier values generate only finitely many values under the available operations, allowing the earlier stabilization argument to apply.

\begin{definition}[Locally finite polymagma]
\label{def:locally-finite-polymagma}
For \(F\subseteq R\), let \(\operatorname{cl}_{\mathscr M}(F)\) be the least subset \(C\subseteq R\) that contains \(F\) and satisfies
\[
x,y\in C,
\quad \mu\in O,
\quad \mu(x,y)\text{ defined}
\quad\Longrightarrow\quad
\mu(x,y)\in C.
\]
The polymagma \(\mathscr M\) is \emph{locally finite} if \(\operatorname{cl}_{\mathscr M}(F)\) is finite for every finite \(F\subseteq R\).
\end{definition}

Deletion-aware iteration and fixed-point saturation extend to the carrier-valued setting. If \(\mathscr M\) is locally finite, the retained extended state is eventually constant, and one obtains
\[
\mathbb{T}_{\mu,1}(\Sigma,\mathscr M)
:=
\mathbb{T}_{\mu,\mathrm{reg+}}(\Sigma,\mathscr M)
\cup
\left\{
\tau^\infty
\;\middle|\;
\tau\in\mathbb{T}_{\mu,\mathrm{reg+}}(\Sigma,\mathscr M)
\right\},
\]
where \(\tau^\infty\) is the visible saturation obtained from the eventual retained extended state. For a non-locally-finite polymagma, a particular transformation/input orbit may still stabilize, but the polymagma axioms do not guarantee a total saturation family. The extended-state definition and saturation argument are given in Appendix~\ref{app:polymagma-multidimensional}, Subsection~\ref{app:carrier-valued-saturation}.

The positional polymagma \(\mathscr M_{\mathrm{pos}}\) is locally finite, and the bijection \(\Phi_\Sigma\) identifies the polymagma versions of simple, \(\gamma\)-regular, \(\gamma\)-regular\({}^+\), and fixed-point-saturation transformations with their ordinary counterparts. This generalization is denotational. The finite-state realization developed in Section~\ref{sec:gamma-transformations-finite-state} uses the concrete integer representation of ranges and executable implementations of the positional operations; no such implementation is asserted here for an arbitrary carrier and polymagma.

\subsection{Multidimensional \texorpdfstring{\(\gamma\)}{Gamma}-Spaces}
\label{sec:multidimensional-gamma-spaces}

Fix \(n\geq 1\) and write
\[
[n]:=\{0,\ldots,n-1\}.
\]
A \emph{multidimensional range profile} is a partial function from \([n]\) to \(\Ranges\) with nonempty domain. Thus the carrier of such profiles is
\[
\mathcal{R}_n
:=
\left\{
p:D\to\Ranges
\;\middle|\;
\emptyset\neq D\subseteq[n]
\right\}.
\]
The support of \(p\) is \(\operatorname{supp}(p):=\operatorname{dom}(p)\). For \(i\in\operatorname{supp}(p)\), the value \(p(i)\) is the range occupied by the block in dimension \(i\).

\begin{definition}[\(n\)-dimensional \(\gamma\)-space]
\label{def:n-dimensional-gamma-space}
Given a finite alphabet \(\Sigma\) and \(n\geq 1\), an \emph{\(n\)-dimensional \(\gamma\)-space} is a carrier-valued \(\gamma\)-space over the profile carrier \(\mathcal{R}_n\). The set of all such spaces is
\[
\mathbb{G}^n(\Sigma)
:=
\mathbb{G}_{\mathcal{R}_n}(\Sigma)
=
\mathcal{P}_{\mathrm{fin}}(\Sigma\times\mathcal{R}_n).
\]
\end{definition}

This definition specifies the data space independently of operations. A polymagma on \(\mathcal{R}_n\) is selected only when trees or transformations require operations on profiles.

For an alphabet \(\Sigma\) containing the displayed labels, the following diagram represents a two-dimensional \(\gamma\)-space \(g\in\mathbb{G}^2(\Sigma)\). The symbol \# merely separates the two displayed dimensions; it is not part of \(g\). A block drawn with double square brackets in several dimensions represents one labeled block whose profile is supported in all those dimensions.

\begin{verbnobox}[\small]
[[0 A 1]]              [[0 A 1]]
[0  a  1][1 b 2]   #   [0  aa 1][1 c 2][2 d 3]
\end{verbnobox}

Appendix~\ref{app:polymagma-multidimensional}, Subsection~\ref{app:multidimensional-encoding}, gives its complete encoding as six labeled profiles.

For each positional operation \(\mu\in\PosOp\), define its \emph{coordinatewise lift} to \(\mathcal{R}_n\) as follows.

\begin{definition}[Coordinatewise lift of a positional operation]
\label{def:coordinatewise-positional-lift}
For \(p,q\in\mathcal{R}_n\), the partial operation
\[
\mu^{(n)}
:
\mathcal{R}_n\times\mathcal{R}_n
\rightharpoonup
\mathcal{R}_n
\]
is defined exactly when
\[
\operatorname{supp}(p)=\operatorname{supp}(q)=D
\]
for some nonempty \(D\subseteq[n]\), and \(\mu(p(i),q(i))\) is defined for every \(i\in D\). In that case,
\[
\operatorname{supp}\bigl(\mu^{(n)}(p,q)\bigr)=D,
\qquad
\mu^{(n)}(p,q)(i)=\mu(p(i),q(i))
\quad(i\in D).
\]
\end{definition}

In particular, the default lift is undefined when the two profiles have different supports. An operation that merges unequal supports would express an additional policy and must be introduced separately; no such operation is included in the coordinatewise lift.

Let
\[
\PosOp^{(n)}
:=
\left\{
\mu^{(n)}
\;\middle|\;
\mu\in\PosOp
\right\},
\qquad
\mathscr M_{\mathrm{pos}}^{(n)}
:=
\bigl(\mathcal{R}_n,\PosOp^{(n)}\bigr).
\]
Because \(\PosOp\) is finite and nonempty, this is a polymagma. The assignment \(\mu\mapsto\mu^{(n)}\) is injective: any difference between two operations on a pair of ranges is already witnessed by profiles supported on a single dimension. Thus the selected operation symbols can be carried over without ambiguity.

For \(n=1\), ordinary \(\gamma\)-spaces and their positional operations are canonically identified with the dimension-one data and lifted operations. Moreover, \(\mathscr M_{\mathrm{pos}}^{(n)}\) is locally finite for every \(n\geq1\), so all four polymagma transformation families apply. The identification and local-finiteness argument are given in Appendix~\ref{app:polymagma-multidimensional}, Subsection~\ref{app:carrier-valued-saturation}.

\subsection{Further Multidimensional Examples}
\label{sec:further-multidimensional-examples}

The following two-dimensional \(\gamma\)-space represents a partial alignment between an English sentence and a French sentence.

\begin{verbbox}[\footnotesize]
     [[       VERB_GROUP         ]]                      [[ VERB_GROUP        ]]
     [[      AUX    ]]             [[   OBJ   ]]         [[ AUX    ]]           [[      OBJ       ]]
[ I ][ would ][ like ][ to ][ buy ][ something ] # [ Je ][ voudrais ][ acheter ][ quelque ][ chose ]
\end{verbbox}
\par\medskip\noindent\resizebox{\linewidth}{!}{\theverbbox}\par\medskip

Taking English as dimension \(0\) and French as dimension \(1\), and writing \(p_{\mathrm{VG}}\) for the profile of the block labeled \texttt{VERB\_GROUP}, we have \(\operatorname{supp}(p_{\mathrm{VG}})=\{0,1\}\), \(p_{\mathrm{VG}}(0)=(1,5)\), and \(p_{\mathrm{VG}}(1)=(1,3)\). The double-bracketed \texttt{AUX} and \texttt{OBJ} blocks are read in the same way.

The next example places a surface string in dimension \(0\) and its predicate--argument representation in dimension \(1\).

\begin{verbbox}[\footnotesize]
       [[              P_TITLE                ]]
       [  PERSON  ]     [ TITLE ]      [  COMP ]        [[ P_TITLE ]][[ Rometty ]][[ IBM ]][[ CEO ]]
[ and ][[ Rometty ][ , ][[ CEO ]][ of ][[ IBM ]][ , ] # [ PREDICATE ][    ARG1   ][  ARG2 ][  ARG3 ]
\end{verbbox}
\par\medskip\noindent\resizebox{\linewidth}{!}{\theverbbox}\par\medskip

Writing \(p_{\mathrm{title}}\) for the profile of the block labeled \texttt{P\_TITLE}, we have \(\operatorname{supp}(p_{\mathrm{title}})=\{0,1\}\), \(p_{\mathrm{title}}(0)=(1,6)\), and \(p_{\mathrm{title}}(1)=(0,1)\). The blocks labeled \texttt{Rometty}, \texttt{IBM}, and \texttt{CEO} similarly align their surface occurrences with \texttt{ARG1}, \texttt{ARG2}, and \texttt{ARG3}, respectively.

\begin{figure}[htbp]
  \centering
  \includegraphics[width=5in]{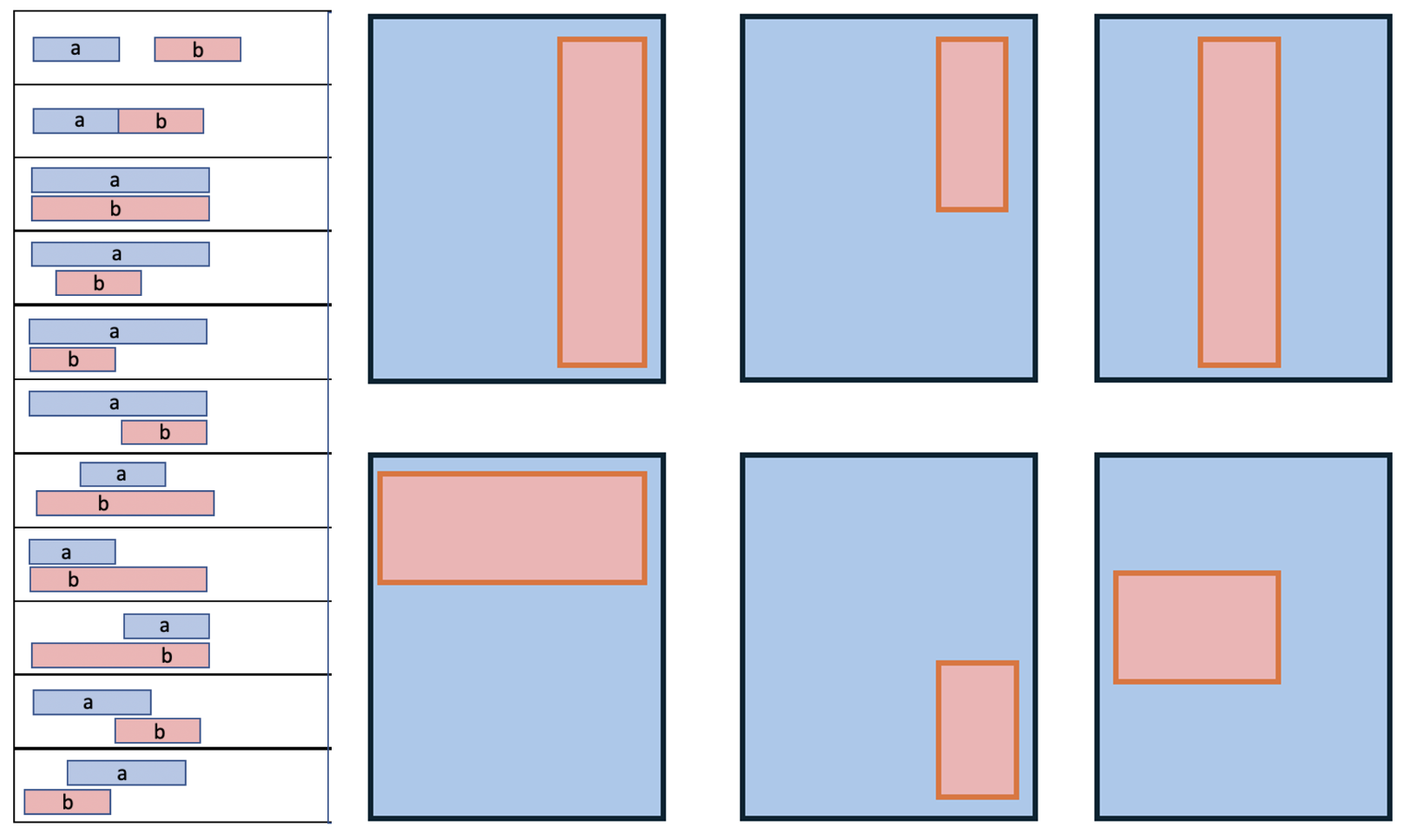}
  \caption{Selected one-dimensional range arrangements and
    two-dimensional containment configurations.}
  \label{fig:onedim_vs_twodim_ranges}
\end{figure}

When profiles \(p,q\in\mathcal R_2\) both have support \(\{0,1\}\), we may visualize them as the rectangles \(p(0)\times p(1)\) and \(q(0)\times q(1)\), respectively. Figure~\ref{fig:onedim_vs_twodim_ranges} compares selected relative positions in one and two dimensions. On the left, the blue range \(a\) and the pink range \(b\) illustrate eleven one-dimensional arrangements. On the right, the blue rectangle \(a\) and the pink, orange-bordered rectangle \(b\) illustrate six two-dimensional containment configurations. These examples are illustrative rather than an exhaustive classification of two-dimensional range relations.

\FloatBarrier

\subsection{Extended Multidimensional
  \texorpdfstring{\(\gamma\)}{Gamma}-Spaces:
  \texorpdfstring{\(\mathbb G^{n+}(\Sigma)\)}{G n-plus}}
\label{sec:extended-multidimensional-gamma-spaces}

For \(\mathcal R_n\), a block has at most one range for each dimension. Relaxing this restriction is useful: it allows a block to have multiple ranges within the same dimension. For example, consider the sentence fragment \emph{John said he would personally \ldots}. The two double-bracketed spans below jointly represent one block labeled \texttt{PERSON}; they indicate that \emph{John} and \emph{he} refer to the same person.

\begin{verbnobox}[\small]
[[ PERSON ]]        [[ PERSON ]]
[   John   ][ said ][   he     ][ would ][ personally ][ ... ]
\end{verbnobox}

Taking the sole dimension to have index \(0\), the profile represented by this block is
\[
P_{\mathrm{PERSON}}
=
\{(0,(0,1)),(0,(2,3))\}.
\]
The repeated dimension index is the feature that ordinary profiles do not permit.

For \(n\geq 1\), with \([n]\) as in Subsection~\ref{sec:multidimensional-gamma-spaces}, define the extended profile carrier by
\[
\mathcal R_{n+}
:=
\left\{
P\subseteq[n]\times\Ranges
\;\middle|\;
0<|P|<\infty
\right\}.
\]

The plus sign records that several pairs may have the same dimension index; the number of dimensions is still \(n\). Defining \(\gamma\)-spaces with multiple ranges per dimension is now straightforward:

\begin{definition}[Extended \(n\)-dimensional \(\gamma\)-space]
\label{def:ext-n-dimensional-gamma-space}
Given a finite alphabet \(\Sigma\) and \(n\geq 1\), an \emph{extended \(n\)-dimensional \(\gamma\)-space} is a carrier-valued \(\gamma\)-space over the extended profile carrier \(\mathcal R_{n+}\). The set of all such spaces is
\[
\mathbb G^{n+}(\Sigma)
:=
\mathbb G_{\mathcal R_{n+}}(\Sigma)
=
\mathcal P_{\mathrm{fin}}(\Sigma\times\mathcal R_{n+}).
\]
\end{definition}

\FloatBarrier

%% file: sections/06_chaotic_propagation_certainty.tex
\section{Chaotic Propagation of Certainty:
\texorpdfstring{\(\mathbb{T}_!(\Sigma)\)}{T!(Sigma)}}
\label{sec:chaotic-propagation-certainty}

\subsection{The Treasure-Hunt Metaphor for Sentence Analysis}
\label{sec:treasure-hunt-metaphor}

A central difficulty in parsing natural language is that words and local configurations can admit several analyses when considered in isolation. As these ambiguities combine, the number of candidate analyses can become prohibitively large. For the class of sentences considered here, however, a locally decisive configuration provides an initial “island of certainty.” This island provides a starting point from which successive locally certain decisions can lead to a complete analysis. Neither its location nor the subsequent path is prescribed in advance.

In this section, \emph{certainty} is used in an operational sense. An analysis block is treated as certain when its local context, under the system's rules, establishes it strongly enough to retain as a resolved analysis rather than as one competing candidate. Such a block can then allow further rule applications and cause analyses declared incompatible with it to be discarded. The formalism records this as a discrete distinction between candidate and certain blocks rather than as a numerical probability. This does not mean every sentence can be analyzed this way; it characterizes the class of sentences considered here.

The order of these locally established decisions is not specified in advance. We call this propagation \emph{chaotic} in a metaphorical sense. It resembles the crystallization of supercooled water: the point at which crystallization begins and the path by which it spreads may be difficult to predict, even though the resulting crystal lattice is highly ordered. Likewise, the first locally decisive configuration may occur anywhere in the sentence; once resolved, it can make another configuration decisive elsewhere. Thus, chaos characterizes the path of disambiguation, not the certainty of each step or the structure of the final analysis.

The same process can also be viewed as a treasure hunt. The speaker is like a cooperative but economical game organizer, the listener like the player, locally decisive configurations like clues, and a complete analysis like the treasure. The analogy does not require the speaker to consciously construct a disambiguation path. Rather, for the class of sentences considered here, the sentence supplies enough local clues for the listener to move from one established decision to another without being given the entire path in advance.

Like the route through a treasure hunt, the disambiguation path need not be unique. A clue that becomes usable after one decision may reveal several possible next steps, and different sequences of steps may lead to the same final analysis. A linguist working in the tradition of Maurice Gross follows such a path deliberately; we hypothesize that a listener follows an analogous path unconsciously when analyzing sentences in this class.

The nonuniqueness of the path is not merely incidental. We interpret it as a fundamental property of language, a form of structural redundancy. Like a biological organism, language should not depend on a single fragile chain of operations. If one local clue is unavailable or one rule fails to apply, other clues and other sequences of locally certain decisions may still support a complete analysis. A model in which the failure of a single element necessarily prevents completion of the analysis would therefore miss an important aspect of the robustness of linguistic communication.

In this limited sense, the listener proceeds on trust: each locally certain step is taken without advance knowledge of the complete path. The expression \emph{chaotic propagation of certainty} refers to the contrast developed above: each disambiguation step establishes a locally certain result, whereas the sequence in which such steps become available is not specified in advance. 

This section formalizes that mechanism as one aspect of language, without attempting to provide a complete model.

We first illustrate the mechanism with a small natural-language example, then compare alternative disambiguation paths in a formal-language example, before introducing the formal definitions.

\subsection{A Small Natural Language Example}
\label{sec:small-natural-language-example}

Consider the sentence
\begin{quote}
\itshape
She is reading a big book
\end{quote}
After a dictionary lookup, its initial certainty-aware \(\gamma\)-space could be \(S_1\):

\[
S_1 =
\includegraphics[width=4in]{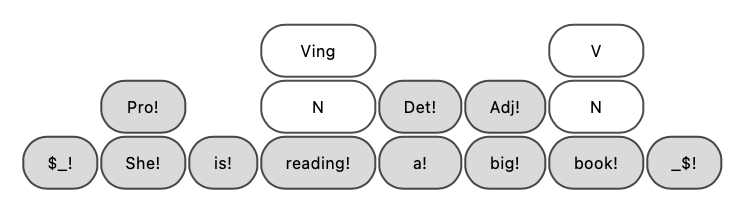}
\]

Gray-filled blocks carry labels that are certain, white blocks carry candidate labels, and dashed outlines in later states record deleted analyses for historical comparison only. Thus, the word and boundary blocks in \(S_1\), together with the dictionary analyses of the unambiguous words, are certain. The noun and progressive analyses of \emph{reading}, and the noun and verb analyses of \emph{book}, remain candidates.

Certainty is encoded in the label rather than in an additional block coordinate. For a candidate label \(a\in\Sigma_?\), its certain counterpart is written \(a!\in\Sigma_!\), and \(\Sigma=\Sigma_?\sqcup\Sigma_!\). The expressions below use three certainty-aware forms:
\begin{enumerate}
\item A marked input \(a!\) matches only the certain label \(a!\), whereas an unmarked input \(a\) may match either \(a\) or \(a!\).
\item The form \((+\;a!\;E)\) adds a certain \(a!\)-block over the range matched by \(E\).
\item The form \(a\mathord{:}!\) promotes a matched candidate \(a\)-block to \(a!\). Competing analyses are removed by explicit deletion transformations.
\end{enumerate}

The example uses seven transformations:
\begin{align*}
t_1 &= \mathrm{a}\;\mathrm{big}\;\mathrm{N}\mathord{:}!\;\texttt{\_\$},\\
t_2 &= (\AlignedRel\;\mathrm{N}!\;\vert\;(-\;\mathrm{V})),\\
t_3 &= \mathrm{Ving}\;(+\;\mathrm{NP}!\;\mathrm{a}\;\mathrm{Adj}!\;\mathrm{N}!)\;\texttt{\_\$},\\
t_4 &= \mathrm{is}\;\mathrm{Ving}\mathord{:}!\;\mathrm{NP}!,\\
t_5 &= \mathrm{Pro}!\;(+\;\mathrm{VG}!\;\mathrm{is}\;\mathrm{Ving}!)\;\mathrm{NP}!,\\
t_6 &= (\AlignedRel\;\mathrm{Ving}!\;\vert\;(-\;\mathrm{N})),\\
t_7 &= \texttt{\$\_}\;(+\;\mathrm{S}!\;\mathrm{Pro}!\;\mathrm{VG}!\;\mathrm{NP}!)\;\texttt{\_\$}.
\end{align*}

The first two transformations resolve \emph{book}. The local sequence \emph{a big book} at the end of the sentence allows \(t_1\) to promote its noun analysis; \(t_2\) then deletes the aligned, incompatible verb analysis. Their composition yields
\[
S_3=\widetilde{t_2}\bigl(\widetilde{t_1}(S_1)\bigr)=
\includegraphics[width=4in]{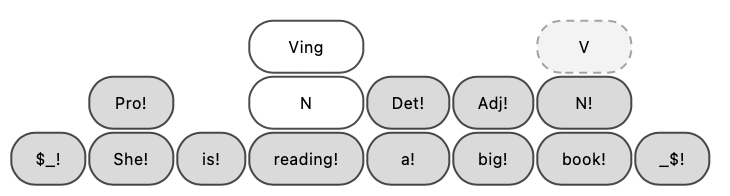}
\]

Next, \(t_3\) uses the established noun analysis to add a certain \(\mathrm{NP}!\)-block over \emph{a big book}. That phrase makes the progressive analysis of \emph{reading} locally decisive, so \(t_4\) promotes it. The result is
\[
S_5=\widetilde{t_4}\bigl(\widetilde{t_3}(S_3)\bigr)=
\includegraphics[width=4in]{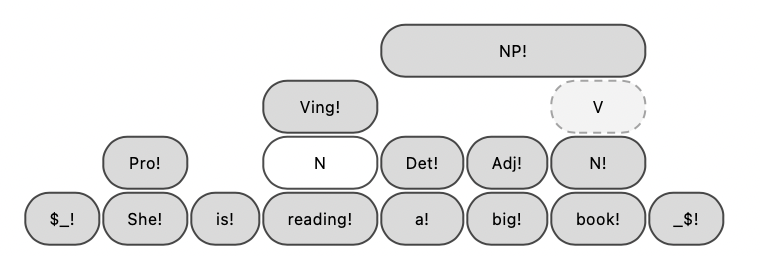}
\]

Finally, \(t_5\) adds the certain verb group \emph{is reading}, \(t_6\) deletes the incompatible noun analysis of \emph{reading}, and \(t_7\) adds a certain sentence block over the full analysis:
\[
S_7=
\widetilde{t_7}\!\left(
  \widetilde{t_6}\!\left(
    \widetilde{t_5}(S_5)
  \right)
\right)=
\includegraphics[width=4in]{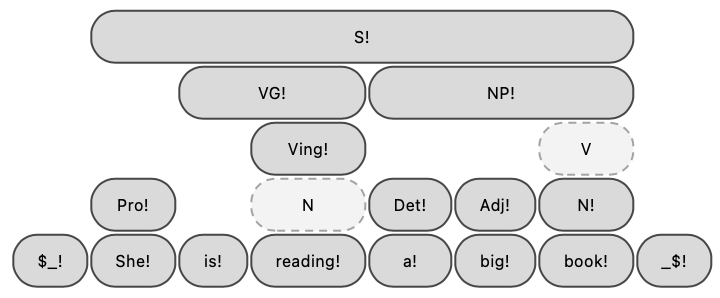}
\]

Every block remaining in \(S_7\) is certain. The sequence therefore exhibits the essential mechanism: one local decision licenses another until a complete sentence analysis is obtained. Appendix~\ref{app:complete-small-natural-language-example} gives the omitted intermediate states and the full step-by-step derivation.

\FloatBarrier

\subsection{Formal Language Example}
\label{sec:formal-language-example}

The order in which locally decisive configurations become available need not be unique. A robust analysis should therefore permit different sequences of locally valid decisions to converge on the same result. The following abstract example isolates this property. Consider the eight-symbol input

\begin{quote}
\itshape
a b c b a a d c
\end{quote}
where each symbol stands for a word token. After dictionary lookup, each token has four candidate category labels. The shared initial state is \(G^B_1\):

\begin{figure}[htbp]
  \centering
  \includegraphics[width=4.5in]{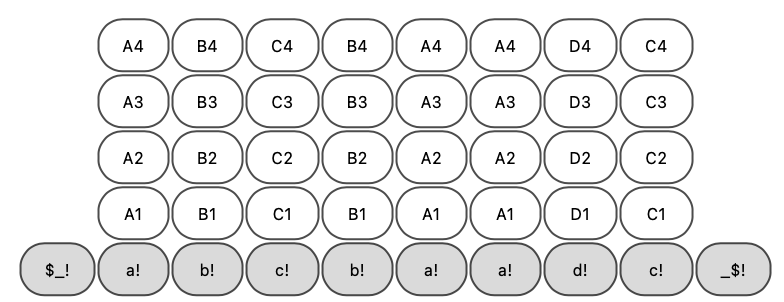}
  \caption{Shared dictionary state for the formal input.}
  \label{fig:formal-shared-dictionary-state}
\end{figure}

Two propagation sequences begin from this common ambiguity:
\[
G^B_1 \longrightarrow G^B_2 \longrightarrow \cdots
\longrightarrow G^B_7=G_A,
\]
and
\[
G^B_1 \longrightarrow H_2 \longrightarrow \cdots
\longrightarrow H_8=G_A.
\]
At comparable intermediate stages the paths have established different structures. In \(G^B_4\), the first path has made the outer \(A2\) and \(C2\) decisions certain and has constructed certain \(BB\) and \(CC\) blocks. In \(H_5\), the second path has instead established \(B2\), \(C1\), and two \(AA\) blocks, while other analyses remain unresolved.

Both paths terminate in the same \(\gamma\)-space \(G_A\), illustrating  that the final analysis does not depend on a single prescribed order of local decisions. Appendix~\ref{app:complete-formal-language-example} records every intermediate state in both propagation paths.

\begin{figure}[htbp]
  \centering
  \textbf{(a) First path: \(G^B_4\)}\par
  \includegraphics[width=3.5in]{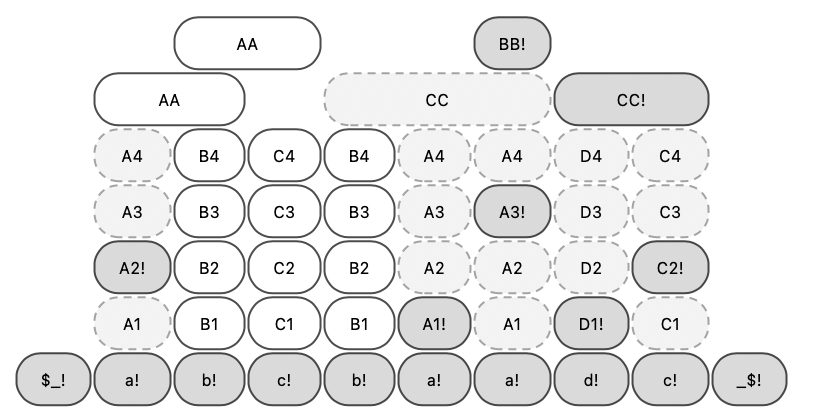}

  \textbf{(b) Second path: \(H_5\)}\par
  \includegraphics[width=3.5in]{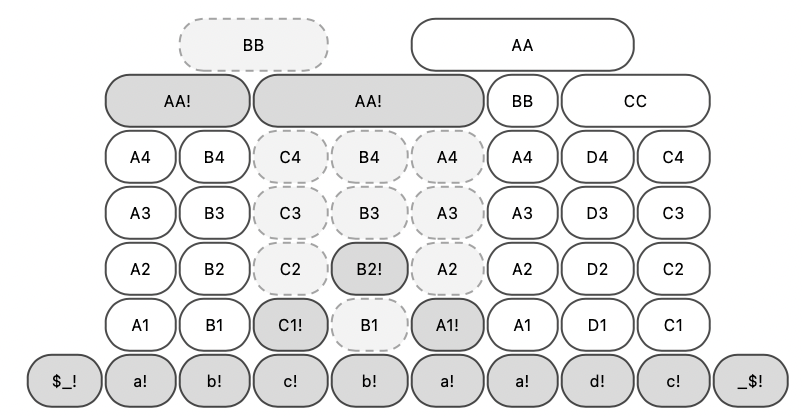}

  \textbf{(c) Common terminal analysis: \(G_A=G^B_7=H_8\)}\par
  \includegraphics[width=4in]{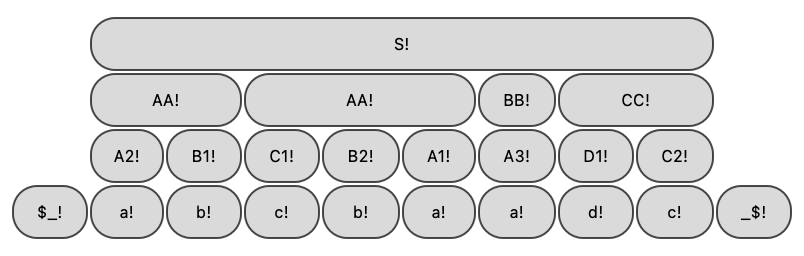}
  \caption{Different propagation paths with a common terminal analysis.}
  \label{fig:formal-path-comparison}
  \label{fig:formal-common-terminal-analysis}
\end{figure}

\FloatBarrier

\subsection{Formal Definitions}
\label{sec:certainty-formal-definitions}

The certainty-aware framework adds only three ingredients to the ordinary t-tree and \(\gamma\)-transformation formalism: an augmented alphabet, a matching convention that distinguishes candidates from established analyses, and an operation that promotes a candidate to its certain counterpart.  An augmented alphabet has the form
\[
\Sigma=\Sigma_{?}\sqcup\Sigma_{!},
\qquad
{!}:\Sigma_{?}\overset{\sim}{\longrightarrow}\Sigma_{!},
\]
where \(a\in\Sigma_{?}\) is a candidate label and \(a!:={!}(a)\in\Sigma_{!}\) is its certain counterpart.  A certainty-aware state is nevertheless still an ordinary \(\gamma\)-space \(g\in\mathbb G(\Sigma)\): each block remains a triple \((s,\ell,e)\), and certainty is encoded in its label rather than in an additional coordinate.

The matching convention is asymmetric.  A candidate pattern \(a\) matches a block labeled either \(a\) or \(a!\), whereas a certain pattern \(a!\) matches only a block labeled \(a!\).  The t!-expression \(a\mathord{:}!\) is a unary promotion operation whose essential effect is
\[
(s,a,e)\xmapsto{\;a\mathord{:}!\;}(s,a!,e).
\]

Promoting a candidate block to certainty replaces it with its certain counterpart; it does not remove blocks carrying competing labels.  Such blocks disappear only through explicit deletion transformations.  Formally, a t!-tree is an ordinary t-tree extended with this unary promotion node, while all other node types and their matching behavior are inherited unchanged.

The ordinary operations of parallel addition, deletion-aware composition, and fixed-point saturation then produce the hierarchy
\[
\mathbb T_{\mathrm{reg0}!}(\Sigma)
\subseteq
\mathbb T_{\mathrm{reg}!}(\Sigma)
\subseteq
\mathbb T_{\mathrm{reg+}!}(\Sigma)
\subseteq
\mathbb T_{1!}(\Sigma).
\]
We use \(\mathbb T_!(\Sigma)\) as an umbrella name for this certainty-aware hierarchy.  The extension is conservative: if \(\jmath:\mathbb G(\Sigma_{?})\hookrightarrow\mathbb G(\Sigma)\) is the natural inclusion and an ordinary t-tree \(t\) contains no promotion nodes, then
\[
\tau_t^{!}(\jmath(g))=\jmath(\tau_t(g))
\qquad
\text{for every }g\in\mathbb G(\Sigma_{?}).
\]

Thus, the new system agrees with the original one on candidate-only states. Appendix~\ref{app:certainty-aware-transformations} gives the complete t!-tree syntax, serialization, recursive matching semantics, simultaneous-update construction, transformation hierarchy, and conservative embedding.

%% file: sections/07_tplus_transformations.tex
\section{Transformations on
  \texorpdfstring{\(\gamma\)}{Gamma}-Space Sequences}
\label{sec:tplus-transformations}

\subsection{Motivation and a Syntactic Transformation}
\label{sec:tplus-motivation}

Harris's account of syntax describes sentences through their relations to other sentence forms as well as through their internal structures \citep{Harris1951Methods,Harris1962StringAnalysis}. Gross places these transformations at the level of individual lexical entries: the relation between \emph{John broke the window} and \emph{The window was broken by John}, for example, belongs to the description of \emph{break} \citep{Gross1975Methodes,Gross1981SyntaxeLexique}. Such mappings may preserve meaning or only part of it. To express them, we extend the preceding unary transformations to partial maps between fixed-length sequences of \(\gamma\)-spaces:
\[
\tau_t:D_t\longrightarrow\mathbb G(\Sigma)^p,
\qquad D_t\subseteq\mathbb G(\Sigma)^n,
\qquad n,p\geq1.
\]
Each transformation has its own fixed input and output arities \((n,p)\).

\begin{figure}[htbp]
  \centering
  \includegraphics[width=\linewidth]{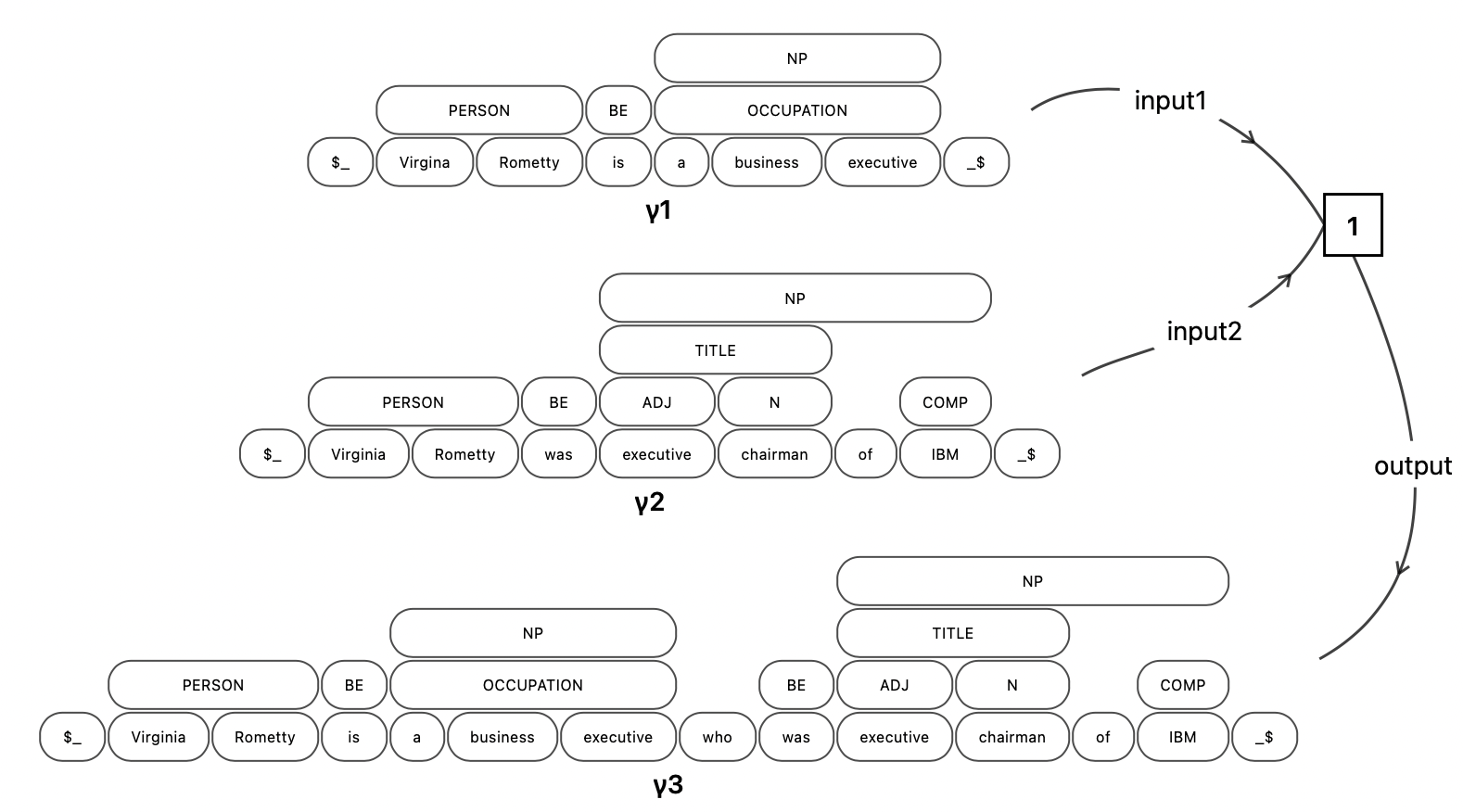}
  \caption{Combining two sentence representations through a shared subject.}
  \label{fig:tplus-rometty}
\end{figure}

For instance, the sentences \emph{Virginia Rometty is a business executive} and \emph{Virginia Rometty was executive chairman of IBM} share a subject. They can be combined into \emph{Virginia Rometty is a business executive who was executive chairman of IBM}. Figure~\ref{fig:tplus-rometty} represents this mapping on their annotated \(\gamma\)-spaces. A mapping in the reverse direction would express a decomposition of the combined sentence.

The two-input, one-output transformation has the expression
\begin{quote}\small
\begin{verbatim}
/- (x PERSON) (y BE NP)/ /- (x PERSON) (z BE NP)/
/+ (x) (y) who (z)/
\end{verbatim}
\end{quote}

The first occurrence of \texttt{x} binds the words \emph{Virginia Rometty} and records their range in the first input. Its second input occurrence requires the same words. The output copies the fragments bound to \texttt{x}, \texttt{y}, and \texttt{z}, inserting the literal word \emph{who}. Copying includes all annotations fully contained in each source range. Sentence-boundary fragments are implicit in the expression; when required, they are explicit leaves of the formal output tree. Defining such transformations, given an example like the one in Figure~\ref{fig:tplus-rometty}, is straightforward. We outline the definitions in this section, with a complete definition in the appendix.

\FloatBarrier

\subsection{How the Mapping Is Constructed}
\label{sec:tplus-construction-overview}

A \(t_+\)-tree extends the earlier t-tree patterns with variables and an ordered list of component instructions. Its serialization uses three forms:
\begin{center}
\begin{tabularx}{\linewidth}{@{}lX@{}}
\toprule
Form & Role \\
\midrule
\texttt{/= P/} & Match the next input and emit that component with the
  additions and deletions prescribed by the selected match. \\
\texttt{/- P/} & Match the next input and emit no component for it. \\
\texttt{/+ F/} & Emit a new component assembled from variable fragments and
  literal labels. \\
\bottomrule
\end{tabularx}
\end{center}

Inputs and outputs follow the relative order of their component instructions. The last form does not consume an input.

Matching retains the ordinary range, matched-block, addition, and deletion information, together with variable bindings. A binding records both a word sequence and its source range and input index. Repeated input occurrences must have equal word projections; the first occurrence, in input order and then depth-first left-to-right preorder, supplies the copy source. Equality of words does not require equality of annotations.

A \emph{complete witness} selects one local match for every input component, with compatible variable bindings. Each witness gives its own candidate output:  retained inputs receive their selected edits, and generated components concatenate fragments copied from the original inputs with literal blocks, using the \(\gamma\)-space monoid of Section~\ref{sec:gamma-space-monoid}. Edits from different witnesses are not pooled. The mapping is defined exactly when at least one complete witness exists and every complete witness produces a defined candidate with the same visible output tuple.

These partial maps form the base families \(\mathbb T_{0+}^{n,p}(\Sigma)\). We can also apply the unary transformations defined previously independently to each input and output component; we call \(\mathbb T_+^{n,p}(\Sigma)\) the set of such possible combinations. Their formal definitions, including an auxiliary label for matching single words, appear in Appendix~\ref{app:tplus-transformations}. As noted above, these definitions are not meant to define any efficient evaluation method.

\subsection{A Small Example with Annotations}
\label{sec:tplus-small-example}

Consider the expression of arity \((2,2)\)
\begin{quote}\small
\begin{verbatim}
/= (+ A b) (x E)/ /- (y d) (x F)/ /+ (x) f (y)/
\end{verbatim}
\end{quote}
with word labels \(b,c,d,f\) and nonword labels \(A,D,E,F\), on the inputs
\[
\begin{aligned}
g_1&=\{(0,b,1),(1,c,2),(1,E,2),(1,D,2)\},\\
g_2&=\{(0,d,1),(1,c,2),(1,F,2)\}.
\end{aligned}
\]
There is one complete witness. Both occurrences of \(x\) project to \(c\), and \(y\) projects to \(d\). The first instruction retains \(g_1\) and adds \((0,A,1)\); the second emits no component. The last instruction copies \(x\) from \(g_1\), inserts \(f\), and copies \(y\) from \(g_2\), giving
\[
\tau_t(g_1,g_2)
=\bigl(g_1\cup\{(0,A,1)\},\ h\bigr),
\qquad
h=\{(0,c,1),(0,E,1),(0,D,1),(1,f,2),(2,d,3)\}.
\]
The generated component retains \(D\) even though the pattern matched only \(E\) on that range. Its \(E,D\) annotations come from the first occurrence of \(x\); the later \(F\)-annotated occurrence supplies only the word-equality test. Boundary fragments are again left implicit.

\FloatBarrier

%% file: sections/08_equations.tex
\section{\texorpdfstring{\(\gamma\)}{Gamma}-Equations and Dictionary Generation}
\label{sec:equations}

\subsection{Categories Defined by Shared Contexts}
\label{sec:equation-contexts}

In the preceding sections, we have used labels such as \(N\), \(\mathrm{PERSON}\), or \(\mathrm{TITLE}\),s but we have never mentioned where these labels come from in the first place. Clearly, they are abstract and are not derived directly from sound patterns. So, where do they come from? In this section, we will show that equations on \(\gamma\)-spaces, if defined correctly, can generate these labels starting only with a set of sentences, each represented as a sequence of words.

\begin{figure}[htbp]
  \centering
  \includegraphics[width=2.7in]{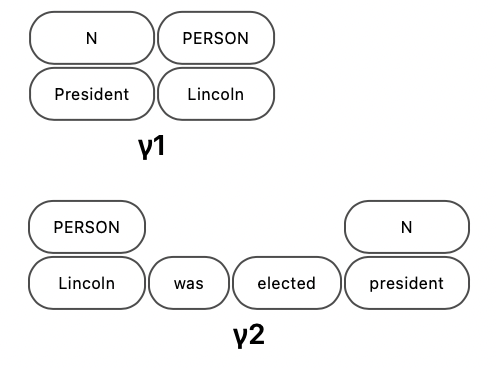}
  \caption{Two annotated segments sharing the variables of equation \(E_1\).}
  \label{fig:equation-lincoln}
\end{figure}

Consider the two \(\gamma\)-spaces representing the two fragments \emph{President Lincoln} and \emph{Lincoln was elected president}, respectively; see Figure~\ref{fig:equation-lincoln}. We will define an equation such as:

\begin{quote}\small
\begin{verbatim}
E1: / (x N) (y PERSON) / (y PERSON) was elected (x N) /
\end{verbatim}
\end{quote}

This equation E1 should be read in the following way: given two \(gamma\)-spaces $g_1$ and $g_2$, the equation matches if the following conditions are true:

\begin{itemize}

\item $g_1$ contains two blocks \(\mathrm{N}\) and \(\mathrm{PERSON}\) are next to each other
\item $g_2$ contains a sequence of blocks \(\mathrm{PERSON}\), \(\mathrm{was}\), \(\mathrm{elected}\) and \(\mathrm{N}\)

\item The $x$ word sequence corresponding to the block \(\mathrm{N}\) of $g_1$ should be the same as the word sequence corresponding to the block \(\mathrm{N}\) of $g_2$ (which is the case here; that word sequence is “President”)

\item Likewise, the $y$ word sequence corresponding to the block \(\mathrm{PERSON}\) of $g_1$ should be the same as the word sequence corresponding to the block \(\mathrm{PERSON}\) of $g_2$ (which is also the case here; that word sequence is “Lincoln”)

\end{itemize}

The result of that match is the word assignement \(\{(x,\text{president}),(y,\text{Lincoln})\}\). Sentence-initial capitalization is ignored in the represented word values.

If, however, we replace “Lincoln” with “Washington” in the second \(\gamma\)-space, the equation produces no match. The following equation $E2$ is a weaker equation which would still produce a match:

\begin{quote}\small
\begin{verbatim}
E2: / (x N) PERSON / PERSON was elected (x N) /
\end{verbatim}
\end{quote}

It still identifies \emph{president}, because it imposes no shared person value.

Formally, a corpus \(c\) is a finite set of \(\gamma\)-spaces. As equations $E1$ and $E2$ make clear, equations are only one type of transformation on sequences of \(\gamma\)-spaces, as defined in the previous section. Indeed, an equation \(e\) is a read-only \(t_+\)-tree with \(N\geq2\) input components: all root children have type \(\mathrm{gopEqual}\), and its patterns contain no addition or deletion nodes. The notation above abbreviates the mandatory \texttt{/=} wrappers. Every complete witness returns the input tuple unchanged, so \(\tau_e(\mathbf g)=\mathbf g\) whenever a witness exists. Its solutions instead retain the word assignments of all complete witnesses:

\[
\operatorname{Sol}(e,c)
=\{\pi_w(q.\mathcal V)\mid
       \mathbf g\in c^N,\ q\in\mathcal Q_e(\mathbf g)\}.
\]
Here \(\mathcal Q_e(\mathbf g)\) is the set of complete witnesses for
equation \(e\) on the input tuple \(\mathbf g\), as defined in
Appendix~\ref{app:tplus-transformations},
Definition~\ref{def:tplus-complete-witnesses}. Each witness selects one
match for every input component, with shared variables bound to the same
word sequences; \(q.\mathcal V\) is its combined binding map.
The projection \(\pi_w\) keeps the word assignments and discards source
ranges and input indices. Different solutions may coexist; the
transformation's unique unchanged output does not require a unique variable
assignment.
\FloatBarrier

\subsection{From Solutions to Dictionaries}
\label{sec:equation-dictionaries}

Once an equation is defined, we can assign an arbitrary label to the result of that equation in the context of a particular corpus. We will call the pair (equation, label) a labeled equation. Moreover, a pair (sequence of words, label) defines a dictionary entry. For example, \((E_1,\lambda)\), with \(\lambda(x)=\mathrm{TITLE}\), gives the dictionary entry \((\text{president},\mathrm{TITLE})\). In general, a dictionary is a finite set \(D\subseteq\Sigma_w^+\times(\Sigma\setminus\Sigma_w)\); \(\operatorname{Dic}(E,c)\) collects the nonempty word--label pairs supplied by a finite set \(E\) of labeled equations on \(c\).

Given a dictionary, that is, a set of pairs (sequence of words,label), we can define a unary transformation \(\tau_D\). This transformation will add a block with that label each time a sequence of blocks with the same words is found in a \(gamma\)-space. For instance, given the dictionary \(\{('president','TITLE')\}\), that associated transformation will be \texttt{(+ TITLE president)}. We can extend that transformation to a mapping on corpora: \(\tau_D[c]=\{\tau_D(g)\mid g\in c\}\), with \(\tau_{\varnothing}\) the identity. Given a raw corpus, containing only words and optional structural boundary blocks, and a finite sequence of equation sets, we can define a sequence of dictionaries in the following way:

\[
D_0=\varnothing,\qquad
D_i=D_{i-1}\cup
\operatorname{Dic}\bigl(E_i,\tau_{D_{i-1}}[c]\bigr).
\]
Thus earlier associations provide the annotations needed by later equations. Repeating a fixed equation set on a fixed finite corpus stabilizes: only finitely many word--label pairs can be added. This does not guarantee that the resulting dictionary is small or that its categories are linguistically useful. The definitions and stabilization result appear in Appendix~\ref{app:equations}.

\subsection{A Progression Starting from Raw Text}
\label{sec:equation-progression}

In this subsection, we illustrate with an example how sequences of equations generate a dictionary. In fact, dictionaries are not given with a language; they need to be derived from simple sequences of words. The example, which attempts to reconstitute a very small subset of an English dictionary, shows a sequence of equations that assumes nothing about the language in which it is applied beyond the fact that it contains a sequence of discrete elements with no initial additional structure.

To proceed, we need the auxiliary label \(W\) from Definition~\ref{def:tplus-word-enrichment}. This label allows an equation to match word positions. Each \texttt{(x W)} binds one word. For example, the first equation below expresses the abstract relation \(A\ B\leftrightarrow a\ B\ b\ A\); its displayed solution supplies \emph{the} and \emph{of}. These words can then be used in the second equation, whose labeled solutions supply nouns. Further relations supply adjectives, verbs, and the category \(\mathrm{Aux}\).

The sequence of equations is such that initial equations refer only to a sequence of words, whereas later equations can reuse the result of earlier equations. We ignore morphological differences such as \emph{book/books} or \emph{read/reads} for clarity’s sake. The expressions use these values despite retaining ordinary surface spellings. Boundary blocks are implicit, and patterns may match segments within a sentence.

Take the raw corpus to contain the displayed segments and also \emph{boy names} / \emph{the names of boys}. Equation \(e_2\), which labels both noun positions, then supplies \emph{boy} as well as \emph{book} before \(e_5\)--\(e_7\). No initial dictionary is used.

\begin{quote}\small
\begin{minipage}{\linewidth}
\textbf{Equation sequence \(ES_1\)}
\begin{verbatim}
e1: /(x W) (y W)/(a W) (y W) (b W) (x W)/
    "book prices" / "the prices of books"
    a = the, b = of
e2: /(x W) (y W)/the (y W) of (x W)/
    lambda(x) = lambda(y) = N
    "book prices" / "the prices of books"
    labels book and price as N
e3: /the (x N) (y W) (z W)/the (z W) (x N)/
    "the book is red" / "the red book"
    y = is
e4: /the (x W) (y N)/the (y N) is (x W)/, lambda(x) = Adj
    "the red book" / "the book is red"
    labels red as Adj
e5: /the (x N) (y W) the N/
    the (x N) (z W) (k W) (y W) the/
    "the boy reads the book" / "the boy wants to read the book"
    z = want, k = to
e6: /the N wants to (x W)/the N (x W)/, lambda(x) = V
    "the boy wants to read" / "the boy reads"
    labels read as V
e7: /the N (x W) to (y V)/the N (y V)/, lambda(x) = Aux
    "the boy hopes to read" / "the boy reads"
    labels hope as Aux
\end{verbatim}
\end{minipage}
\end{quote}

Once \(\mathrm{Aux}\), which stands for auxiliary verb, is available, further equations can use it to identify additional verbs. A dictionary obtained through such a progression is called \emph{universally induced} in the schematic sense that its equations are abstract or use previously discovered words and labels.

\FloatBarrier

%% file: sections/09_rewriting_transformations.tex
\section{From Functional Transformations to Rewriting Candidates}
\label{sec:rewriting-transformations}

This section completes the first part, which develops the properties of \(\gamma\)-spaces and \(\gamma\)-transformations needed to model languages.

The transformations in \(\mathbb T(\Sigma)\) are functions: whenever a transformation is defined, it returns a single output tuple. For the \(t_+\)-specifications of Section~\ref{sec:tplus-transformations}, several complete witnesses may match the same input tuple. The associated partial function is defined exactly when at least one complete witness exists, every complete witness produces a defined output tuple, and all visible output tuples agree. We now introduce transformations that retain distinct defined output tuples as alternative candidates for the same input.

\begin{figure}[!htbp]
  \centering
  \includegraphics[width=\linewidth]{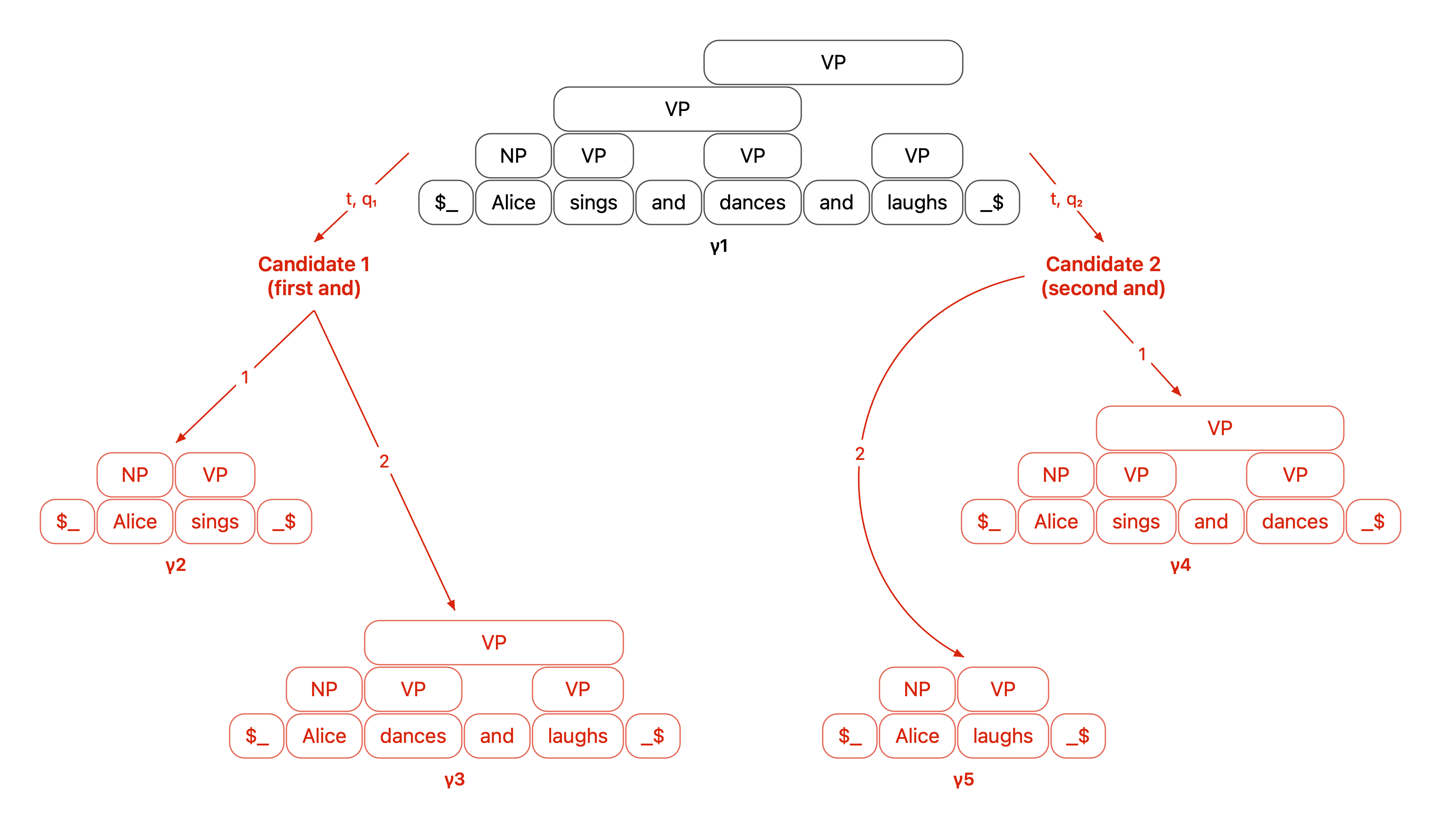}
  \caption{Two candidate output pairs for one rewriting specification \(t\). The black input \(\gamma_1\) admits two witnesses, \(q_1\) and \(q_2\), yielding the red pairs \((\gamma_2,\gamma_3)\) and \((\gamma_4,\gamma_5)\), respectively.}
  \label{fig:journal-rewriting-two-candidates}
\end{figure}

Consider the rewriting specification \(t\):

\begin{verbatim}
/- $_ (s NP) (x VP) and (y VP) _$/
/+ $_ (s) (x) _$/
/+ $_ (s) (y) _$/
\end{verbatim}

Consider the input \(\gamma\)-space \(\gamma_1\), shown in black at the top of Figure~\ref{fig:journal-rewriting-two-candidates}. Its input pattern

\begin{verbatim}
/- $_ (s NP) (x VP) and (y VP) _$/

\end{verbatim}

matches this input in two ways, splitting at the first or the second occurrence of \emph{and}. Applying the output instructions to these two witnesses yields the pairs \((\gamma_2,\gamma_3)\) and \((\gamma_4,\gamma_5)\), respectively, shown in red.

\FloatBarrier

For the one-component input tuple \(\mathbf g=(\gamma_1)\), the candidate set is

\[
\operatorname{Cand}_t(\mathbf g)
=\{(\gamma_2,\gamma_3),(\gamma_4,\gamma_5)\}.
\]

Retaining both candidates allows the graph-rewriting rules introduced later to examine each decomposition separately and determine whether its components can be analyzed and accepted.

The specification \(t\) has arity \((1,2)\): it takes one \(\gamma\)-space as input, and each candidate contains two \(\gamma\)-spaces. The output arity counts the components of each candidate, independently of the number of alternative candidates. We call the set-valued maps defined by such specifications rewriting transformations because they will be used by the graph-rewriting rules introduced later. We denote their family of arity \((n,p)\) by \(\mathbb T_{\mathrm{rw}}^{n,p}(\Sigma)\). The specification \(t\) is a tree; the transformation it defines will be written \(\tau_t^{\mathrm{rw}}\). The output-agreement requirement for the functional transformations in \(\mathbb T(\Sigma)\) remains unchanged.

\subsection{Anchored Matches and Candidate Outputs}

A rewriting specification \(t\) has fixed arity \((n,p)\), with \(n,p\geq1\). Its root has exactly \(n\) input instructions \mbox{\texttt{/- P/}} and \(p\) output instructions \mbox{\texttt{/+ F/}}, and no other instructions. Every output variable has an input occurrence. Each input match is \emph{anchored}: it spans the entire supplied input component and matches its designated beginning and ending boundary blocks. When that component represents a complete sentence, the match therefore covers the whole sentence rather than only a fragment of it.

Anchoring ensures that a candidate is constructed from a match of the whole supplied input, rather than an unnoticed substring match. For example, in \emph{John thinks Mary sings}, an unanchored pattern for \emph{Mary sings} could produce \emph{Mary is singing} without accounting for \emph{John thinks}. An anchored specification must also match the surrounding context.

For an input tuple \(\mathbf g=(g_1,\ldots,g_n)\in\mathbb G(\Sigma)^n\), we define \(\mathcal Q_t^{\mathrm{anch}}(\mathbf g)\) to be the set of complete witnesses of \(t\) whose matches are anchored in every input component. For each such witness \(q\), we construct the ordered output tuple \(\operatorname{out}_t(\mathbf g,q)\) using the copying and concatenation construction of Appendix~\ref{app:tplus-transformations}. This tuple is defined when every output component is defined; otherwise, it is undefined. Set

\[
\operatorname{Cand}_t(\mathbf g)
=\{\operatorname{out}_t(\mathbf g,q)\mid
q\in\mathcal Q_t^{\mathrm{anch}}(\mathbf g),\;
\operatorname{out}_t(\mathbf g,q)\text{ is defined}\}.
\]
Different witnesses may yield different candidate tuples; identical tuples occur only once in the set. A witness with an undefined output contributes no candidate and does not invalidate the outputs of other witnesses. An empty candidate set means that the specification produces no result on this input tuple. The rewriting transformation defined by \(t\) is the set-valued map
\[
\tau_t^{\mathrm{rw}}:\mathbb G(\Sigma)^n\longrightarrow\mathcal P(\mathbb G(\Sigma)^p),
\qquad
\tau_t^{\mathrm{rw}}(\mathbf g)=\operatorname{Cand}_t(\mathbf g).
\]
For \(n,p\geq1\), define
\[
\begin{aligned}
\mathbb T_{\mathrm{rw}}^{n,p}(\Sigma)
&=\left\{\tau_t^{\mathrm{rw}}\;\middle|\;
\begin{array}{l}
t\text{ is a rewriting specification over }\Sigma\\
\text{of arity }(n,p)
\end{array}
\right\},\\[4pt]
\mathbb T_{\mathrm{rw}}(\Sigma)
&=\bigcup_{n,p\geq1}\mathbb T_{\mathrm{rw}}^{n,p}(\Sigma).
\end{aligned}
\]

These families contain transformations, not their presenting trees. Arity is part of the transformation's type: two specifications of the same arity define the same transformation exactly when they give the same candidate set on every input tuple. Witnesses and copying instructions refer to specifications; transformation application refers to the resulting maps. Thus \(\mathbb T(\Sigma)\) contains ordinary single-valued maps, whereas \(\mathbb T_{\mathrm{rw}}(\Sigma)\) contains maps whose values are sets of output tuples.

When the variable is copied into an output, its first input occurrence supplies the source range.  Copying includes all blocks fully contained in that range, including their annotations, and excludes blocks crossing its boundaries. Occurrences are ordered first by input component and then by depth-first, left-to-right preorder traversal of each input pattern.

Appendix~\ref{app:rewriting-transformations} supplies the formal definitions.

%% file: sections/10_model_graphs.tex
\section{Model Graphs}
\label{sec:model-graphs}

We are now ready for the second part. The first part, from section~\ref{sec:gamma-spaces} to section~\ref{sec:rewriting-transformations}, described \(\gamma\)-spaces and \(\gamma\)-transformations, which are the core building blocks of the second part. This second part, which we start in this section and continue through section~\ref{sec:L5-contextual-reconstruction}, will assemble formal approximations of languages of increasing complexity.

At the core of this second part is the model graph, which we define in this section. Intuitively, a model graph is a graph whose vertices can be labeled either by \(\gamma\)-spaces or arbitrary symbols of an abstract alphabet and whose edges can be labeled either by \(\gamma\)-transformations or some other arbitrary symbols. The next section, section~\ref{sec:graph-rewriting}, will describe rewriting rules on these model graphs. Together, they form the backbone of the language approximations introduced later.

\subsection{Labels, Vertices, and Model Graphs}

Fix a \emph{well-formed alphabet family}
\[
\mathcal A=(\Sigma,\Sigma_w,\Sigma_V,\Sigma_{V!},\Sigma_E),
\qquad
\Sigma_w\subseteq\Sigma,
\qquad
\Sigma_{V!}\subseteq\Sigma_V,
\]
whose components are finite and whose alphabets \(\Sigma,\Sigma_V,\Sigma_E\) are pairwise disjoint. The alphabet \(\Sigma\) labels \(\gamma\)-space blocks, with word labels in \(\Sigma_w\); \(\Sigma_V\) and \(\Sigma_E\) supply symbolic vertex and edge labels. Labels in \(\Sigma_{V!}\) are reserved for unique vertices. We use these component names with the family understood; \(\mathbb H(\Sigma)\) below is relative to this fixed family.

\begin{samepage}
\begin{definition}[h-vertices and h-edges]
\label{def:model-graph-elements}
An \emph{h-vertex} has a unique identity and either a \(\gamma\)-space label \(v.g\in\mathbb G(\Sigma)\) or a symbolic label \(v.l\in\Sigma_V\). An \emph{h-edge} is a triple
\[
e=(s,\lambda,t),
\qquad
\lambda\in\Sigma_E\sqcup\mathbb T_{\mathrm{rw}}(\Sigma),
\]
with source and target h-vertices \(e.s=s\) and \(e.t=t\). The disjoint union records the label's type: write \(e.l=\lambda\) for a symbolic label and \(e.\tau=\lambda\) for a rewriting transformation.
\end{definition}
\end{samepage}

Distinct h-vertices may carry equal \(\gamma\)-space labels. Their identities distinguish occurrences. Two h-edges are equal exactly when their sources, targets, and typed labels agree; edges have no additional identities. A transformation label is a typed set-valued map, so two presenting specifications defining the same transformation do not distinguish edge labels. Presenting specifications may supply construction certificates, but they are not additional h-edge identities.

\begin{definition}[Model graph]
\label{def:model-graph}
A \emph{model graph} relative to a well-formed alphabet family \(\mathcal A\) is a structure
\[
G=(G.\mathcal A,G.\tau_M,G.\gamma,G.\tau,G.V,G.E)
\]
satisfying the following conditions:
\begin{enumerate}
\item \(G.\mathcal A=\mathcal A\).
\item \(G.\tau_M\in\mathbb T(\Sigma)\) is an ordinary deterministic unary transformation, defined on every flat sentence encoding in the intended input domain and producing exactly one \(\gamma\)-space.
\item \(G.\gamma\subseteq\mathbb G(\Sigma)\) and \(G.\tau\subseteq\mathbb T_{\mathrm{rw}}(\Sigma)\).
\item \(G.V\) is a set of h-vertices, each labeled by an element of \(G.\gamma\) or \(\Sigma_V\). For each \(\ell\in\Sigma_{V!}\), at most one vertex in \(G.V\) has label \(\ell\).
\item \(G.E\) is a set of h-edges with endpoints in \(G.V\) and typed labels in \(\Sigma_E\sqcup G.\tau\).
\end{enumerate}
Write \(\mathbb H(\Sigma)\) for the set of such graphs. Model graphs need not be finite; finiteness conditions on seed graphs will be stated separately.
\end{definition}

\begin{figure}[htbp]
  \centering
  \includegraphics[width=0.75\linewidth]{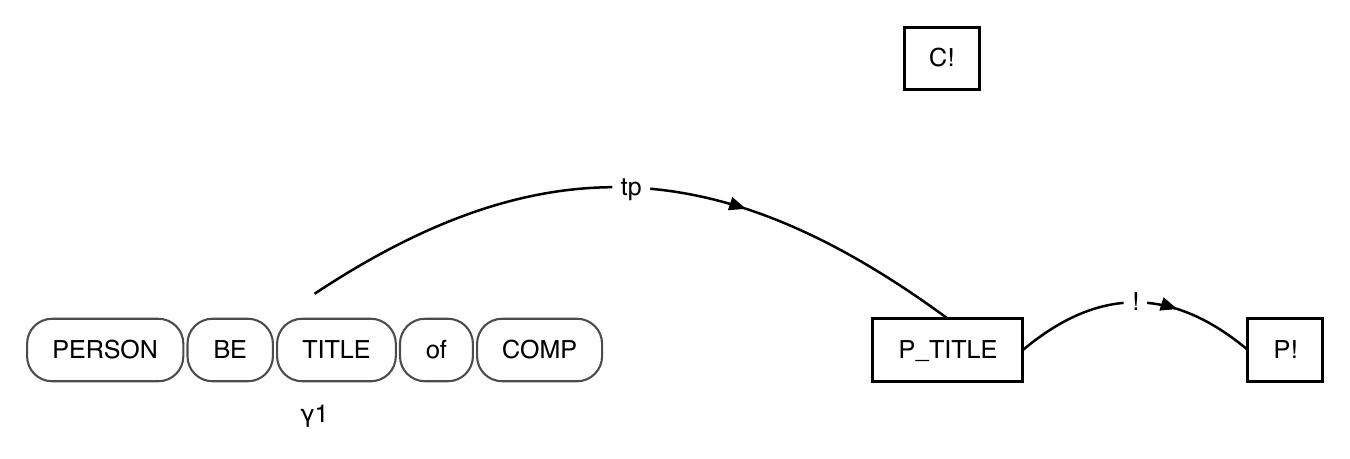}
  \caption{A model graph with its \(\gamma\)-space label shown explicitly. The five blocks together label one h-vertex.}
  \label{fig:model-graph-example-explicit}
\end{figure}

Figure~\ref{fig:model-graph-example-explicit} shows a small graph with a \(\gamma\)-space-labeled vertex and three symbolic vertices. The five blocks together form the label of a single h-vertex. The \texttt{tp} and \(!\) edges are symbolic; their roles in recognition will be specified with the language definitions. The main transformation and the sets \(G.\gamma,G.\tau\) are implicit.

\begin{figure}[htbp]
  \centering
  \includegraphics[width=0.58\linewidth]{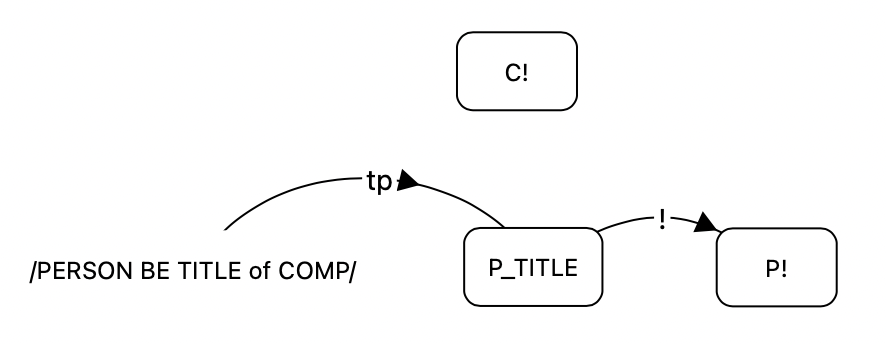}
  \caption{The same model graph as in Figure~\ref{fig:model-graph-example-explicit}, with its \(\gamma\)-space label abbreviated between slashes.}
  \label{fig:model-graph-example}
\end{figure}

Figure~\ref{fig:model-graph-example} shows the same graph using a visual abbreviation: \texttt{/PERSON BE TITLE of COMP/} denotes the same \(\gamma\)-space as the explicit block diagram in Figure~\ref{fig:model-graph-example-explicit}. In subsequent model-graph figures, labels between slashes abbreviate \(\gamma\)-spaces, leaving their block-and-range structure implicit.

A bounded drawing is reserved for a label in \(\Sigma_{V!}\) indicating that there is at most one vertex labeled this way; if multiple rounded rectangles are drawn in a figure with the same label, they refer to one actual vertex, and the multiplicity of rectangles for that single vertex is there only to improve the readability of a given figure. Repeated bounded drawings with the same label denote one h-vertex, whose incident edges are interpreted jointly; unbounded drawings are not identified by label equality. In later figures, arrows marked \(\leq\) display comparisons of \(\gamma\)-space labels and are not h-edges of \(G.E\).

\begin{figure}[htbp]
  \centering
  \begingroup
  \setlength{\fboxsep}{0pt}
  \colorbox{white}{%
    \includegraphics[width=0.70\linewidth]{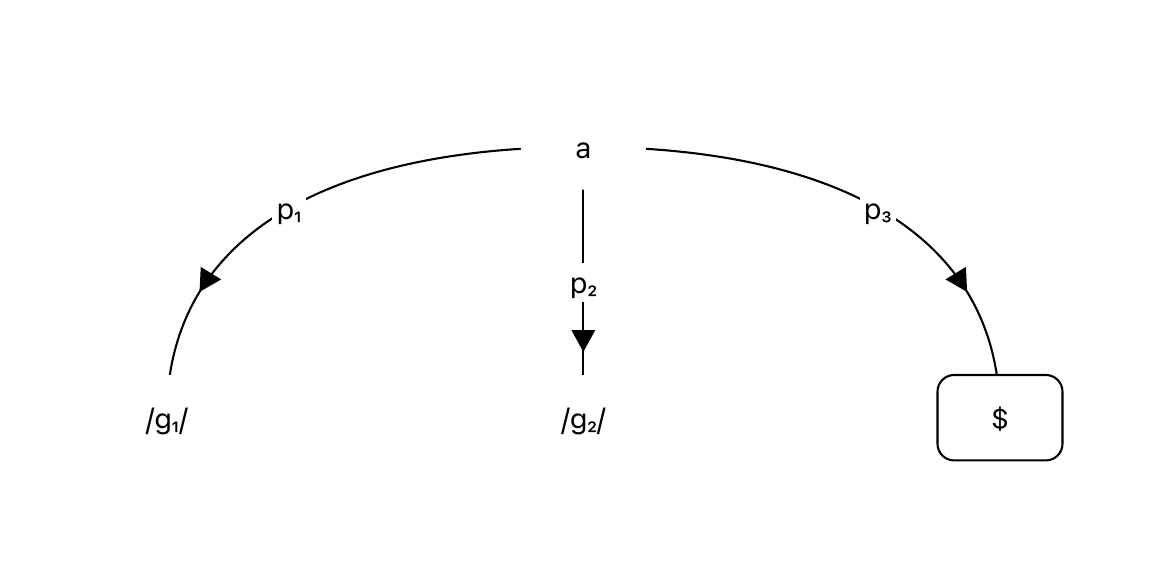}%
  }
  \endgroup
  \caption{An ordered tuple container for two \(\gamma\)-space-labeled vertices. The terminal projection \(p_3\) to the boxed \(\$\) marks the exact arity of two.}
  \label{fig:ordered-tuple-example}
\end{figure}

\begin{samepage}
\subsection{Ordered Tuples}

Fixed-arity transformations require ordered input and output tuples. Ordinary h-vertices and projection edges represent these. The following definition explains how t-tuples of \(gamma\)-spaces are represented in model graphs using reserved symbols $p_1$, $p_2$, ...

\begin{definition}[Ordered tuple container]
\label{def:ordered-tuple-container}
Let \(G\in\mathbb H(\Sigma)\) and \(n\geq1\). Assume that the required pairwise distinct projection labels \(p_1,\ldots,p_{n+1}\) belong to \(\Sigma_E\), and that \(d_{\$}\in G.V\) is the unique vertex labeled by \(\$\in\Sigma_{V!}\). A vertex \(a\in G.V\) is an \emph{ordered tuple container} for \((v_1,\ldots,v_n)\in G.V^n\) when its outgoing projection edges are exactly
\[
(a,p_1,v_1),\ldots,(a,p_n,v_n),(a,p_{n+1},d_{\$}).
\]
The component vertices need not be distinct. A container is introduced together with this complete projection set, which is immutable: no admissible extension may add, remove, or redirect an outgoing projection edge of the container. Other incident edges may be added.
\end{definition}

The terminal projection to \(d_{\$}\) marks the exact arity. Figure~\ref{fig:ordered-tuple-example} shows a container \(a\) for \((v_1,v_2)\), where \(v_1.g=g_1\) and \(v_2.g=g_2\). The projections \(p_1,p_2\) identify the first and second components, while \(p_3\) reaches the unique vertex labeled \(\$\). The projection labels determine the order, independently of the vertices' positions in the drawing. This convention represents both inputs and outputs without adding a new vertex type or hyperedges.
\end{samepage}

\FloatBarrier

\subsection{Admissible Extensions}

The rewrite rules introduced in the next section will expand a model graph into another. We now define what it means for the first graph to be a sub-model graph of the second, or, put differently, for the second to be an extension of the first.

\begin{definition}[Model-graph extension]
\label{def:model-graph-extension}
For \(G,H\in\mathbb H(\Sigma)\), write \(G\subseteq H\) when
\[
G.\mathcal A=H.\mathcal A,
\qquad
G.\tau_M=H.\tau_M,
\]
and
\[
\begin{aligned}
G.\gamma&\subseteq H.\gamma,&
G.\tau&\subseteq H.\tau,\\
G.V&\subseteq H.V,&
G.E&\subseteq H.E.
\end{aligned}
\]
Then \(H\) is an \emph{extension}, or \emph{supergraph}, of \(G\). The extension is \emph{admissible} when every ordered tuple container of \(G\) has exactly the same outgoing projection edges in \(H\), and every ordered tuple container of \(H\) whose vertex belongs to \(G.V\) is already an ordered tuple container of \(G\).
\end{definition}

\begin{figure}[htbp]
  \centering
  \begingroup
  \setlength{\fboxsep}{0pt}
  \colorbox{white}{%
    \includegraphics[width=0.78\linewidth]{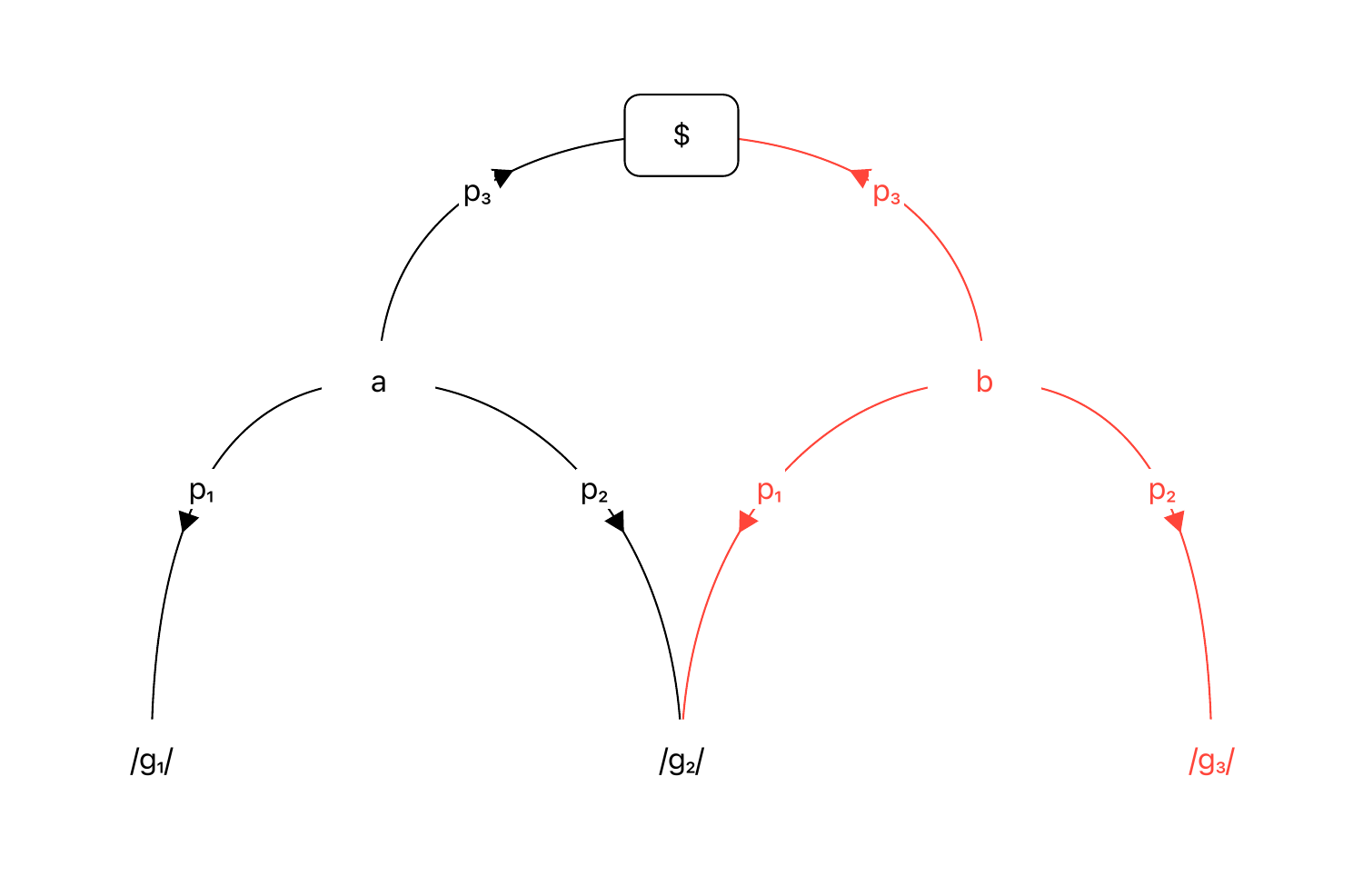}%
  }
  \endgroup
  \caption{An admissible extension \(G\subseteq H\). Black shows the original graph \(G\); red shows the additions forming \(H\). The existing tuple container \(a\) is preserved, while the new container \(b\) represents \((v_2,v_3)\). Both containers use the same unique terminal vertex labeled \(\$\).}
  \label{fig:admissible-extension-example}
\end{figure}

Figure~\ref{fig:admissible-extension-example} extends the preceding tuple example. The black subgraph is \(G\); adding the red vertices and edges gives \(H\). Here \(v_i.g=g_i\), and the fresh container \(b\) represents \((v_2,v_3)\), sharing the existing component \(v_2\) and terminal vertex \(d_{\$}\), while \(v_3\) is fresh. The projections of \(a\) remain unchanged, and \(b\) is introduced with its complete projection set. The alphabet family, main transformation, and transformation set remain unchanged, while \(H.\gamma=G.\gamma\cup\{g_3\}\).

All graph extensions used below are admissible. They preserve existing vertices, their labels, and edges while allowing new occurrences and model records. The tuple conditions preserve the ordered inputs and outputs of previously recorded applications. 

\FloatBarrier

%% file: sections/11_graph_rewriting.tex
\section{Additive Rewriting and Language Membership}
\label{sec:graph-rewriting}

Graph rewriting is essentially a two-step process: the first step consists of pattern matching, that is, finding a subgraph verifying a set of conditions, and the second step consists of a set of instructions on how to modify the original graph. This process produces a new graph \citep{ehrig2006fundamentals,rozenberg1997handbook}. Our approach to graph rewriting is restricted to graph modifications that include only additions of vertices and edges, never deletions; this simplifies the process and is essential to our construction of a single, potentially infinite virtual supergraph, independent of rule-application order. However, the most important distinction between the type of rules that will be introduced here and rewrite rules within the literature is that our rules depend not only on graph topology but also on the algebra carried by its labels: order comparisons between \(\gamma\)-spaces select occurrences, and \(\gamma\)-transformations produce new labels or are themselves constructed from algebraic data.

\subsection{Structural Matching and Algebraic Actions}

\begin{figure}[htbp]
  \centering
  \includegraphics[width=0.68\linewidth]{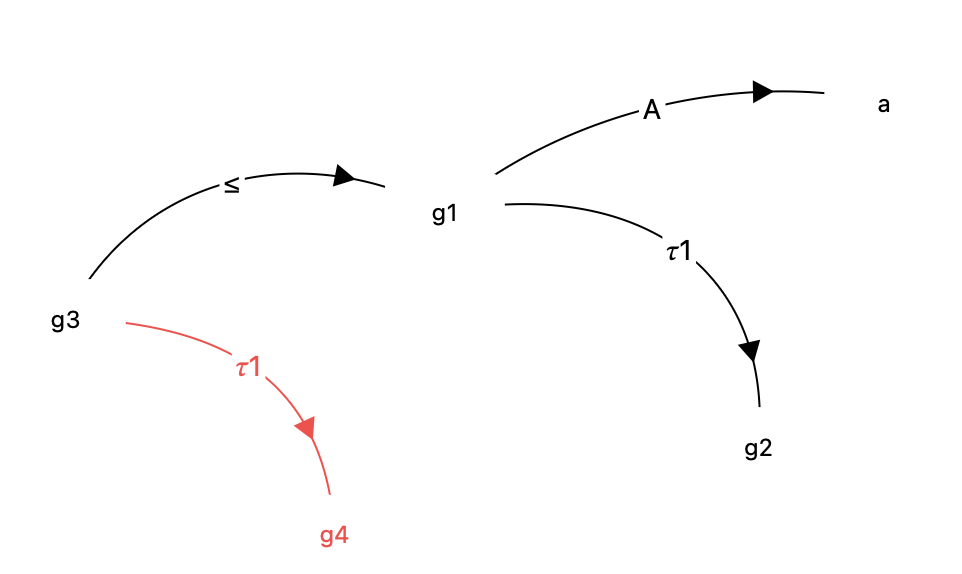}
  \caption{An additive rule using both an order comparison and a
    \(\gamma\)-transformation. Black objects are given; red objects are added.}
  \label{fig:algebraic-graph-rewriting}
\end{figure}

Figure~\ref{fig:algebraic-graph-rewriting} illustrates a graph rewriting rule propagating a unary application. The black graph, which is the input graph before the rule is applied, records a transformation \(\tau_1\) and an edge labeled \(A\) to a symbolic vertex labeled \(a\). The black graph also represents the pattern the rule must match before it applies. The rule application consists in the red portion of the graph. It creates a new vertex whose label \(g_4\) is a selected successful postprocessed output of \(\tau_1\) on \(g_3\), and an edge labeled \(\tau_1\) to that vertex.

A formal definition, using a formalism we will define later, is given by the following expression ($\sim e$ stands for 'match edge', $<=$ stands for lesser-than applied to $\gamma-$spaces, $\mbox{tau}$ stands for applying a transformation to a $\gamma$-space, $+v$ stands for 'add vertex' and '+e" stands for 'add edge'):

\begin{quote}\small
\begin{verbatim}
~e/_G:g1 A a/
~e/g1 _Tau:tau1 _G/
<=/:g3 g1/
tau/tau1 g3.g return g4/
+v/g4:G4/
+e/g3 tau1 G4/
\end{verbatim}
\end{quote}

In this experssion, the variables \texttt{g1}, \texttt{g3}, and \texttt{G4} bind vertices, \texttt{tau1} binds a transformation, and \texttt{g4} binds its postprocessed output label. The figure abbreviates the four \(\gamma\)-space labels by \(g_1,\ldots,g_4\). Its \(\leq\) arrow displays a comparison, not an h-edge. That comparison selects a potential application; a successful output for the actual input is additionally required.

Variables are typed and bound once. A bound vertex variable refers to that particular occurrence; \texttt{x.g} and \texttt{x.l} access its label when the corresponding type is present. Table~\ref{tab:graph-rule-actions} summarizes the structural actions. In matching, \texttt{\_G} and \texttt{\_S} select \(\gamma\)-space and symbolic vertices; edge-label conditions \texttt{\_Tau}, \texttt{\_S}, and \texttt{\_} select transformation, symbolic, and arbitrary typed labels, respectively. A suffix \texttt{:x} binds the matched value to a fresh variable.

The following definition makes explicit what it means to match an order relation between \(\gamma\)-spaces.

\begin{table}[htbp]
\centering\small
\caption{Structural actions. Matching branches over all qualifying edges.}
\label{tab:graph-rule-actions}
\begin{tabularx}{\linewidth}{@{}lX@{}}
\toprule
Notation & Effect \\
\midrule
\texttt{\textasciitilde e/start label end/} & Match an h-edge satisfying
  the endpoint and typed-label conditions. \\
\texttt{+v/source:x/} & Request a vertex with the supplied label and bind
  it to \texttt{x}; reuse an existing vertex for a label in
  \(\Sigma_{V!}\). A vertex source supplies its label. \\
\texttt{+e/start label end/} & Add the resolved edge; an existing identical
  edge is unchanged. Endpoints are bound vertices or existing unique labels. \\
\bottomrule
\end{tabularx}
\end{table}

\begin{definition}[Order matching]
\label{def:graph-rule-order}
If \texttt{u} binds a \(\gamma\)-space-labeled vertex and \texttt{v} is unbound, \texttt{<=/:v u/} creates one branch for each vertex \(v\) in the current graph satisfying \(v.g\leq u.g\). The action \texttt{>=/:v u/} instead requires \(u.g\leq v.g\). Distinct vertices yield distinct branches even when their labels agree. No qualifying vertex means that the branch fails.
\end{definition}

The following definition explains how to perform an action that propagates a \(\gamma\)-transformation. It needs to combine the fact that the application of the transformation is valid with the shape of the edges and vertices necessary to represent this transformation.

\Needspace{12\baselineskip}
\begin{definition}[Transformation application]
\label{def:graph-rule-application}
For a model graph \(G\), \(\tau\in\mathbb T_{\mathrm{rw}}^{n,p}(\Sigma)\), and \(\mathbf g\in\mathbb G(\Sigma)^n\), define the successful candidates

\[
\operatorname{SuccCand}_{G,\tau}(\mathbf g)
=\left\{
\bigl(G.\tau_M(h_1),\ldots,G.\tau_M(h_p)\bigr)
\;\middle|\;
\begin{array}{l}
\mathbf h\in\tau(\mathbf g),\\
h_j\ne\emptyset\text{ for }1\leq j\leq p,\\
G.\tau_M(h_j)\text{ defined and nonempty for }1\leq j\leq p
\end{array}
\right\}.
\]
For a unary input, write \(\operatorname{SuccCand}_{G,\tau}(g)\) for \(\operatorname{SuccCand}_{G,\tau}((g))\). This operator depends on \(G\) only through its main transformation \(G.\tau_M\); its operands need not already belong to \(G.\tau\) and \(G.\gamma\). Here \(\tau\) is a transformation map; if \(t\) is a presenting specification, then \(\tau=\tau_t^{\mathrm{rw}}\) and \(\tau(\mathbf g)=\operatorname{Cand}_t(\mathbf g)\). In the action syntax, \texttt{t} is a variable holding \(\tau\), not a specification tree. The action 
\begin{verbatim}
tau/t input_1 ... input_n return out_1 ... out_p/}
\end{verbatim}
creates one branch for each distinct tuple in this set, binds its components to the fresh output variables, and proposes adding them to \(G.\gamma\). Its operands must have the indicated types and be available from the input graph, supplied as explicit rule parameters, or computed and bound earlier in the same branch. Their use does not commit prospective additions or make them available to matching. An empty candidate set makes the branch fail. The action itself creates no vertices or edges.
\end{definition}

This extends the definitions of Section~\ref{sec:rewriting-transformations}.

For example, consider one successful unary branch. The transformation \(\tau\), held by \texttt{t}, yields a raw candidate \((h)\in\tau(g)\); the main transformation then produces the nonempty output \(k=G.\tau_M(h)\). The action binds \texttt{k} to this output and proposes adding it to \(G.\gamma\), without creating a vertex or an edge.

Some rules not only reuse existing transformations but also allow the construction of subsequent transformations, as illustrated in Section~\ref{sec:deletion-propagation}, beginning with the contextual generalization shown in Figure~\ref{fig:journal-propagation-generalization}. We denote such construction actions by \texttt{ctau}, distinguishing them from the application of existing transformations \texttt{tau}. This definition may appear abstract at this point; it will become clearer when applied to the concrete example of Section~\ref{sec:deletion-propagation}.

\begin{definition}[Transformation construction]
\label{def:graph-rule-construction}
A construction action has the form 

\begin{verbatim}
ctau/constructor operands return t/
\end{verbatim}

 Its operands are well-typed bound values or explicit parameters while \texttt{t} is unbound. The constructor's algebraic premises and declared positive input and output arities must be specified at its use. Each distinct transformation candidate \(\tau\) satisfying these premises and certified by a presenting specification \(u\) of the declared arity, with \(\tau=\tau_u^{\mathrm{rw}}\in\mathbb T_{\mathrm{rw}}^{n,p}(\Sigma)\), creates a branch, binds \texttt{t} to \(\tau\), and proposes adding \(\tau\) to \(G.\tau\). 

If no certified candidate exists, it means failure. The construction itself creates no h-edge.
\end{definition}

A simple composition illustrates this definition. Suppose \texttt{t1} holds a transformation \(\tau_1\) taking the bounded word \(a\) to the sole candidate \((b)\), and \texttt{t2} holds a transformation \(\tau_2\) taking \(b\) to the sole candidate \((c)\). For this example, \texttt{compose} produces the explicit transformation \(a\mapsto c\), applying \texttt{t1} first and \texttt{t2} second.

\begin{center}
\small
\begin{tabularx}{\linewidth}{@{}lX@{}}
\toprule
Notation & Effect \\
\midrule
\texttt{ctau/compose t1 t2 return t3/} & Construct the transformation \(\tau_3=\tau_2\circ\tau_1\), here \(a\mapsto c\); bind it to \texttt{t3} and propose adding it to \(G.\tau\). \\
\texttt{tau/t3 g return h/} & Apply the constructed transformation to the \(\gamma\)-space \texttt{g}, binding a successful postprocessed output to \texttt{h}. \\
\bottomrule
\end{tabularx}
\end{center}

In this example, the constructor returns one transformation of arity \((1,1)\), certified by an explicit rewriting specification; the resulting map belongs to \(\mathbb T_{\mathrm{rw}}^{1,1}(\Sigma)\). The example assumes a rewriting specification certifying the composite; closure under arbitrary composition is not asserted. Composition uses the raw candidate maps and the set-valued convention of Appendix~\ref{app:rw-map-composition}. Applying the composite through \texttt{tau} postprocesses its final outputs once, whereas two successive \texttt{tau} actions also postprocess the intermediate outputs. The two procedures therefore need not agree.

\subsection{Complete Firings and Persistent Applicability}

A rewrite rule is a sequence of the type of elementary actions we just introduced. We now give the central definition that combines them into a complete rewriting step. A rule should match the existing structure,  then perform the required algebraic computations, and finally add the resulting vertices and edges to the graph. A complete firing is one successful application of the whole rule; all its requirements must be satisfied before any change is committed. 

\begin{definition}[Rule and complete firing]
\label{def:graph-rule-firing}
A rule is a finite, well-typed sequence \(r=(b_1,\ldots,b_m,c_1,\ldots,c_q)\), where the \(b_i\) are matching or computation actions and the \(c_i\) are vertex or edge additions. Every variable read has been bound earlier, and every new binding is fresh. A \emph{complete matching witness} selects one successful branch of the \(b_i\), recording its matched objects, typed bindings, candidate outputs, and prospective additions to \(G.\gamma\) and \(G.\tau\).

Matching inspects the input graph \(G\). Prospective values can be used by later computations through their bindings but create no new matches within this firing. Additions are resolved provisionally in order, so a requested vertex can be used by a later edge addition. The resulting extension commits atomically only if every action resolves and all the conditions below hold. An unsuccessful branch makes no change.
\end{definition}

Consider the following example: a rule with four actions. Let \(A\) be a symbolic edge label and \(\tau\in G.\tau\cap\mathbb T_{\mathrm{rw}}^{1,1}(\Sigma)\) an explicit rule parameter, named \texttt{t} in the action syntax. The following rule applies \(\tau\) to a \(\gamma\)-space vertex having an outgoing \(A\)-labeled edge to a symbolic vertex, then records a successful result:

\begin{quote}\small
\begin{verbatim}
~e/_G:u A _S/
tau/t u.g return h/
+v/h:v/
+e/u t v/
\end{verbatim}
\end{quote}

The first action selects an edge and binds its source vertex to \texttt{u}. The second applies \(\tau\) to that vertex's label and selects a successful postprocessed output \texttt{h}. Together, the selected edge and output determine a complete matching witness. The last two actions request a vertex \texttt{v} labeled by \texttt{h} and an edge from \texttt{u} to \texttt{v} labeled by \(\tau\). These additions are committed together only if the complete firing satisfies all requirements; otherwise, the graph remains unchanged.

For labels outside \(\Sigma_{V!}\), generated vertices have fixed fresh identities indexed by the rule, complete witness, and vertex-addition position. Repeating the same witness reuses these identities. Unique symbolic vertices are identified by their labels, consistently with the initial graph. Every firing must give an admissible extension. Projection edges can be introduced only with the atomic creation of their source tuple container, including its terminal projection. New containers have \(\gamma\)-space labels or labels outside \(\Sigma_{V!}\); existing containers may be reused. All firings sharing a container identity must agree on its complete projection set.

An extension is compatible with this fixed identity convention when it uses the same vertex for each unique symbolic label and every generated identity it contains has its prescribed label and tuple-container status, including its complete prescribed projection set when it is a container. Reserved generated identities cannot be reused for other objects. Extensions obtained by complete firings from the same initial graph satisfy this convention.

\begin{definition}[Certification of transformation edges]
\label{def:graph-rule-certification}
In the provisional extension \(H\), a vertex represents a tuple of \(\gamma\)-spaces either by its own label for a singleton or by an ordered tuple container whose component vertices carry those labels. A \(\gamma\)-space-labeled container may admit both representations. A requested edge \((u,\tau,v)\), with \(\tau\in H.\tau\cap\mathbb T_{\mathrm{rw}}^{n,p}(\Sigma)\), is certified when there exist tuples \(\mathbf g\in(H.\gamma)^n\) represented by \(u\) and \(\mathbf k\in(H.\gamma)^p\) represented by \(v\) such that
\[
\mathbf k\in\operatorname{SuccCand}_{H,\tau}(\mathbf g).
\]
\end{definition}

In the preceding example, \texttt{tau/t u.g return h/} selects a successful output \texttt{h}, and \texttt{+v/h:v/} gives the requested vertex \texttt{v} that label. The edge requested by \texttt{+e/u t v/} is therefore correct. If instead the rule requested an edge to a vertex whose label was not a successful output of \(\tau\) on \texttt{u.g}, the entire rule would fail, and the graph would be left unchanged.

A rule or figure displaying only a new transformation edge abbreviates the successful application and output materialization that certifies it.

The following proposition guarantees that, under the conventions above, a rule application that is possible on a graph remains possible after any finite sequence of rule applications.

\begin{proposition}[Persistence]
\label{prop:graph-rule-persistence}
Under the fixed identity convention, a firing enabled on \(G\) remains enabled on every admissible extension \(H\) compatible with that convention. Its certified edges remain certified.
\end{proposition}

The proof is straightforward and is left to the reader.

\subsection{Sentence Insertion and Finite-Derivation Membership}
\label{sec:graph-membership}

To begin analyzing a sentence, we augment the model graph with a \(\gamma\)-space representing the sentence. We insert this representation as a distinguished new vertex. This augmented graph will be the starting point of all subsequent rule applications.

\begin{definition}[Insertion and derivation]
\label{def:graph-insertion-derivation}
For \(g\in\mathbb G(\Sigma)\), the insertion \(G\boxplus g\) adds \(g\) to \(G.\gamma\) and a distinguished fresh vertex \(v_g\) labeled by \(g\) to \(G.V\), leaving every other component unchanged. It adds no edge and creates a new occurrence even if the same label is already present. Separate insertions have separate distinguished vertices.

Write \(G\Rightarrow_R H\) when \(H\) results from one complete certified firing of a rule in the finite rule set \(R\). Write \(G\Rightarrow_R^*H\) for a finite sequence of such firings, including the empty sequence.
\end{definition}

For an input sentence \(s=w_1\cdots w_k\in\Sigma_w^+\) such that \(G.\tau_M(\operatorname{Flat}(s))\) is defined, put
\[
\operatorname{Flat}(s)=\{(i-1,w_i,i):1\leq i\leq k\},\qquad
g_s=G.\tau_M\bigl(\operatorname{Flat}(s)\bigr),\qquad
H_s=G\boxplus g_s.
\]

$\operatorname{Flat}(s)$ is the "flat" \(\gamma\)-space representing the sentence: it has one block per per word.

Given an acceptance vertex \(\mathrm{cc}\) with a designated unique label, the common membership schema will be
\[
\boxed{\quad s\in L(G,R)
\quad\Longleftrightarrow\quad
\exists H\;\bigl(G\boxplus g_s\Rightarrow_R^*H
\ \text{and}\ (v_s,!,\mathrm{cc})\in H.E\bigr),\quad}
\]
where \(v_s\) is the distinguished occurrence inserted in \(G\boxplus g_s\) and \(!\in\Sigma_E\). Each language type specifies the seed graph, rule set, and acceptance marker; later scoped constructions also specify the scope of insertion. This criterion requires one finite acceptance witness. Other derivations may continue indefinitely or produce unaccepted alternatives.

We also write \([R](H_s)\) for the \emph{virtual supergraph} collecting all objects obtainable by finite derivations. This potentially infinite graph will be useful later. Appendix~\ref{app:graph-rewriting} gives the action-reference details, compatible unions, and the closure justification.
\FloatBarrier

%% file: sections/12_recognition_meaning_propositions.tex
\section{Recognition, Meaning Classes, and Propositions}
\label{sec:recognition-meaning-propositions}

Now that we have established the graph types and rewriting rules we need, we are ready for the final stage of language formalization. We will proceed by constructing language families of increasing complexity, which we will call \(\Lgamma{0}\) to \(\Lgamma{5}\). Each element of this sequence will be a closer approximation of language. We will see that each language family is defined in a very similar manner; namely, we will first define what a seed graph of a language in that family is and what rewriting rules can be applied, rewriting rules that will be specific to the language family but not, contrarily to the seed graph, to the instantiated language itself.

\subsection{Languages of Type \texorpdfstring{\(\Lgamma{0}\)}{L-gamma-0}: Recognition}
\label{sec:languages-L0}

The first language and simplest language type recognizes sentences by comparison with a finite set of patterns. We introduce its recognition rule \(r.\!\Lgamma{0}\) below, using the insertion and membership conventions of Section~\ref{sec:graph-membership}.

\begin{figure}[!htbp]
  \centering
  \includegraphics[width=0.65\linewidth]{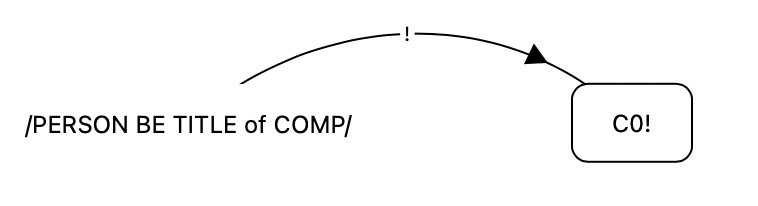}
  \caption{An \(\Lgamma{0}\) seed graph with one accepted pattern. In the definition below, the pattern vertex is \(v_1\), the vertex labeled \(C0!\) is \(\mathrm{cc}\), and \(n=1\). The slash notation abbreviates the pattern's \(\gamma\)-space; the main transformation \(G.\tau_M\) is implicit.}
  \label{fig:journal-L0-seed}
\end{figure}

Figure~\ref{fig:journal-L0-seed} shows a seed graph of type \(\Lgamma{0}\) with a single pattern. The \(!\)-edge marks that pattern as accepted, and the boxed \(C0!\) is the unique acceptance vertex.

\FloatBarrier

\begin{definition}[Seed graphs of type \(\Lgamma{0}\)]
\label{def:journal-L0-seed}
A seed graph of type \(\Lgamma{0}\) is a model graph \(G\in\mathbb H(\Sigma)\) with
\[
G.V=\{\mathrm{cc},v_1,\ldots,v_n\},\qquad
G.E=\{(v_i,!,\mathrm{cc}):1\leq i\leq n\},
\]
where \(n\geq1\), \(\mathrm{cc}.l=C0!\in\Sigma_{V!}\), \(!\in\Sigma_E\), and \(v_i.g=g_i\in G.\gamma\) with the \(g_i\) pairwise distinct. The main transformation \(G.\tau_M\) is defined on \(\operatorname{Flat}(s)\) for every \(s\in\Sigma_w^+\).
\end{definition}

The seed graph records the accepted patterns. We now specify how acceptance propagates from those patterns to an inserted sentence.

\begin{figure}[!htbp]
  \centering
  \includegraphics[width=0.78\linewidth]{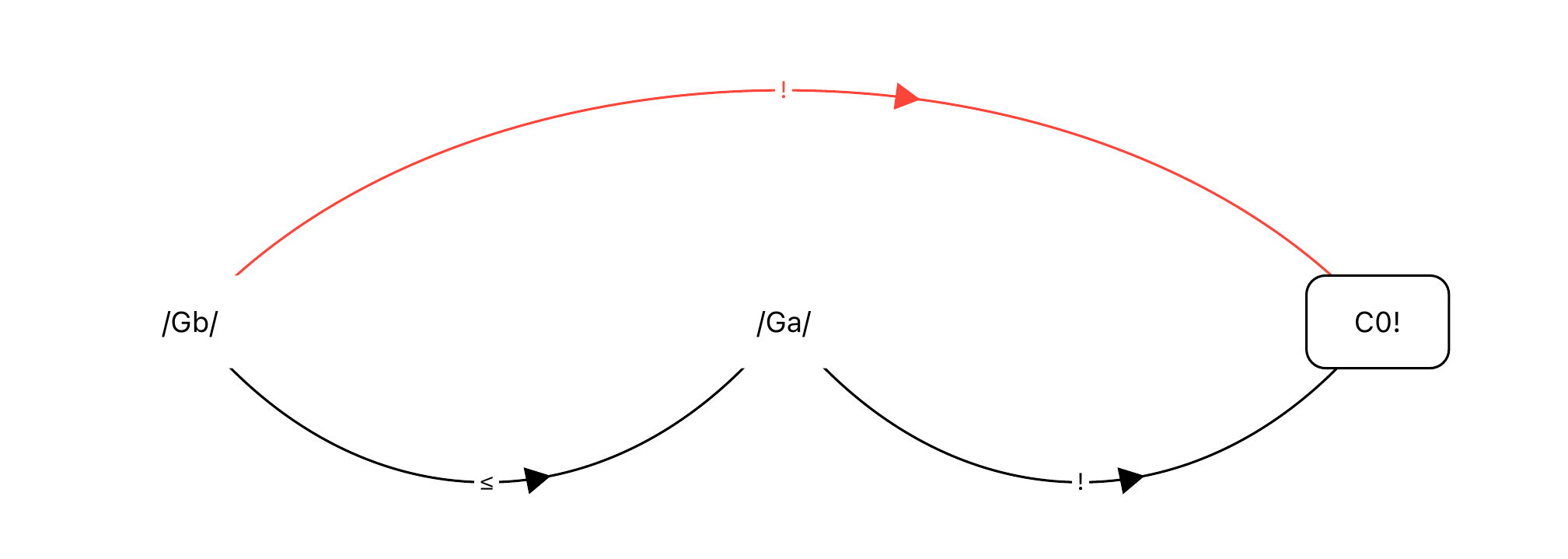}
  \caption{Recognition \(r.\!\Lgamma{0}\). Black shows two existing \(\gamma\)-space-labeled vertices, their comparison \(G_b\leq G_a\), and the acceptance edge from the vertex carrying \(G_a\) to \(C0!\). Red shows the added acceptance edge from the vertex carrying \(G_b\) to the same \(C0!\) vertex. The \(\leq\)-arrow denotes a comparison of labels, not an h-edge.}
  \label{fig:journal-L0-rule}
\end{figure}

\Needspace{.32\textheight}
\paragraph{Recognition: \(r.\!\Lgamma{0}\).}
Figure~\ref{fig:journal-L0-rule} defines the recognition rule, with black indicating the matching conditions at \(t=0\) and red indicating the edge added at \(t=1\). The accepted occurrence may belong to the seed or have received its acceptance edge in an earlier firing.

\FloatBarrier

Equivalently, in the rule syntax of Section~\ref{sec:graph-rewriting}, \(r.\!\Lgamma{0}\) is
\begin{quote}\small
\begin{verbatim}
~e/_G:g1 ! C0!/
<=/:g2 g1/
+e/g2 ! C0!/
\end{verbatim}
\end{quote}
Here \texttt{g1} and \texttt{g2} bind the vertices carrying \(G_a\) and \(G_b\), respectively, in Figure~\ref{fig:journal-L0-rule}. The first two lines express the black matching conditions; the last line adds the red acceptance edge.

\Needspace{16\baselineskip}
\begin{definition}[Languages of type \(\Lgamma{0}\)]
\label{def:journal-L0}
Using the rule defined in Figure~\ref{fig:journal-L0-rule}, define
\[
R_0=\{r.\!\Lgamma{0}\}.
\]
For an \(\Lgamma{0}\) seed graph \(G\) and \(s\in\Sigma_w^+\), put
\[
g_s=G.\tau_M(\operatorname{Flat}(s)),\qquad
H_s=G\boxplus g_s,
\]
where \(v_s\) is the distinguished inserted occurrence and \(\mathrm{cc}\) is the acceptance vertex labeled \(C0!\). Define
\[
\Lgamma{0}(G)=\{s\in\Sigma_w^+:
 \exists H'\quad H_s\Rightarrow_{R_0}^*H',
                 \ (v_s,!,\mathrm{cc})\in H'.E\}.
\]
A language is of type \(\Lgamma{0}\) if it equals \(\Lgamma{0}(G)\) for some \(\Lgamma{0}\) seed graph \(G\). All derivations in this definition are finite.
\end{definition}

Equivalently, for \(s\in\Sigma_w^+\), membership is characterized by
\[
s\in \Lgamma{0}(G)
\quad\Longleftrightarrow\quad
G.\tau_M\bigl(\operatorname{Flat}(s)\bigr)\leq g_i
\quad\text{for some }1\leq i\leq n.
\]
Indeed, a direct comparison with a seed pattern gives a one-firing acceptance witness, and transitivity of \(\leq\) ensures that successive firings accept no additional sentences.

\begin{figure}[htbp]
  \centering
  \includegraphics[width=0.98\linewidth]{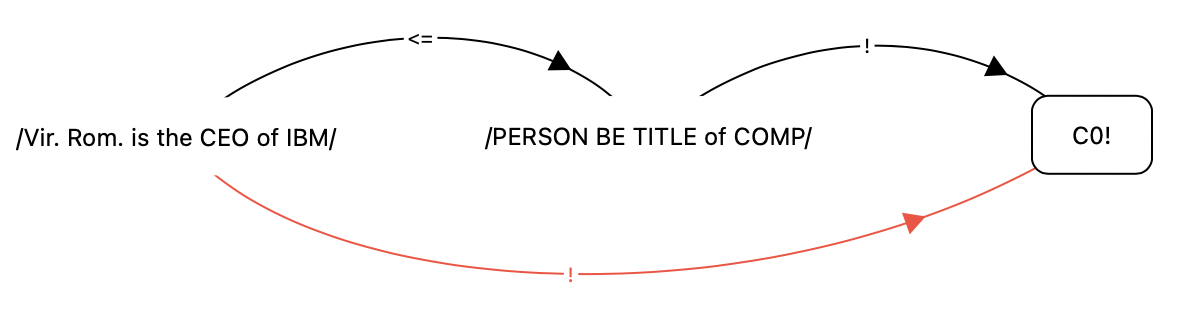}
  \caption{An \(\Lgamma{0}\) membership witness: the inserted sentence lies below the seed pattern and receives the red acceptance edge to \(C0!\).}
  \label{fig:journal-L0-acceptance}
\end{figure}

For example, take the single seed pattern abbreviated as \texttt{/PERSON BE TITLE of COMP/}. For the sentence \emph{Virginia Rometty is the CEO of IBM}, assume that \(G.\tau_M\) supplies annotations yielding \(g_s\leq g_1\), as illustrated in Figure~\ref{fig:journal-L0-acceptance}. The black pattern edge is present in the seed, the \(\leq\) comparison concerns the vertex labels, and one firing adds the red acceptance edge from the inserted occurrence.

\FloatBarrier

The resulting graph records membership but does not record which seed pattern supplied the successful comparison or assign a separate meaning representation. The next language type adds that structure explicitly.
\FloatBarrier

\subsection{Languages of Type \texorpdfstring{\(\Lgamma{1}\)}{L-gamma-1}: Meaning Classes}
\label{sec:languages-L1}

With languages of type \(\Lgamma{0}\), a sentence was either in the language or out. In this section, we define languages of type  \(\Lgamma{1}\)  where a simple sentence is assigned an atomic meaning. By atomic, we mean that a sentence's meaning is represented by a class label, without further decomposition within this model.

\begin{figure}[!htbp]
  \centering
  \includegraphics[width=0.72\linewidth]{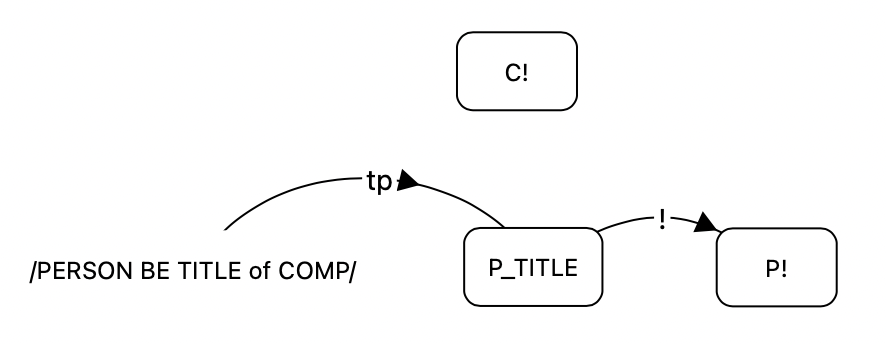}
  \caption{An \(\Lgamma{1}\) seed graph with one pattern and one meaning class (\(m=n=1\)). The \(\mathrm{tp}\)-edge assigns the pattern to \(P_{\mathrm{TITLE}}\), and the \(!\)-edge identifies it as a meaning class through \(P!\). The acceptance vertex \(C!\) is initially isolated. The main transformation \(G.\tau_M\) is implicit.}
  \label{fig:journal-L1-seed}
\end{figure}

\begin{figure}[htbp]
  \centering
  \includegraphics[width=0.94\linewidth]{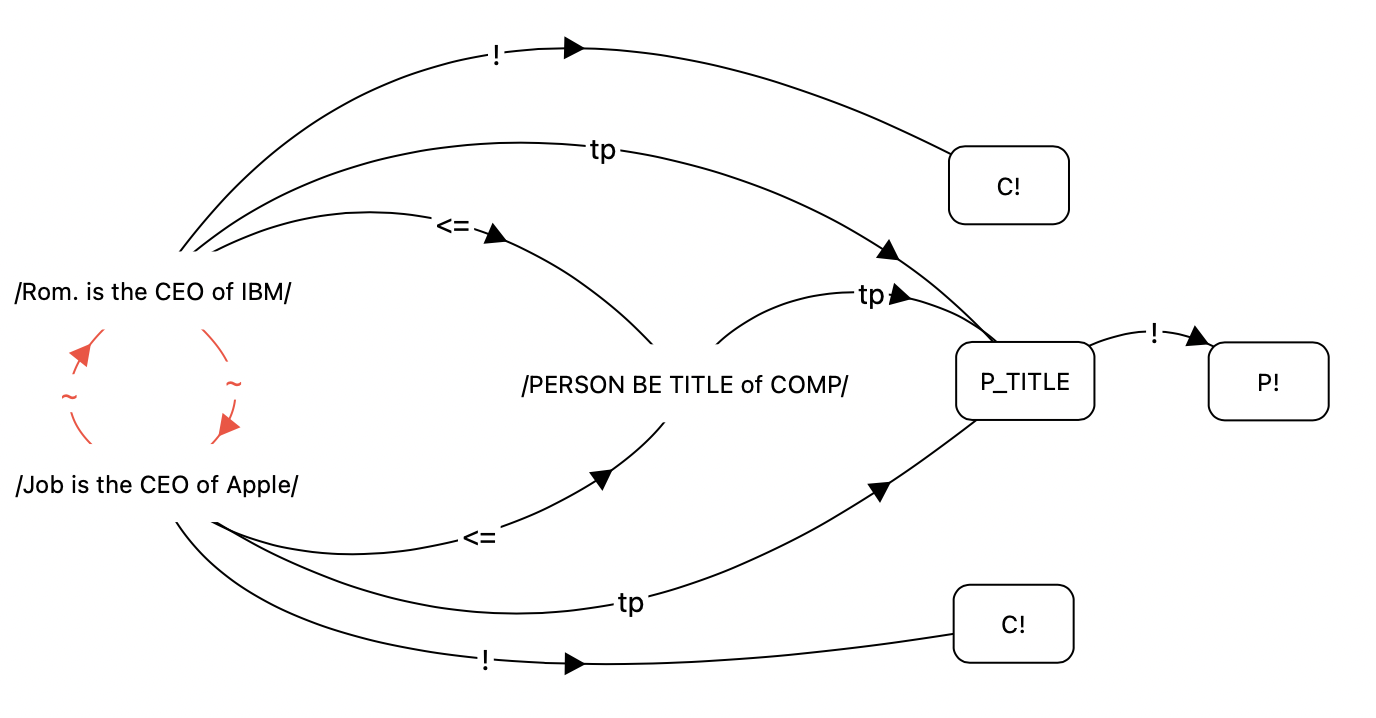}
  \caption{\(\Lgamma{1}\) records both membership and a shared meaning class. The two drawings of \(C!\) denote one vertex. The displayed \(\sim\)-edges are selected consequences; other applicable instances of the rules need not be drawn. Sentence labels abbreviate their preprocessed \(\gamma\)-spaces.}
  \label{fig:journal-L1-meaning}
\end{figure}

We first specify the seed graph, which assigns each stored pattern to a meaning class. Figure~\ref{fig:journal-L1-seed} shows the seed used in the example of Figure~\ref{fig:journal-L1-meaning}, before any sentence occurrences are inserted.

\FloatBarrier

\begin{definition}[Seed graphs of type \(\Lgamma{1}\)]
\label{def:journal-L1-seed}
A seed graph of type \(\Lgamma{1}\) is a model graph \(G\in\mathbb H(\Sigma)\) with pairwise distinct vertices
\[
G.V=\{\mathrm{pp},\mathrm{cc},p_1,\ldots,p_n,v_1,\ldots,v_m\},
\qquad n,m\geq1,
\]
where \(\mathrm{pp}.l=P!\), \(\mathrm{cc}.l=C!\), and \(p_i.l=P_i\) are pairwise distinct labels in \(\Sigma_{V!}\). The labels \(v_j.g=g_j\in G.\gamma\) are pairwise distinct. For a class assignment \(c:\{1,\ldots,m\}\to\{1,\ldots,n\}\), the edge set is exactly
\[
G.E=\{(p_i,!,\mathrm{pp}):1\leq i\leq n\}
 \cup\{(v_j,\mathrm{tp},p_{c(j)}):1\leq j\leq m\}.
\]
Here \(!,\mathrm{tp},\sim\) are distinct elements of \(\Sigma_E\), and \(G.\tau_M\) is defined on every \(\operatorname{Flat}(s)\), \(s\in\Sigma_w^+\).
\end{definition}

We now define the language through three rules: they respectively propagate a class to a more specific occurrence, accept a classified occurrence, and relate occurrences sharing a class.

\begin{definition}[Languages of type \(\Lgamma{1}\)]
\label{def:journal-L1}
Consider the three rules
\begin{quote}\small
\noindent
\begin{minipage}[t]{0.32\linewidth}
\textbf{\(r.\!\Lgamma{1}.1\): class}
\begin{verbatim}
~e/_S:p ! P!/
~e/_G:g1 tp p/
<=/:g2 g1/
+e/g2 tp p/
\end{verbatim}
\end{minipage}\hfill
\begin{minipage}[t]{0.30\linewidth}
\textbf{\(r.\!\Lgamma{1}.2\): accept}
\begin{verbatim}
~e/_S:p ! P!/
~e/_G:g1 tp p/
+e/g1 ! C!/
\end{verbatim}
\end{minipage}\hfill
\begin{minipage}[t]{0.34\linewidth}
\textbf{\(r.\!\Lgamma{1}.3\): relate}
\begin{verbatim}
~e/_G:g1 tp _S:p/
~e/_G:g2 tp p/
+e/g1 ~ g2/
\end{verbatim}
\end{minipage}
\end{quote}
Define
\[
R_1=\{r.\!\Lgamma{1}.1,r.\!\Lgamma{1}.2,r.\!\Lgamma{1}.3\}.
\]
For an \(\Lgamma{1}\) seed graph \(G\) and \(s\in\Sigma_w^+\), put
\[
g_s=G.\tau_M(\operatorname{Flat}(s)),\qquad
H_s=G\boxplus g_s,
\]
where \(v_s\) is the distinguished inserted occurrence and \(\mathrm{cc}\) is the acceptance vertex labeled \(C!\). Define
\[
\Lgamma{1}(G)=\{s\in\Sigma_w^+:
 \exists H'\quad H_s\Rightarrow_{R_1}^*H',
                 \ (v_s,!,\mathrm{cc})\in H'.E\}.
\]
A language is of type \(\Lgamma{1}\) if it equals \(\Lgamma{1}(G)\) for some \(\Lgamma{1}\) seed graph \(G\). All derivations in this definition are finite.
\end{definition}

Thus \(g_s=G.\tau_M(\operatorname{Flat}(s))\leq g_j\) supplies a two-firing membership witness: add \((v_s,\mathrm{tp},p_{c(j)})\), then \((v_s,!,\mathrm{cc})\). Figure~\ref{fig:journal-L1-meaning} shows two inserted occurrences assigned to the same class and subsequently related by the third rule.

\FloatBarrier

All attainable classes of an inserted sentence are characterized by
\[
\mathcal C_G(s)=\{p_{c(j)}:g_s\leq g_j,\ 1\leq j\leq m\},
\qquad
s\in \Lgamma{1}(G)\ \Longleftrightarrow\ \mathcal C_G(s)\ne\varnothing.
\]
For recognized sentences, define
\[
s\sim_G t
\quad\Longleftrightarrow\quad
\mathcal C_G(s)\cap\mathcal C_G(t)\ne\varnothing.
\]
Call \(G\) \emph{meaning coherent} if \(\lvert\mathcal C_G(s)\rvert\leq1\) for every \(s\in\Sigma_w^+\). Then each recognized sentence has a unique class \(\mu_G(s)\), and \(s\sim_G t\) is equivalent to \(\mu_G(s)=\mu_G(t)\); hence it is an equivalence relation. Without coherence, sharing a class need not be transitive. The characterization follows from transitivity of \(\leq\): propagating a class through intermediate occurrences produces no assignments beyond those obtainable by direct comparison with a seed pattern.
\FloatBarrier

\subsection{Learning within the Algebraic Constraints}
\label{sec:L1-learning}

\subsubsection{An Example}

Even though we have, through \(\Lgamma{0}\)  and \(\Lgamma{1}\) , only described a very crude approximation of languages containing only simple sentences, it is already valid to ask where these models come from. Humans are unlikely to be born with anything resembling seed graphs. This brings us to the central division proposed in this article. Namely, what we have done so far through the definition of seed graphs and rewriting rules is only the definition of algebraic constraints within which languages operate. This is what we call, somewhat metaphorically, the geometry of language. The second part, namely what happens within that geometry to fully define a language,  hasn’t been discussed yet. This part will be left largely outside the scope of this article. This section, however, begins to bridge this geometry of language and the optimization problem that finalizes the formal definition of a given language.

\par\addvspace{\intextsep}
\noindent\begin{minipage}{\linewidth}
\setlength{\parindent}{1.2em}
Consider the model graph of Figure~\ref{fig:journal-L1-learning-new-t0}. Five sentences are represented by their respective flat \(\gamma\)-spaces. The first two sentences are assigned to one equivalence class labeled \texttt{P\_TITLE}, indicating one meaning: that somebody has a company title at the company where he or she works. The last three sentences are assigned to the second equivalence class, labeled \texttt{P\_PERSON\_LOSE\_OBJECT}, corresponding to the meaning that somebody loses some object. This graph is nearly a  \(\Lgamma{1}\) seed graph (the vertex labeled \texttt{C!} is omitted as it doesn’t add anything here). One way to think about this graph is as a small sample of an observation from a young child recognizing that some sentences have the same meaning because they are produced in similar real-life contexts.

\par\medskip
{\centering
  \captionsetup{type=figure}
  \includegraphics[width=0.98\linewidth]{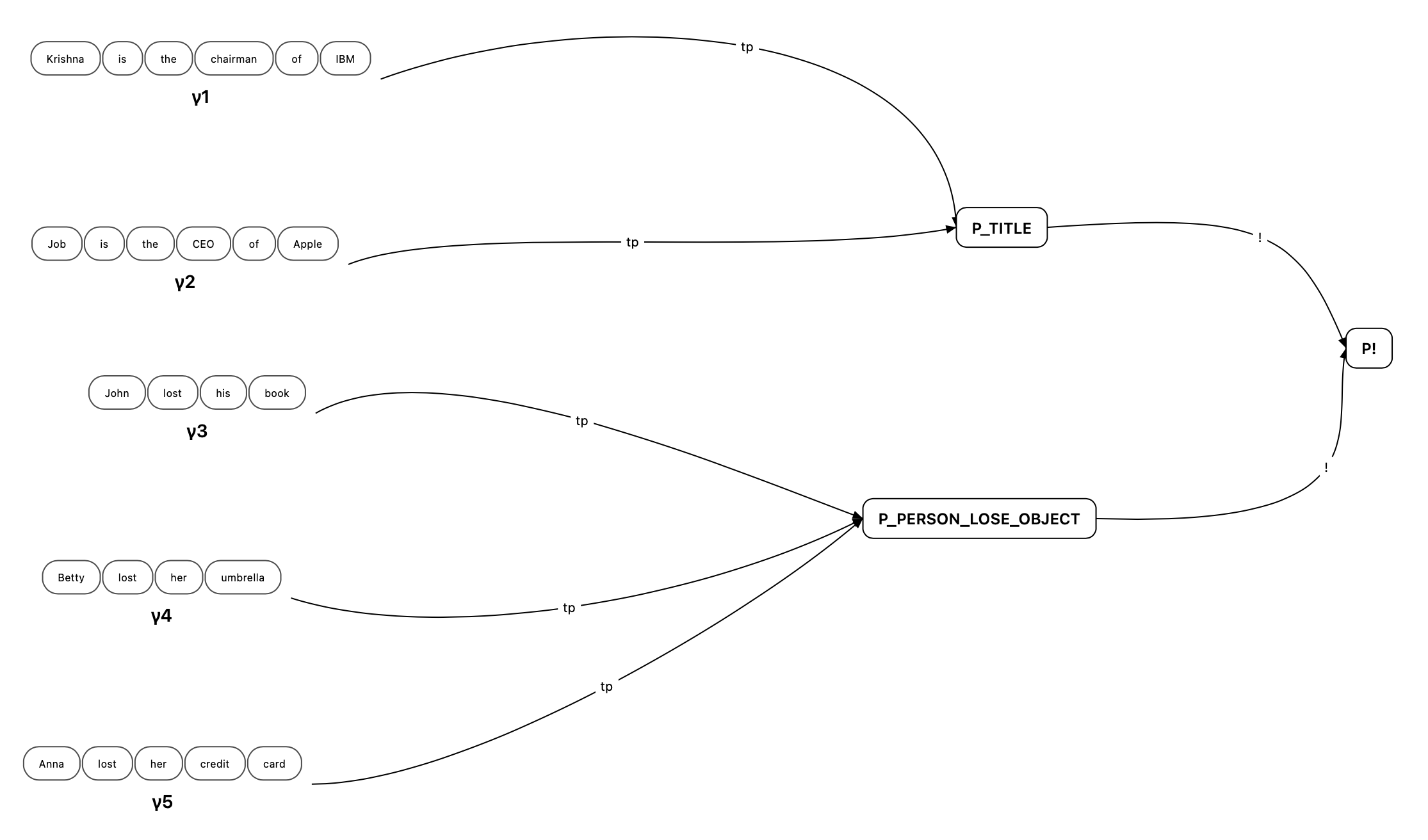}
  \caption{Initial observations assigned to two meaning classes (\(t=0\)).}
  \label{fig:journal-L1-learning-new-t0}
\par}
\end{minipage}
\par\addvspace{\intextsep}

\par\addvspace{\intextsep}
\noindent\begin{minipage}{\linewidth}
\setlength{\parindent}{1.2em}
Now assume that, somewhat magically, through a process we don’t describe, we discover the transformation \(G.\tau_M\in\mathbb T(\Sigma)\) that produces the new \(\gamma\)-spaces in Figure~\ref{fig:journal-L1-learning-new-t1}. 

\par\medskip
{\centering
  \captionsetup{type=figure}
  \includegraphics[width=0.98\linewidth]{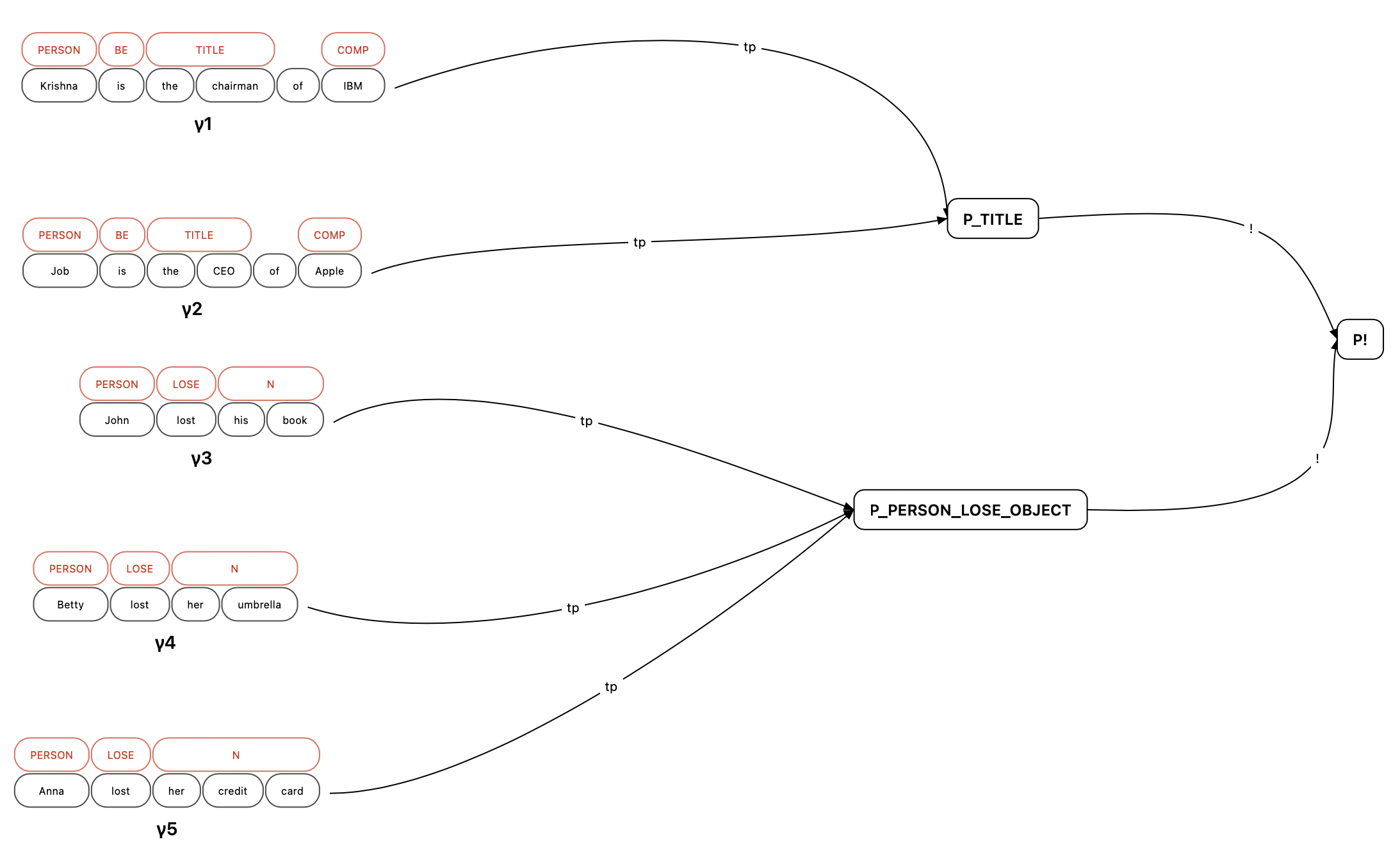}
  \caption{Annotations added to the observed sentences (\(t=1\)). The added blocks appear in red.}
  \label{fig:journal-L1-learning-new-t1}
\par}
\end{minipage}
\par\addvspace{\intextsep}

\par\addvspace{\intextsep}
\noindent\begin{minipage}{\linewidth}
\setlength{\parindent}{1.2em}
The pattern \(\gamma_6\) is a common upper bound of the annotated spaces \(\gamma_1\) and \(\gamma_2\):

\[
\gamma_1\leq\gamma_6,\qquad \gamma_2\leq\gamma_6.
\]

Similarly, \(\gamma_7\) is a common upper bound of \(\gamma_3,\gamma_4,\gamma_5\):

\[
\gamma_3\leq\gamma_7,\qquad \gamma_4\leq\gamma_7,\qquad \gamma_5\leq\gamma_7.
\]

Between Figure~\ref{fig:journal-L1-learning-new-t2} and Figure~\ref{fig:journal-L1-learning-new-t1}, there is no new discovery, only the observation of order relations.

\par\medskip
{\centering
  \captionsetup{type=figure}
  \includegraphics[width=0.98\linewidth]{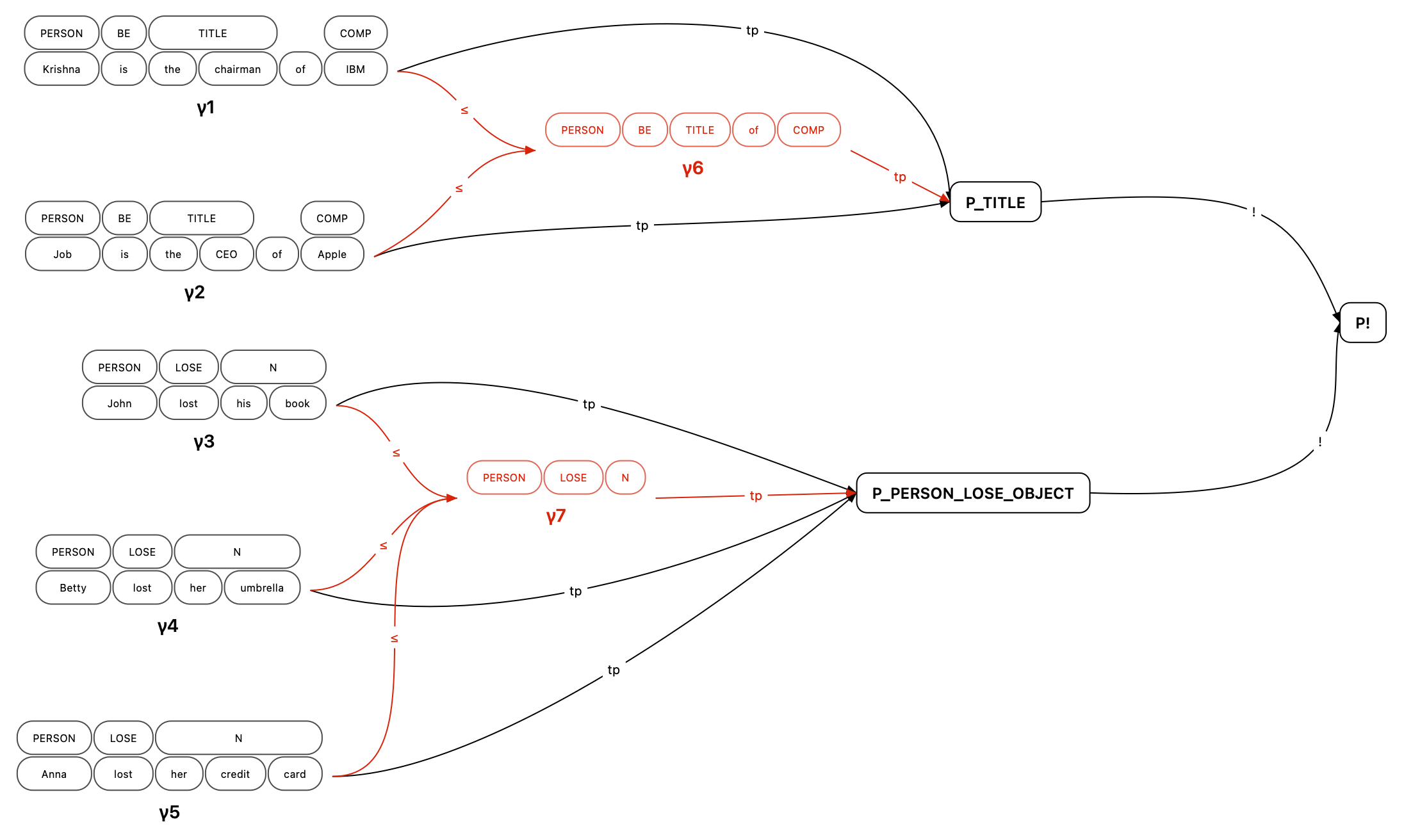}
  \caption{Two shared patterns introduced alongside the annotated observations (\(t=2\)). Red highlights the patterns and their links; the \(\leq\)-arrows compare \(\gamma\)-spaces.}
  \label{fig:journal-L1-learning-new-t2}
\par}
\end{minipage}
\par\addvspace{\intextsep}

\par\addvspace{\intextsep}
\noindent\begin{minipage}{\linewidth}
\setlength{\parindent}{1.2em}
At this point, we see that deleting the original observed sentences yields the model graph in Figure~\ref{fig:journal-L1-learning-new-t3}. This model graph is a seed graph of type \(\Lgamma{1}\) (modulo the vertex labeled \texttt{C!}, which we omit here). The language of type \(\Lgamma{1}\) derived from this seed graph is an exact generalization of the initial observations of Figure~\ref{fig:journal-L1-learning-new-t0}. By this, we mean that the original five sentences are indeed part of the language and the equivalence relation is preserved. This generalizes the language because sentences not in the original observation set, such as \texttt{Krishna is the CEO of IBM}, are now part of it.
\par\medskip
{\centering
  \captionsetup{type=figure}
  \includegraphics[width=0.98\linewidth]{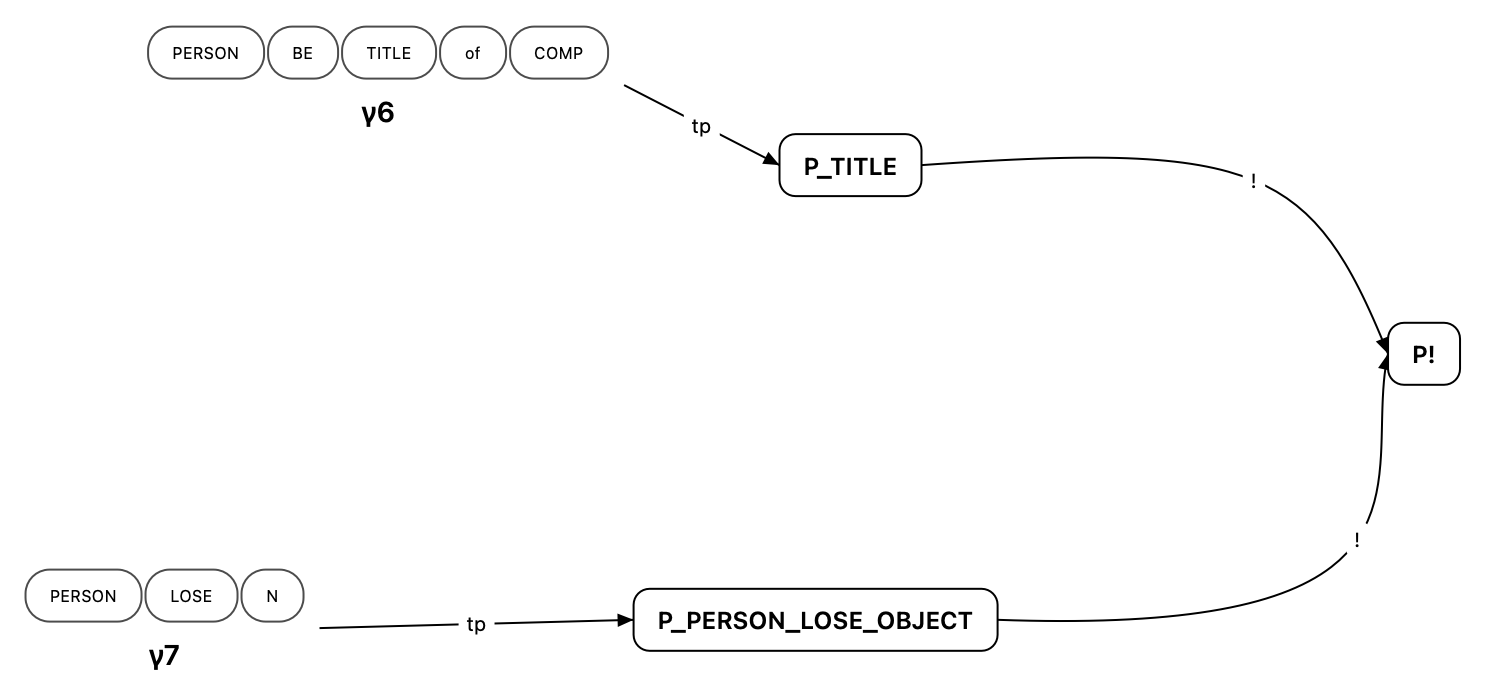}
  \caption{The two-pattern representation after removing the individual observations (\(t=3\)). The isolated acceptance vertex \(C!\) and the main transformation \(G.\tau_M\) are implicit.}
  \label{fig:journal-L1-learning-new-t3}
\par}
\end{minipage}
\par\addvspace{\intextsep}

The reduction to two \(\gamma\)-space vertices suggests a compression. However, whether it compresses the total length depends  on the cost of the learned transformation \(G.\tau_M\), which must be included alongside the stored patterns, vertices, and edges. This motivates a machine learning problem: given the observations and their meaning classes, find an \(\Lgamma{1}\) seed graph of minimum description length that preserves those assignments. The main transformation \(G.\tau_M\), including the abstract labels it introduces, must be learned.

\subsubsection{Machine Learning Problem}

Let us now formalize the previous example. Let \(\mathscr M\) be a class of models \(G\) of type \(\Lgamma{1}\), and let’s assume that we have a function \(\ell\) that associates to a model \(G\) its length, a positive scalar. This length function must account for \(G.\tau_M\) and \(G.\tau\) in addition to the number of vertices and edges.

Let \(S\subseteq\Sigma_w^+\) be a finite nonempty set of observed sentences, equipped with an equivalence relation \(\approx\), where \(s\approx t\) means that \(s\) and \(t\) are assigned to the same meaning class in the observations.

One possible learning problem, given a bound \(B\) standing for a maximum budget, can be defined as 

\[
\boxed{\quad
\underset{G\in\mathscr M}{\operatorname{minimize}}\ \ell(G)
\quad\text{subject to}\quad
\begin{gathered}
 \ell(G)\leq B,\\
 \mathcal C_G(s)=\{q_s\}\quad(s\in S),\\
 q_s=q_t\ \Longleftrightarrow\ s\approx t\quad(s,t\in S).
\end{gathered}
\quad}
\]

Here \(q_s\) denotes the class vertex assigned to sentence \(s\) by the model. Recall that \(\mathcal C_G(s)\) is the set of meaning-class vertices attainable for \(s\) in \(G\). We require this set to be a singleton for each observed sentence and denote its unique element by \(q_s\).

The fact that the optimization is restricted to \(\Lgamma{1}\) seed graphs implies that every solution, if one exists, defines a language of type \(\Lgamma{1}\) and that language recognizes the observed sentences and preserves their assigned equivalence classes. These constraints require a unique meaning class for each observed sentence; they do not impose meaning coherence on every sentence recognized by the model.

In this example, the rewriting rules do not use the auxiliary transformation set \(G.\tau\), so we may take \(G.\tau=\varnothing\).  Later language types use \(G.\tau\) to store additional transformations applied during graph rewriting.

\subsection{Languages of Type \texorpdfstring{\(\Lgamma{2}\)}{L-gamma-2}: Predicates and Arguments}
\label{sec:languages-L2}

An \(\Lgamma{1}\) model provides more than simply a yes/no answer about whether a sentence belongs to the language. For example, a model may assign \emph{Rometty was CEO of IBM} and \emph{Gates was chairman of Microsoft} to the same meaning class, representing the common assertion that someone held a particular title at a company. This meaning is represented by an atomic class label, without internal decomposition within the model. To represent the differences between these assertions, \(\Lgamma{2}\) adds an ordered argument structure to the predicate class. For these two sentences, the analyses can take the following form:

\[
\begin{aligned}
P_{\mathrm{TITLE}}(\text{Rometty},\text{CEO},\text{IBM}),\\
P_{\mathrm{TITLE}}(\text{Gates},\text{chairman},\text{Microsoft}).
\end{aligned}
\]
They share a predicate class, while their arguments distinguish the represented propositions. Formally the arguments are \(\gamma\)-spaces; words in this notation abbreviate their encodings. Predicate--argument organization is thus represented inside the language model. Logical relations between such analyses will be constructed in later sections.

\subsubsection{Seed Records and Extraction}

We fix a positive integer \(A\) as the maximum arity of the predicate and decomposition records considered below. For each \(1\leq n\leq A\), include the corresponding rule in the rule set, whether or not the seed graph contains a record of arity \(n\).

\begin{figure}[htbp]
  \centering
  \includegraphics[width=0.64\linewidth]{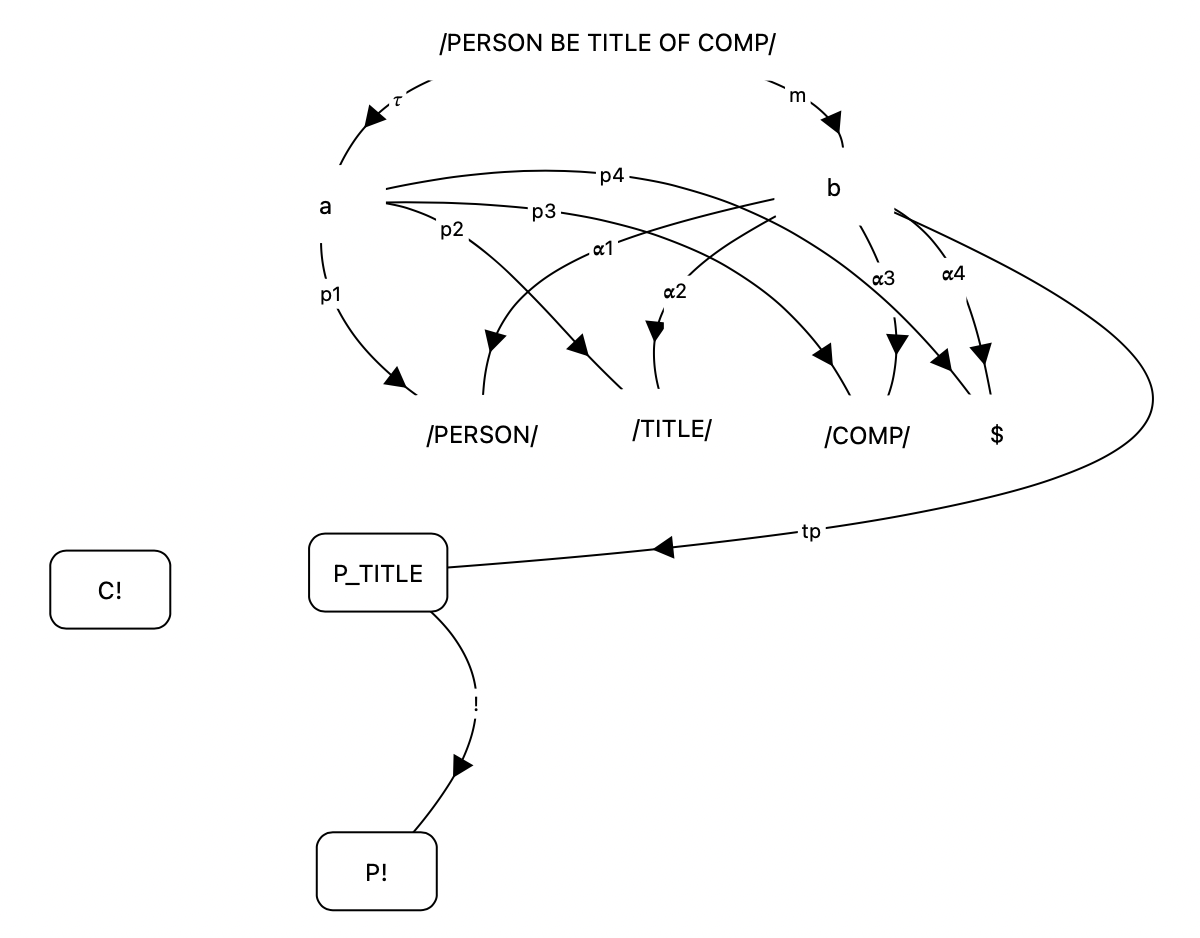}
  \caption{An \(\Lgamma{2}\) seed record for \(P_{\mathrm{TITLE}}\). The output tuple \(a\) and analysis node \(b\) share three argument vertices. The acceptance vertex \(C!\) is initially isolated. Gamma-space boundaries are implicit, and \texttt{OF} denotes the word \texttt{of}.}
  \label{fig:journal-L2-seed}
\end{figure}

As for \(\Lgamma{0}\) and \(\Lgamma{1}\), we first specify the seed graphs for languages of type \(\Lgamma{2}\). A seed graph of this type is shown in Figure~\ref{fig:journal-L2-seed}. The seed record links a stored sentence pattern to an extraction transformation, an ordered tuple of arguments, and a predicate class.

\FloatBarrier

The following definition makes this arrangement precise and generalizes it to finitely many records.

\begin{definition}[Seed graphs of type \(\Lgamma{2}\)]
\label{def:journal-L2-seed}
An \(\Lgamma{2}\) seed graph \(G\in\mathbb H(\Sigma)\) has vertices \(\mathrm{pp},\mathrm{cc},d_{\$},q_1,\ldots,q_r\), labeled respectively by distinct symbols \(P!,C!,\$,P_1,\ldots,P_r\in\Sigma_{V!}\), where \(r\geq1\). Each \(q_i\) has an edge \((q_i,!,\mathrm{pp})\). The remaining vertices and edges form \(m\geq1\) records. Record \(j\) specifies
\[
g_j,\quad
\tau_j\in G.\tau\cap\mathbb T_{\mathrm{rw}}^{1,k_j}(\Sigma),
\quad
\mathbf h_j=(h_{j,1},\ldots,h_{j,k_j})
 \in\operatorname{SuccCand}_{G,\tau_j}(g_j),
\quad c(j),
\]
where \(1\leq k_j\leq A\), \(c:\{1,\ldots,m\}\to\{1,\ldots,r\}\), and all displayed \(\gamma\)-spaces belong to \(G.\gamma\). Every predicate class has a fixed arity:
\[
c(j)=c(j')\quad\Longrightarrow\quad k_j=k_{j'}.
\]
The record has vertices \(u_j,a_j,b_j,w_{j,1},\ldots,w_{j,k_j}\), distinct from each other and from all vertices outside this record. Their labels are \(u_j.g=g_j\), \(w_{j,i}.g=h_{j,i}\), \(a_j.l=\mathrm a\), and \(b_j.l=\mathrm b\), for fixed distinct \(\mathrm a,\mathrm b\in\Sigma_V\setminus\Sigma_{V!}\). Its edges are exactly
\[
\begin{gathered}
u_j\xrightarrow{\tau_j}a_j,\qquad
u_j\xrightarrow{\mathrm m}b_j,\qquad
b_j\xrightarrow{\mathrm{tp}}q_{c(j)},\\
a_j\xrightarrow{p_i}w_{j,i},\qquad
b_j\xrightarrow{\alpha_i}w_{j,i}\quad(1\leq i\leq k_j),\\
a_j\xrightarrow{p_{k_j+1}}d_{\$},\qquad
b_j\xrightarrow{\alpha_{k_j+1}}d_{\$}.
\end{gathered}
\]
The labels \(!,\mathrm m,\mathrm{tp},p_1,\ldots,p_{A+1},\alpha_1,\ldots,\alpha_{A+1}\) are pairwise distinct elements of \(\Sigma_E\). There are no other vertices or edges. Gamma-space labels need not be distinct, and \(G.\tau_M\) is defined on every \(\operatorname{Flat}(s)\), \(s\in\Sigma_w^+\).
\end{definition}

The two record nodes share argument occurrences but serve different purposes. The node \(a_j\) is the immutable output tuple certifying the transformation. The node \(b_j\) associates those arguments with a predicate class and represents the sentence's analysis. The terminal edges to \(d_{\$}\) specify the arity. Figure~\ref{fig:journal-L2-seed} shows a three-argument record; Appendix~\ref{app:L2} expands the componentwise bookkeeping.

A concrete extraction transformation \(\tau_{\mathrm{TITLE}}\) can use the specification
\begin{quote}\small
\begin{verbatim}
/- $_ (x PERSON) BE (y TITLE) of (z COMP) _$/
/+ $_ (x) _$/
/+ $_ (y) _$/
/+ $_ (z) _$/
\end{verbatim}
\end{quote}
It has arity \((1,3)\) and copies the person, title, and company fragments into three bounded outputs. Assume that \(G.\tau_M\) supplies the displayed annotations and input boundaries, and leaves these already annotated, bounded argument outputs unchanged. In the example, \texttt{BE} spans \emph{was}. The copied arguments retain both their words and their annotations; \texttt{/Rometty/}, \texttt{/CEO/}, and \texttt{/IBM/} abbreviate those resulting spaces. On the schematic seed pattern, the same specification copies the \texttt{PERSON}, \texttt{TITLE}, and \texttt{COMP} blocks, whose word projections may be empty, as permitted by Section~\ref{sec:rewriting-transformations}.

\subsubsection{Rules and Finite Membership Witnesses}

The seed records supply the initial predicate--argument analyses. An extraction rule family extends these analyses to new occurrences, and an acceptance rule accepts occurrences with a complete analysis. In both figures, black shows the match at \(t=0\) and red shows what the rule adds at \(t=1\).

\begin{figure}[!htbp]
  \centering
  \includegraphics[width=\linewidth]{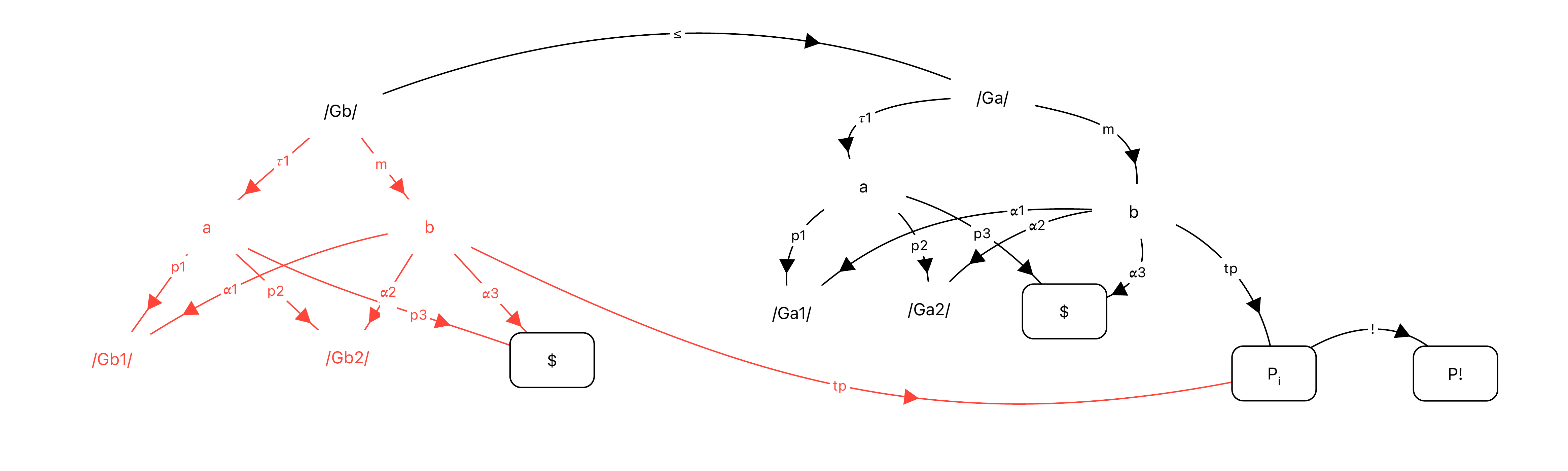}
  \caption{Predicate--argument extraction \(r.\!\Lgamma{2}.n\), shown for \(n=2\). The black \(\leq\)-arrow compares the input \(\gamma\)-space with the source of the matched record. The red record uses the same transformation and predicate class \(P_i\). For arity \(n\), the fresh tuple and analysis nodes point to the same \(n\) fresh argument occurrences in the same order. Their terminal edges \(p_{n+1}\) and \(\alpha_{n+1}\) point to the unique vertex labeled \(\$\).}
  \label{fig:journal-L2-rule-extract}
\end{figure}

\Needspace{.44\textheight}
\paragraph{Predicate--argument extraction: \(r.\!\Lgamma{2}.n\).}
Figure~\ref{fig:journal-L2-rule-extract} defines the extraction rule for a predicate class of fixed arity \(n\). The rule can match any complete predicate record in the current graph \(H\), including one produced by an earlier extraction.

\FloatBarrier

For the matched input occurrence \(v\) and transformation \(\tau\), each tuple \((h_1,\ldots,h_n)\in\operatorname{SuccCand}_{H,\tau}(v.g)\) gives one branch. Its argument occurrences carry the respective \(h_i\), which already include componentwise postprocessing by \(G.\tau_M\). All additions in that branch form one atomic firing under the identity convention of Section~\ref{sec:graph-rewriting}. An empty candidate set gives no branch. Appendix~\ref{app:L2-rule} gives the indexed rule in full.

\begin{figure}[!htbp]
  \centering
  \includegraphics[width=0.68\linewidth]{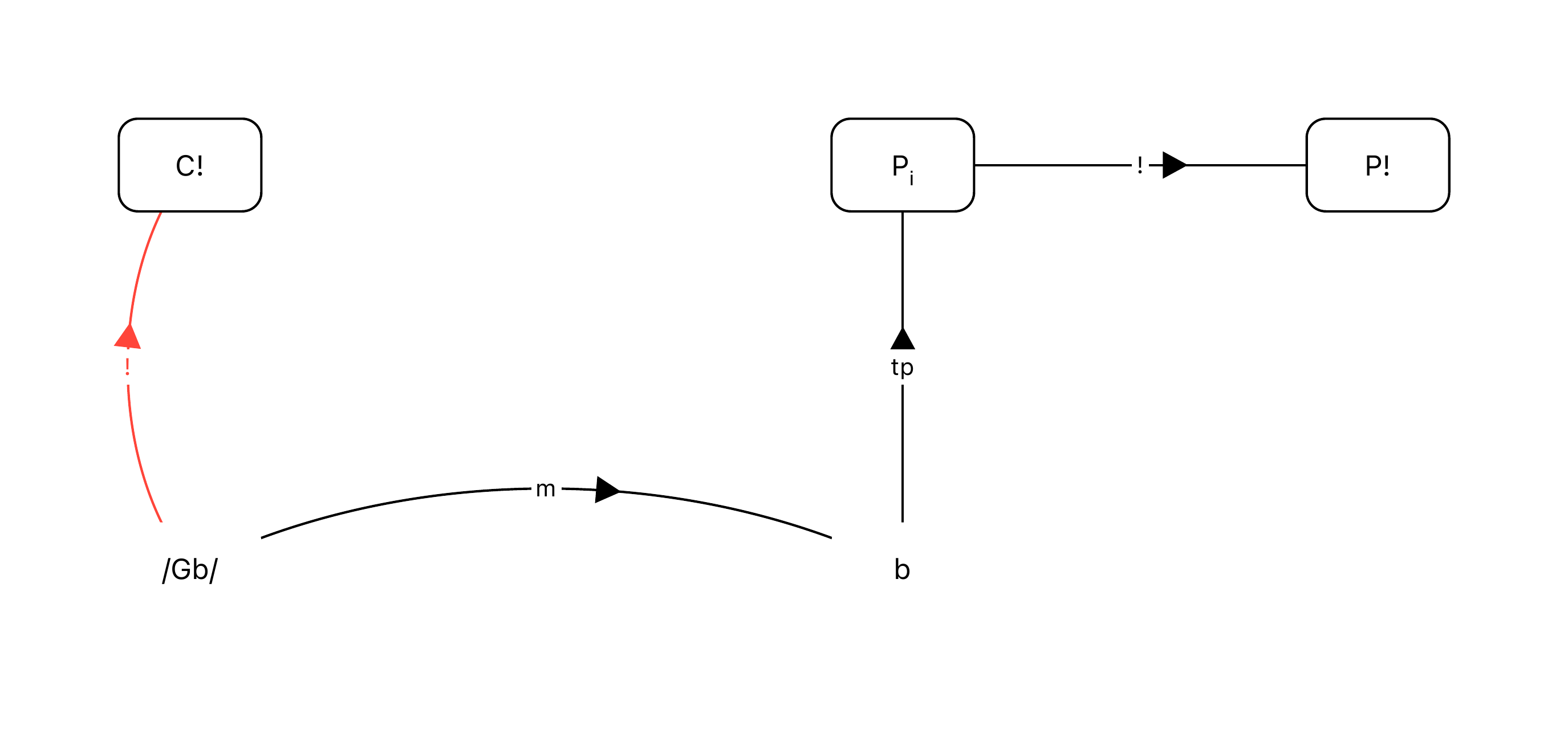}
  \caption{Predicate acceptance \(r.\!\Lgamma{2}.\mathrm{accept}\). The black path links the source occurrence to its analysis \(b\), its predicate class \(P_i\), and the marker \(P!\). The rule adds the red acceptance edge from the source occurrence to \(C!\).}
  \label{fig:journal-L2-rule-accept}
\end{figure}

\Needspace{.37\textheight}
\paragraph{Predicate acceptance: \(r.\!\Lgamma{2}.\mathrm{accept}\).}
Figure~\ref{fig:journal-L2-rule-accept} defines acceptance for every arity. The matched path suffices because each seed record and each extraction firing supplies the predicate class and all its arguments together. The arguments need no acceptance edges of their own.

\FloatBarrier

With the seed graphs, extraction rule family, and acceptance rule defined, we can now define languages of type \(\Lgamma{2}\) in the same format as for \(\Lgamma{0}\) and \(\Lgamma{1}\).

\Needspace{19\baselineskip}
\begin{definition}[Languages of type \(\Lgamma{2}\)]
\label{def:journal-L2}
For the fixed arity bound \(A\), define
\[
R_2=\{r.\!\Lgamma{2}.n:1\leq n\leq A\}
       \cup\{r.\!\Lgamma{2}.\mathrm{accept}\}.
\]
For an \(\Lgamma{2}\) seed graph \(G\) and \(s\in\Sigma_w^+\), put
\[
g_s=G.\tau_M(\operatorname{Flat}(s)),\qquad
H_s=G\boxplus g_s,
\]
where \(v_s\) is the distinguished inserted occurrence and \(\mathrm{cc}\) is the acceptance vertex labeled \(C!\). Define
\[
\Lgamma{2}(G)=\{s\in\Sigma_w^+:
 \exists H'\quad H_s\Rightarrow_{R_2}^*H',
                 \ (v_s,!,\mathrm{cc})\in H'.E\}.
\]
A language is of type \(\Lgamma{2}\) if it equals \(\Lgamma{2}(G)\) for some \(\Lgamma{2}\) seed graph \(G\). All derivations in this definition are finite.
\end{definition}

\begin{figure}[htbp]
  \centering
  \includegraphics[width=0.97\linewidth]{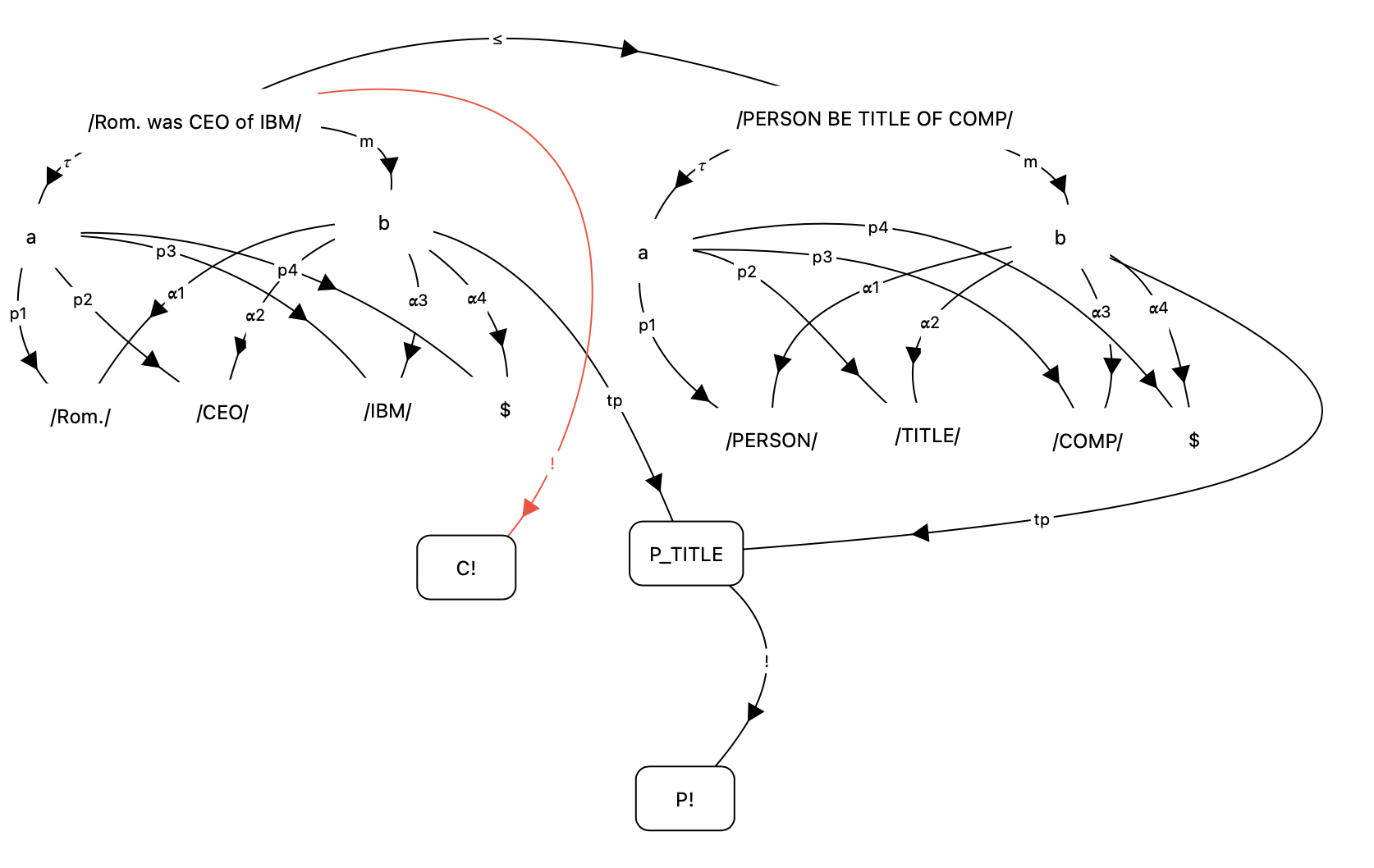}
  \caption{A complete predicate--argument analysis and its acceptance edge. The two dollar markers denote the same terminal vertex; repeated ordinary labels \(a,b\) denote distinct record nodes. Sentence and argument labels abbreviate their bounded, annotated gamma spaces, and \texttt{OF} denotes \texttt{of}.}
  \label{fig:journal-L2-acceptance}
\end{figure}

In Figure~\ref{fig:journal-L2-acceptance}, one extraction firing records the three arguments of \emph{Rometty was CEO of IBM} and associates them with \(P_{\mathrm{TITLE}}\). A subsequent acceptance firing adds the red edge to \(C!\). These two firings give the membership witness.

\FloatBarrier

\subsubsection{Analyses, Coherence, and Learning}

For \(s\in\Sigma_w^+\), let us call \(\mathcal A_G(s)\), the analyses of \(s\), the set of  all tuples \((P_i;h_1,\ldots,h_n)\) represented by complete predicate analyses of \(v_s\) in some finite \(R_2\)-derivation from \(G\boxplus g_s\). Write such a tuple as \(P_i(h_1,\ldots,h_n)\), and put

\[
\mathcal P_G(s)
=\left\{q\text{ a vertex of }G:q.l=P_i\text{ for some }(P_i;h_1,\ldots,h_n)\in\mathcal A_G(s)\right\}.
\]

For example, for \(s=\text{``Rometty was CEO of IBM''}\), the model might yield
\[
\mathcal A_G(s)=
\left\{
P_{\mathrm{TITLE}}(\text{Rometty},\text{CEO},\text{IBM})
\right\}.
\]
Here the argument names abbreviate their corresponding \(\gamma\)-spaces. In this case,
\[
\mathcal P_G(s)=\{q_{\mathrm{TITLE}}\},
\]
where \(q_{\mathrm{TITLE}}\) is the vertex labeled \(P_{\mathrm{TITLE}}\). Thus \(\mathcal A_G(s)\) records the predicate together with its ordered arguments, while \(\mathcal P_G(s)\) retains only the vertex representing its predicate class.

The precise graph conditions and the corresponding membership and coherence results appear in Appendix~\ref{app:L2}. They give
\[
s\in \Lgamma{2}(G)\quad\Longleftrightarrow\quad
\mathcal A_G(s)\ne\varnothing
\quad\Longleftrightarrow\quad\mathcal P_G(s)\ne\varnothing.
\]
Consequently:
\begin{itemize}
\item \(\mathcal A_G(s)=\varnothing\): the model cannot derive a complete analysis, so it does not recognize \(s\).
\item \(|\mathcal A_G(s)|=1\): the model derives exactly one distinct predicate--argument analysis.
\item \(|\mathcal A_G(s)|>1\): the model permits several analyses, differing in predicate class, arguments, or both.
\end{itemize}
Different derivations yielding the same predicate and ordered argument labels contribute only one element to \(\mathcal A_G(s)\).

For recognized sentences, define shared predicate class by
\[
s\sim_G t\quad\Longleftrightarrow\quad
\mathcal P_G(s)\cap\mathcal P_G(t)\ne\varnothing.
\]
\Needspace{7\baselineskip}

Meaning coherence requires \(|\mathcal P_G(s)|=1\) for every recognized \(s\) and makes the shared predicate-class relation an equivalence relation, as in \(\Lgamma{1}\). The stronger condition of analysis coherence requires \(|\mathcal A_G(s)|=1\) for every recognized \(s\). When \(|\mathcal A_G(s)|=1\), write \(m_G(s)\) for its unique element, the represented proposition. A unique predicate class alone need not determine the arguments. Neither coherence condition is required for an \(\Lgamma{2}\) seed graph.

For languages of type \(\Lgamma{2}\), the transformations in \(G.\tau\) recover ordered arguments. Extending the learning approach of Section~\ref{sec:L1-learning}, we seek these extraction transformations jointly with the main transformation \(G.\tau_M\) and the seed records.

\FloatBarrier

%% file: sections/13_L3_decomposition.tex
\Needspace{22\baselineskip}
\section{Syntactic Transformations and Sentence Decomposition:
  \texorpdfstring{\(\Lgamma{3}\)}{L-gamma-3}}
\label{sec:languages-L3}

\subsection{Analysis through Relations between Sentences}

\(\Lgamma{0}\) through \(\Lgamma{2}\) establish the formalism for recognizing simple sentences and representing their predicate--argument structure. The key to formalizing language, however, lies in the ability to analyze complex sentences. We analyze complex sentences through relations with component sentences. In this construction, simple sentences serve as terminal components of sentence decomposition, while retaining the predicate--argument structure introduced by \(\Lgamma{2}\). Following the transformational approach of Harris and Gross \citep{Harris1965TransformationalTheory,Gross1975Methodes}, \(\Lgamma{3}\) is the first level of our construction that explicitly represents decomposition into component sentences. In that sense, it is the most important of the sequence.

Consider

\begin{quote}
\emph{Rometty is a business executive who was CEO of IBM.}
\end{quote}

\begin{figure}[htbp]
  \centering
  \includegraphics[width=0.78\linewidth]{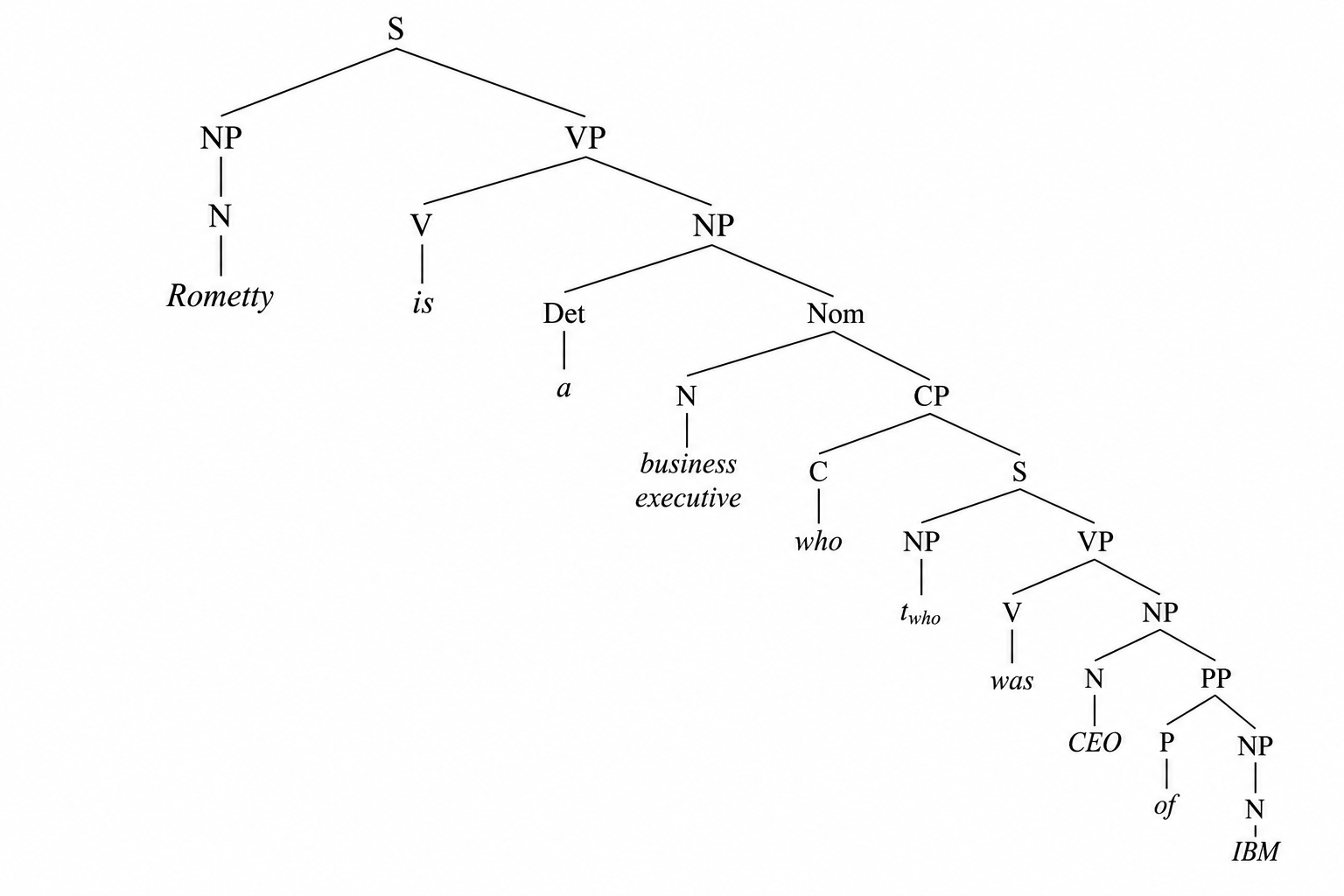}
  \caption{A schematic constituent-tree analysis of the relative-clause example.}
  \label{fig:journal-L3-constituents}
\end{figure}

Figure~\ref{fig:journal-L3-constituents} schematically illustrates a constituent-tree analysis of the original sentence. Here we instead organize the analysis around the reconstruction of component sentences and the transformation relating them to the original.

\FloatBarrier

The transformational analysis developed here reconstructs the following two component sentences:

\begin{quote}
\emph{Rometty is a business executive.}\\ \emph{Rometty was CEO of IBM.}
\end{quote}

Each component receives its own analysis, and a transformation record states how those analyses contribute to the original sentence.

It is helpful to think about the analysis in terms of combination and decomposition. For this example, let \(x\), \(y\), and \(z\) denote the word fragments \emph{Rometty}, \emph{is a business executive}, and \emph{was CEO of IBM}, respectively:

\[
(xy,xz)\longmapsto xy\,\mathtt{who}\,z,
\qquad
xy\,\mathtt{who}\,z\longmapsto(xy,xz).
\]

In the combination direction, the two component sentences share the subject \(x\) and are combined using the grammatical word \emph{who}. For these chosen fragments, decomposition reverses the displayed combination by reconstructing the shared subject in both outputs. The \(\Lgamma{3}\) rules construct candidate decompositions and accept the original occurrence when all components of one decomposition are accepted.

\begin{figure}[!htbp]
  \centering
  \includegraphics[width=\linewidth]{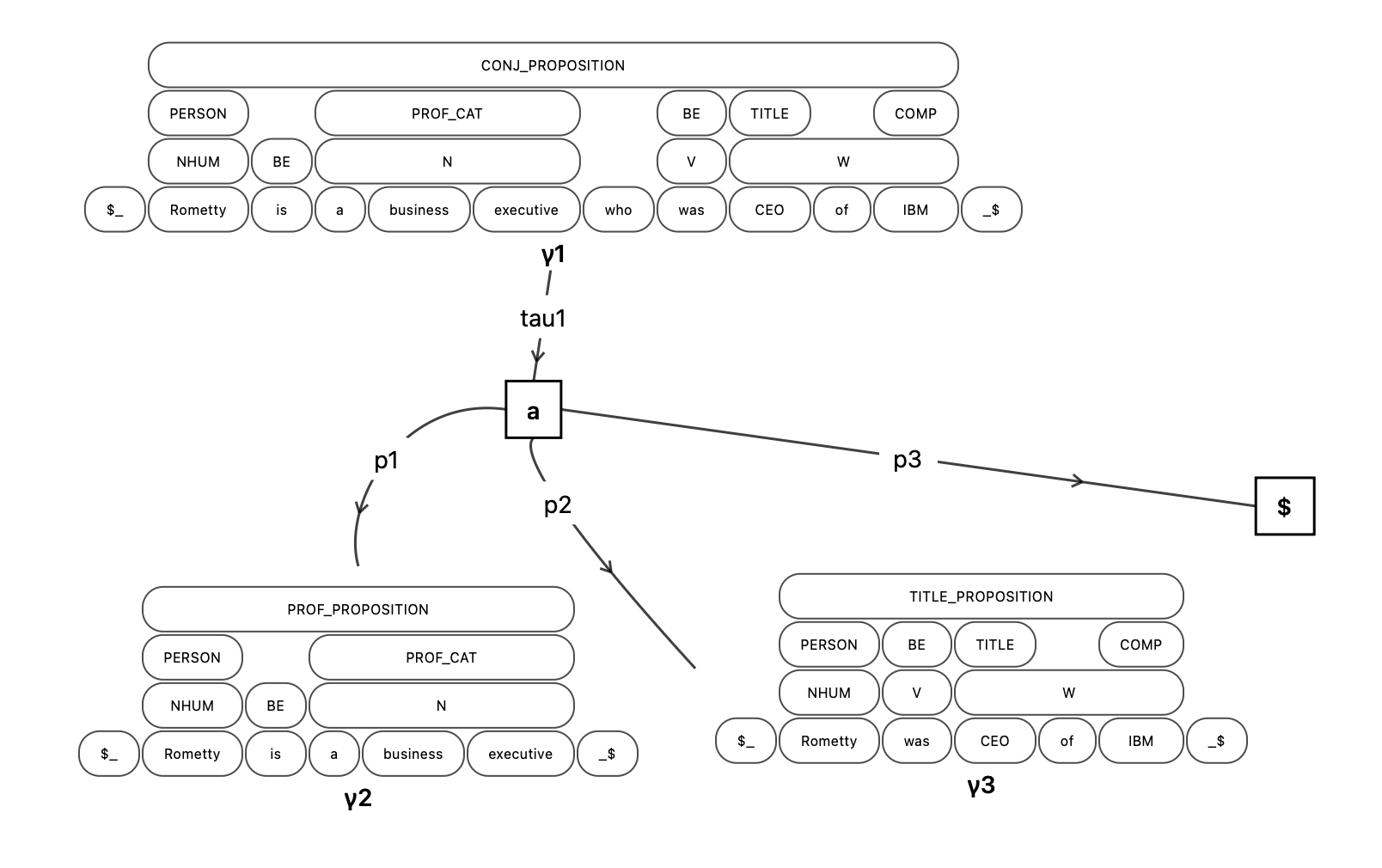}
  \caption{Reconstructing two component \(\gamma\)-spaces from the relative-clause sentence. The shared subject is copied into both outputs. The tuple node \(a\) records their order, with a terminal projection to \(\$\). In this original schematic, the box around \(a\) does not indicate a unique symbolic label. The original labels \texttt{N} and \texttt{W} correspond to \texttt{PHRASE}, and \texttt{PROF\_CAT} to \texttt{OCCUPATION}. The proposition-wide annotations are schematic; they are not produced by the copying specification of Section~\ref{sec:L3-example}.}
  \label{fig:journal-L3-gamma-decomposition}
\end{figure}

Figure~\ref{fig:journal-L3-gamma-decomposition} shows this reconstruction at the level of \(\gamma\)-spaces. The fragment representing \emph{Rometty} is copied into both component sentences, together with its annotations. The word \emph{who} is omitted from the outputs. This is a schematic view of the decomposition; the precise transformations, predicate analyses, and acceptance of the components will be established below.

\FloatBarrier

\Needspace{30\baselineskip}
\subsection{Transformation Records and the Two Rule Families}
\label{sec:L3-records-rules}

Section~\ref{sec:L3-example} provides a complete worked analysis of a sentence in a language of type \(\Lgamma{3}\). Readers may find it helpful to consult that example alongside the definitions below.

\begin{figure}[htbp]
  \centering
  \includegraphics[width=0.96\linewidth]{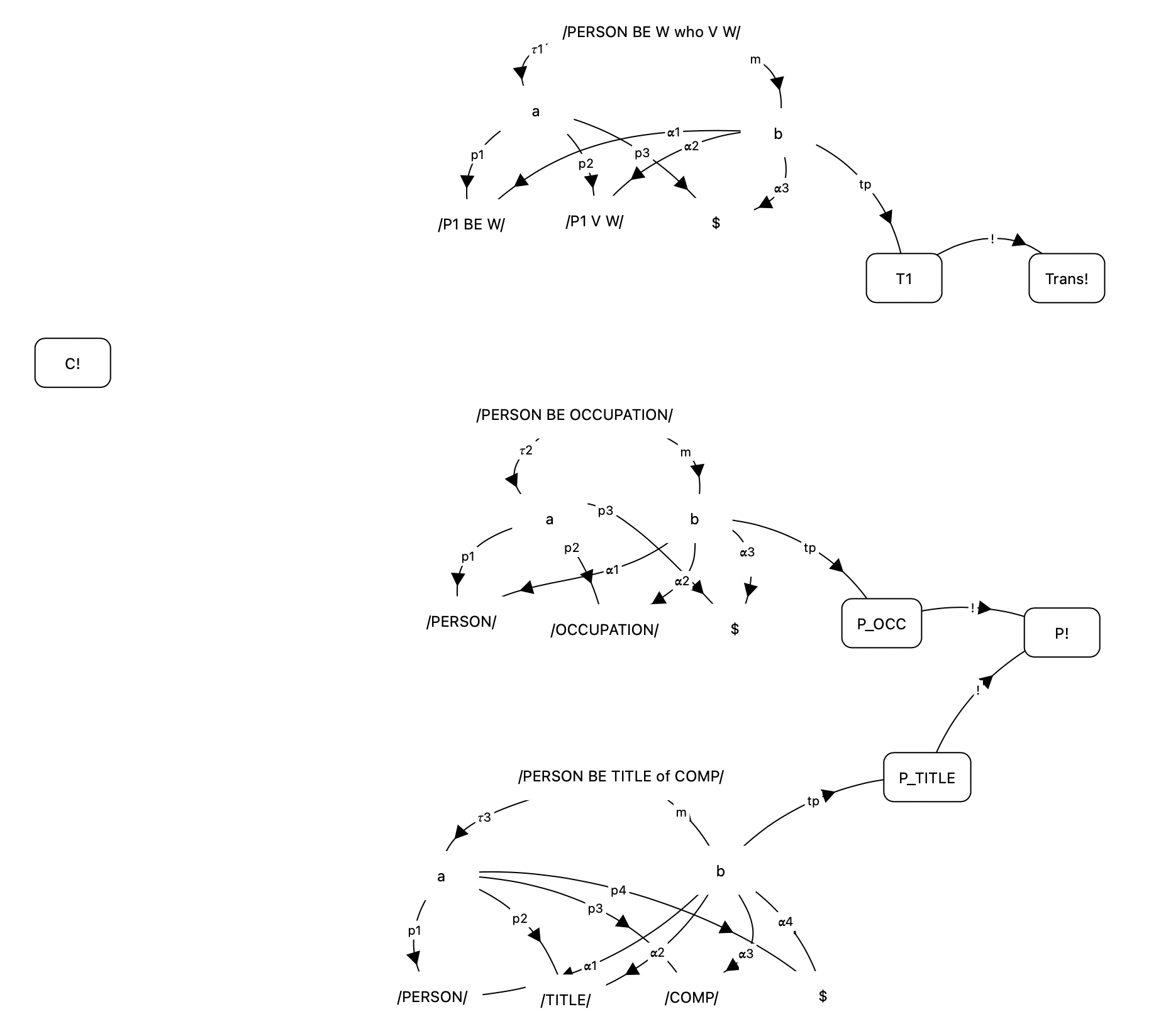}
  \caption{An \(\Lgamma{3}\) seed: a transformation class \(T_1\) with two components, and an \(\Lgamma{2}\) core with predicate classes \(P_{\mathrm{OCC}}\) and \(P_{\mathrm{TITLE}}\). The repeated dollar markers denote the same unique terminal vertex.}
  \label{fig:journal-L3-seed}
\end{figure}

As for \(\Lgamma{0}\), \(\Lgamma{1}\), and \(\Lgamma{2}\), we first specify the seed graphs. Figure~\ref{fig:journal-L3-seed} shows an \(\Lgamma{3}\) seed consisting of an \(\Lgamma{2}\) core together with a transformation record describing a binary decomposition.

The \(\Lgamma{3}\) drawings use \(P1\) as an abbreviation for \texttt{PERSON} and \(W\) for a phrase annotation, written \texttt{PHRASE} in the formal expression below. This phrase label may span several words; it is distinct from the auxiliary single-word label of Appendix~\ref{app:tplus-transformations}. Primes on the displayed \(\tau_i\) distinguish the seed and concrete uses of the same rewriting transformation. Boundaries and additional annotations are implicit.

\FloatBarrier

The following definition generalizes this arrangement to finitely many transformation classes and records.

\begin{definition}[Seed graphs of type \(\Lgamma{3}\)]
\label{def:journal-L3-seed}
An \(\Lgamma{3}\) seed graph \(G\in\mathbb H(\Sigma)\) is an admissible extension of a \(\Lgamma{2}\) seed core \(G_2\), with the same main transformation. It reuses the core's vertices \(\mathrm{pp},\mathrm{cc},d_{\$}\). Its additional vertices consist of a unique marker \(\mathrm{tr}\) with label \(\mathrm{Trans!}\), transformation-class vertices \(t_1,\ldots,t_r\), and finitely many transformation records. The labels \(\mathrm{Trans!},T_1,\ldots,T_r\in\Sigma_{V!}\) are pairwise distinct and absent from the core's vertex labels; \(t_i.l=T_i\) and \((t_i,!,\mathrm{tr})\in G.E\).

Index the new records by \(j=1,\ldots,m\), with class assignment \(c_3:\{1,\ldots,m\}\to\{1,\ldots,r\}\). A transformation record has exactly the topology of a predicate record in Definition~\ref{def:journal-L2-seed}, with its class vertex replaced by \(t_{c_3(j)}\). Its data satisfy
\[
\tau_j\in G.\tau\cap\mathbb T_{\mathrm{rw}}^{1,k_j}(\Sigma),
\qquad
\mathbf h_j=(h_{j,1},\ldots,h_{j,k_j})
 \in\operatorname{SuccCand}_{G,\tau_j}(g_j),
\qquad 1\leq k_j\leq A.
\]
The source carries \(g_j\), the component occurrences carry the \(h_{j,i}\), and all these labels belong to \(G.\gamma\). Its output node and analysis node have the inherited ordinary labels \(\mathrm a,\mathrm b\); their \(p_i\) and \(\alpha_i\) edges share the component occurrences and end at \(d_{\$}\). All new record vertices are pairwise distinct and distinct from the core and marker and class vertices. Transformation classes have fixed arity:
\[
c_3(j)=c_3(j')\quad\Longrightarrow\quad k_j=k_{j'}.
\]
The transformation records use the projection and argument labels reserved in the core. There are no other vertices or edges. The finite class and record families may be empty.
\end{definition}

The two record types have different acceptance conditions. A complete predicate record supplies an \(\Lgamma{2}\) analysis directly. A transformation record supplies component occurrences whose acceptance remains to be established, either through an \(\Lgamma{2}\) predicate analysis or through further \(\Lgamma{3}\) decomposition. A successful finite analysis eventually reaches components with complete predicate analyses. In a transformation record, node \(a\) certifies the transformation's output, while node \(b\) records the ordered decomposition and its class. Figure~\ref{fig:journal-L3-seed} shows a binary transformation record above two predicate records.

The seed graph supplies elementary predicate analyses and decomposition patterns. We first define two additional rule families graphically, then combine them with the inherited predicate rules to define the language. The figures show the case \(n=2\): black indicates the matching conditions, and red indicates the elements created. For general \(n\), the component branches run from \(1\) to \(n\), with terminal edges labeled \(p_{n+1}\) and \(\alpha_{n+1}\) wherever the corresponding tuple or analysis node is shown. The displayed \(T_1\) stands for any transformation class of that fixed arity.

\par\addvspace{\medskipamount}\noindent
\begin{minipage}{\linewidth}
\paragraph{Decomposition: \(r.\!\Lgamma{3}.1.n\).}
This rule is defined graphically in Figure~\ref{fig:journal-L3-rule-decompose}. It constructs the component occurrences and their complete record; it does not accept the source.

\par\medskip
\captionsetup{type=figure}
\centering
  \includegraphics[width=\linewidth]{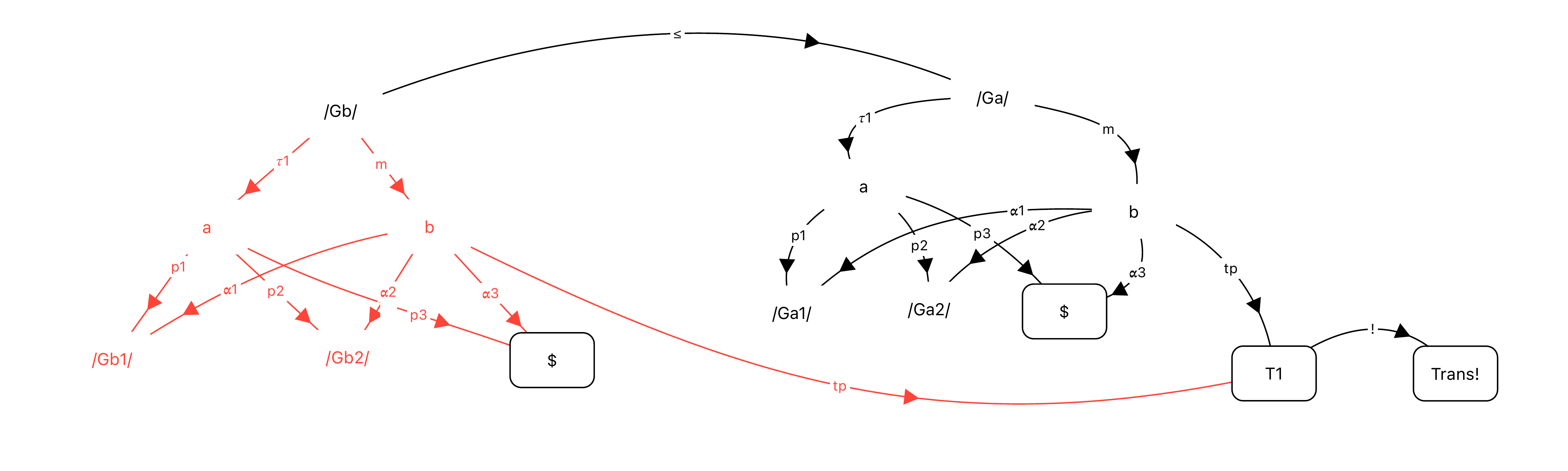}
  \caption{Decomposition \(r.\!\Lgamma{3}.1.n\), shown for \(n=2\). Black shows the matched transformation record and input occurrence; red shows the new decomposition record, whose tuple and analysis nodes share the two component occurrences. The \(\leq\)-arrow compares \(\gamma\)-spaces; it is not an h-edge. Repeated boxed dollar markers denote the same unique terminal vertex.}
  \label{fig:journal-L3-rule-decompose}
\par
\end{minipage}\par
\FloatBarrier

As in the extraction rule \(r.\!\Lgamma{2}.n\) of Figure~\ref{fig:journal-L2-rule-extract}, each successful output candidate gives one branch, and all additions in that branch commit atomically. Thus the component labels must form a tuple in \(\operatorname{SuccCand}_{H,\tau}(v.g)\), where \(v\) is the matched input occurrence and \(\tau\) is the matched transformation. The tuple node, analysis node, and component occurrences are fresh; the transformation and class are retained. Any complete transformation record in the current graph \(H\), including a previously derived record, may be matched. The order comparison alone does not ensure success: an empty candidate set gives no branch.

\par\addvspace{\medskipamount}\noindent
\begin{minipage}{\linewidth}
\paragraph{Component acceptance: \(r.\!\Lgamma{3}.2.n\).}
This rule is defined graphically in Figure~\ref{fig:journal-L3-rule-accept}. All \(n\) components must be accepted and belong to the same decomposition record. One such record suffices to accept the parent; other decomposition branches impose no further acceptance requirement.

\par\medskip
\captionsetup{type=figure}
\centering
  \includegraphics[width=0.77\linewidth]{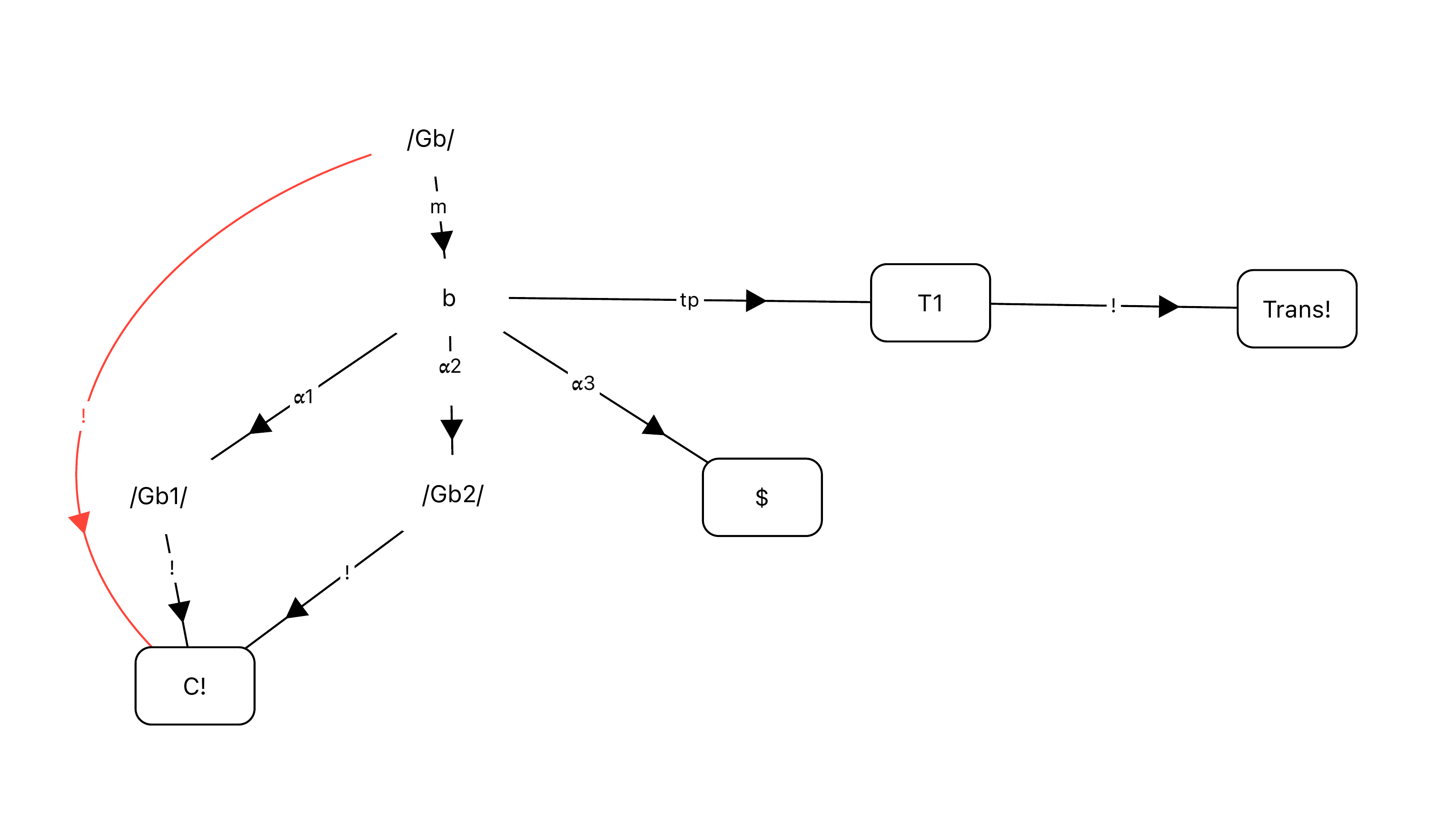}
  \caption{Component acceptance \(r.\!\Lgamma{3}.2.n\), shown for \(n=2\). Black shows one existing decomposition whose two components already have acceptance edges to \(C!\). The sole addition is the red acceptance edge from their parent to \(C!\). The paired transformation-output tuple remains part of the record, although this rule does not need to match it.}
  \label{fig:journal-L3-rule-accept}
\par
\end{minipage}\par
\FloatBarrier

\Needspace{5\baselineskip}
The language definition now combines these two rule families with the inherited predicate rules.
\begin{definition}[Languages of type \(\Lgamma{3}\)]
\label{def:journal-L3}
For the fixed arity bound \(A\), define
\[
R_3
=R_2\cup
 \{r.\!\Lgamma{3}.1.n,\ r.\!\Lgamma{3}.2.n:1\leq n\leq A\}.
\]
For an \(\Lgamma{3}\) seed graph \(G\) and \(s\in\Sigma_w^+\), put
\[
g_s=G.\tau_M(\operatorname{Flat}(s)),\qquad
H_s=G\boxplus g_s,
\]
where \(v_s\) is the distinguished inserted occurrence and \(\mathrm{cc}\) is the inherited acceptance vertex labeled \(C!\). Define
\[
\Lgamma{3}(G)=\{s\in\Sigma_w^+:
 \exists H'\quad H_s\Rightarrow_{R_3}^*H',
                 \ (v_s,!,\mathrm{cc})\in H'.E\}.
\]
A language is of type \(\Lgamma{3}\) if it equals \(\Lgamma{3}(G)\) for some \(\Lgamma{3}\) seed graph \(G\). All derivations in this definition are finite.
\end{definition}

Appendix~\ref{app:L3} gives the expanded record structure, explicit action resolution, the record-preservation result, and a proof of the finite-analysis characterization. The immutable tuples and positive premises preserve the previously established applicability of these rules.

\subsection{A Complete Relative-Clause Analysis}
\label{sec:L3-example}

Let us now follow the step-by-step analysis of the sentence

\begin{quote}
\emph{Rometty is a business executive who was CEO of IBM.}
\end{quote}

For this example, assume \(A\geq3\). For the seed of Figure~\ref{fig:journal-L3-seed}, take the binary decomposition specification
\begin{quote}\small
\begin{verbatim}
/- $_ (x PERSON) (y BE PHRASE) who (z V PHRASE) _$/
/+ $_ (x) (y) _$/
/+ $_ (x) (z) _$/
\end{verbatim}
\end{quote}
The subject fragment \(x\) is copied into both outputs. Assume \(G.\tau_M\) supplies the boundaries and the following annotations on the example: \texttt{PERSON} on \emph{Rometty}, \texttt{BE} on \emph{is} and \emph{was}, \texttt{V} on \emph{was}, \texttt{PHRASE} on \emph{a business executive} and \emph{CEO of IBM}, \texttt{OCCUPATION} on \emph{a business executive}, \texttt{TITLE} on \emph{CEO}, and \texttt{COMP} on \emph{IBM}. It leaves the resulting bounded component and argument spaces unchanged. Copying retains the lexical blocks and all contained annotations, including those needed by the subsequent predicate extractors.

\Needspace{.90\textheight}
\par
\begin{figure}[!htbp]
  \centering
  \includegraphics[width=\linewidth,height=0.68\textheight,keepaspectratio]{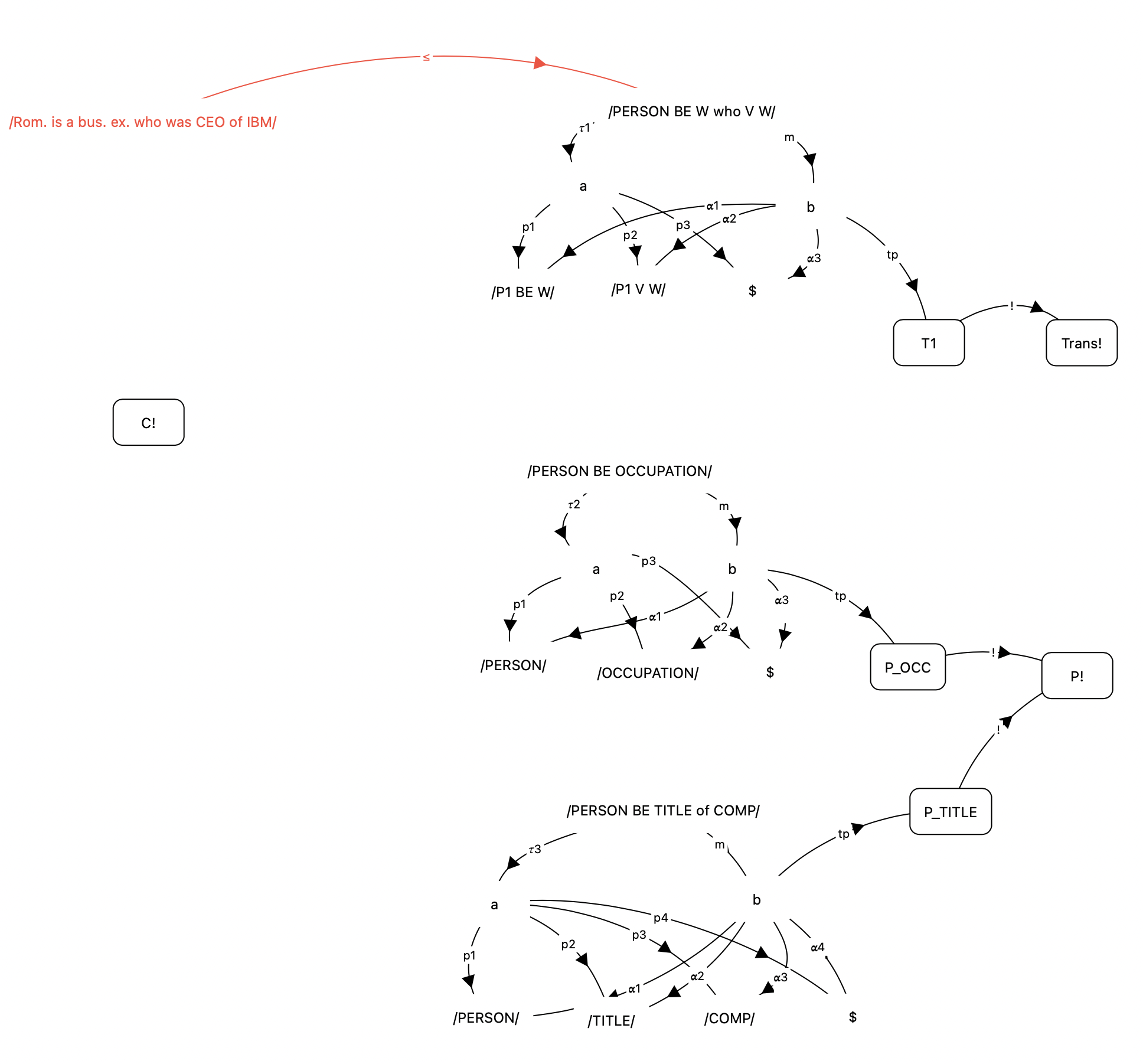}
  \caption{Initial insertion of the sentence occurrence. The red order arrow displays the comparison with the stored decomposition pattern; it is not an added graph edge.}
  \label{fig:journal-L3-insertion}
\end{figure}

\medskip\noindent\textbf{Initial insertion.} We first form \(g_s=G.\tau_M(\operatorname{Flat}(s))\) and insert it as the distinguished occurrence \(v\) in \(G\boxplus g_s\). Figure~\ref{fig:journal-L3-insertion} shows this occurrence beside the seed records. Its label satisfies the displayed order comparison with the decomposition pattern. This comparison identifies a potential application; a successful output must still be computed. Insertion itself adds no edge and is not a rule firing.

\FloatBarrier

\par\addvspace{\medskipamount}\noindent
\begin{minipage}{\linewidth}
\par\medskip\noindent\textbf{Step 1: Decompose the sentence.} One application of \(r.\!\Lgamma{3}.1.2\) creates occurrences \(v_1,v_2\) representing \emph{Rometty is a business executive} and \emph{Rometty was CEO of IBM}. Figure~\ref{fig:journal-L3-decomposition} shows this completed transformation record. The computation has succeeded, while the membership of its components is still to be established.

\par\medskip
\captionsetup{type=figure}
\centering
  \includegraphics[width=\linewidth,height=0.68\textheight,keepaspectratio]{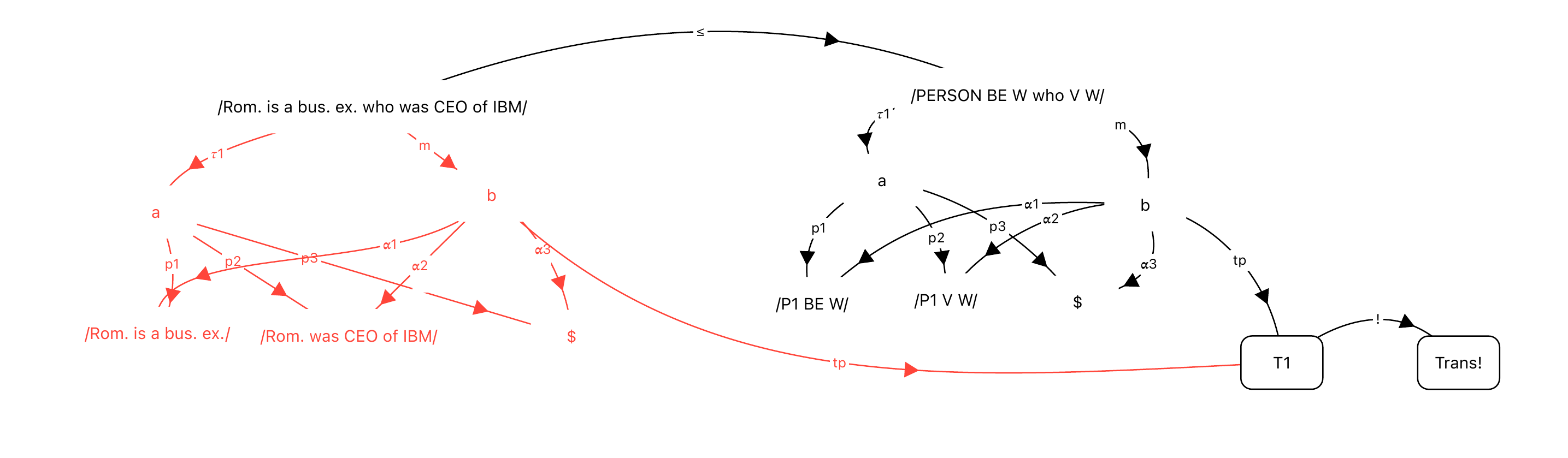}
  \caption{Step 1: a successful binary decomposition. The added tuple and analysis record share two component occurrences. Neither component nor the original sentence is accepted by this firing alone.}
  \label{fig:journal-L3-decomposition}
\par
\end{minipage}\par
\FloatBarrier

\par\addvspace{\medskipamount}\noindent
\begin{minipage}{\linewidth}
\par\medskip\noindent\textbf{Step 2: Analyze the first component.} The \(\Lgamma{2}\) core supplies a binary extractor for \texttt{/PERSON BE OCCUPATION/}. Applying \(r.\!\Lgamma{2}.2\) to \(v_1\) produces the predicate analysis
\[
A_1=P_{\mathrm{OCC}}(\text{Rometty},\text{business executive}).
\]
As before, words abbreviate bounded, annotated argument spaces; \emph{business executive} here abbreviates the copied phrase \emph{a business executive}, including its determiner. Figure~\ref{fig:journal-L3-first-analysis} shows the new predicate record. The component now has a complete analysis, but its acceptance edge has not yet been added.

\par\medskip
\captionsetup{type=figure}
\centering
  \includegraphics[width=0.94\linewidth]{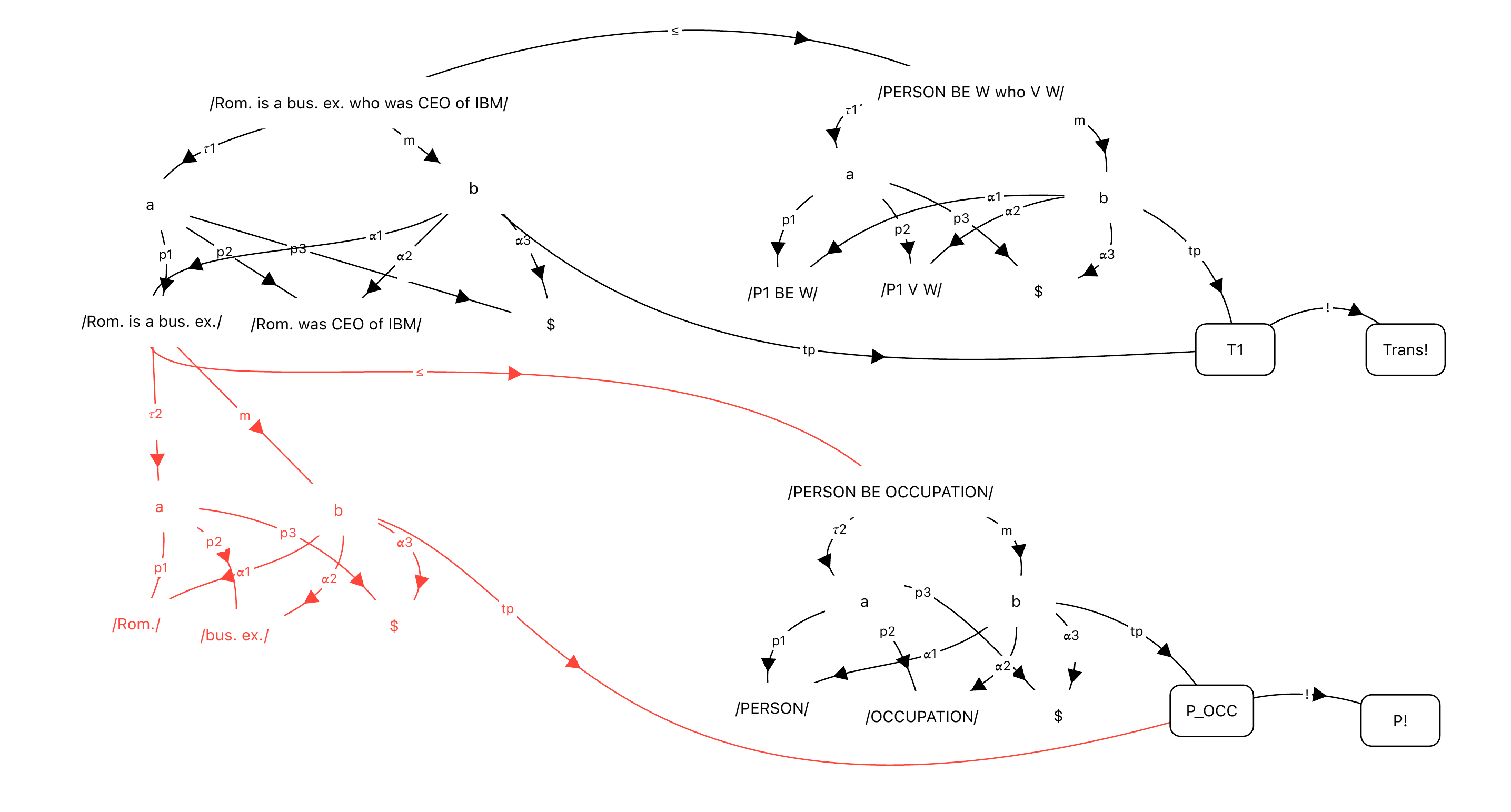}
  \caption{Step 2: predicate analysis of the first component. The focused view shows the decomposition and the occupation record; the new argument and analysis structure is highlighted in red. The red order arrow is a comparison, not an h-edge.}
  \label{fig:journal-L3-first-analysis}
\par
\end{minipage}\par
\FloatBarrier

\par\addvspace{\medskipamount}\noindent
\begin{minipage}{\linewidth}
\par\medskip\noindent\textbf{Step 3: Accept the first component.} Its complete predicate record enables \(r.\!\Lgamma{2}.\mathrm{accept}\), which adds \((v_1,!,\mathrm{cc})\). Figure~\ref{fig:journal-L3-first-acceptance} highlights this edge. The original sentence is still awaiting acceptance of the second component.

\par\medskip
\captionsetup{type=figure}
\centering
  \includegraphics[width=\linewidth]{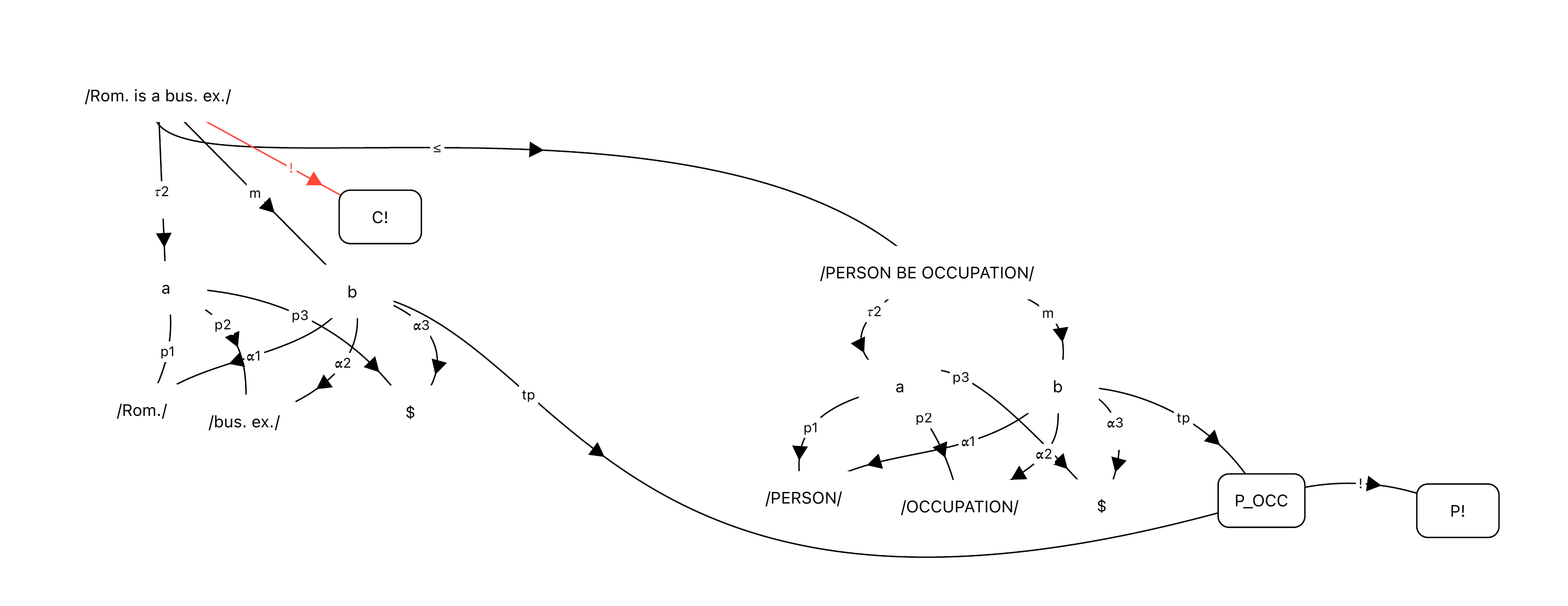}
  \caption{Step 3: acceptance of the first component. This focused view shows its predicate record and the new red edge to \(C!\).}
  \label{fig:journal-L3-first-acceptance}
\par
\end{minipage}\par
\FloatBarrier

\par\addvspace{\medskipamount}\noindent
\begin{minipage}{\linewidth}
\par\medskip\noindent\textbf{Step 4: Analyze the second component.} The ternary title extractor of Section~\ref{sec:languages-L2} applies to \(v_2\). The rule \(r.\!\Lgamma{2}.3\) records
\[
A_2=P_{\mathrm{TITLE}}(\text{Rometty},\text{CEO},\text{IBM}).
\]
Figure~\ref{fig:journal-L3-second-analysis} shows the resulting three-argument record. The first component remains accepted; the second now has its predicate analysis and can be accepted in the next step.

\par\medskip
\captionsetup{type=figure}
\centering
  \includegraphics[width=0.93\linewidth]{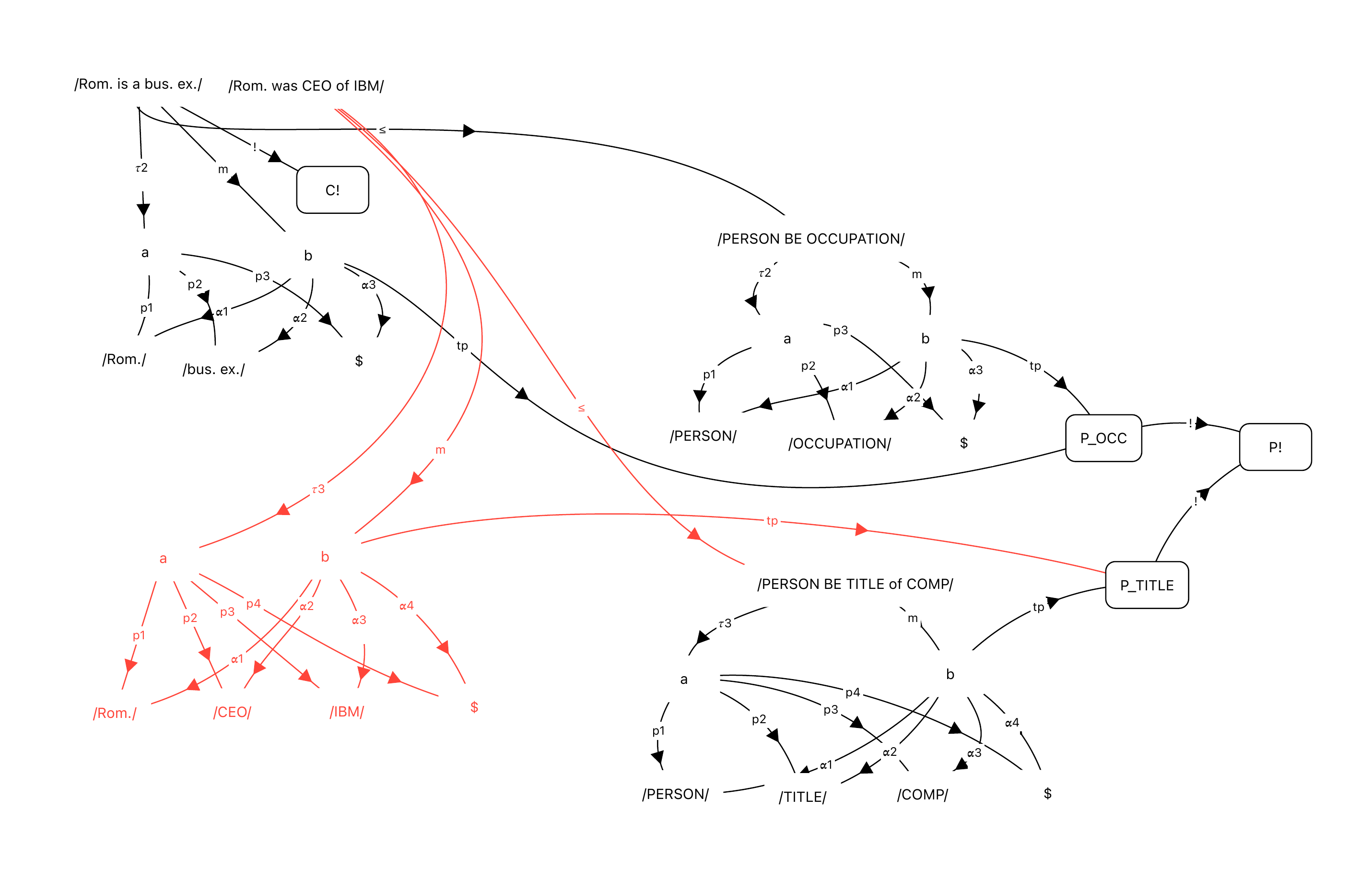}
  \caption{Step 4: predicate analysis of the second component. The focused view shows the new title record in red beneath the occupation record already constructed. The order arrows display comparisons of labels.}
  \label{fig:journal-L3-second-analysis}
\par
\end{minipage}\par
\FloatBarrier

\par\addvspace{\medskipamount}\noindent
\begin{minipage}{\linewidth}
\par\medskip\noindent\textbf{Step 5: Accept the second component.} A second application of \(r.\!\Lgamma{2}.\mathrm{accept}\) adds \((v_2,!,\mathrm{cc})\), as shown in Figure~\ref{fig:journal-L3-second-acceptance}. Both components of the same recorded decomposition are now accepted, so the parent-acceptance rule is enabled.

\par\medskip
\captionsetup{type=figure}
\centering
  \includegraphics[width=\linewidth]{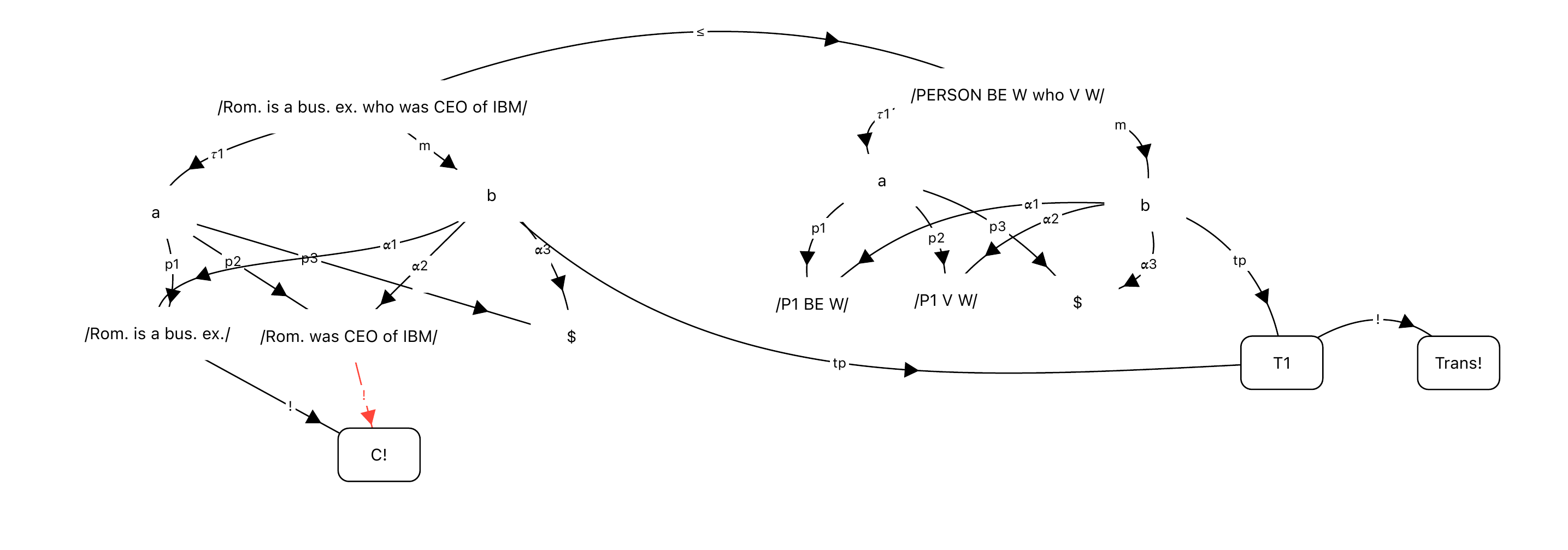}
  \caption{Step 5: acceptance of the second component. The focused view shows the parent decomposition and the two component acceptance edges: the first is black and the newly added second edge is red. Their supporting predicate records are omitted from this view.}
  \label{fig:journal-L3-second-acceptance}
\par
\end{minipage}\par
\FloatBarrier

\par\addvspace{\medskipamount}\noindent
\begin{minipage}{\linewidth}
\par\medskip\noindent\textbf{Step 6: Accept the original sentence.} The rule \(r.\!\Lgamma{3}.2.2\) matches the complete decomposition together with both component acceptance edges and adds \((v,!,\mathrm{cc})\). Figure~\ref{fig:journal-L3-acceptance} focuses on this final step. This one successful branch establishes membership of the original sentence; no claim about other possible decomposition branches is needed.

\par\medskip
\captionsetup{type=figure}
\centering
  \includegraphics[width=\linewidth]{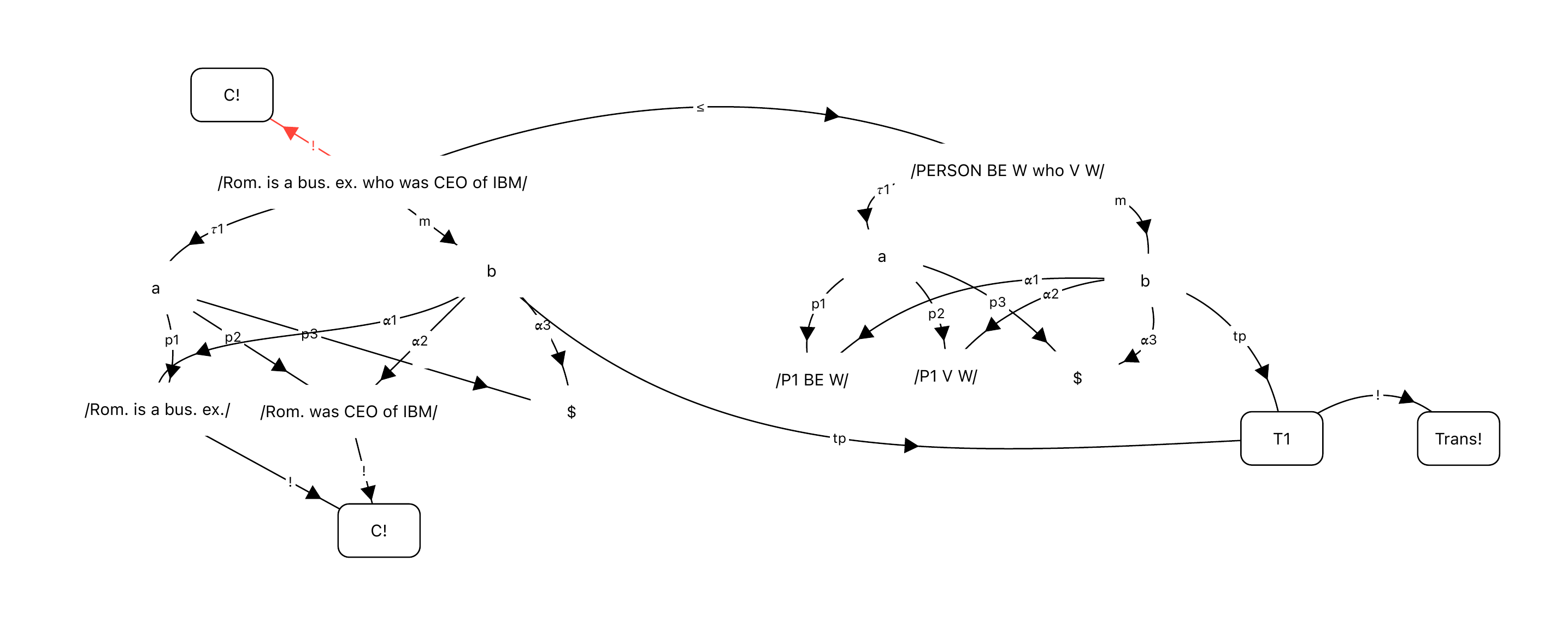}
  \caption{Step 6: acceptance of the original occurrence after both components of its recorded decomposition are accepted. The focused view shows the parent record, the two existing component acceptance edges, and the new red acceptance edge for the parent. The two boxed \(C!\) drawings denote the same unique vertex; the preceding steps supply the supporting component analyses.}
  \label{fig:journal-L3-acceptance}
\par
\end{minipage}\par
\FloatBarrier

\par\medskip\noindent
\begin{minipage}{\linewidth}
The six firings are summarized below. The initial insertion precedes them and is not counted as a firing.
\begin{center}\small
\begin{tabularx}{\linewidth}{@{}cllX@{}}
\toprule
Step & Rule & Figure & Result\\
\midrule
1 & \(r.\!\Lgamma{3}.1.2\) & \ref{fig:journal-L3-decomposition} & The decomposition record with components \(v_1,v_2\).\\
2 & \(r.\!\Lgamma{2}.2\) & \ref{fig:journal-L3-first-analysis} & The predicate analysis \(A_1\) of \(v_1\).\\
3 & \(r.\!\Lgamma{2}.\mathrm{accept}\) & \ref{fig:journal-L3-first-acceptance} & The edge \((v_1,!,\mathrm{cc})\).\\
4 & \(r.\!\Lgamma{2}.3\) & \ref{fig:journal-L3-second-analysis} & The predicate analysis \(A_2\) of \(v_2\).\\
5 & \(r.\!\Lgamma{2}.\mathrm{accept}\) & \ref{fig:journal-L3-second-acceptance} & The edge \((v_2,!,\mathrm{cc})\).\\
6 & \(r.\!\Lgamma{3}.2.2\) & \ref{fig:journal-L3-acceptance} & The edge \((v,!,\mathrm{cc})\), using both component edges.\\
\bottomrule
\end{tabularx}
\end{center}
\end{minipage}\par\medskip
\Needspace{7\baselineskip}
Appendix~\ref{app:L3-example} checks the required matches and candidates. One successful analysis of the original sentence is therefore
\[
T_1\!\left(
P_{\mathrm{OCC}}(\text{Rometty},\text{business executive}),
P_{\mathrm{TITLE}}(\text{Rometty},\text{CEO},\text{IBM})
\right).
\]
The transformation class \(T_1\) remains part of the analysis and records how the two propositions contribute to the whole.

The learning perspective of Section~\ref{sec:L1-learning} now includes the selection of decomposition transformations, transformation classes, and their latent labels, jointly with \(G.\tau_M\) and the predicate records.

%% file: sections/14_L4_questions.tex
\Needspace{18\baselineskip}
\section{Knowledge, Questions, and Information:
  \texorpdfstring{\(\Lgamma{4}\)}{L-gamma-4}}
\label{sec:languages-L4}

\subsection{From Sentence Analysis to Questions and Answers}

Traditionally, question answering, that is, answering a question given a set of sentences, is not treated as part of the syntax of language but rather as a distinct semantic layer. Languages of type \(\Lgamma{4}\) extend the mechanism developed so far to this problem. Following Harris' vision, later sections use the same graph and transformation machinery to reconstruct omitted material from context as part of sentence analysis. The omitted material can be viewed as an answer to a question determined by the compressed sentence. In this framework, question answering is therefore treated as part of syntax. Consider the following assertion, question, and answer supplied by the assertion:

\begin{quote}
\emph{Rometty stepped down as CEO of IBM in 2020.}\\ \emph{When did Rometty step down as CEO of IBM?}\\ \emph{2020.}
\end{quote}

We will now define the relation between knowledge, question, and answer using the same graph and transformation machinery. This will allow us to define the information a sentence adds through the questions it makes newly answerable.

A \emph{knowledge scope} defines a context. This context could be a single assertion, as above, or a set of assertions. We use a unique marker \(\mathrm{kk}\) labeled \(K!\) for the following purpose: a symbolic vertex \(\kappa\) is a scope when \((\kappa,!,\mathrm{kk})\) is present; an edge \((v,\mathrm{k},\kappa)\) places \(v\) in that scope. Different occurrences of the same sentence can belong to different scopes. The following definition makes explicit what it means to add a sentence to a given scope.

\begin{definition}[Scoped insertion]
\label{def:journal-L4-insertion}
For a model graph \(H\), a gamma space \(g\), and an existing or fresh scope vertex \(\kappa\), the insertion \(H\boxplus_\kappa g\) performs \(H\boxplus g\), retaining its distinguished fresh occurrence \(v_{\mathrm{ins}}\). It adds \(\kappa\) if fresh, introduces \(\mathrm{kk}\) if absent, and ensures the edges
\[
(v_{\mathrm{ins}},\mathrm{k},\kappa),
\qquad
(\kappa,!,\mathrm{kk}).
\]
The chosen vertices and labels respect the unique-label convention.
\end{definition}

Sentence acceptance and scope membership have separate roles: the former certifies a linguistic analysis, while the latter makes an occurrence available to the rules using that context.

\subsection{Seed Records and the New Rules}
\label{sec:L4-records-rules}

We abbreviate a certified unary application by \(v\overset{\tau}{\leadsto}_H w\), meaning that \(H\) records \(w\) as a result of applying \(\tau\) to the \(\gamma\)-space at \(v\). This notation denotes the complete structure

\[
v\xrightarrow{\tau}a,\qquad
a\xrightarrow{p_1}w,\qquad
a\xrightarrow{p_2}d_{\$},
\qquad
(w.g)\in\operatorname{SuccCand}_{H,\tau}(v.g),
\]

where \(a\) is an immutable unary output container. Thus the transformation edge ends at the container. The figures draw it directly toward the output occurrence as an abbreviation. Likewise, an abbreviated inherited analysis record retains its paired certified output tuple from Section~\ref{sec:languages-L3}.

\begin{figure}[!htbp]
  \centering
  \begin{minipage}[t]{0.49\linewidth}
    \centering\vspace{0pt}
    \includegraphics[width=\linewidth,trim=0 438bp 0 0,clip]{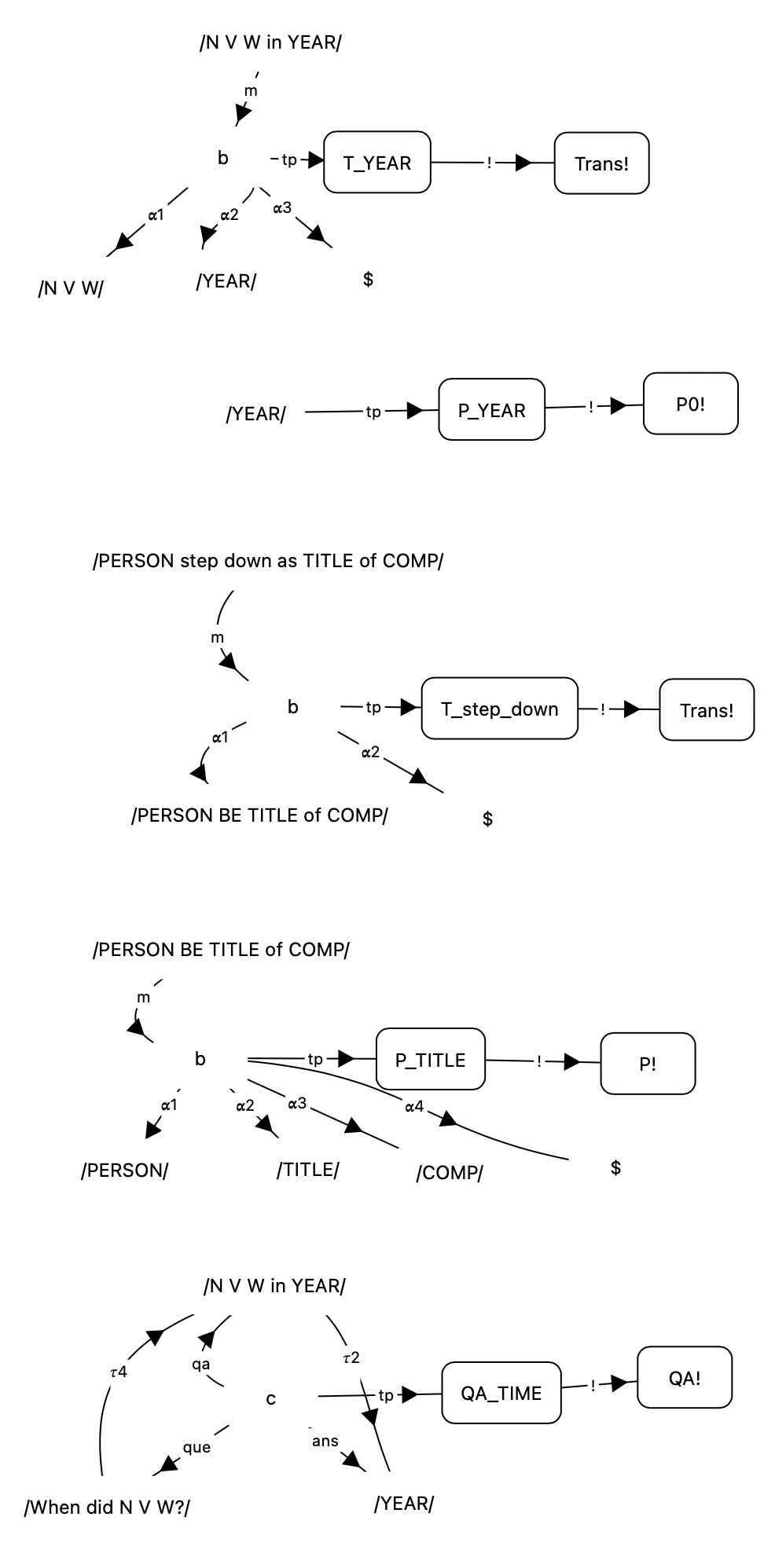}
    \par\small (a) Temporal, atomic-year, and step-down records.
  \end{minipage}\hfill
  \begin{minipage}[t]{0.49\linewidth}
    \centering\vspace{0pt}
    \includegraphics[width=\linewidth,trim=0 0 0 560bp,clip]{graph_L4_2_t1}
    \par\small (b) Title-predicate and temporal QA records.
  \end{minipage}
  \caption{The five seed records for the temporal example. The atomic and QA records extend the inherited transformation and predicate records. The seed contains patterns; the concrete assertion and question have not yet been inserted.}
  \label{fig:journal-L4-seed}
\end{figure}

Figure~\ref{fig:journal-L4-seed} shows an example of an \(\Lgamma{4}\) seed graph. For this example, assume \(A\geq3\). Its five records are:
\begin{itemize}
\item a binary temporal record of class \(T_{\mathrm{YEAR}}\), separating a sentence from its year;
\item an atomic record of class \(P_{\mathrm{YEAR}}\), recognizing an annotated year without further decomposition;
\item a unary record of class \(T_{\mathrm{step\_down}}\), relating the \emph{step down} construction to a person--title--company pattern;
\item the title predicate record of Section~\ref{sec:languages-L2};
\item a question--answer record of class \(\mathrm{QA}_{\mathrm{TIME}}\), relating a temporal question, a possible source, and an answer pattern.
\end{itemize}

The two transformation records and the title predicate belong to the \(\Lgamma{3}\) core. The atomic record ending at \(P0!\) and the QA record ending at \(QA!\) are the two new record types.

\par\medskip\noindent\textbf{Diagram conventions.} In the successive states, red highlights the current stage; arrows labeled \(\leq\) display comparisons of gamma-space labels, not graph edges. Inherited analysis records retain their omitted paired output tuples, and direct unary transformation arrows abbreviate complete certified applications as described above. Also, recall that repeated boxed drawings with the same unique label denote one vertex; repeated ordinary labels such as \(b\) do not identify their vertices. Boundaries and additional annotations are implicit. Furthermore, the drawings abbreviate \emph{Rometty} and \emph{step down} as \emph{Rom.} and \emph{st. do.}; \(N\) marks the subject, \(V\) the verb, and \(W\) the possibly multiword \texttt{PHRASE} annotation. Their labels \(\tau_4\) and \(\tau_2\) denote the QA transformations written \(\rho\) and \(\epsilon\) below.

\FloatBarrier

The following definition generalizes this arrangement to finitely many atomic-recognition and question--answer records.

\begin{definition}[Seed graphs of type \(\Lgamma{4}\)]
\label{def:journal-L4-seed}
An \(\Lgamma{4}\) seed \(G\) is an admissible extension of an \(\Lgamma{3}\) core \(G_3\) with the same main transformation. Reserve new, pairwise distinct symbolic edge labels \(\mathrm{k},\mathrm{que},\mathrm{qa},\mathrm{ans}\), and new unique marker labels \(K!,QA!,P0!\), distinct from the inherited labels of their respective types. Add vertices \(\mathrm{qq}\) and \(\mathrm{p0}\) labeled \(QA!\) and \(P0!\). The marker \(\mathrm{kk}\) may be present as an isolated vertex or introduced by scoped insertion.

The new records form two finite families. A question--answer record has gamma-space occurrences \(q_j,u_j,a_j\), an ordinary record vertex \(c_j\), and a class vertex \(d_j\), with
\[
\begin{gathered}
q_j\overset{\rho_j}{\leadsto}_G u_j
       \overset{\epsilon_j}{\leadsto}_G a_j,
\qquad
\rho_j,\epsilon_j\in G.\tau\cap
                 \mathbb T_{\mathrm{rw}}^{1,1}(\Sigma),\\
c_j\xrightarrow{\mathrm{que}}q_j,\quad
c_j\xrightarrow{\mathrm{qa}}u_j,\quad
c_j\xrightarrow{\mathrm{ans}}a_j,\quad
c_j\xrightarrow{\mathrm{tp}}d_j\xrightarrow{!}\mathrm{qq}.
\end{gathered}
\]
An atomic-predicate record consists of a gamma-space occurrence \(z_\ell\) and a class vertex \(e_\ell\), with
\[
z_\ell\xrightarrow{\mathrm{tp}}e_\ell\xrightarrow{!}\mathrm{p0}.
\]
Class vertices have unique labels, distinct from the core and the new markers, and may be shared within their record family. All other new record vertices and unary containers are distinct and outside the core. There are no further seed vertices or edges. Either new record family may be empty.
\end{definition}

We write \(\mathrm{cc}\) for the inherited acceptance vertex. The following rules use the finite families of records in \(G\). The rules are given now because they are necessary for the definition of \(\Lgamma{4}\); however, they are best understood by following the complete example of Section~\ref{sec:L4-example}.

\begin{figure}[htbp]
  \centering
  \includegraphics[width=0.72\linewidth]{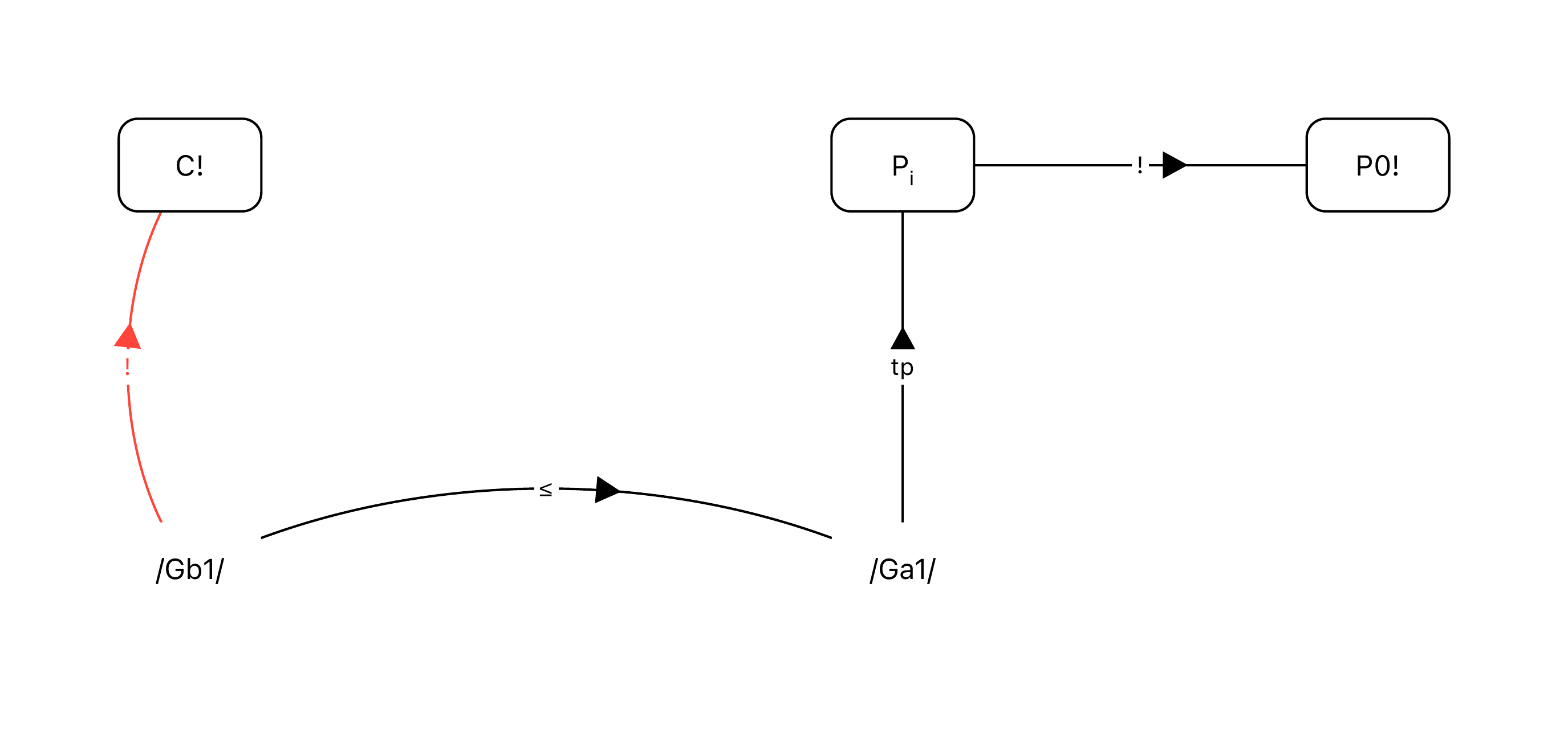}
  \caption{Atomic recognition \(r.\!\Lgamma{4}.\mathrm{atomic}\). Black shows the existing vertices and atomic-pattern record; red shows the added acceptance edge to \(C!\). The \(\leq\)-arrow denotes a comparison of \(\gamma\)-spaces, not an h-edge.}
  \label{fig:journal-L4-atomic-rule}
\end{figure}

\paragraph{Atomic recognition: \(r.\!\Lgamma{4}.\mathrm{atomic}\).}
This rule is described in Figure~\ref{fig:journal-L4-atomic-rule}, with black indicating the matching conditions and red indicating the created elements.

\FloatBarrier

\par\addvspace{\medskipamount}\noindent
\begin{minipage}{\linewidth}
\paragraph{Question to source: \(r.\!\Lgamma{4}.1\).}
This rule is defined graphically in Figure~\ref{fig:journal-L4-question-rule}, with black indicating the matching conditions and red indicating the generated elements.

\par\medskip
\captionsetup{type=figure}
\centering
  \includegraphics[width=0.78\linewidth]{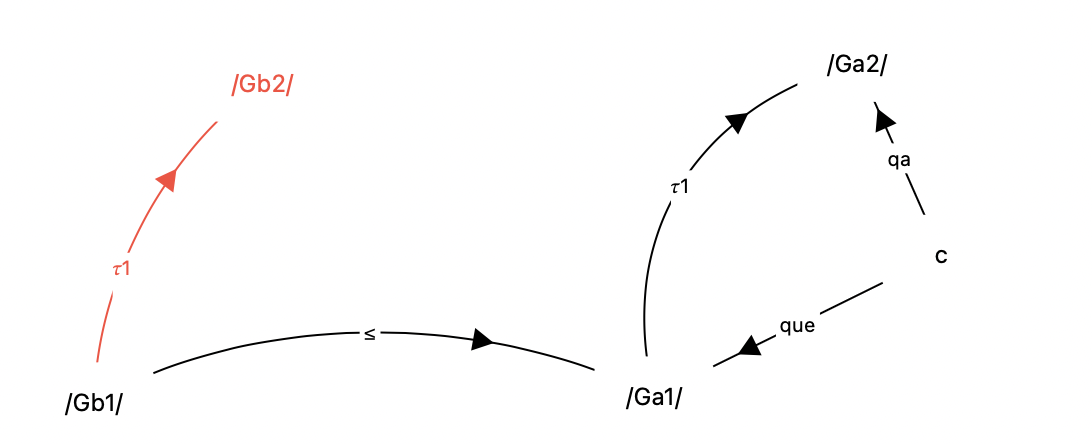}
  \caption{Question to source \(r.\!\Lgamma{4}.1\). Black shows the matching conditions; red shows the generated source template and its transformation application. Unary transformation arrows abbreviate complete certified output tuples. The remaining fields of the matched seed record are implicit. The \(\leq\)-arrow denotes a comparison of \(\gamma\)-spaces, not an h-edge.}
  \label{fig:journal-L4-question-rule}
\par
\end{minipage}\par
\FloatBarrier

\begin{figure}[!htbp]
  \centering
  \includegraphics[width=0.94\linewidth]{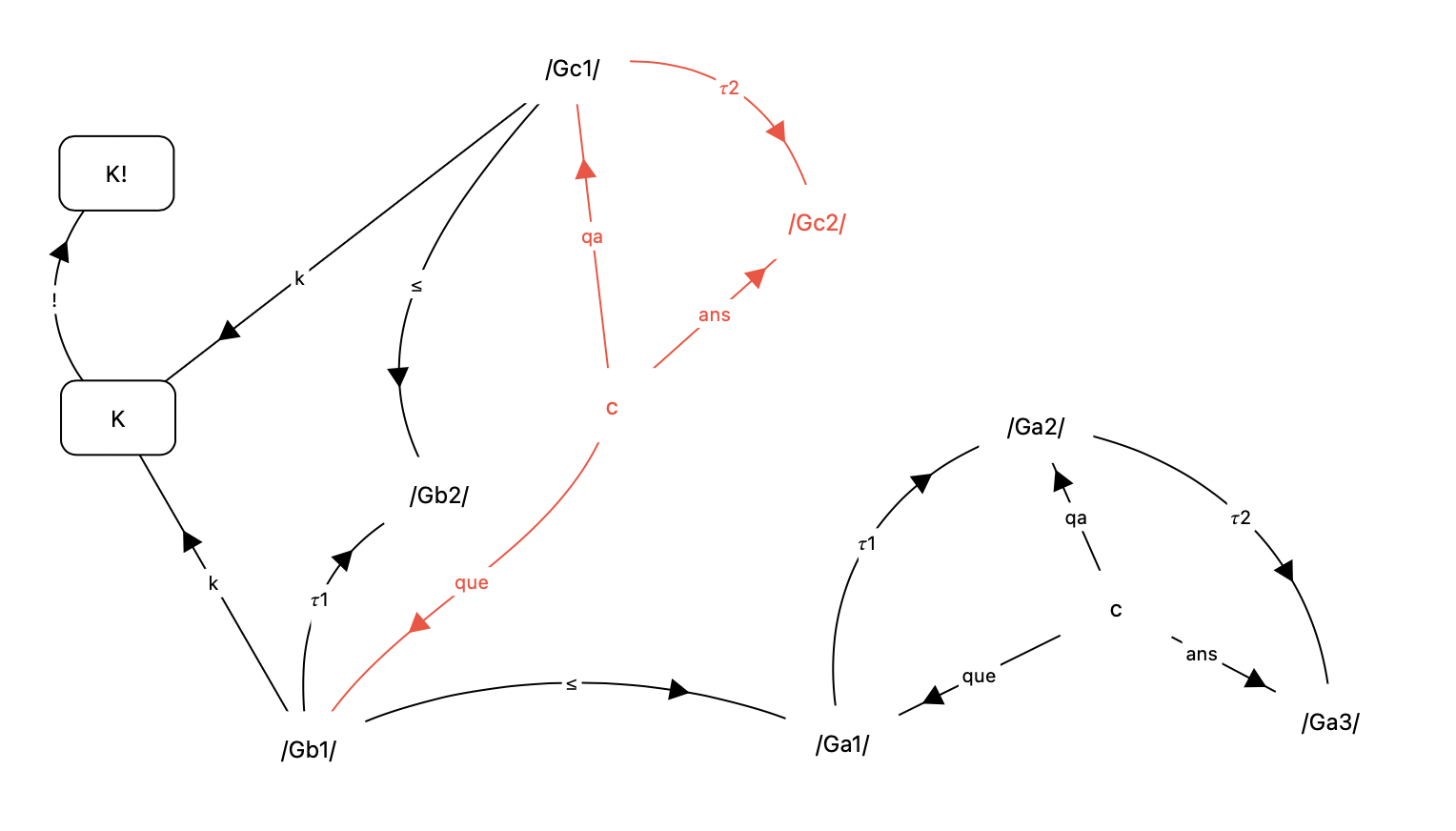}
  \caption{Answer extraction \(r.\!\Lgamma{4}.2\). Black shows the matching conditions, including the common scope; red shows the generated answer, its transformation application, and the record connecting question, source, and answer. Unary transformation arrows abbreviate complete certified output tuples. The \(\leq\)-arrows denote comparisons of \(\gamma\)-spaces, not h-edges. Source acceptance is required when this witness is counted as an answer.}
  \label{fig:journal-L4-answer-rule}
\end{figure}

\Needspace{0.65\textheight}
\paragraph{Answer extraction: \(r.\!\Lgamma{4}.2\).}
This rule is defined graphically in Figure~\ref{fig:journal-L4-answer-rule}, with black indicating the matching conditions and red indicating the generated elements.

\FloatBarrier

\begin{figure}[!htbp]
  \centering
  \includegraphics[width=\linewidth]{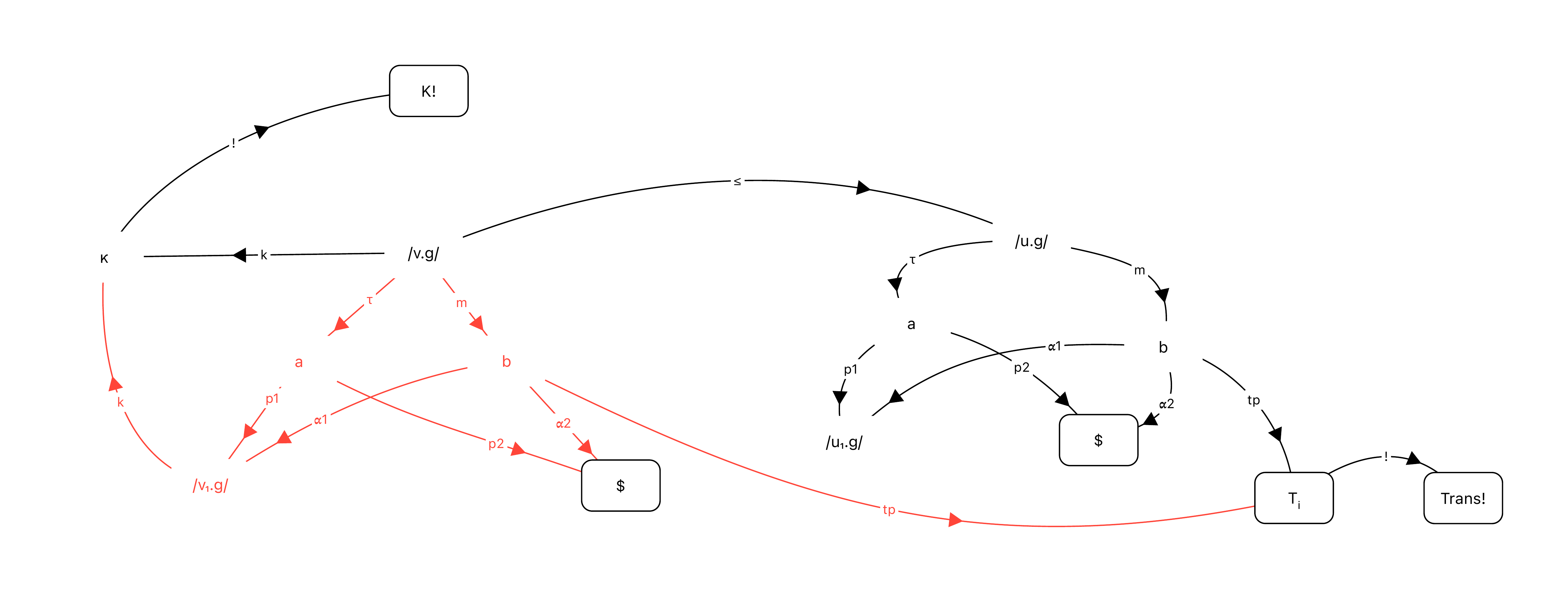}
  \caption{Scoped decomposition \(r.\!\Lgamma{4}.\mathrm{scope}.1\). Black shows the matched transformation record and the source \(v\) in a scope \(\kappa\) marked by \(K!\). Red shows the new decomposition record and the edge \(v_1\xrightarrow{\mathrm{k}}\kappa\) added in the same firing. The \(\leq\)-arrow compares \(\gamma\)-spaces.}
  \label{fig:journal-L4-rule-scope}
\end{figure}

\Needspace{.50\textheight}
\paragraph{Scoped decomposition: \(r.\!\Lgamma{4}.\mathrm{scope}.n\).}
Figure~\ref{fig:journal-L4-rule-scope} defines the unary rule. For \(n=2\), when \(A\geq 2\), use the binary decomposition record of Figure~\ref{fig:journal-L3-rule-decompose} with the same scope edges: the source \(v\) must belong to \(\kappa\), and only its first output \(v_1\) is placed in \(\kappa\). In both cases \(T_i\) stands for any transformation class of the indicated arity marked by \(\mathrm{Trans!}\). Appendix~\ref{app:L4-actions} gives the explicit actions.

\FloatBarrier

We are now ready to define languages of type \(\Lgamma{4}\), following the same pattern as the definitions for \(\Lgamma{0}\) through \(\Lgamma{3}\):

\begin{definition}[Languages of type \(\Lgamma{4}\)]
\label{def:journal-L4}
For the fixed arity bound \(A\), define
\[
\begin{aligned}
R_4
&=R_3\cup\{r.\!\Lgamma{4}.\mathrm{atomic},\ r.\!\Lgamma{4}.1,\ r.\!\Lgamma{4}.2\}\\
&\quad{}\cup\{r.\!\Lgamma{4}.\mathrm{scope}.n:1\leq n\leq\min\{2,A\}\}.
\end{aligned}
\]
For an \(\Lgamma{4}\) seed graph \(G\) and \(s\in\Sigma_w^+\), put
\[
g_s=G.\tau_M(\operatorname{Flat}(s)),\qquad
H_s=G\boxplus_{\kappa_s}g_s,
\]
where \(\kappa_s\) is fresh and \(v_s\) is the distinguished inserted occurrence. Define
\[
\Lgamma{4}(G)=\{s\in\Sigma_w^+:
 \exists H'\quad H_s\Rightarrow_{R_4}^*H',
                 \ (v_s,!,\mathrm{cc})\in H'.E\}.
\]
A language is of type \(\Lgamma{4}\) if it equals \(\Lgamma{4}(G)\) for some \(\Lgamma{4}\) seed graph \(G\). All derivations in this definition are finite.
\end{definition}

\subsection{The Temporal Question: A Complete Example}
\label{sec:L4-example}

The example shows how the rules reconstruct an answer to the opening temporal question, starting from the seed in Figure~\ref{fig:journal-L4-seed}. The successive figures display the intermediate states. Appendix~\ref{app:L4-example} supplies further details.

\Needspace{.91\textheight}
\par
\begin{figure}[!htbp]
  \centering
  \includegraphics[width=\linewidth,height=0.68\textheight,keepaspectratio]{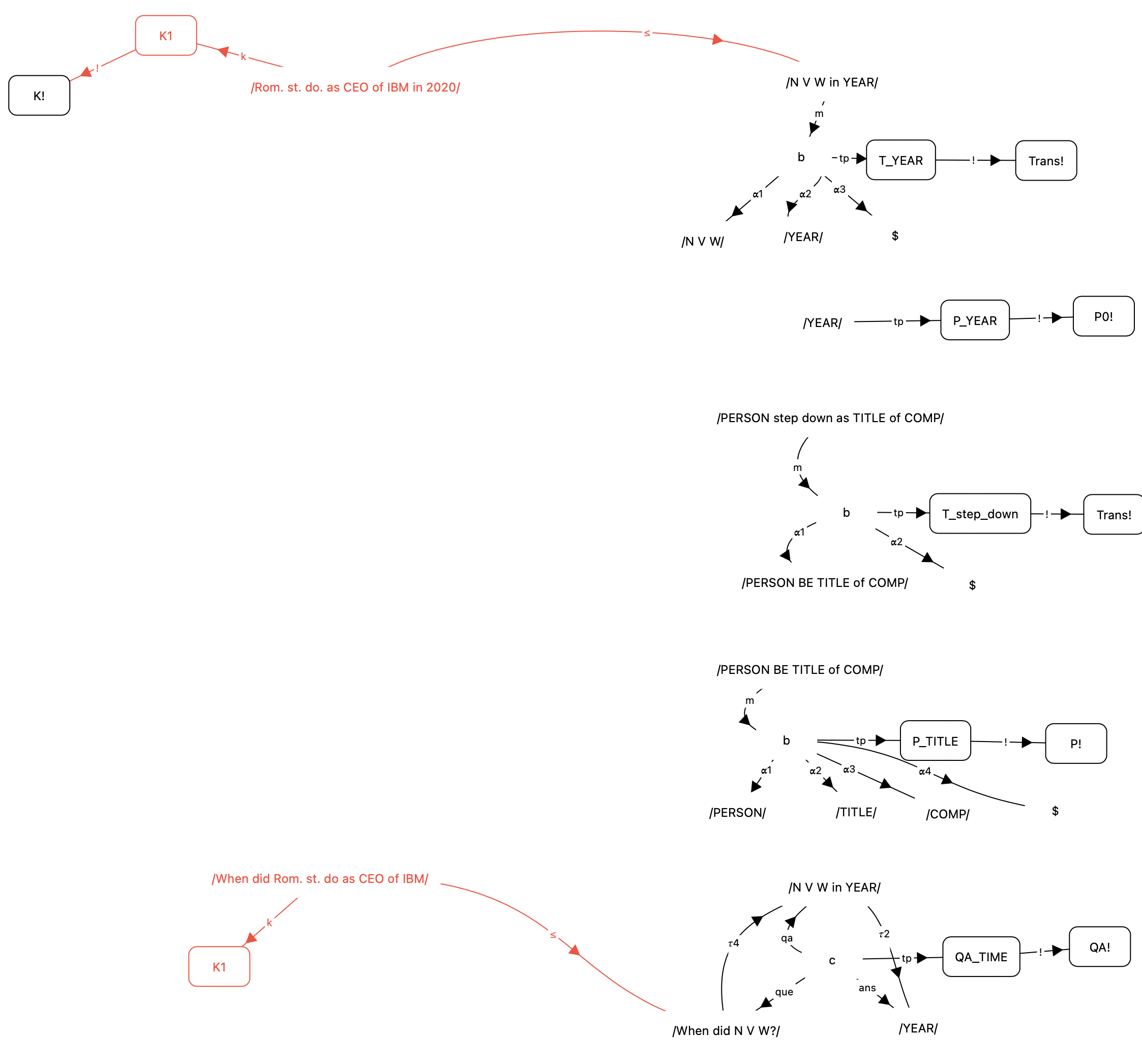}
  \caption{Initial insertion of the source assertion and question into scope \(K1\). The two boxed drawings of \(K1\) denote one vertex. The order comparisons identify possible applications of the seed patterns.}
  \label{fig:journal-L4-insertion}
\end{figure}

\medskip\noindent\textbf{Initial scoped insertion.} Insert the assertion \(s\) and question \(q\) from the opening example into the same fresh scope:
\[
H_{s,q}=G\boxplus_\kappa g_s\boxplus_\kappa g_q.
\]
Write \(v_0\) for the inserted source assertion and \(v_q\) for the question. The main transformation uses lemma-level \emph{step} for \emph{stepped}, supplies the required boundaries and annotations, and fixes the displayed bounded outputs. Figure~\ref{fig:journal-L4-insertion} shows the two occurrences beside the seed. Both have \(\mathrm{k}\)-edges to \(\kappa\), drawn twice as the same unique vertex \(K1\). Neither occurrence has been accepted, and no answer has been constructed. Scoped insertion adds these occurrences and scope edges; it is not a rule firing.

\FloatBarrier

\Needspace{.90\textheight}
\par
\begin{figure}[!htbp]
  \centering
  \includegraphics[width=\linewidth,height=0.68\textheight,keepaspectratio]{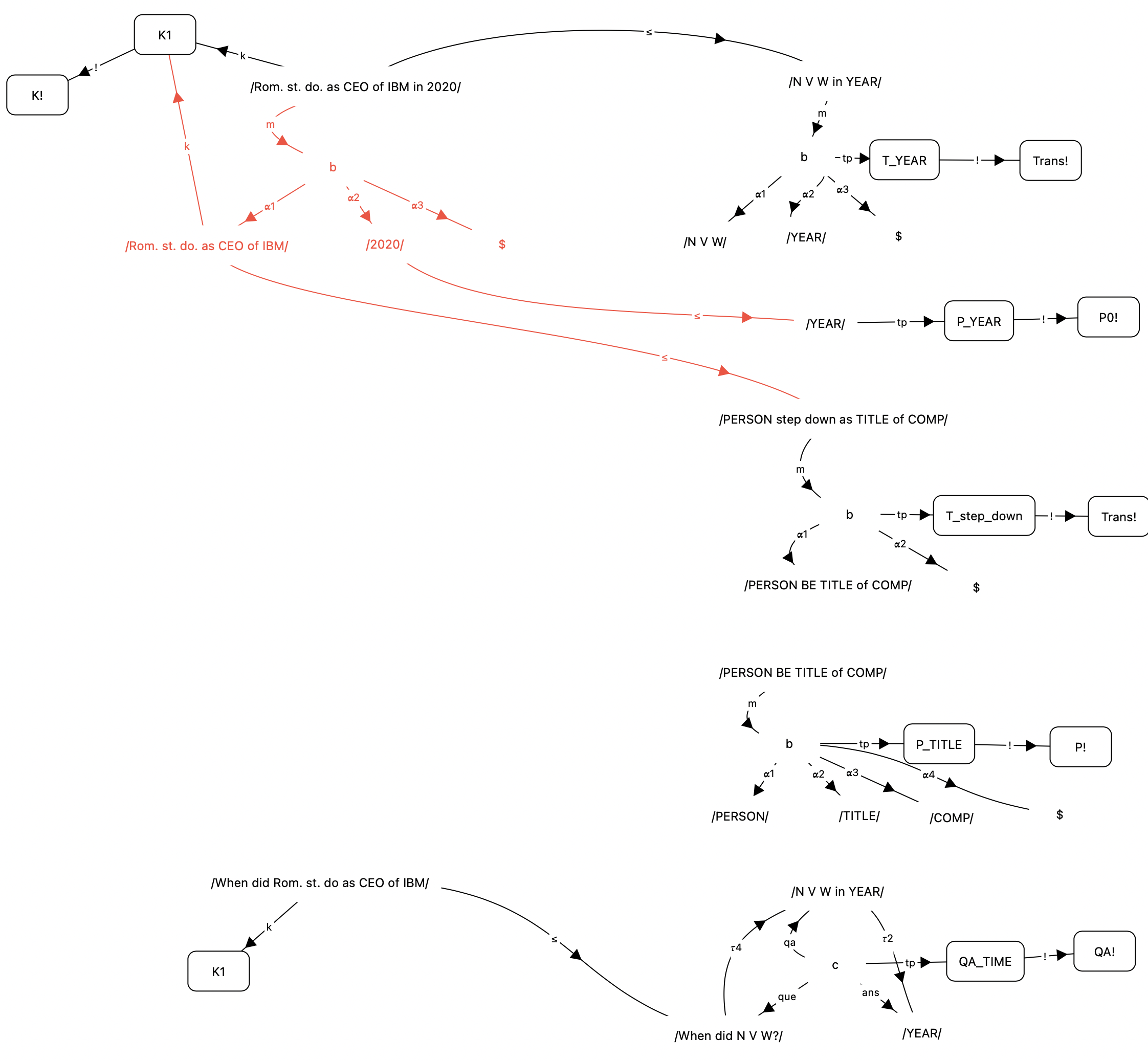}
  \caption{Step 1: temporal decomposition into a sentence and an annotated year. The red scope edge places only the sentence component in \(K1\). The comparisons identify the patterns available for subsequent analysis.}
  \label{fig:journal-L4-temporal-decomposition}
\end{figure}

\medskip\noindent\textbf{Step 1: Separate the sentence and year.} The scoped binary rule \(r.\!\Lgamma{4}.\mathrm{scope}.2\) applies the temporal record to \(v_0\), producing a sentence component \(v_1\) carrying \emph{Rometty step down as CEO of IBM} and a year component \(v_y\) carrying the annotated \emph{2020}. Its complete record stores these two outputs in order. The scoped version explicitly adds \((v_1,\mathrm{k},\kappa)\); the year receives no scope edge. Figure~\ref{fig:journal-L4-temporal-decomposition} shows the additions. This firing establishes a decomposition, but accepts neither the source nor its components.

\FloatBarrier

\Needspace{.96\textheight}
\par
\begin{figure}[!htbp]
  \centering
  \includegraphics[width=\linewidth,height=0.65\textheight,keepaspectratio]{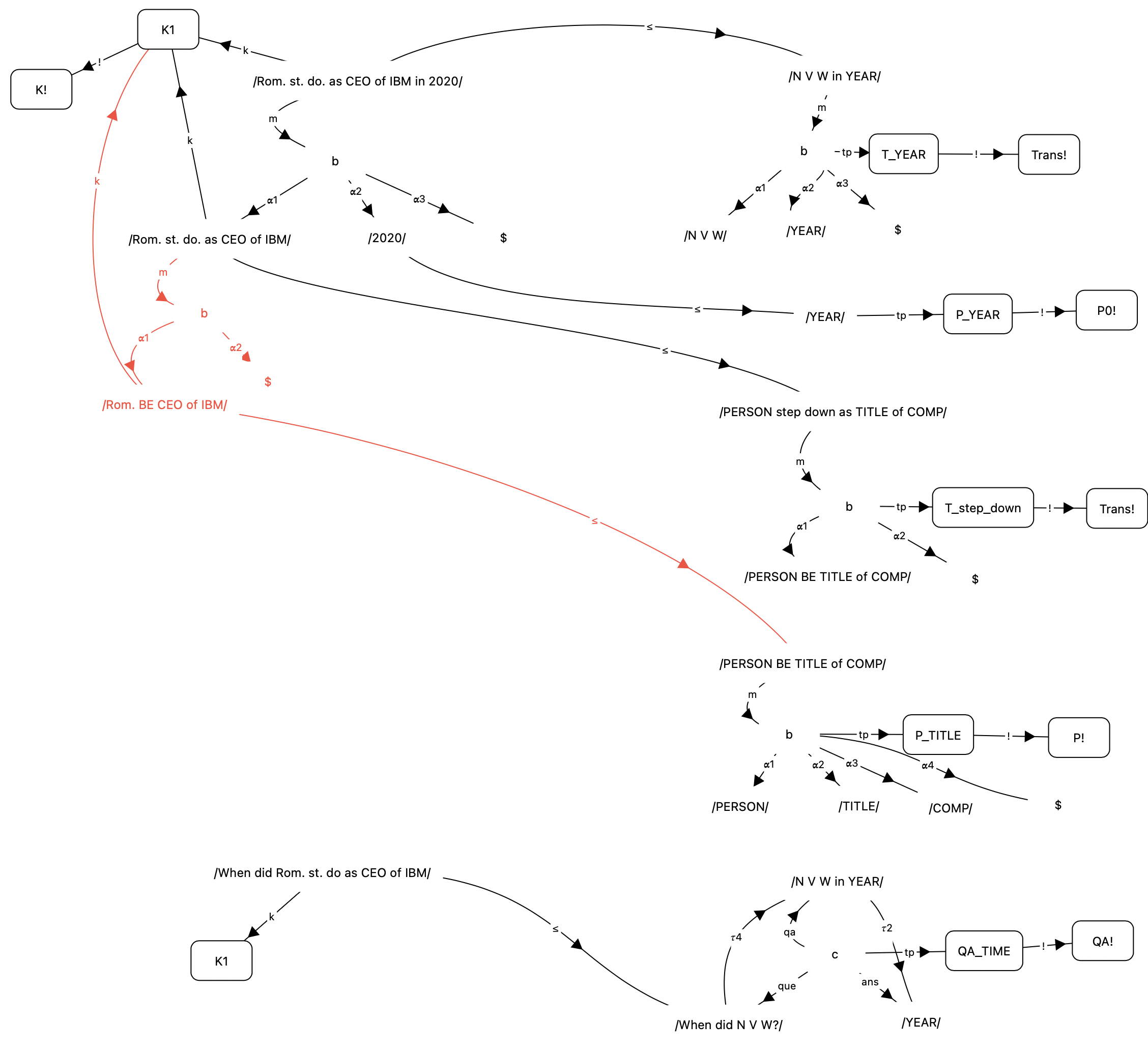}
  \caption{Step 2: the unary step-down transformation produces the person--title--company representation. Its output is explicitly placed in the same scope. The \texttt{BE} block is part of the intermediate representation.}
  \label{fig:journal-L4-title-representation}
\end{figure}

\medskip\noindent\textbf{Step 2: Construct the title representation.} To analyze \(v_1\), the scoped unary rule \(r.\!\Lgamma{4}.\mathrm{scope}.1\) uses the \emph{step down} record with specification
\begin{quote}\small
\begin{verbatim}
/- $_ (x PERSON) step down as (y TITLE of COMP) _$/
/+ $_ (x) BE (y) _$/
\end{verbatim}
\end{quote}
It copies \emph{Rometty} and \emph{CEO of IBM} and inserts the category block \texttt{BE}, producing a fresh occurrence \(v_2\) carrying \texttt{/Rometty BE CEO of IBM/}. The copied fragments retain their \texttt{PERSON}, \texttt{TITLE}, and \texttt{COMP} annotations, allowing the title predicate extractor to apply. The rule also explicitly adds \((v_2,\mathrm{k},\kappa)\). Figure~\ref{fig:journal-L4-title-representation} shows this intermediate representation and its scope edge; acceptance is still to be established.

\FloatBarrier

\Needspace{.90\textheight}
\par
\begin{figure}[!htbp]
  \centering
  \includegraphics[width=\linewidth,height=0.68\textheight,keepaspectratio]{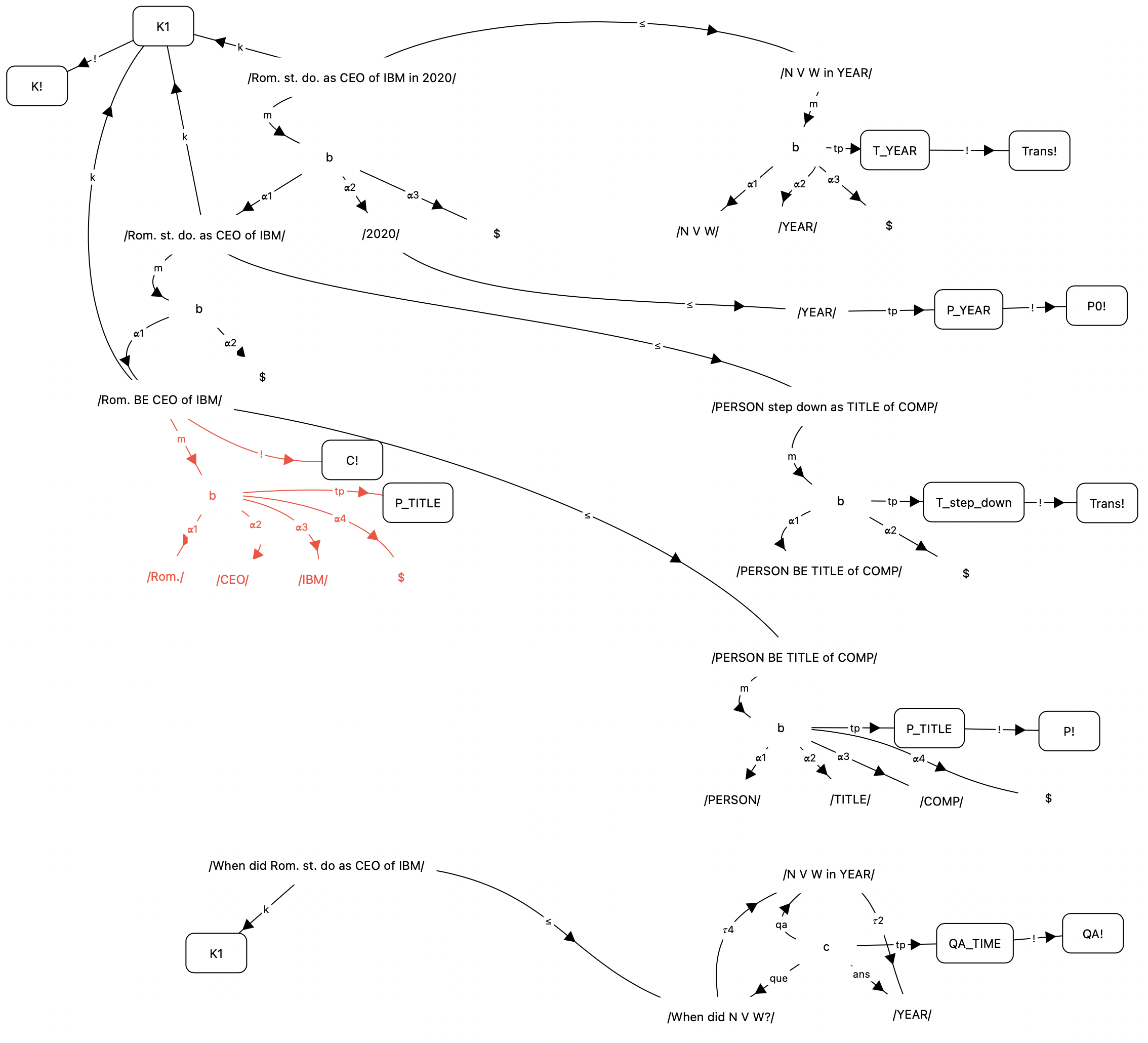}
  \caption{Steps 3--4: title predicate analysis followed by acceptance of the \texttt{BE} representation. The red analysis record identifies the ordered arguments Rometty, CEO, and IBM; the acceptance edge is added by a separate firing.}
  \label{fig:journal-L4-title-analysis}
\end{figure}

\medskip\noindent\textbf{Steps 3--4: Analyze and accept the title representation.} Applying \(r.\!\Lgamma{2}.3\) to \(v_2\) constructs the complete predicate analysis
\[
P_{\mathrm{TITLE}}(\text{Rometty},\text{CEO},\text{IBM}).
\]
The inherited rule \(r.\!\Lgamma{2}.\mathrm{accept}\) then adds \((v_2,!,\mathrm{cc})\). Figure~\ref{fig:journal-L4-title-analysis} displays the combined result of these two firings: the argument record and the acceptance edge to \(C!\). The original assertion is not yet accepted. Reusing the elementary title analysis follows the learning perspective of Section~\ref{sec:L1-learning}.

\FloatBarrier

\Needspace{7\baselineskip}
\par
\begin{figure}[!htbp]
  \centering
  \includegraphics[width=\linewidth,height=0.62\textheight,keepaspectratio]{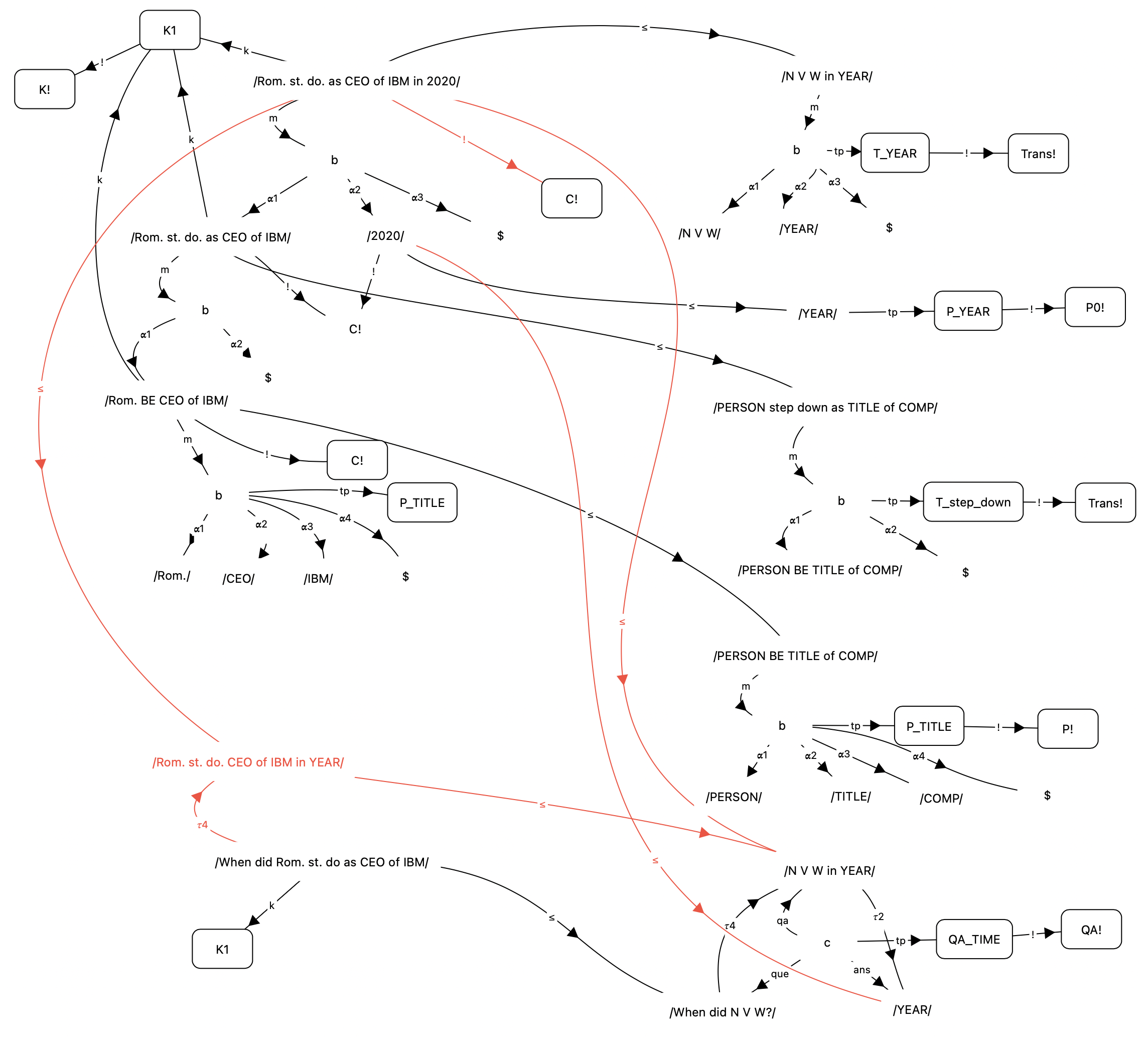}
  \caption{Steps 5--8: atomic year recognition, upward propagation of source acceptance, and construction of the question-derived template. This state groups four firings. The template and its comparison with the accepted source prepare the answer extraction. The abbreviated template label omits \emph{as}; the specification copies it as part of the verb phrase.}
  \label{fig:journal-L4-source-template}
\end{figure}

\medskip\noindent\textbf{Steps 5--7: Accept the original assertion.} Atomic recognition adds \((v_y,!,\mathrm{cc})\), since the year component matches the atomic \texttt{YEAR} record. Independently of this year recognition, the unary acceptance rule uses the accepted \(v_2\) to add \((v_1,!,\mathrm{cc})\). The binary acceptance rule can then use both accepted components \(v_1,v_y\) of the temporal record to add \((v_0,!,\mathrm{cc})\). Thus seven firings suffice to accept the original assertion. The upper part of Figure~\ref{fig:journal-L4-source-template} shows the completed source analysis.

\Needspace{.94\textheight}
\par\medskip\noindent\textbf{Step 8: Construct a possible source from the question.} The question-to-source rule \(r.\!\Lgamma{4}.1\) uses the QA record and the transformation \(\rho\), defined by the specification
\begin{quote}\small
\begin{verbatim}
rho:
/- $_ When did (x N) (y V PHRASE) ? _$/
/+ $_ (x) (y) in YEAR _$/
\end{verbatim}
\end{quote}
It copies the subject and verb phrase from \(v_q\), constructing a fresh template occurrence \(v_t\) carrying \emph{Rometty step down as CEO of IBM in YEAR}. The concrete source lies below this template: its year block carries the annotation \texttt{YEAR} in addition to the word \emph{2020}. The lower part of Figure~\ref{fig:journal-L4-source-template} shows this construction, with \(\tau_4\) denoting \(\rho\). The template receives no scope edge and is not an assertion of available knowledge. This firing requires neither acceptance of the question nor a completed source analysis; it could have occurred earlier.

\FloatBarrier

\Needspace{.70\textheight}
\par
\begin{figure}[!htbp]
  \centering
  \includegraphics[width=0.88\linewidth]{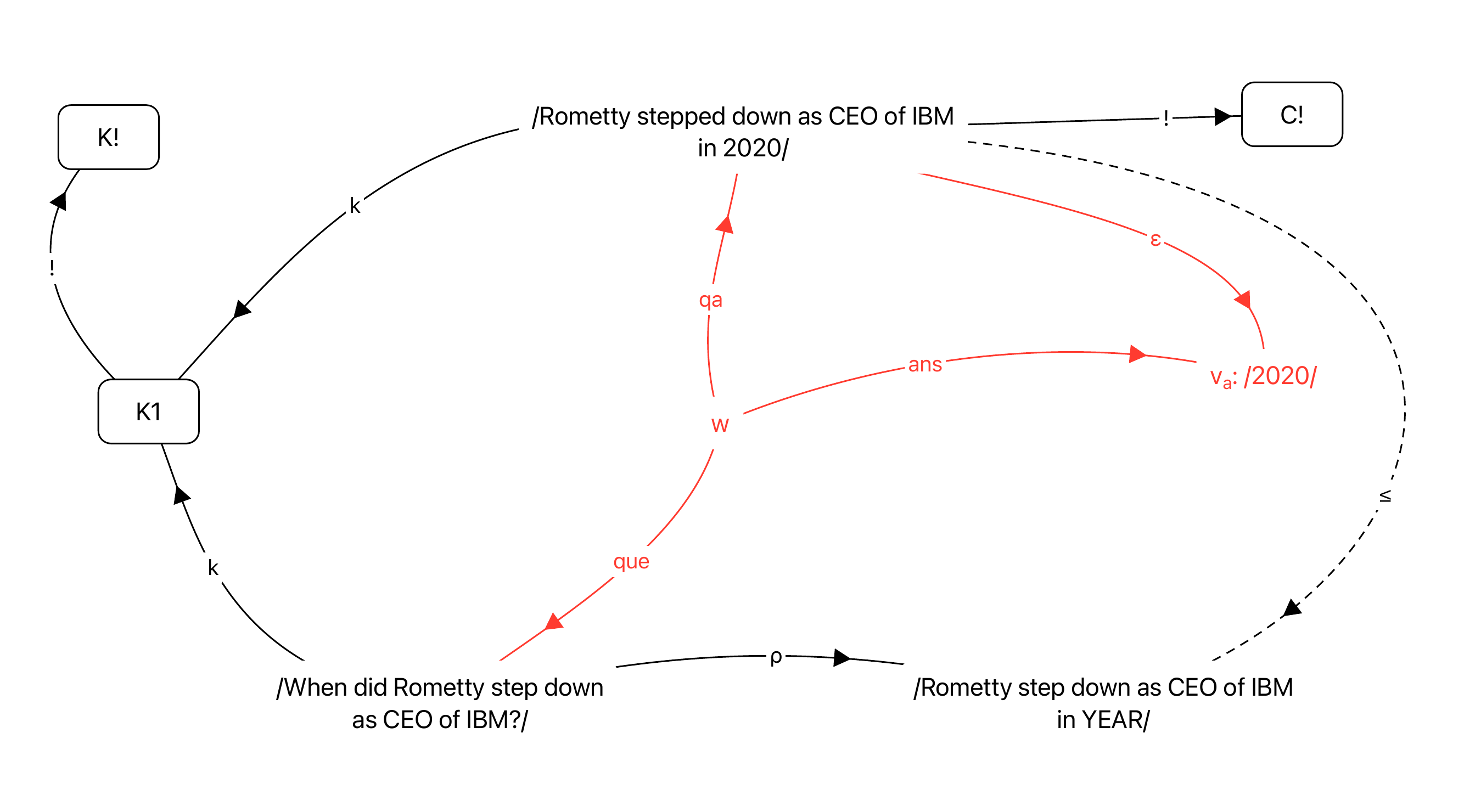}
  \caption{Step 9: a complete answer witness in scope \(K1\). The source has been accepted through its sentence analysis. The new answer occurrence \(v_a\) carries the bounded year space. The intermediate source-analysis records are omitted; \(\rho\) and \(\epsilon\) abbreviate their complete certified unary applications.}
  \label{fig:journal-L4-answer}
\end{figure}

\medskip\noindent\textbf{Step 9: Extract the answer and record its source.} The question and source already belong to \(\kappa\), and the source satisfies the template comparison. The answer-extraction rule \(r.\!\Lgamma{4}.2\) applies the transformation \(\epsilon\), defined by the specification
\begin{quote}\small
\begin{verbatim}
epsilon:
/- $_ N V PHRASE in (y YEAR) _$/
/+ $_ (y) _$/
\end{verbatim}
\end{quote}
to the actual source \(v_0\), extracting its bounded, annotated year into a fresh occurrence \(v_a\). In the same firing, it creates the certified unary application and the witness \(w\) shown in Figure~\ref{fig:journal-L4-answer}. Its \(\mathrm{que}\)-edge identifies the question \(v_q\), its \(\mathrm{qa}\)-edge identifies the source \(v_0\), and its \(\mathrm{ans}\)-edge identifies the answer \(v_a\). The shared scope supplies the extraction rule's context premises; source acceptance makes the resulting witness count toward the answer set. Acceptance is not a prerequisite for the extraction firing itself.

The answer occurrence is fresh: \(v_a.g=v_y.g\) in this example, but \(v_a\ne v_y\). Thus extracting the answer does not reuse the year occurrence created by the temporal decomposition. Neither the template nor the answer receives a scope edge from the QA rules.

\FloatBarrier

Table~\ref{tab:journal-L4-firings} summarizes this derivation. Its numbering distinguishes individual firings from the grouped states in the figures. The initial scoped insertions are separate from these nine firings.

\begin{table}[!htbp]
\centering\small
\caption{Nine rule firings yielding the temporal answer witness.}
\label{tab:journal-L4-firings}
\begin{tabularx}{\linewidth}{@{}clX@{}}
\toprule
Step & Rule & Additions relevant to the witness\\
\midrule
1 & \(r.\!\Lgamma{4}.\mathrm{scope}.2\) &
  The complete temporal record at \(v_0\), with \(v_1,v_y\);
  \((v_1,\mathrm{k},\kappa)\).\\
2 & \(r.\!\Lgamma{4}.\mathrm{scope}.1\) &
  The complete step-down record at \(v_1\), with \(v_2\);
  \((v_2,\mathrm{k},\kappa)\).\\
3 & \(r.\!\Lgamma{2}.3\) &
  The title predicate record at \(v_2\), with arguments
  Rometty, CEO, IBM.\\
4 & \(r.\!\Lgamma{2}.\mathrm{accept}\) & \((v_2,!,\mathrm{cc})\).\\
5 & \(r.\!\Lgamma{4}.\mathrm{atomic}\) & \((v_y,!,\mathrm{cc})\).\\
6 & \(r.\!\Lgamma{3}.2.1\) & \((v_1,!,\mathrm{cc})\), using \(v_2\).\\
7 & \(r.\!\Lgamma{3}.2.2\) & \((v_0,!,\mathrm{cc})\), using \(v_1,v_y\).\\
8 & \(r.\!\Lgamma{4}.1\) &
  The question-derived template \(v_t\) and its certified unary
  connection from \(v_q\).\\
9 & \(r.\!\Lgamma{4}.2\) &
  The fresh answer \(v_a\), its certified connection from \(v_0\),
  and the witness linking \(v_q,v_0,v_a\).\\
\bottomrule
\end{tabularx}
\end{table}
\FloatBarrier

For the seed graph in this example, the temporal question has no answer in an empty scope. Inserting the source assertion makes it answerable, with the bounded, annotated \emph{2020} as an answer label. This change provides the concrete example for the definition of information below; Appendix~\ref{app:L4-example} verifies the empty-scope claim.

\Needspace{12\baselineskip}
\subsection{Admissible Questions, Answers, and Information}
\label{sec:L4-information}

The set of admissible questions is determined by successful question-to-source applications, independently of sentence acceptance.

\begin{definition}[Admissible questions]
\label{def:journal-L4-questions}
For \(q\in\Sigma_w^+\), let \(g_q=G.\tau_M(\operatorname{Flat}(q))\) and \(H_q=G\boxplus_{\kappa_q}g_q\), using a fresh scope. Put
\[
\mathcal Q_4(G)=
\{q\in\Sigma_w^+:\exists j\quad
 g_q\leq q_j.g,\ 
 \operatorname{SuccCand}_{H_q,\rho_j}(g_q)\ne\varnothing\}.
\]
\end{definition}

\begin{definition}[Answer sets]
\label{def:journal-L4-answers}
Let \(H\) be an admissible extension of the seed graph \(G\), containing a designated scope \(\kappa\). For \(q\in\mathcal Q_4(G)\), form
\[
H[q;\kappa]=H\boxplus_\kappa g_q
\]
with distinguished question occurrence \(v_q\). The set \(\operatorname{Ans}_G(q\mid H,\kappa)\) consists of all gamma-space labels \(v_a.g\) for which some finite \(R_4\)-derivation from \(H[q;\kappa]\) reaches a graph containing a witness \(w\) with
\[
\begin{gathered}
(w,\mathrm{que},v_q),\quad
(w,\mathrm{qa},v_s),\quad
(w,\mathrm{ans},v_a),\\
(v_q,\mathrm{k},\kappa),\quad
(v_s,\mathrm{k},\kappa),\quad
(v_s,!,\mathrm{cc}).
\end{gathered}
\]
\end{definition}

Thus, the source and the inserted question must belong to the same designated scope. The source must have an accepted analysis; the question need only be admissible. Answers are gamma-space labels, so distinct witnesses carrying the same answer label contribute only one element to the answer set.

We define the information added by a sentence as the set of previously unanswerable questions that become answerable after that sentence is added to the context.

\begin{definition}[Information added by a sentence]
\label{def:journal-L4-information}
Let \(s_1,\ldots,s_n,s_{n+1}\in \Lgamma{4}(G)\). Start with the seed and an empty fresh scope \(\kappa\), obtaining \(H_0\), and set
\[
H_i=H_{i-1}\boxplus_\kappa
G.\tau_M(\operatorname{Flat}(s_i))
\qquad(1\leq i\leq n+1).
\]
The information added by \(s_{n+1}\) relative to the preceding sentences is
\[
\mathcal I_G(s_{n+1}\mid s_1,\ldots,s_n)
=\left\{q\in\mathcal Q_4(G):
\begin{array}{l}
\operatorname{Ans}_G(q\mid H_n,\kappa)=\varnothing,\\
\operatorname{Ans}_G(q\mid H_{n+1},\kappa)\ne\varnothing
\end{array}\right\}.
\]
\end{definition}

An additional answer to an already answerable question does not add that question to this information set.


\FloatBarrier

%% file: sections/15_implication_context.tex
\Needspace{18\baselineskip}
\section{Implication and Contextual Reconstruction}
\label{sec:implication-context}

\subsection{Link between Reversible Compression and Logic}

In the previous section, we saw that the mechanisms introduced here apply not only to syntax but also to something traditionally considered part of semantics: question-answering. In this section, we blur this separation between syntax and semantics even further. In fact, within the approach developed here, parts of logic can, and must, be treated using a similar mechanism. Consider some knowledge scope containing the following sentence:

\begin{quote}
\textit{(A) Rometty was CEO of IBM}
\end{quote}

In the context of that knowledge, consider the analysis of

\begin{quote}
\textit{(B) Rometty was named executive chairman}
\end{quote}

For this example, we take the following sentence (C) as the intended expansion of (B):

\begin{quote}
\textit{(C) Rometty was named executive chairman of IBM}
\end{quote}

This sentence could, for instance, belong to a language of type \(\Lgamma{2}\). In this section, we need to break the analysis of (B) into two parts:

\begin{itemize}

\item Together with a stored implication relating company titles to employment, sentence (A) yields the contextual proposition that Rometty worked for IBM. Applying this implication is an instance of modus ponens.

\item Given this derived contextual proposition, sentence (B) can be analyzed by reconstructing it as (C).

\end{itemize}

In this approach, parts of logic, such as modus ponens, are therefore incorporated into the modeling of language. This suggests that logical knowledge could be learned within the same framework as syntactic knowledge, extending the learning perspective introduced for \(\Lgamma{1}\). Here, however, the implication records are model data, while the rules implementing modus ponens are fixed.

\subsection{The Implication Seed}
\label{sec:implication-seed}

In this subsection, we show how implication can be represented using the same model graphs and rewriting-rule mechanism. In the next subsection, we will describe how it fits within the overall modelization of language.

Before we start, we need a few drawing conventions to keep the graphs readable:

\noindent\textbf{Drawing convention.}
From this section onward, figures may display only the portion of the model graph that is relevant to the construction being discussed. Vertices and edges determined unambiguously by the preceding sections remain part of the full graph and of the corresponding rewriting rules even when they are not drawn.

In particular, when an implication is applied within a knowledge scope $\kappa$, the full graph contains the unique vertex labeled $K!$, the typing edge from $\kappa$ to $K!$, the $\mathrm{k}$-edge from the antecedent sentence occurrence to $\kappa$, and the $\mathrm{k}$-edge from the inferred consequent proposition to the same scope. The corresponding rule explicitly matches and adds these edges; their omission from a figure is only a drawing abbreviation and does not make scope propagation automatic.

Let us start by seeing how the following implication:

\[
P_{\mathrm{TITLE}}(\mathrm{PERSON},\mathrm{TITLE},\mathrm{COMP})
\implies
P_{\mathrm{WORK}}(\mathrm{PERSON},\mathrm{COMP}).
\]
is represented. 

\begin{figure}[!htbp]
\centering
\includegraphics[width=0.90\linewidth]{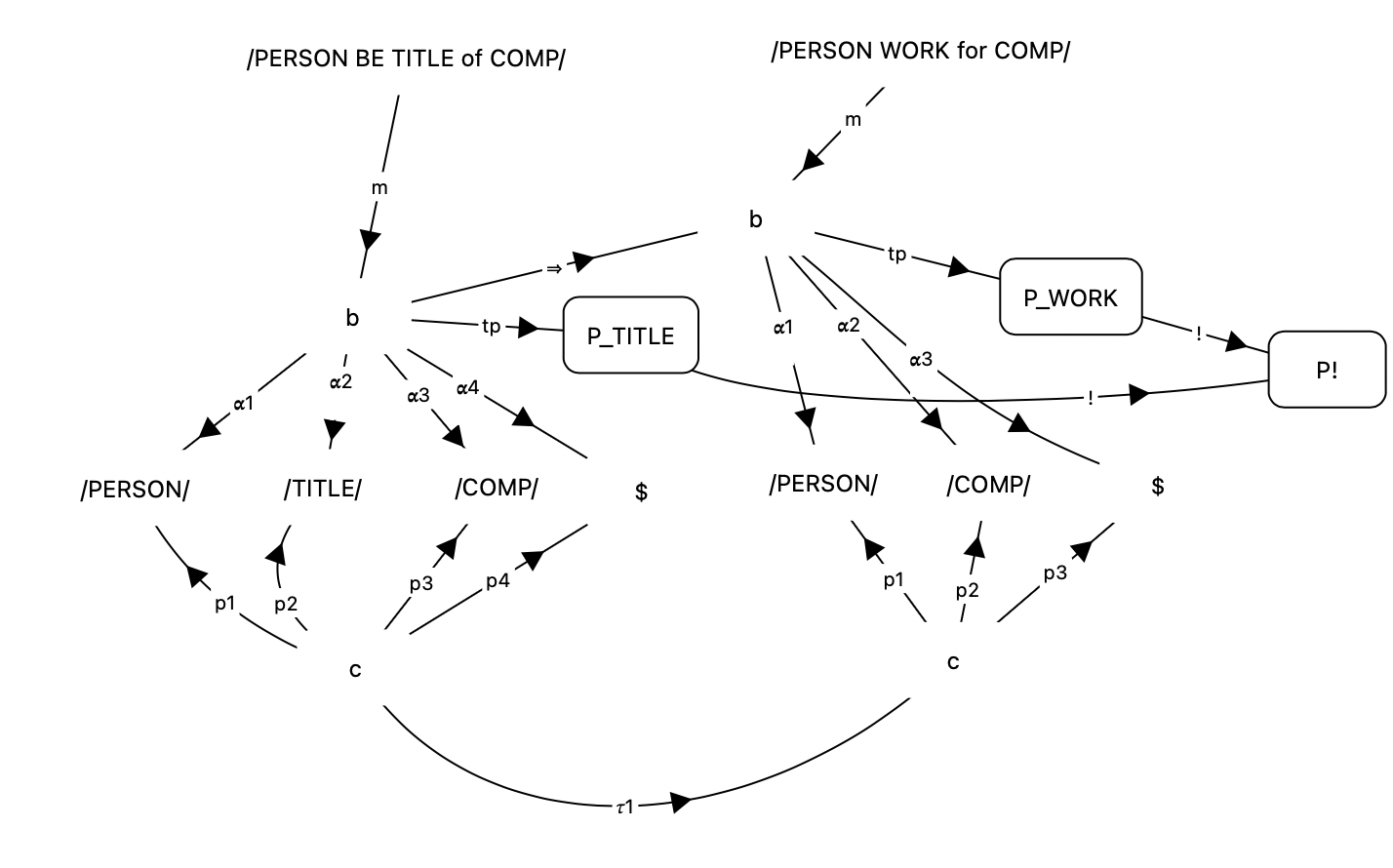}
\caption{Implication/modus ponens seed.}
\label{fig:journal-imply-seed}
\end{figure}

Figure~\ref{fig:journal-imply-seed} shows a seed graph representing that very implication. The general idea is that any instantiation of this implication to particular sentences can be processed with rewriting rules applied to this type of graph. This graph can be decomposed into two parts: (1) the structural part representing the fact that there is an implication and (2) a rewriting transformation $\tau_1$ of arity \((3,2)\), mapping the antecedent's ordered argument tuple to the consequent's argument tuple by retaining the person and company components. The projection edges, including the terminal projections to $\$$, make the input and output arities explicit. The two rule schemata below describe how this stored implication record applies to a concrete antecedent analysis.

\FloatBarrier

\subsection{Applying the Stored Implication}
\label{sec:implication-rules}

In this section, we follow a concrete example to see how an implication is instantiated using the seed graph from the previous subsection and the rewriting rules. We compute the example in four stages: insert the sentence, analyze its predicate and arguments, transform the argument tuple, and construct the final proposition. The two implication-specific rule schemata are presented together after this walkthrough.

\paragraph{Stage 1: Insert the antecedent.}
Let $s$ be the sentence \emph{Rometty was CEO of IBM}, and put
\[
g_s
=
G_{\mathrm{seed}}.\tau_M
\bigl(\operatorname{Flat}(s)\bigr).
\]
For a designated knowledge scope $\kappa$, perform the scoped insertion of Definition~\ref{def:journal-L4-insertion}:
\[
H_s
=
G_{\mathrm{seed}}\boxplus_{\kappa}g_s.
\]
The insertion creates a distinguished fresh antecedent occurrence $v_s$. Its gamma-space label satisfies
\[
g_s\leq g_A,
\]
where $g_A$ is the gamma-space label of the antecedent pattern \emph{PERSON BE TITLE of COMP}. This is an order comparison between gamma-space labels, not an h-edge. The scope vertices and edges associated with $v_s$ are omitted, following the drawing convention above.

\begin{figure}[!htbp]
\centering
\includegraphics[width=\linewidth]{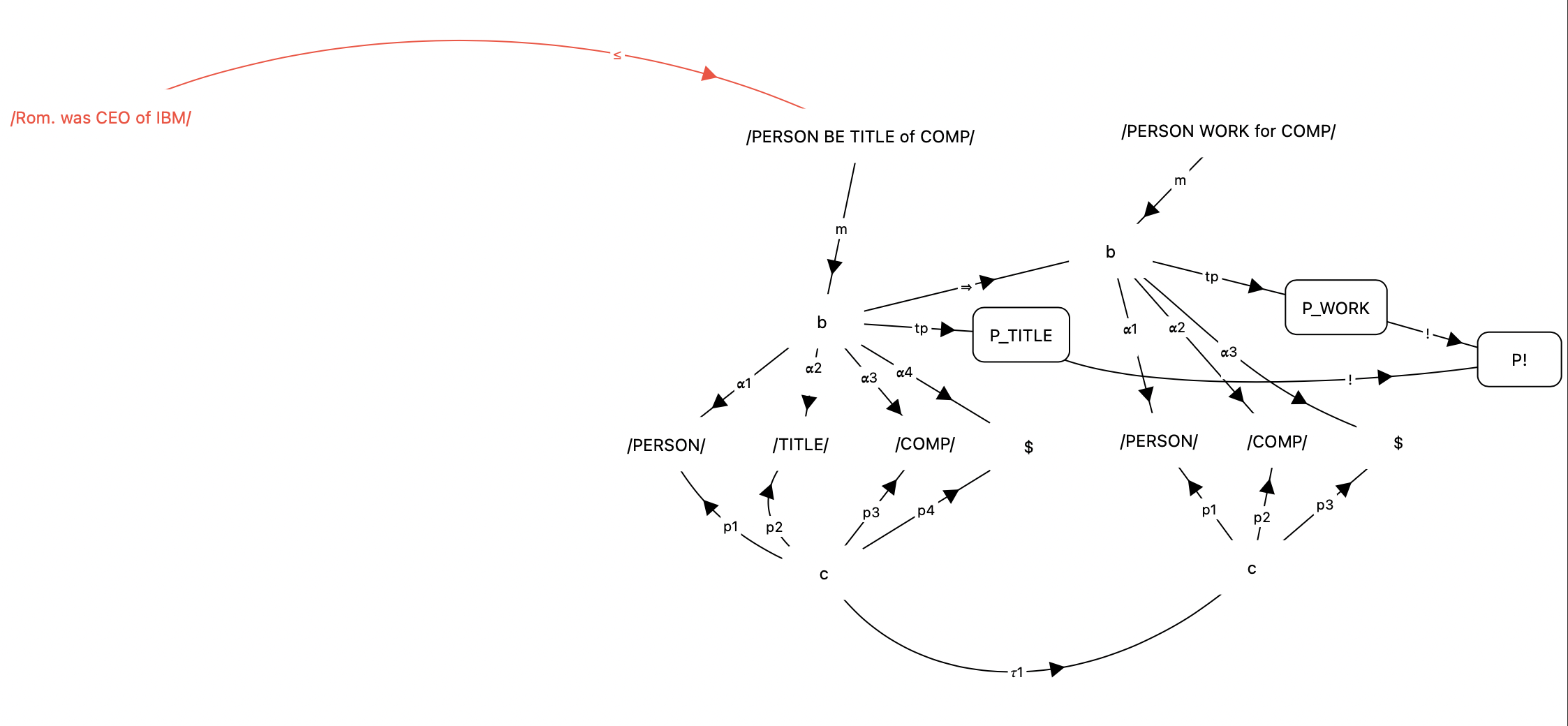}
\caption{Inserting the concrete antecedent before predicate analysis.}
\label{fig:journal-imply-insertion}
\end{figure}

Figure~\ref{fig:journal-imply-insertion} shows this initial state. The concrete occurrence is compatible with the antecedent pattern, but it does not yet have a predicate--argument analysis.

\FloatBarrier

\begin{figure}[!htbp]
\centering
\includegraphics[width=\linewidth]{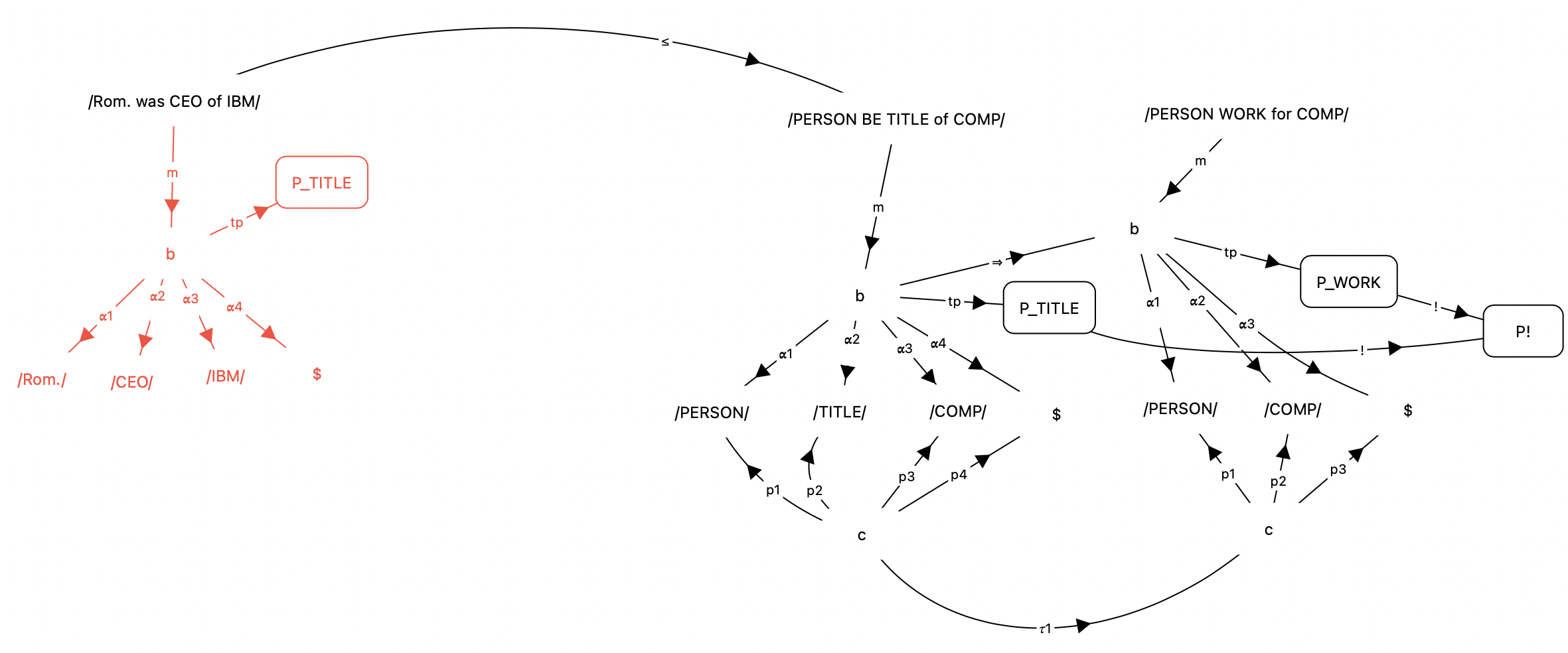}
\caption{Inherited $P_{\mathrm{TITLE}}$ analysis of the concrete antecedent.}
\label{fig:journal-imply-antecedent}
\end{figure}

\paragraph{Stage 2: Analyze the antecedent.}
Figure~\ref{fig:journal-imply-antecedent} shows a successful application of the inherited rule $r.\!\Lgamma{2}.3$ to the antecedent occurrence $v_s$. The resulting predicate--argument analysis node has ordered argument edges to \emph{Rometty}, \emph{CEO}, and \emph{IBM}, a terminal argument edge to $\$$, and a $\mathrm{tp}$ edge to the predicate-class vertex $P_{\mathrm{TITLE}}$. This completed $P_{\mathrm{TITLE}}$ analysis is the concrete antecedent analysis used by the implication rules.

\FloatBarrier

\begin{figure}[!htbp]
\centering
\includegraphics[width=\linewidth]{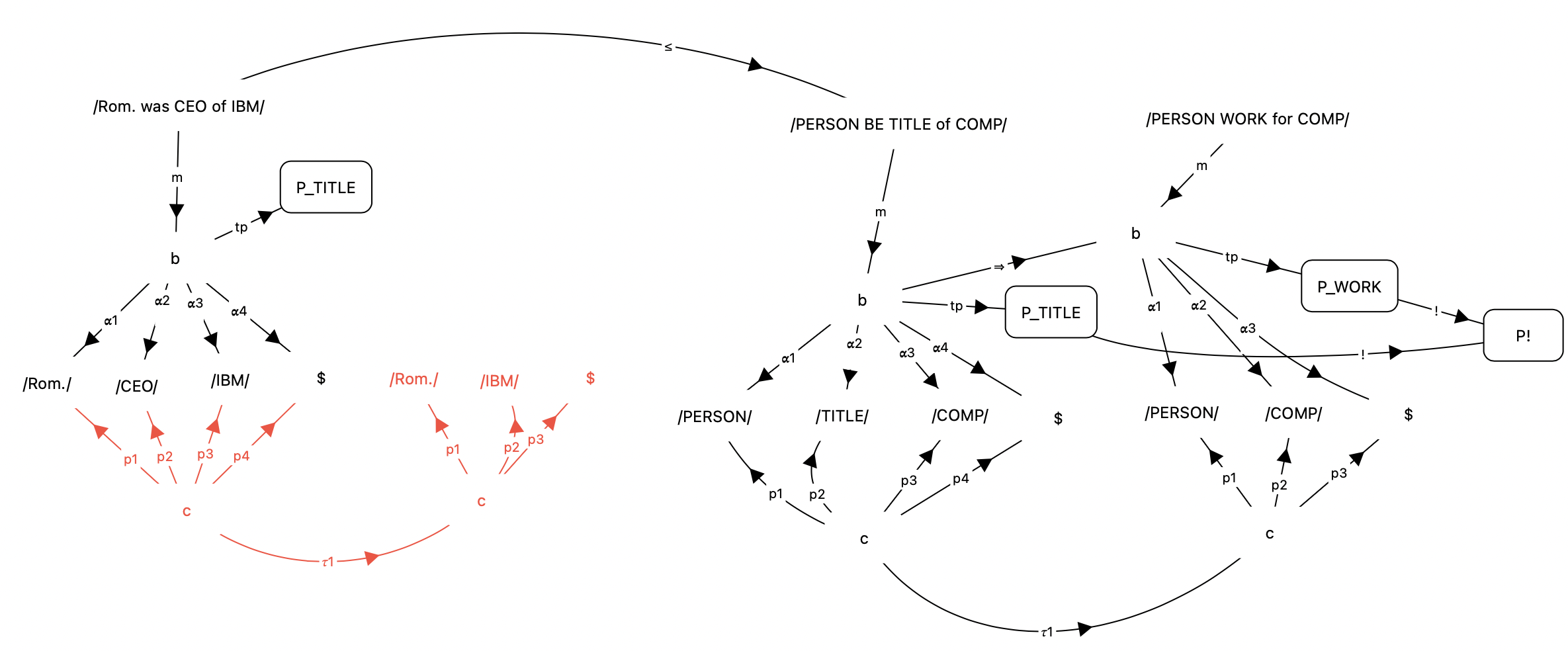}
\caption{Successful application of the stored argument transformation $\tau_1$.}
\label{fig:journal-imply-tuple}
\end{figure}

\begin{figure}[!htbp]
\centering
\includegraphics[width=\linewidth]{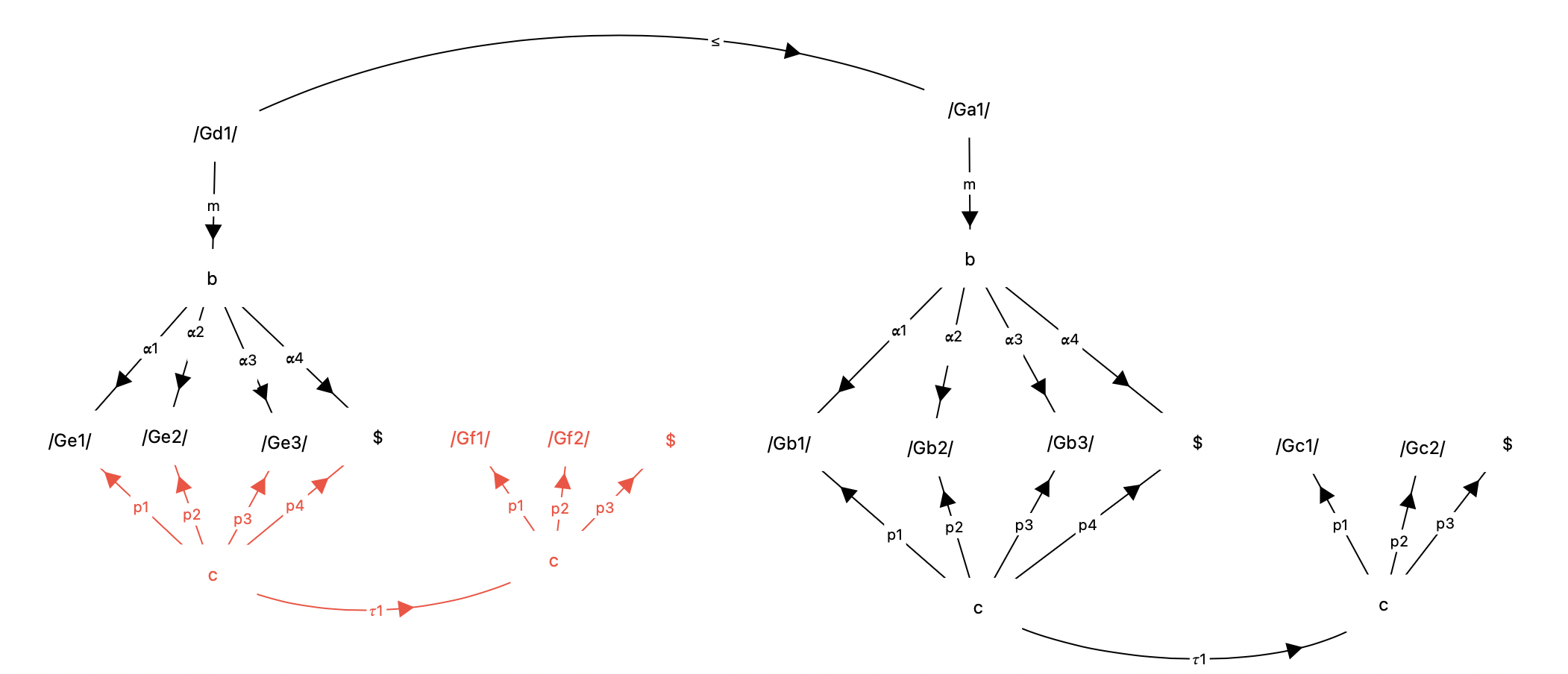}
\caption{Rule $r.\!\Lgamma{5}.1(3,2)$: propagating the stored argument transformation.}
\label{fig:journal-imply-rule1}
\end{figure}

\paragraph{Stage 3: Transform the argument tuple.}
Figure~\ref{fig:journal-imply-tuple} shows the first implication-specific computation, performed by $r.\!\Lgamma{5}.1(3,2)$ (Figure~\ref{fig:journal-imply-rule1}). The order comparison between the concrete sentence and the antecedent pattern, together with the completed $P_{\mathrm{TITLE}}$ analysis, identifies the stored implication record as compatible. The rule then evaluates $\tau_1$ on the ordered concrete argument tuple
\[
(/Rom./,/CEO/,/IBM/).
\]
This computation is conditional: each distinct successful candidate, after componentwise postprocessing by $G_{\mathrm{seed}}.\tau_M$, produces a separate rule branch. In this example, the successful output tuple is
\[
(/Rom./,/IBM/),
\]
which is the tuple displayed in the figure. If no successful candidate exists, the rule does not fire. Thus, the whole-sentence order comparison selects a compatible implication record but does not by itself guarantee that $\tau_1$ succeeds on the concrete argument tuple.

\FloatBarrier

\begin{figure}[!htbp]
\centering
\includegraphics[width=\linewidth]{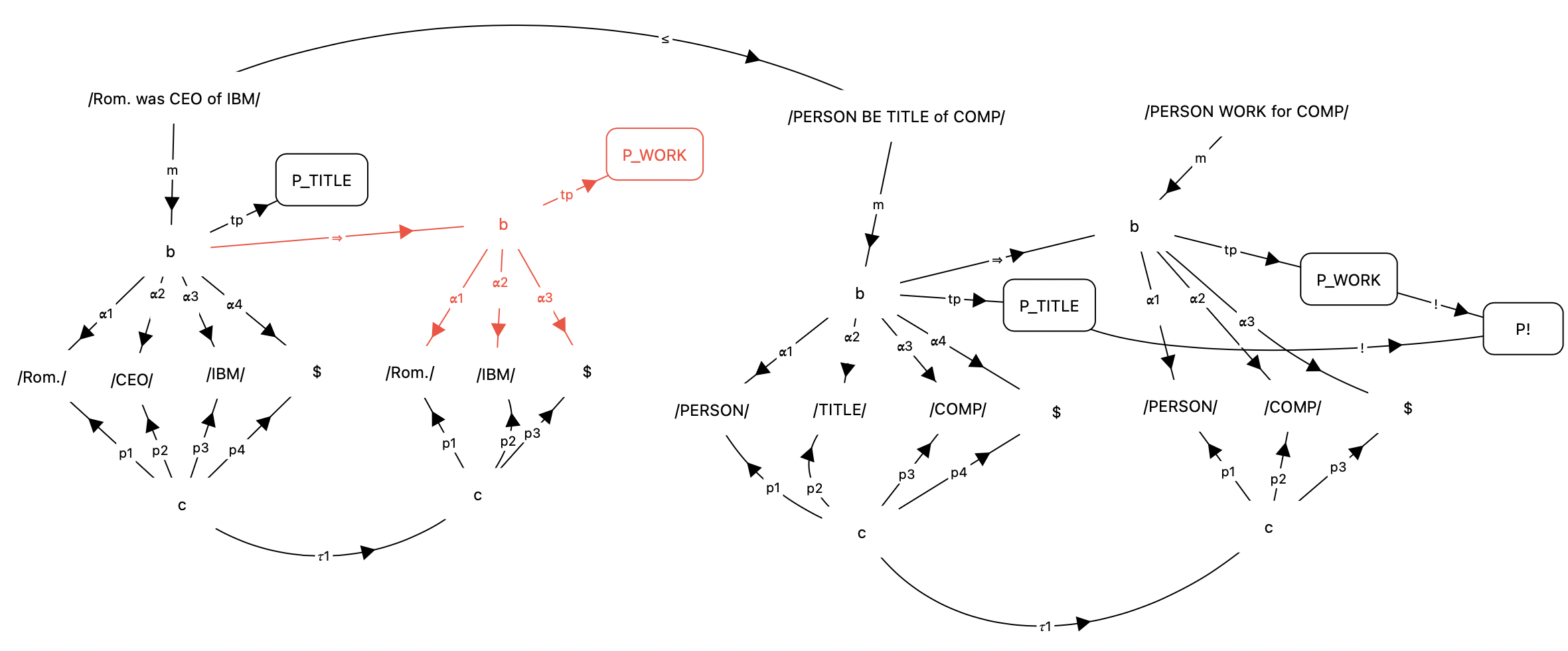}
\caption{Materializing the scoped consequent proposition.}
\label{fig:journal-imply-consequent}
\end{figure}

\begin{figure}[!htbp]
\centering
\includegraphics[width=\linewidth]{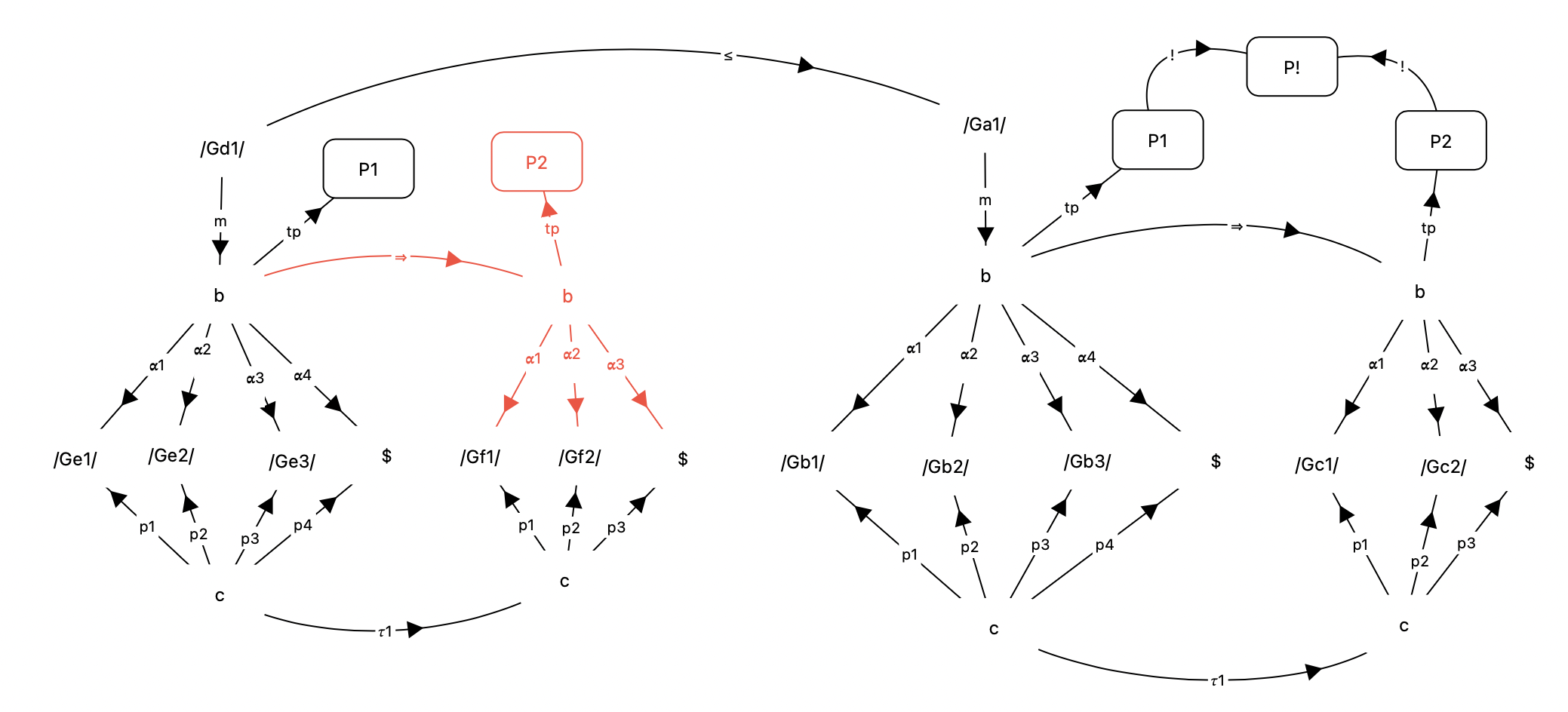}
\caption{Rule $r.\!\Lgamma{5}.2(3,2)$: materializing the scoped consequent proposition.}
\label{fig:journal-imply-rule2}
\end{figure}

\paragraph{Stage 4: Construct the consequent proposition.}
Figure~\ref{fig:journal-imply-consequent} shows the second implication-specific stage, performed by $r.\!\Lgamma{5}.2(3,2)$ (Figure~\ref{fig:journal-imply-rule2}). Using the successful output tuple
\[
(/Rom./,/IBM/),
\]
the rule materializes a consequent predicate--argument analysis node with ordered argument edges to \emph{Rometty} and \emph{IBM}, a terminal argument edge to $\$$, and a $\mathrm{tp}$ edge to $P_{\mathrm{WORK}}$. It also adds an implication edge from the concrete $P_{\mathrm{TITLE}}$ analysis to this new consequent node.

Under the drawing convention above, the full graph also contains an explicit $\mathrm{k}$-edge from the consequent node to the same knowledge scope $\kappa$ as the antecedent sentence occurrence. The rule does not construct a surface-sentence gamma-space occurrence; it constructs the inferred proposition
\[
P_{\mathrm{WORK}}(\mbox{\em Rometty},\mbox{\em IBM}).
\]

\FloatBarrier

\paragraph{The two implication rules.}
The following schemata formalize the two implication-specific stages just illustrated.

Figure~\ref{fig:journal-imply-rule1} defines the rule schema $r.\!\Lgamma{5}.1(m,n)$ by showing the case $(m,n)=(3,2)$. The rule matches a seed implication record whose stored argument transformation has arity $(m,n)$, together with a concrete occurrence below the antecedent pattern and its completed $m$-argument predicate analysis. It then conditionally evaluates the stored transformation on the concrete ordered argument tuple.

For every distinct successful $n$-component output tuple, after componentwise postprocessing by the main transformation, the rule creates a separate branch and materializes the output components, their ordered tuple container and projection edges, and the certified transformation edge from the concrete input tuple. If no successful output tuple exists, the rule does not fire. This rule constructs the transformed argument tuple; it does not yet construct the consequent predicate--argument proposition.

\FloatBarrier

Figure~\ref{fig:journal-imply-rule2} defines the rule schema $r.\!\Lgamma{5}.2(m,n)$ by showing the case $(m,n)=(3,2)$. The rule matches the same seed implication record and concrete antecedent analysis as $r.\!\Lgamma{5}.1(m,n)$, together with one successful ordered output tuple already materialized by that rule. It then constructs a consequent predicate--argument analysis node with ordered argument edges to the $n$ output components, a terminal argument edge to $\$$, a $\mathrm{tp}$ edge to the consequent predicate-class vertex, and an implication edge from the concrete antecedent analysis.

As specified by the drawing convention, the full rule also matches the $\mathrm{k}$-edge placing the antecedent sentence occurrence in a knowledge scope $\kappa$ and adds a $\mathrm{k}$-edge placing the consequent proposition in that same scope. The rule does not reevaluate the stored transformation and does not construct a surface-sentence gamma-space occurrence. Distinct successful output tuples produced by $r.\!\Lgamma{5}.1(m,n)$ may therefore yield distinct consequent propositions. If $r.\!\Lgamma{5}.1(m,n)$ produces no successful output tuple, this rule has no corresponding match.

\FloatBarrier

The inferred WORK proposition supplies the kind of contextual information used in the next example: it associates Rometty with IBM even when the company is omitted from a subsequent sentence.

The two rule schemata described here provide the implication component used to construct languages of type $\Lgamma{5}$. They do not by themselves define $\Lgamma{5}$ as a whole. The remainder of this section develops contextual deletion and reconstruction. Section~\ref{sec:syntactic-model-extension} then derives additional syntactic records by propagating deletion across sentence patterns, and Section~\ref{sec:L5-contextual-reconstruction} combines these mechanisms in a complete sentence analysis.

\FloatBarrier

\Needspace{18\baselineskip}
\subsection{Compression through Deletions and Reductions}
\label{sec:contextual-deletion}

In 1977, Abraham Lempel and Jacob Ziv (\citeyear{lempel1977lz77}) published the lossless data-compression algorithm now known as LZ77.

The general idea is that texts tend to reuse character sequences, so when a sequence appears a second time, rather than encoding the whole sequence, one encodes a pointer back to its first occurrence.

We can formalize natural language in ways that allow past information to support contextually reversible compression. 

Natural language uses past information in ways much more complex than the simple LZ77 algorithm. Compression involves changes of shape and uses past information that may have a very different shape than the compressed sentence.

This is partially related to what Zellig Harris called zeroing, namely reducing sequences to the empty string.

\par
Here are a few examples in which the zeroing is a compression derived by sentence-level syntactic rules only:

\begin{itemize}

\item \textbf{Repeated subject in conjoined clauses}\\ John left and $\varepsilon$ took the keys.

\item \textbf{Recoverable arguments of verbs}\\ He already ate $\varepsilon$. \quad (understood as {\em something})

\item \textbf{Elliptic deletion in questions}\\ Who did you see $\varepsilon$? \quad (the object position after {\em see} is zeroed)

\item \textbf{Reduced relatives}\\ the book $\varepsilon$ written by Harris \quad ({\em that was} is zeroed)

\end{itemize}

\par
\Needspace{3\baselineskip}
In our case, {\em zeroing} or {\em reduction} can happen because of information known to the speaker and assumed to be known to the listener.

This information can be the current sentence, a previous sentence, or some more general shared knowledge expressible using language. In addition, this compression need not be a complete deletion, or zeroing; natural language provides a range of ways to compress information.

\par
Consider a sentence referring to {\em President H.W. Bush}; based on context and past information, progressively reduced forms can refer to the same person: {\em President Bush}, {\em the president}, {\em he/him/who}, or complete deletion $\varepsilon$.

In other words, natural language is astonishingly flexible in how it can compress information based on what came before.

\par
These mechanisms allow natural language to use shared context efficiently.

\begin{figure}[!htbp]
\centering
\includegraphics[width=0.62\linewidth]{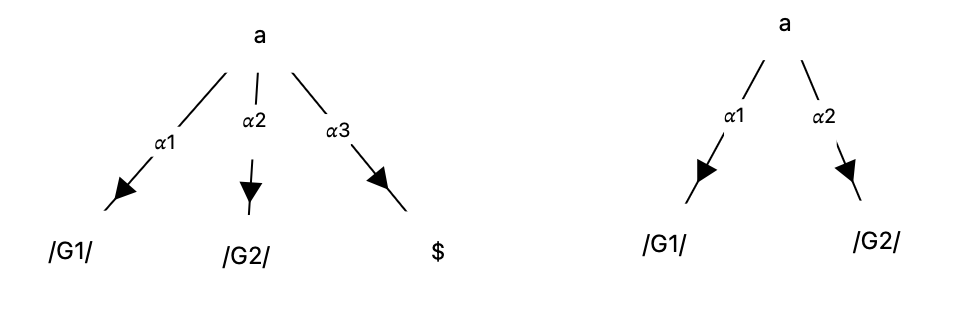}
\caption{Abbreviation: \$ vertices are implicit.}
\label{fig:journal-deletion-dollar}
\end{figure}

Before we make this compression explicit, we need to add two drawing conventions to keep the graphs readable. The first new drawing convention is that of Figure~\ref{fig:journal-deletion-dollar}. Subgraphs similar to the subgraph on the left will be drawn without the vertex labeled $\$$. You can add the vertex back by using the highest $\alpha_i$ or highest $p_i$ from a single source.

The final edge to \(\$\) is also implicit; its label uses the next index after the highest displayed \(\alpha_i\) or \(p_i\) from the same source.

\FloatBarrier

\begin{figure}[!htbp]
\centering
\includegraphics[width=0.78\linewidth]{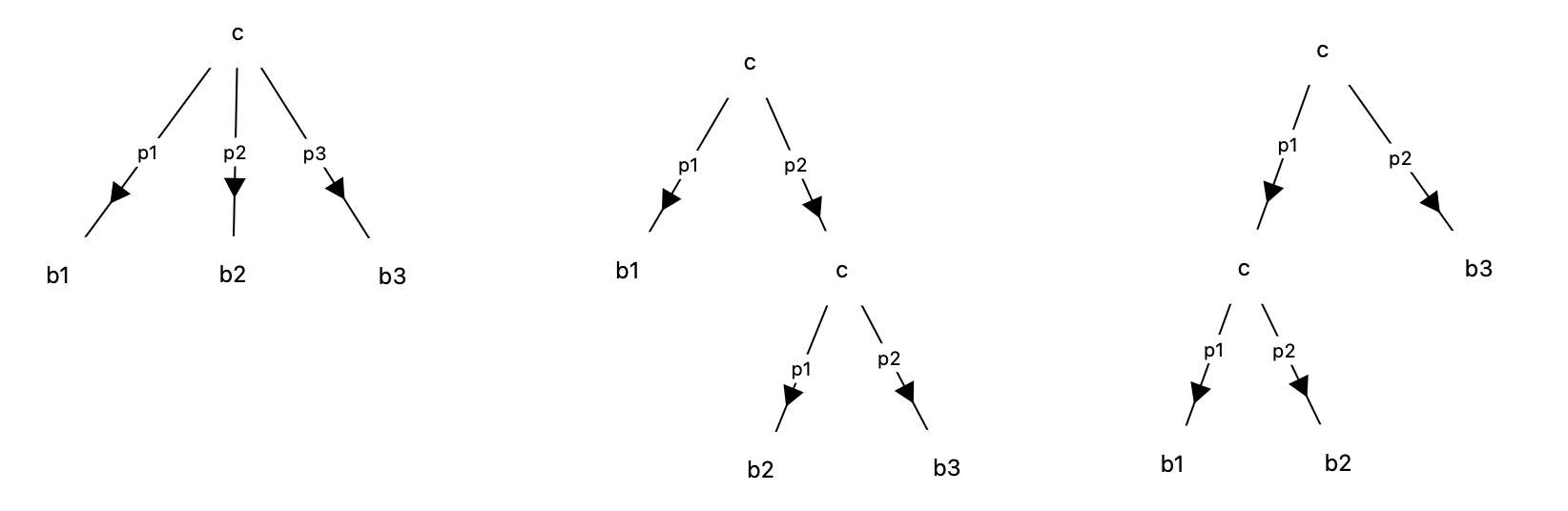}
\caption{Graph drawing convention: displaying projections.}
\label{fig:journal-deletion-projections}
\end{figure}

The second convention is that of Figure~\ref{fig:journal-deletion-projections}. Projections such as the subgraphs on the left will sometimes be drawn as the subgraphs on the right, depending on the context and the order in which rewriting rules are applied.

In these abbreviated drawings, a regrouped projection tree represents the same flat ordered tuple, obtained by reading its gamma-space leaves from left to right; it does not introduce a nested tuple.

\FloatBarrier

\Needspace{12\baselineskip}
\subsection{Contextual Deletion Records and Reconstruction}
\label{sec:deletion-reconstruction}

We will now formalize what it means to erase {\em IBM} from the sentence {\em Rometty is the CEO of IBM} to produce the compressed sentence {\em Rometty is the CEO}. The idea is that the compression is possible as long as it is known that Rometty was working for IBM (we consider this statement only in the context of the formal languages described here, not as a claim that it is true in all circumstances).

\begin{figure}[!htbp]
\centering
\includegraphics[width=0.78\linewidth]{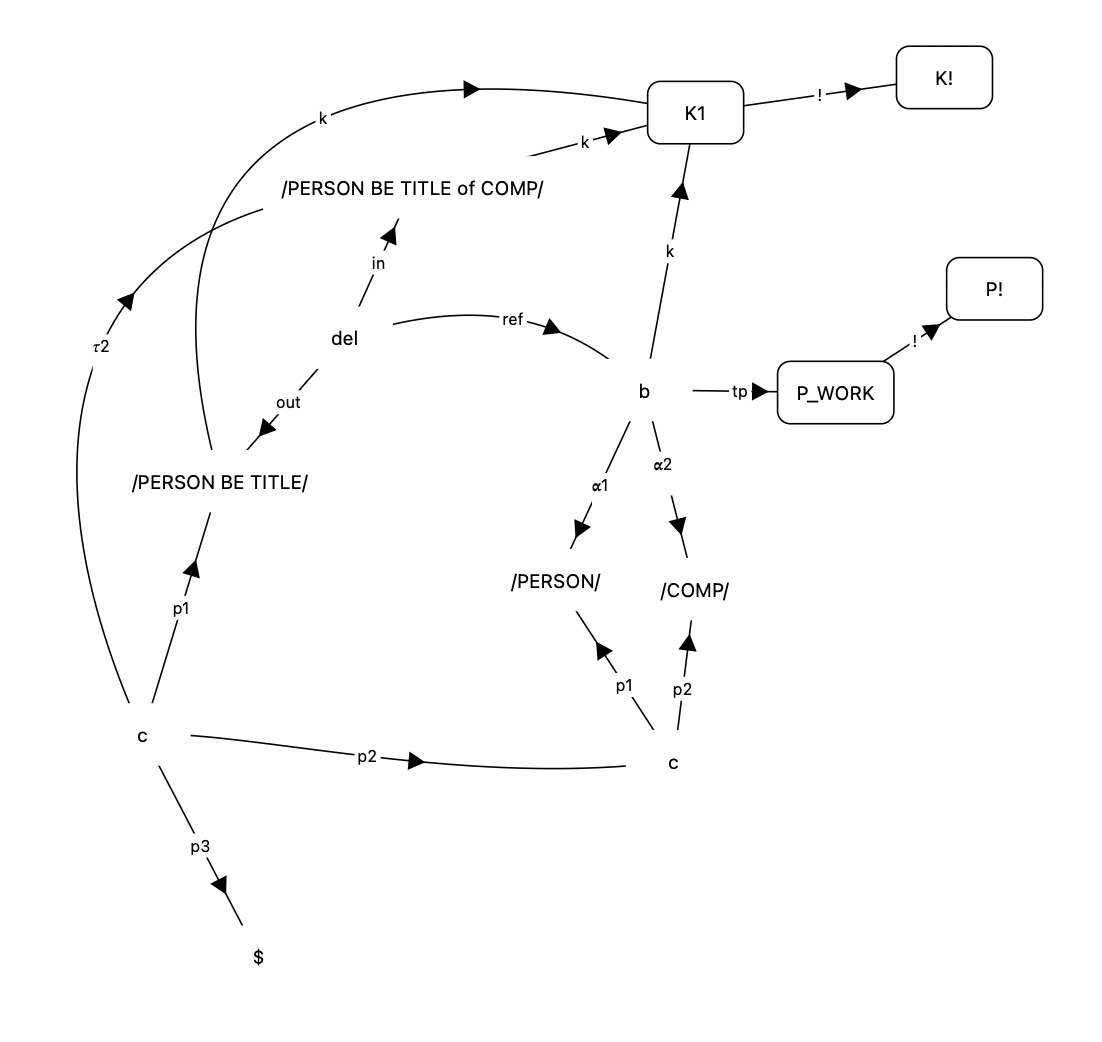}
\caption{Deletion seed graph.}
\label{fig:journal-deletion-seed}
\end{figure}

We start with the seed graph of Figure~\ref{fig:journal-deletion-seed}. The key part of that graph is the subgraph with the vertex labeled {\em del} (for {\em deletion}) at the center.

This vertex has three output edges: (1) {\em in} pointing to the sentence pattern to be compressed, (2) {\em out} pointing to the sentence pattern after compression, and (3) {\em ref} pointing to the reference proposition used to reconstruct a candidate expansion.

The names \emph{in} and \emph{out} follow the direction of compression. The reconstruction will proceed in the other direction: the compressed \emph{out} occurrence and the contextual \emph{ref} proposition supply the information needed to construct an \emph{in} candidate.

All three target vertices belong to the same knowledge scope \(K1\).

Here \(\tau_2\in\mathbb T_{\mathrm{rw}}^{3,1}(\Sigma)\) acts on the flat tuple formed by the compressed sentence and the two arguments of the reference proposition. The transformation requires the subject of the compressed sentence and the first reference argument to have the same projected word sequence; the compressed sentence supplies the subject copied to the output.

\FloatBarrier

\begin{figure}[!htbp]
\centering
\includegraphics[width=\linewidth]{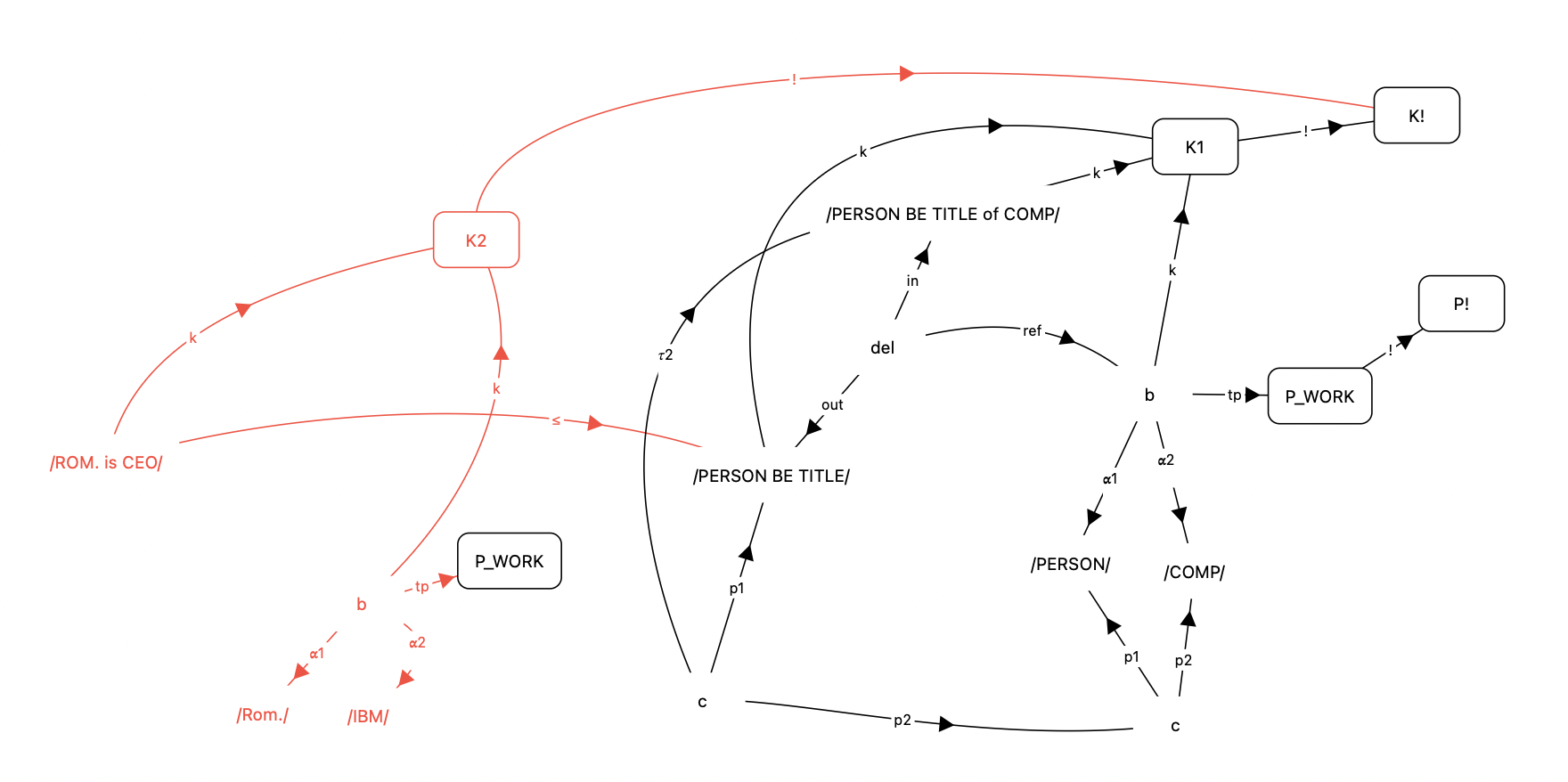}
\caption{The compressed occurrence and its reference proposition in a common scope.}
\label{fig:journal-deletion-context}
\end{figure}

\paragraph{Stage 1: Identify the compressed occurrence and its context.}
Now let the current model graph contain the concrete compressed sentence \emph{Rometty is the CEO} and the reference proposition \(P_{\mathrm{WORK}}(\mathrm{Rometty},\mathrm{IBM})\). This is the kind of contextual proposition derived by implication in Section~\ref{sec:implication-rules}. Each occurrence has a \(k\)-edge to the same vertex \(K2\), placing them in the same knowledge scope. These occurrences instantiate, but are distinct from, the seed patterns. Figure~\ref{fig:journal-deletion-context} shows this available context before any expanded candidate has been constructed.

\FloatBarrier

\begin{figure}[!htbp]
\centering
\includegraphics[width=\linewidth]{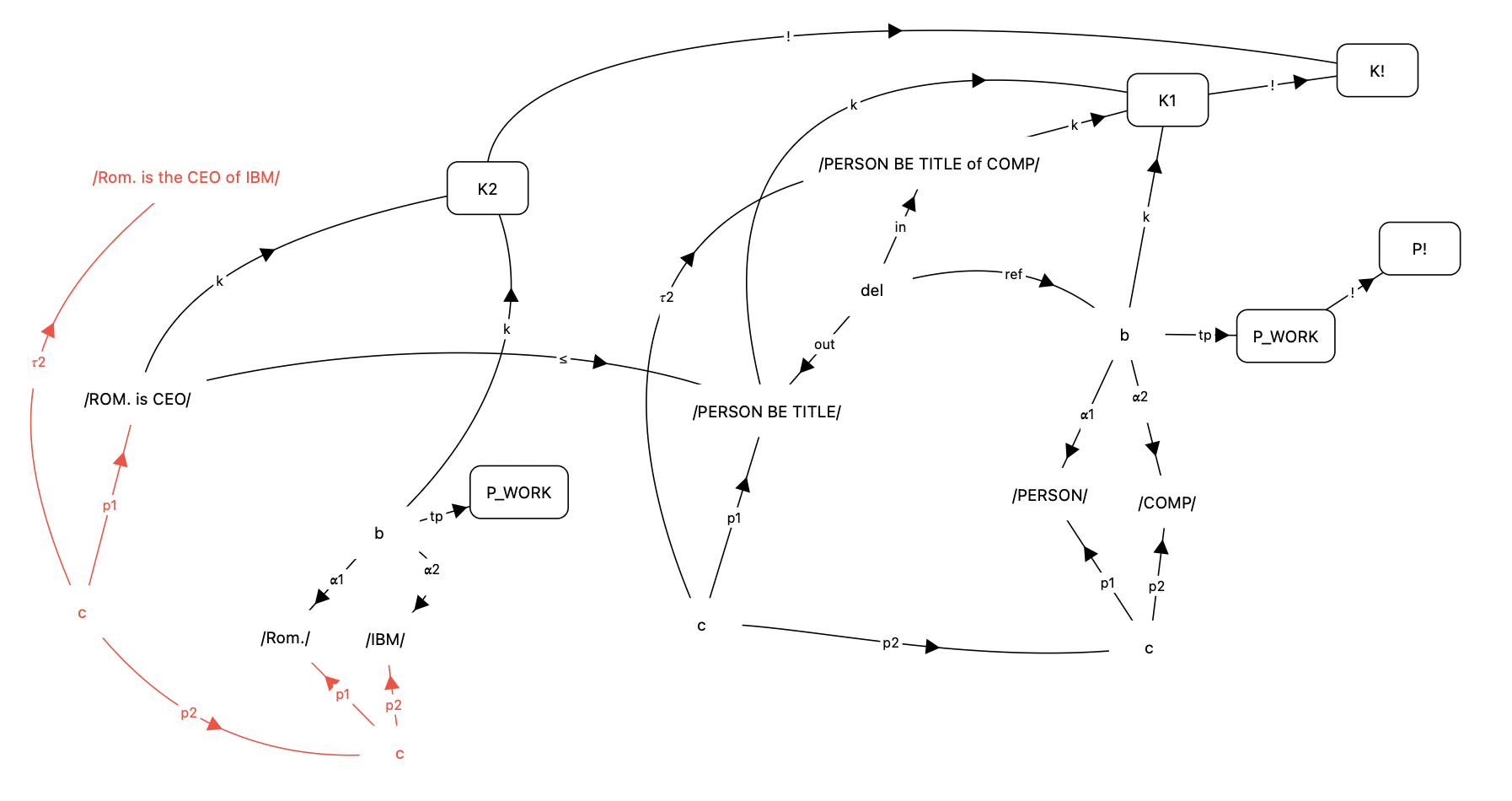}
\caption{Applying $\tau_2$ to reconstruct the expanded sentence.}
\label{fig:journal-deletion-expansion}
\end{figure}

\paragraph{Stage 2: Reconstruct an expanded candidate.}
To produce Figure~\ref{fig:journal-deletion-expansion}, a rewriting rule matches the relevant {\em del} seed structure and applies \(\tau_2\) to the flat tuple formed from the compressed sentence and the reference proposition's two arguments. In this example, the three input components carry the gamma-space labels for \emph{Rometty is the CEO}, \emph{Rometty}, and \emph{IBM}, in that order. The last two components come from the WORK proposition, with the subject agreement required by \(\tau_2\).

The rule creates one branch for each distinct nonempty candidate that remains defined and nonempty after \(G.\tau_M\) is applied to its output component. The displayed branch produces {\em Rometty is the CEO of IBM} and places it explicitly in \(K2\); if there is no successful candidate, the rule does not fire.

\FloatBarrier

\begin{figure}[!htbp]
\centering
\includegraphics[width=\linewidth]{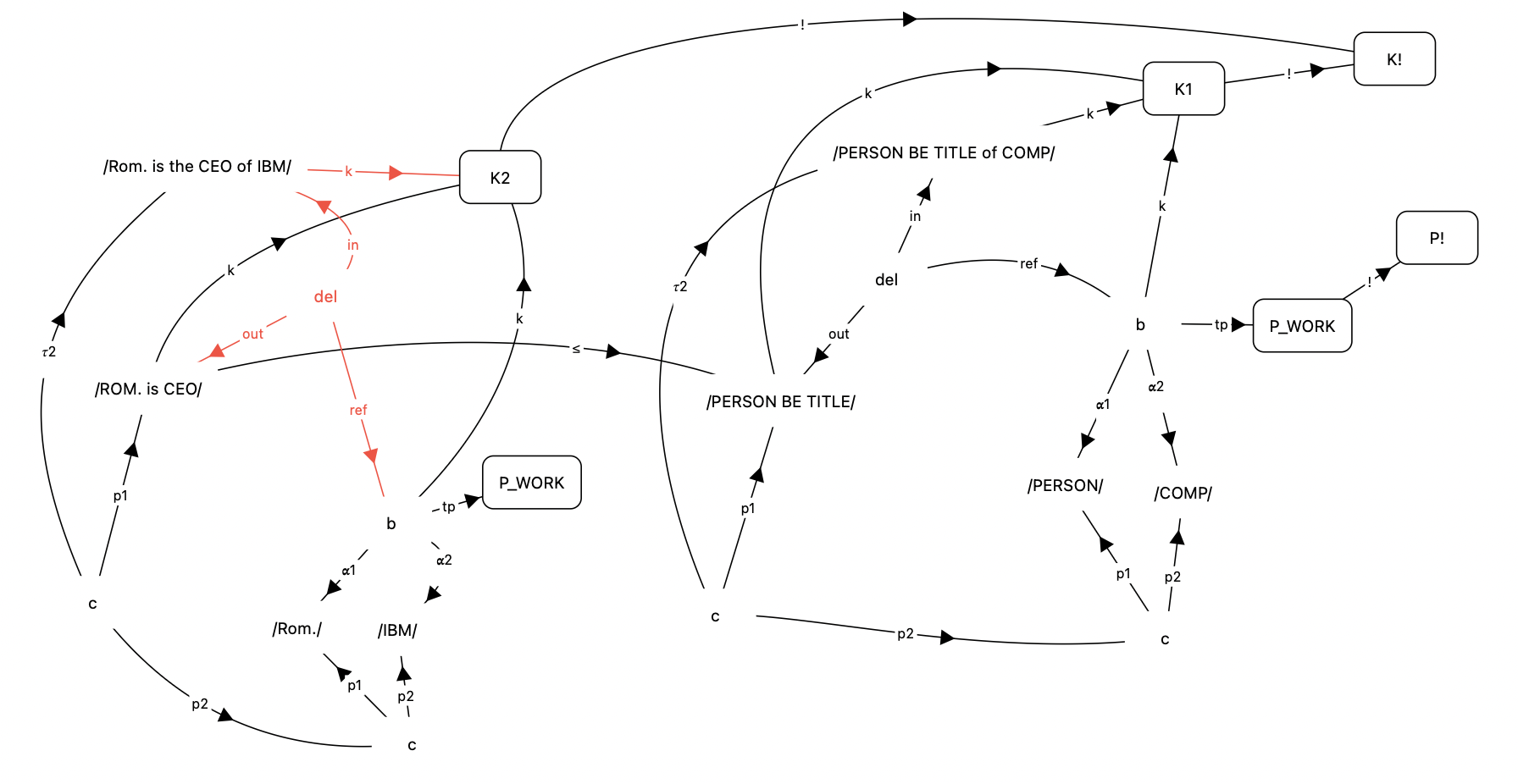}
\caption{Materializing a concrete deletion record.}
\label{fig:journal-deletion-record}
\end{figure}

\paragraph{Stage 3: Record the reconstruction and its context.}
Figure~\ref{fig:journal-deletion-record} materializes a concrete {\em del} record. Its {\em in} edge points to the reconstructed expanded sentence, its {\em out} edge to the previously inserted compressed sentence, and its {\em ref} edge to the concrete \(P_{\mathrm{WORK}}(\mathrm{Rometty},\mathrm{IBM})\) proposition. All three targets belong to the same matched knowledge scope. The record relates the three occurrences, but neither sentence has yet been accepted in this walkthrough.

\FloatBarrier

\begin{figure}[!htbp]
\centering
\includegraphics[width=\linewidth]{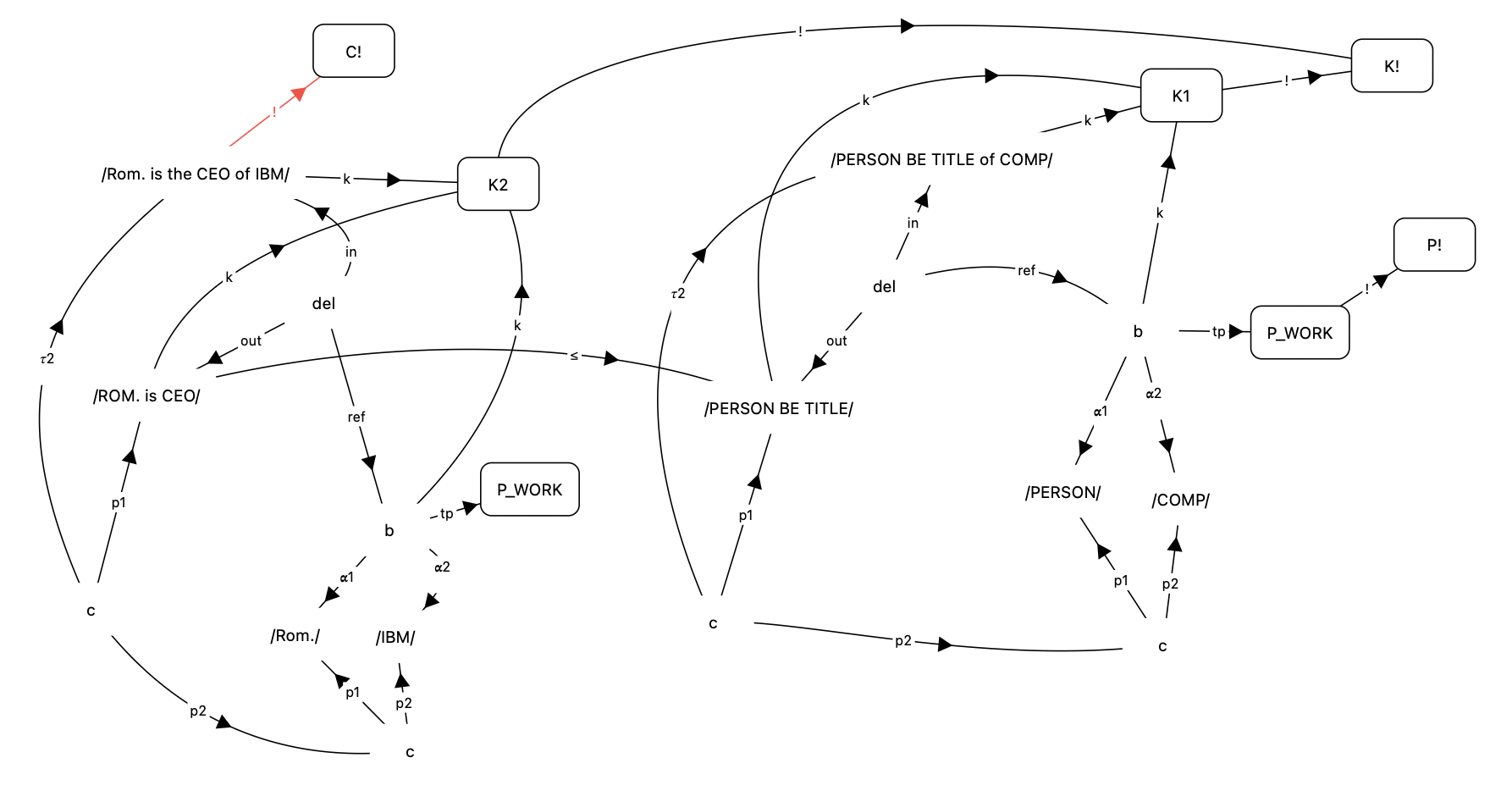}
\caption{Analyzing the reconstructed sentence.}
\label{fig:journal-deletion-analysis}
\end{figure}

\paragraph{Stage 4: Analyze the expanded sentence.}
In Figure~\ref{fig:journal-deletion-analysis}, the inherited analysis rules analyze the reconstructed expanded sentence. The \(!\) edge to \(C!\) is added only if that independent analysis succeeds; generation by \(\tau_2\) alone does not certify the sentence. This illustrated stage summarizes the analysis and acceptance firings, rather than a single rewriting step.

\FloatBarrier

\par\addvspace{\medskipamount}\noindent
\begin{minipage}{\linewidth}
\paragraph{Stage 5: Accept the compressed occurrence.}
Figure~\ref{fig:journal-deletion-acceptance} shows the final rewriting rule. If the {\em in} target of a concrete {\em del} record has a \(!\) edge to \(C!\), the rule adds a \(!\) edge from its {\em out} target, the compressed sentence, to \(C!\). This certifies the compressed occurrence through a successful reconstruction; it does not assert that the expanded and compressed occurrences have the same syntactic analysis.

\par\medskip
\captionsetup{type=figure}
\centering
\includegraphics[width=\linewidth]{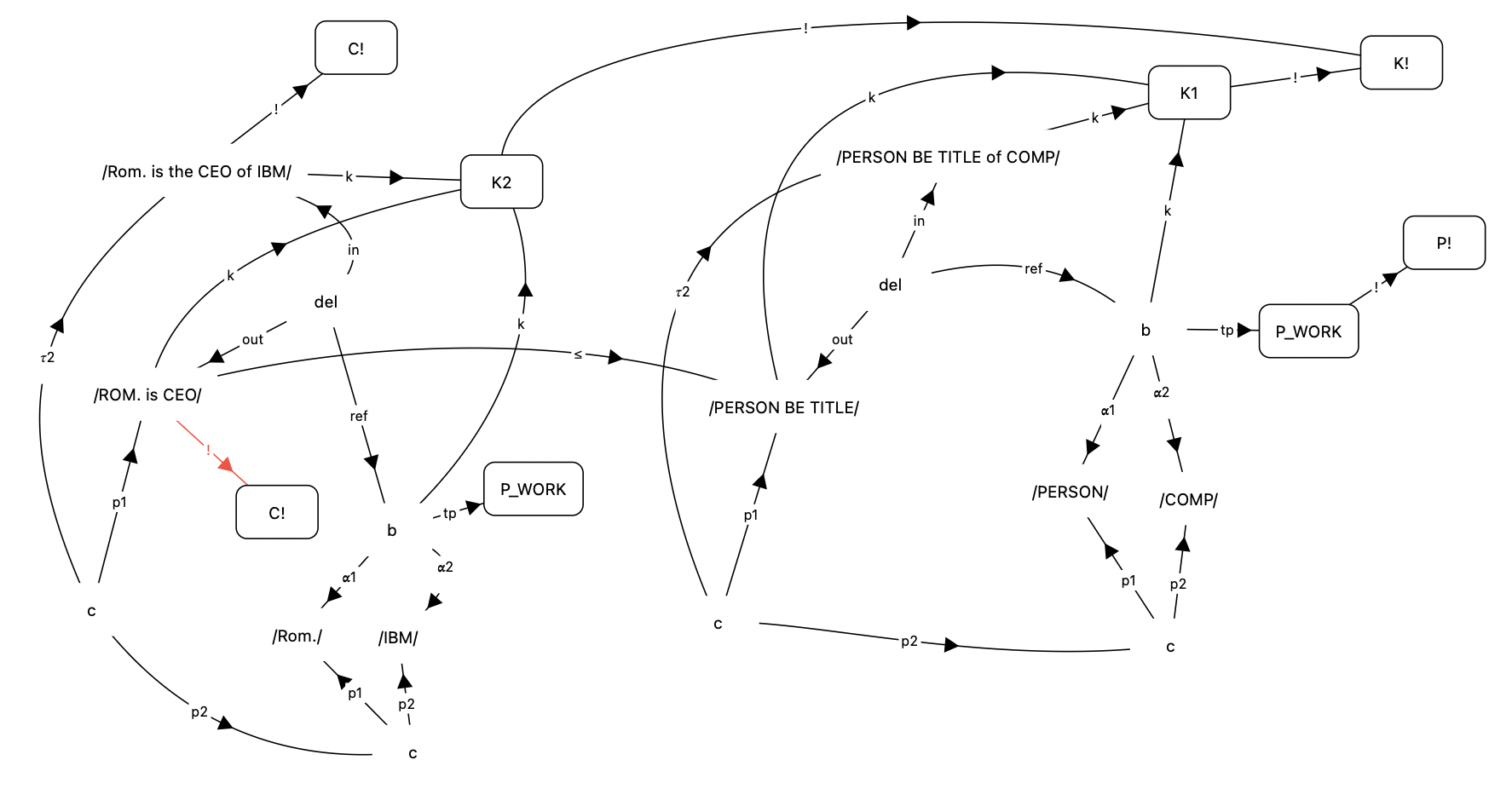}
\caption{Marking the compressed sentence as analyzed.}
\label{fig:journal-deletion-acceptance}
\par
\end{minipage}\par
\FloatBarrier

We have seen how a sentence with implicit deleted information can be analyzed by reconstructing that missing information given context knowledge, a context itself enriched by applying implications to the sentence in the same knowledge scope.

\FloatBarrier

%% file: sections/15a_syntactic_model_extension.tex
\Needspace{18\baselineskip}
\section{Extending the Syntactic Model through Graph Rewriting}
\label{sec:syntactic-model-extension}

In the preceding two sections, we showed that model graphs and graph-rewriting rules provide a common mechanism for at least some aspects of syntax and semantics, thereby blurring the distinction between them. In this section, we extend this common mechanism to the derivation of syntactic records. In the usual presentation of a context-free grammar, the grammar consists of fixed productions, and the language consists of the strings they generate. Here, starting from a fixed seed graph, the same graph-rewriting formalism constructs sentence analyses and derives additional syntactic records in the current model graph. The rewriting rules remain fixed, although the rules constructing records need not be the same individual rules used to analyze sentences. This has consequences for viewing language learning as a machine learning problem: deriving some syntactic records instead of storing them individually may reduce the seed graph's description length. The approach thus provides a common formalism for sentence analysis and extension of the model's syntactic structure.

The construction has two parts. In Section~\ref{sec:deletion-propagation}, we construct transformation values using the action of Definition~\ref{def:graph-rule-construction}; constructing a transformation is distinct from evaluating it on a sentence or tuple. In Section~\ref{sec:propagated-deletion-record}, we incorporate the resulting transformations into a scoped deletion record for the \emph{step down} pattern.

\subsection{Constructing the Propagated Transformations}
\label{sec:deletion-propagation}

Following the transformational approach of Harris recalled above, we analyze \emph{Rometty stepped down as CEO of IBM} through the person--title--company representation used for simple title sentences. In this analysis, the constraints between the arguments are defined once for the simple pattern and then propagated. Here, we consider contextual deletion: suitable context can supply the omitted material needed to reconstruct a candidate expansion.

Surface sentences below provide explanatory readings; the transformations act on the normalized \(\gamma\)-space representations introduced in Section~\ref{sec:L4-example}. As there, the main transformation uses lemma-level \emph{step} for \emph{stepped}, and the displayed transformations insert the category block \texttt{BE} or the words \emph{step down} rather than inflected surface forms.

\begin{figure}[!htbp]
\centering
\includegraphics[width=\linewidth]{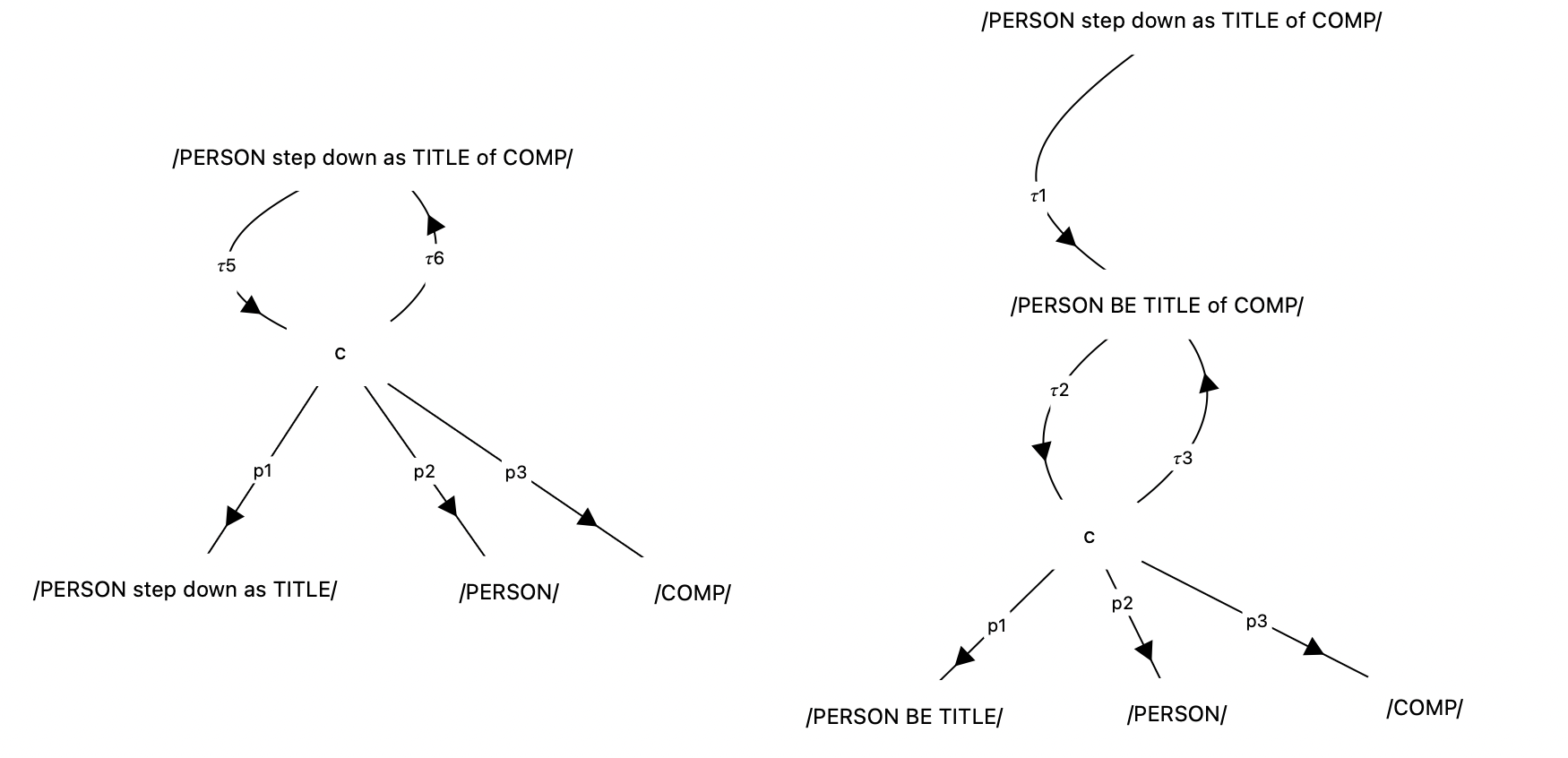}
\caption{What needs to be propagated.}
\label{fig:journal-propagation-overview}
\end{figure}

This subsection explains how that deletion mechanism is propagated from the pattern \emph{PERSON BE TITLE of COMP} to the pattern \emph{PERSON step down as TITLE of COMP}. In the right-hand graph of Figure~\ref{fig:journal-propagation-overview}, $\tau_1$ maps the full \emph{step down} pattern to the full \emph{BE} pattern, $\tau_2$ decomposes the latter into a three-component tuple, and $\tau_3$ reconstructs a candidate expansion from that tuple. The left-hand graph shows the desired propagated transformations $\tau_5$ and $\tau_6$. The task of this subsection is to construct these transformations conditionally from the available graph facts. When the required constructions succeed, the added graph structure records the derivation; otherwise, the corresponding rewriting rule is inapplicable.

Transformation indices are local to this example: the contextual reconstruction denoted by $\tau_2$ in Section~\ref{sec:deletion-reconstruction} is denoted here by $\tau_3$.

Table~\ref{tab:journal-deletion-transformations} summarizes the six transformations used along the way.

\FloatBarrier

\begin{table}[!htbp]
\centering
\small
\renewcommand{\arraystretch}{1.15}
\begin{tabularx}{\linewidth}{@{}lcX@{}}
\toprule
Transformation & Arity & Role in this example\\
\midrule
$\tau_1$ & $1\to1$ & Full \emph{step down} pattern to full \emph{BE} pattern.\\
$\tau_2$ & $1\to3$ & Full \emph{BE} pattern to compressed \emph{BE} pattern, PERSON, and COMP.\\
$\tau_3$ & $3\to1$ & Compressed \emph{BE} pattern, PERSON, and COMP to a full \emph{BE} candidate.\\
$\tau_4$ & $1\to1$ & Context-generalized replacement of \emph{BE} by \emph{step down as}.\\
$\tau_5$ & $1\to3$ & Full \emph{step down} pattern to compressed \emph{step down} pattern, PERSON, and COMP.\\
$\tau_6$ & $3\to1$ & Compressed \emph{step down} pattern, PERSON, and COMP to a full \emph{step down} candidate.\\
\bottomrule
\end{tabularx}
\caption{Roles and arities of the transformations in deletion propagation.}
\label{tab:journal-deletion-transformations}
\end{table}
\FloatBarrier

\begin{figure}[!htbp]
\centering
\includegraphics[width=0.47\linewidth]{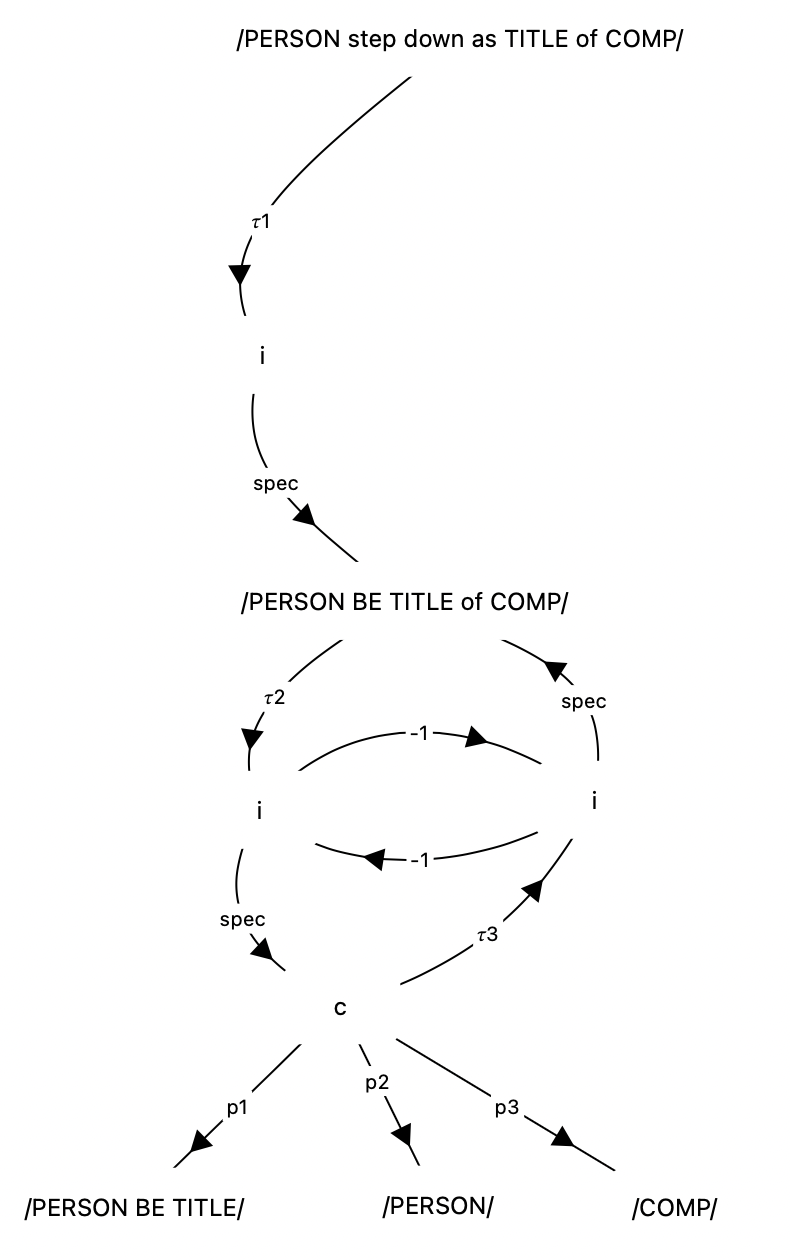}
\caption{Transformation data before propagation.}
\label{fig:journal-propagation-metadata}
\end{figure}

\Needspace{18\baselineskip}
Figure~\ref{fig:journal-propagation-metadata} expands the direct transformation edges of Figure~\ref{fig:journal-propagation-overview} into paths of the form

\[
G_1 \xrightarrow{\tau} i \xrightarrow{\mathrm{spec}\ \text{or}\ \mathrm{gen}} G_2.
\]

The intermediate vertex \(i\) permits the graph to record information about the transformation. In these figures, “spec” indicates that a transformation is tied to the displayed input and output templates, whereas “gen” indicates a candidate obtained by abstracting unchanged context around a local edit. These annotations describe the roles of the transformations in this construction; they do not assert that the transformations are order-theoretic minima or maxima.

The rules match and create these annotated paths together with their omitted tuple structure. Each intermediate vertex \(i\) is also an ordered output-tuple container: its complete projections, including the terminal projection to \(\$\), point to the same ordered component vertices represented by \(G_2\). For a singleton output displayed as a \(\gamma\)-space-labeled vertex \(G_2\), the first projection points directly to that vertex. The rules match these projections on existing records and create them atomically with each new \(i\); the projection set remains immutable. Thus the edge \(G_1\xrightarrow{\tau}i\) is certified using the tuples represented by its actual endpoints, as required by Definition~\ref{def:graph-rule-certification}. The \(\mathrm{spec}\) and \(\mathrm{gen}\) edges carry metadata.

In Figure~\ref{fig:journal-propagation-metadata}, \(\tau_1\), \(\tau_2\), and \(\tau_3\) are pattern-specific. The two edges labelled \(-1\) pair \(\tau_2\) and \(\tau_3\) as the decomposition and contextual reconstruction transformations for the displayed templates; they do not assert a total, uniquely invertible mapping. The copy-preserving specification for \(\tau_1\), introduced in Section~\ref{sec:L4-example}, is

\begin{verbatim}
/- $_ (x PERSON) step down as (y TITLE of COMP) _$/
/+ $_ (x) BE (y) _$/
\end{verbatim}

It constructs a fresh output by copying the fragments bound to \(x\) and \(y\), omitting “step down as”, and inserting “BE”.

\FloatBarrier

\Needspace{18\baselineskip}
The next construction step is conditional. From the displayed pair

\[
\emph{PERSON BE TITLE of COMP}
\longmapsto
\emph{PERSON step down as TITLE of COMP},
\]

a constructor may identify the local replacement of “BE” by “step down as” and abstract the unchanged surrounding context into bounded variables. One candidate presenting specification \(t_4\) is

\begin{verbatim}
/- $_ (x .*) BE (y .*) _$/
/+ $_ (x) step down as (y) _$/
\end{verbatim}

\begin{figure}[!htbp]
\centering
\includegraphics[width=0.50\linewidth]{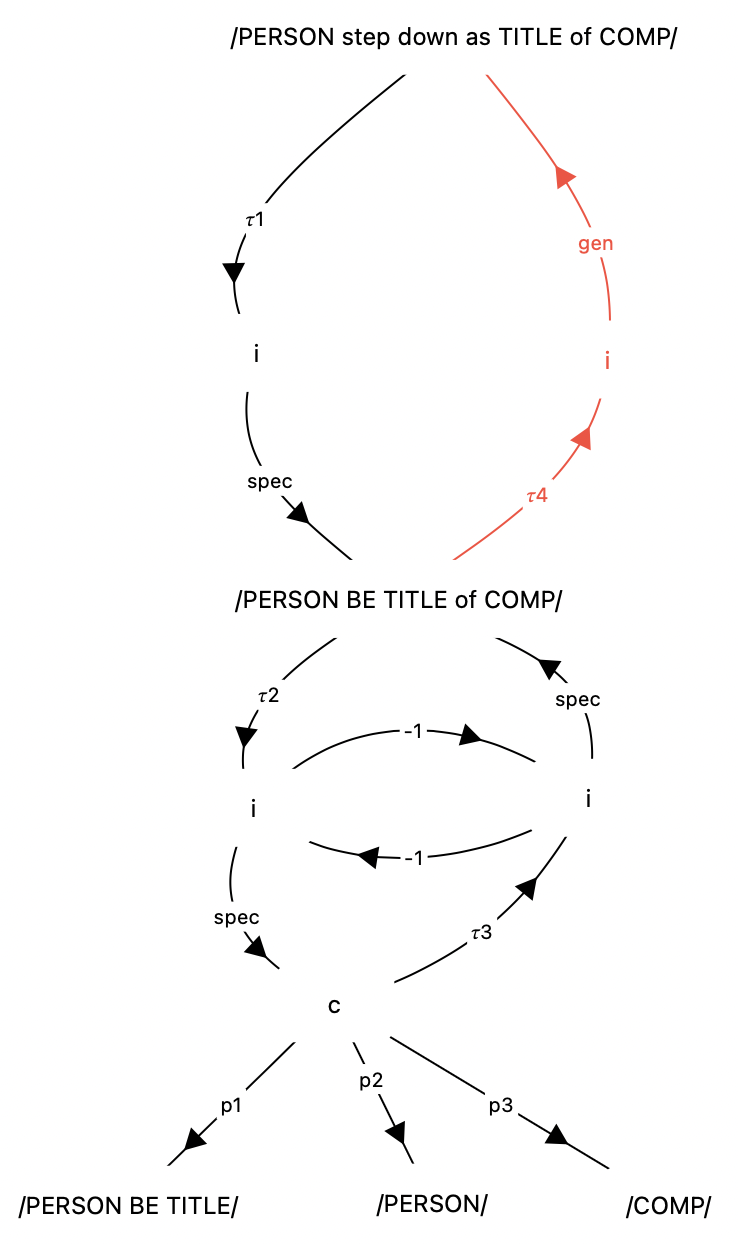}
\caption{Constructing the context-generalized $\tau_4$.}
\label{fig:journal-propagation-generalization}
\end{figure}

When \(t_4\) is certified as a rewriting specification of arity \((1,1)\) and satisfies the constructor's presentation-level premises, Figure~\ref{fig:journal-propagation-generalization} records the induced transformation \(\tau_4=\tau_{t_4}^{\mathrm{rw}}\in\mathbb T_{\mathrm{rw}}^{1,1}(\Sigma)\) with the annotation “gen”. The contextual-generalization conditions of Definition~\ref{def:rw-contextual-generalization} concern explicit presenting specifications. This annotation does not claim that \(\tau_4\) is an order-theoretic maximum. If several distinct transformation maps are produced, each gives rise to a separate rewriting branch; different specifications of the same map give only one candidate. If none is produced, the rule is inapplicable.

\FloatBarrier

\Needspace{18\baselineskip}
For each constructed candidate $\tau_4$, the next constructor attempts to produce a rewriting specification for the fixed-arity composition
\[
\tau_5
=
(\tau_4,\operatorname{id},\operatorname{id})
\circ\tau_2\circ\tau_1.
\]
Reading the composition from right to left, $\tau_1$ first produces the full \emph{BE} form. Then $\tau_2$ separates it into the compressed \emph{BE} form, PERSON, and COMP. Finally, $\tau_4$ changes only the first component into the compressed \emph{step down} form, while the two identity transformations leave the PERSON and COMP components unchanged. Thus the composition retains the reference arguments needed for subsequent reconstruction. Composition ranges over all intermediate candidates, and the identity maps are singleton-valued, as defined in Appendix~\ref{app:rw-map-composition}.

\begin{figure}[!htbp]
\centering
\includegraphics[width=\linewidth]{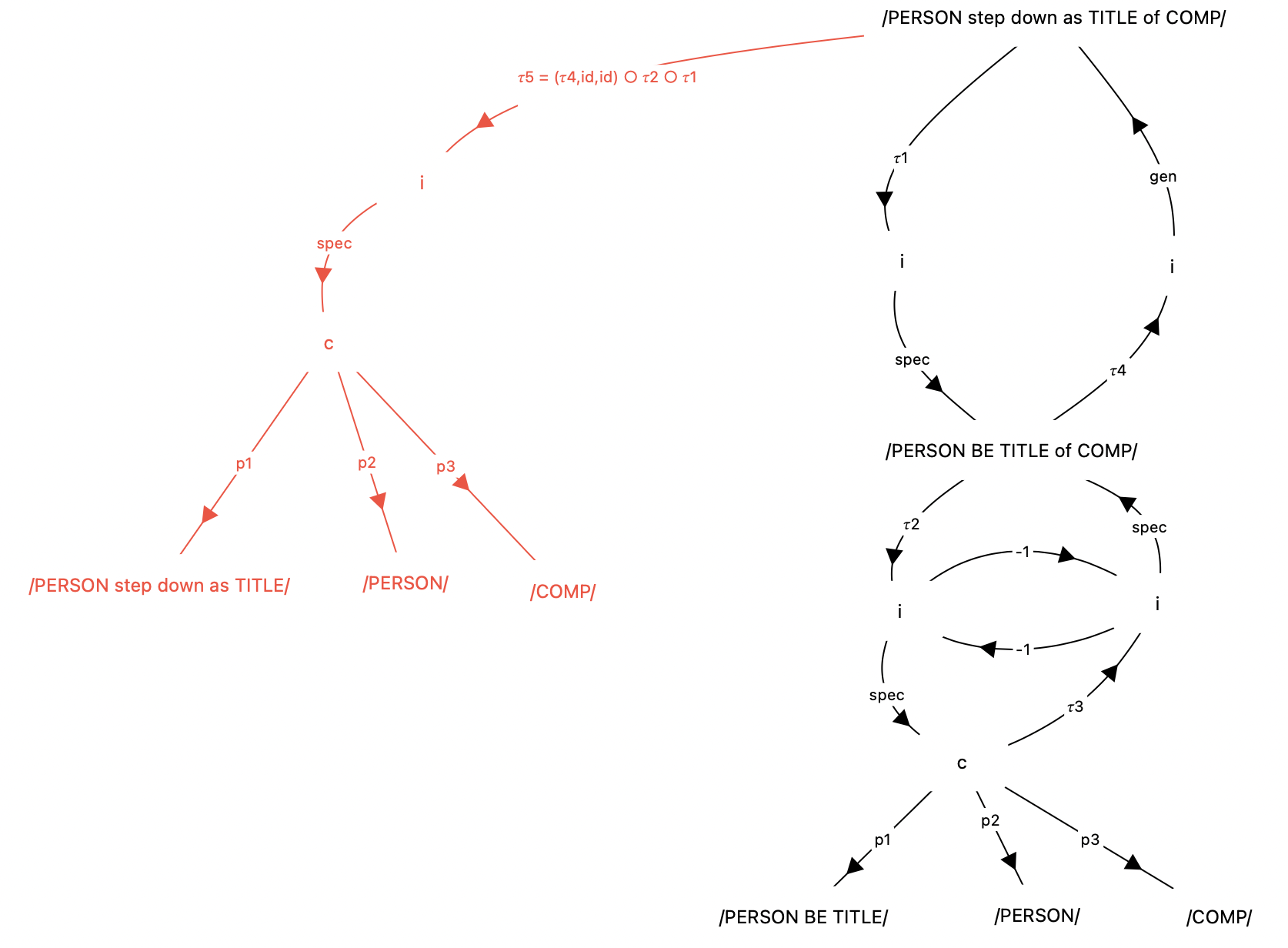}
\caption{Constructing the propagated decomposition $\tau_5$.}
\label{fig:journal-propagation-decomposition}
\end{figure}

If the constructor supplies a rewriting specification \(t_5\) of arity \((1,3)\) and certifies that \(\tau_{t_5}^{\mathrm{rw}}\) equals this composition, Figure~\ref{fig:journal-propagation-decomposition} records the resulting map as \(\tau_5\in\mathbb T_{\mathrm{rw}}^{1,3}(\Sigma)\) with the annotation “spec”. If no such specification is certified, that branch adds no \(\tau_5\).

\FloatBarrier

\begin{figure}[!htbp]
\centering
\includegraphics[width=\linewidth]{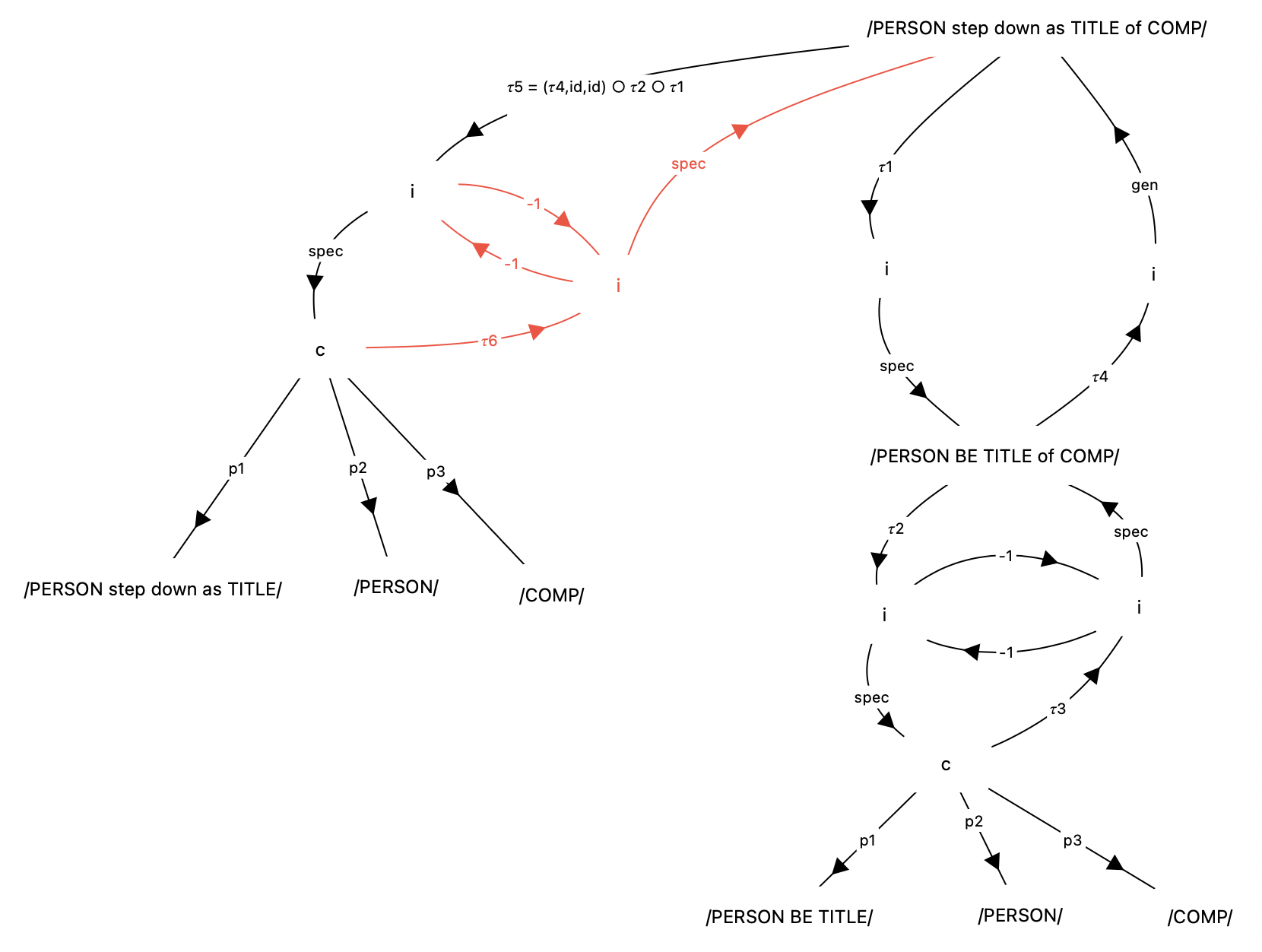}
\caption{Constructing the contextual reconstruction $\tau_6$.}
\label{fig:journal-propagation-reconstruction}
\end{figure}

\Needspace{22\baselineskip}
Figure~\ref{fig:journal-propagation-reconstruction} shows the conditional addition of $\tau_6$. This transformation reconstructs the full \emph{PERSON step down as TITLE of COMP} pattern from the three components \emph{PERSON step down as TITLE}, \emph{PERSON}, and \emph{COMP}. A presenting specification \(t_6\) is
\begin{verbatim}
/- $_ (x PERSON) step down as (y TITLE) _$/
/- $_ (x PERSON) _$/
/- $_ (z COMP) _$/
/+ $_ (x) step down as (y) of (z) _$/
\end{verbatim}
The repeated variable $x$ requires the two \emph{PERSON} ranges to have the same projected word sequence. Its first occurrence is the canonical copy source; the second occurrence is an equality constraint. A constructor may obtain $\tau_6$ through certified contextual inversion of $\tau_5$ or from an explicit copy-and-edit specification. In either case, it must supply a rewriting specification \(t_6\) satisfying its declared premises. The resulting map \(\tau_6=\tau_{t_6}^{\mathrm{rw}}\) belongs to \(\mathbb T_{\mathrm{rw}}^{3,1}(\Sigma)\); the figure records that map with the annotation “spec”. Without a certified specification, that branch adds no $\tau_6$.

\FloatBarrier

\Needspace{12\baselineskip}
\subsection{Propagating the Scoped Deletion Record}
\label{sec:propagated-deletion-record}

The construction in Section~\ref{sec:deletion-propagation} supplied the transformations. We now follow their incorporation into the model graph, ending with the deletion record that can later be matched when analyzing a concrete sentence.

\begin{figure}[!htbp]
\centering
\includegraphics[width=0.84\linewidth]{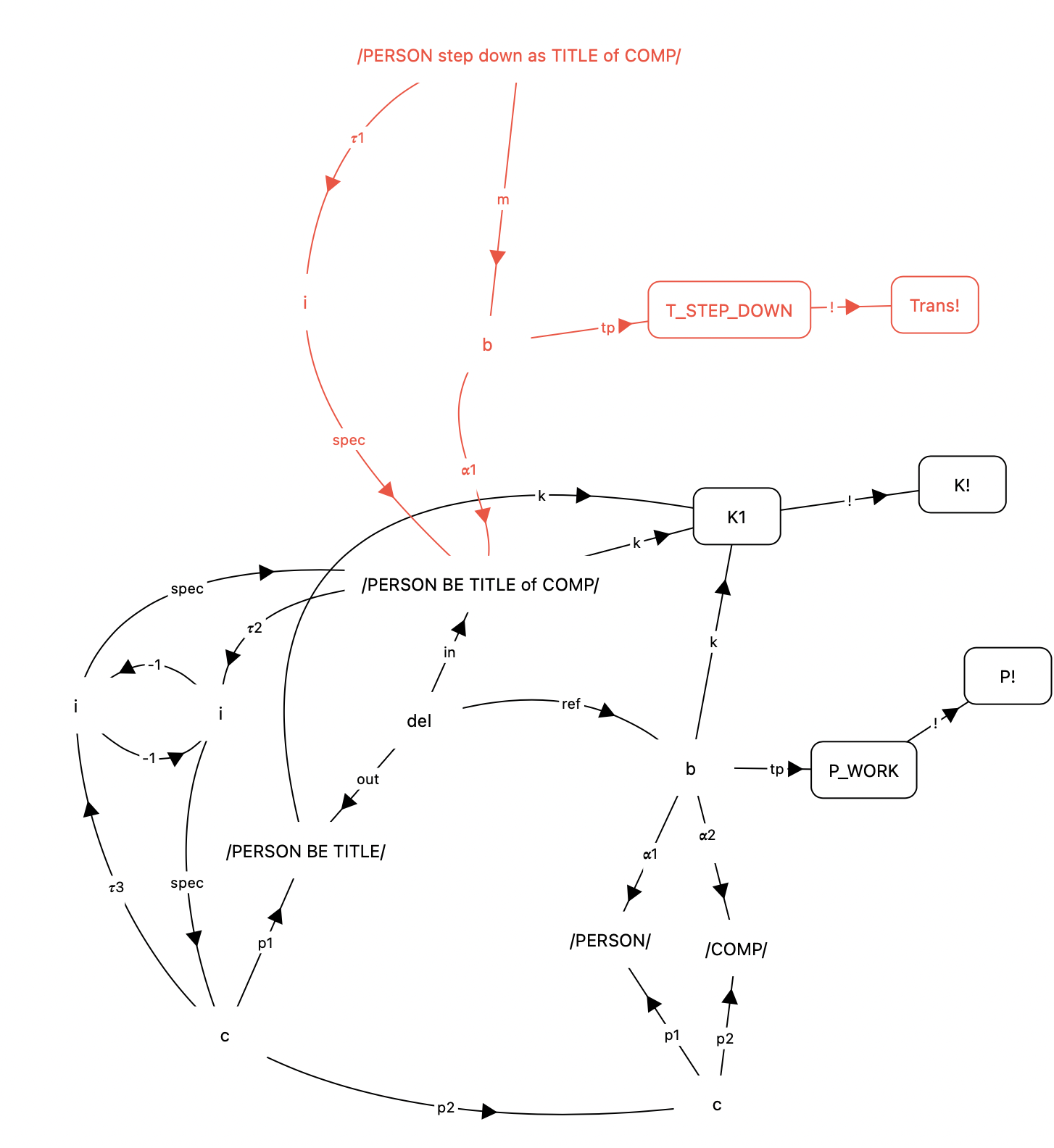}
\caption{Seed graph for both sentence patterns.}
\label{fig:journal-propagation-seed}
\end{figure}

\paragraph{Stage 1: Relate the two sentence patterns.}
Figure~\ref{fig:journal-propagation-seed} gives the seed graph for both sentence patterns. Its \emph{PERSON BE TITLE of COMP} subgraph contains the pattern-specific decomposition $\tau_2$, the contextual reconstruction $\tau_3$, their three-component tuple, and the associated deletion and proposition structure established in Section~\ref{sec:deletion-reconstruction}. The graph also contains the \emph{PERSON step down as TITLE of COMP} pattern, the pattern-specific transformation $\tau_1$ that maps it to the \emph{BE} pattern, and the associated transformation-type structure. The graph can now relate the two sentence patterns, but the deletion transformations for the \emph{step down} pattern have not yet been added.

\FloatBarrier

\begin{figure}[!htbp]
\centering
\includegraphics[width=\linewidth]{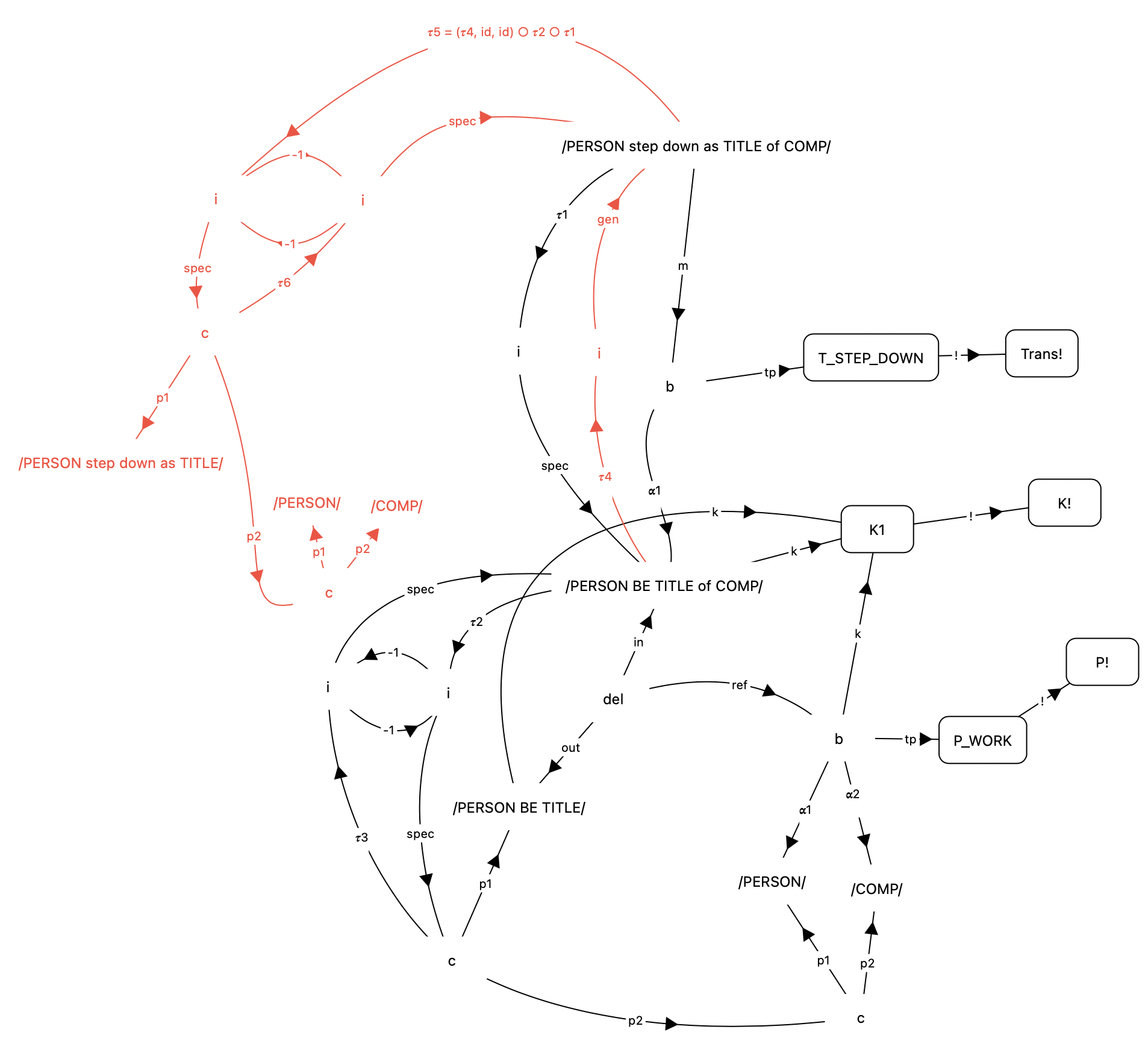}
\caption{Constructing the propagated deletion interface.}
\label{fig:journal-propagation-interface}
\end{figure}

\Needspace{18\baselineskip}
\paragraph{Stage 2: Add the constructed transformations.}
Figure~\ref{fig:journal-propagation-interface} shows a branch in which the required transformation constructions have succeeded. The red subgraph adds the context-generalized transformation $\tau_4$, the propagated decomposition $\tau_5$, the contextual reconstruction $\tau_6$, and the corresponding three-component tuple for the \emph{step down} pattern. These additions transport the decomposition and reconstruction interface from the \emph{BE} pattern, but they do not yet create the propagated deletion record.

\FloatBarrier

\Needspace{22\baselineskip}
\paragraph{Stage 3: Establish the shared scope.}
The next step adds the knowledge scope $K2$ and places the full \emph{step down} pattern, its compressed pattern, and the $P_{\mathrm{WORK}}$ reference structure in that same scope. This shared-scope condition is required before the propagated deletion record can be materialized; it does not by itself assert that reconstruction succeeds.

\begin{figure}[!htbp]
\centering
\includegraphics[width=\linewidth,height=0.78\textheight,keepaspectratio]{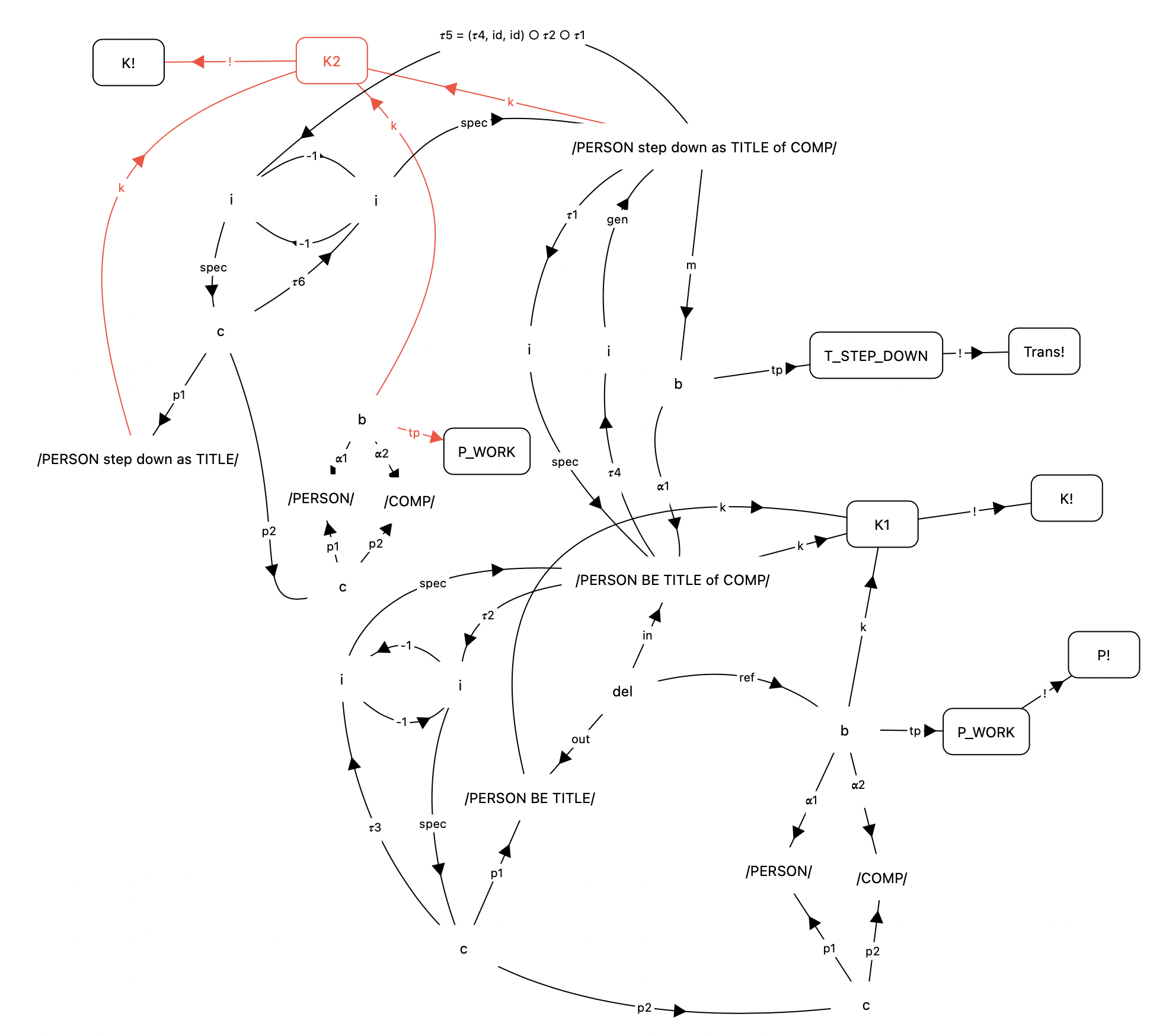}
\caption{Establishing the shared scope for the propagated deletion record.}
\label{fig:journal-propagation-scope}
\end{figure}

Figure~\ref{fig:journal-propagation-scope} isolates these additions. Here $K2$ groups patterns and reference structure in the model being constructed. Scope names are local to each example; this vertex is not identified with an utterance scope named $K2$ in another example.

\FloatBarrier

\begin{figure}[!htbp]
\centering
\includegraphics[width=\linewidth]{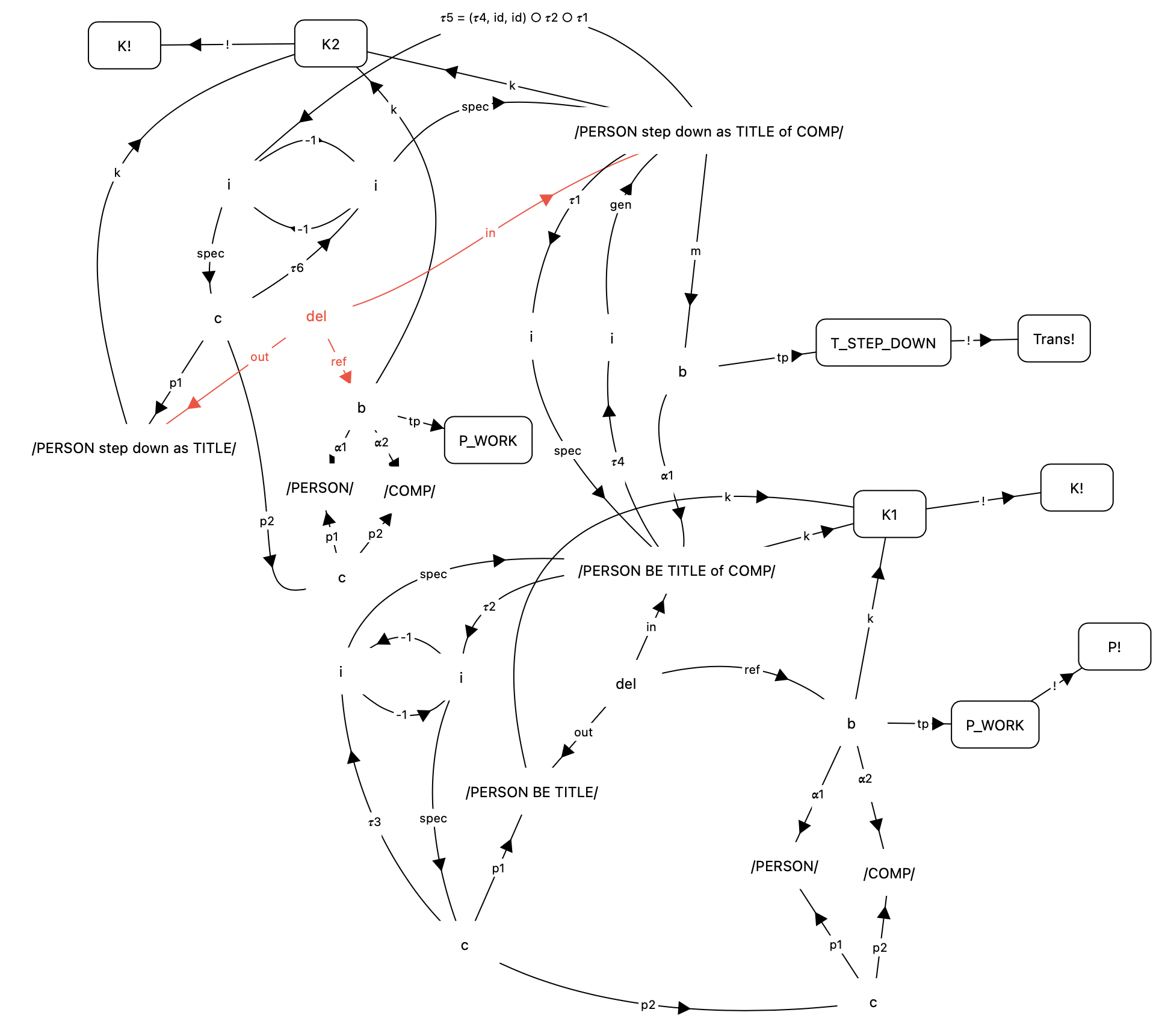}
\caption{Finalizing deletion propagation.}
\label{fig:journal-propagation-record}
\end{figure}

\Needspace{0.85\textheight}
\paragraph{Stage 4: Materialize the propagated deletion record.}
Figure~\ref{fig:journal-propagation-record} materializes the propagated \emph{del} record. Its \emph{in} edge points to the full \emph{PERSON step down as TITLE of COMP} pattern, its \emph{out} edge to the compressed \emph{PERSON step down as TITLE} pattern, and its \emph{ref} edge to the $P_{\mathrm{WORK}}$ reference structure; all three targets belong to the same knowledge scope.

\FloatBarrier

For example, $\tau_6$ may act on the input tuple consisting of the normalized \(\gamma\)-space representation of \emph{Rometty stepped down as CEO} and the \emph{PERSON} and \emph{COMP} gamma spaces obtained from a matching $P_{\mathrm{WORK}}(\mathrm{Rometty},\mathrm{IBM})$ proposition, reconstructing the normalized candidate \texttt{/Rometty step down as CEO of IBM/}.

That candidate must then be analyzed independently. Only a successful analysis permits acceptance to propagate to the compressed occurrence; neither the deletion record nor reconstruction alone certifies it. Section~\ref{sec:L5-contextual-reconstruction} combines these derived syntactic records with implication and contextual reconstruction in the analysis of a complete sentence.

%% file: sections/16_L5_contextual_reconstruction.tex
\Needspace{14\baselineskip}
\section{Languages of Type \texorpdfstring{\(\Lgamma{5}\)}{L-gamma-5}: Contextual Reconstruction}
\label{sec:L5-contextual-reconstruction}

In this section, we walk through a more complex example that combines implication and contextual reconstruction from Section~\ref{sec:implication-context} with the syntactic records derived in Section~\ref{sec:syntactic-model-extension}. We will analyze the sentence:

\begin{quote}
\textit{Rometty became chairman of IBM after stepping down as CEO in 2020.}
\end{quote}

For this example, assume \(A\geq3\). The displayed sentences abbreviate bounded, annotated \(\gamma\)-space representations. As in the preceding examples, the main transformation \(G.\tau_M\) supplies the required boundaries and annotations, including \texttt{YEAR} on \emph{2020}, and uses lemma-level \emph{step} for \emph{stepped}. Inflected sentence forms in the text and figures provide explanatory readings of these normalized representations.

The figures retain the preceding drawing conventions: complete certified output tuples, their terminal projections, and the required scope edges remain part of the full graph even when omitted from the drawings. One illustrated stage may combine several rewriting rule firings.

When $A\geq 3$, level five also uses a scoped version of the ternary decomposition rule $r.\!\Lgamma{3}.1.3$, denoted $r.\!\Lgamma{5}.\mathrm{scope}.3$. It matches a source in a scope $\kappa$ and, in the same firing, adds $\mathrm{k}$-edges to $\kappa$ from the first and second outputs only. In this example, those outputs are the two clauses, so both inherit $K2$. For the unary \emph{become} transformation, the inherited rule $r.\!\Lgamma{4}.\mathrm{scope}.1$ places its sole output, the \emph{BE} representation, in $K2$. Implication adds the inferred WORK proposition to this same scope, and contextual reconstruction adds the expanded candidate to it. These are explicit rule additions, abbreviated in the figures. The three targets of the seed deletion record likewise share $K1$, with the compressed pattern's scope edge implicit.

\begin{figure}[!htbp]
\centering
\includegraphics[width=\linewidth,height=0.88\textheight,keepaspectratio]{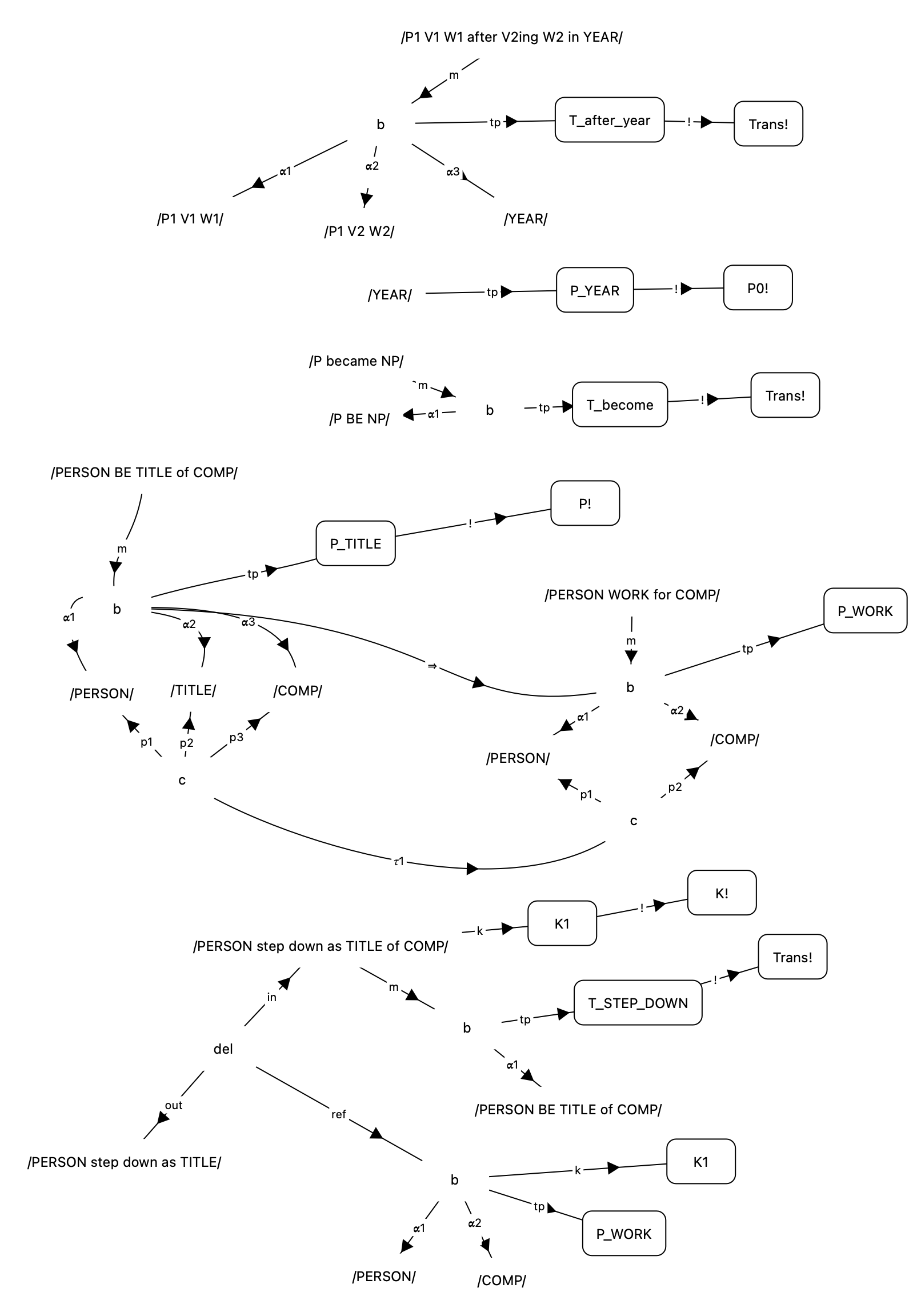}
\caption{Graph of type $\Lgamma{5}$ after deletion propagation.}
\label{fig:journal-L5-seed}
\end{figure}

Figure~\ref{fig:journal-L5-seed} shows the focused portion of the $\Lgamma{5}$ seed graph used in this example. It contains the relevant transformation, atomic-recognition, predicate-analysis, and implication records, together with the contextual deletion record propagated to {\em PERSON step down as TITLE of COMP} as constructed in Section~\ref{sec:propagated-deletion-record}.

An $\Lgamma{5}$ seed graph $G$ is an $\Lgamma{4}$ seed graph extended by finitely many implication records, contextual deletion records, and the transformation-construction data used to propagate those records, as illustrated in Figure~\ref{fig:journal-L5-seed}.

\FloatBarrier

Write \(R_{\mathrm{del}}\) and \(R_{\mathrm{prop}}\) for the fixed finite families of contextual deletion and deletion-propagation rules described in Sections~\ref{sec:deletion-reconstruction} and~\ref{sec:syntactic-model-extension}, respectively. As before, the seed graph supplies the records and transformation data to which the rules apply.

\Needspace{22\baselineskip}
\begin{definition}[Languages of type \(\Lgamma{5}\)]
\label{def:journal-L5}
For the fixed arity bound \(A\), define
\[
\begin{aligned}
R_5
&=R_4\cup\{r.\!\Lgamma{5}.1(m,n),\ r.\!\Lgamma{5}.2(m,n):1\leq m,n\leq A\}\\
&\quad{}\cup R_{\mathrm{del}}\cup R_{\mathrm{prop}}\cup
\begin{cases}
\{r.\!\Lgamma{5}.\mathrm{scope}.3\}, & A\geq 3,\\
\varnothing, & A<3.
\end{cases}
\end{aligned}
\]
For an \(\Lgamma{5}\) seed graph \(G\) and \(s\in\Sigma_w^+\), put
\[
g_s=G.\tau_M(\operatorname{Flat}(s)),\qquad
H_s=G\boxplus_{\kappa_s}g_s,
\]
using the scoped insertion of Definition~\ref{def:journal-L4-insertion}, where \(\kappa_s\) is fresh, \(v_s\) is the distinguished inserted occurrence, and \(\mathrm{cc}\) is the inherited acceptance vertex labeled \(C!\). Define
\[
\Lgamma{5}(G)=\{s\in\Sigma_w^+:
 \exists H'\quad H_s\Rightarrow_{R_5}^*H',
                 \ (v_s,!,\mathrm{cc})\in H'.E\}.
\]
A language is of type \(\Lgamma{5}\) if it equals \(\Lgamma{5}(G)\) for some \(\Lgamma{5}\) seed graph \(G\). All derivations in this definition are finite.
\end{definition}

No terminating saturation procedure is required.

\Needspace{28\baselineskip}
\paragraph{Phase A: Insert and decompose.}
We introduce the sentence to be analyzed with its own fresh knowledge scope $K2$, using scoped insertion as for languages of type $\Lgamma{4}$.

\begin{figure}[!htbp]
\centering
\includegraphics[width=\linewidth,height=0.78\textheight,keepaspectratio]{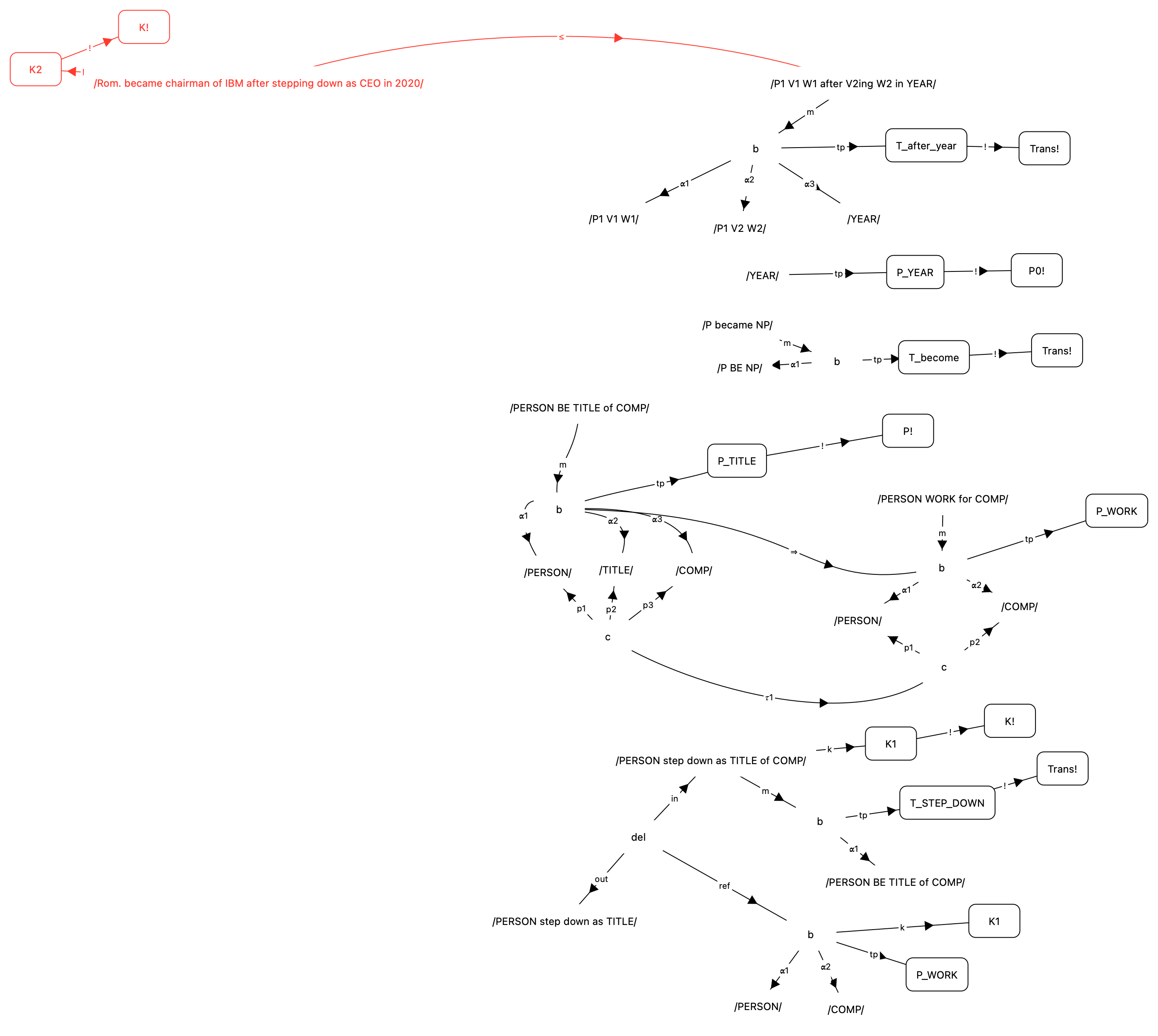}
\caption{Inserting the sentence in its own knowledge scope.}
\label{fig:journal-L5-insertion}
\end{figure}

Figure~\ref{fig:journal-L5-insertion} shows this initial state. The sentence is compatible with the top-level pattern, but no component occurrences have yet been constructed. The drawn order comparison does not itself constitute a decomposition or an acceptance edge.

\FloatBarrier

\begin{figure}[!htbp]
\centering
\includegraphics[width=\linewidth]{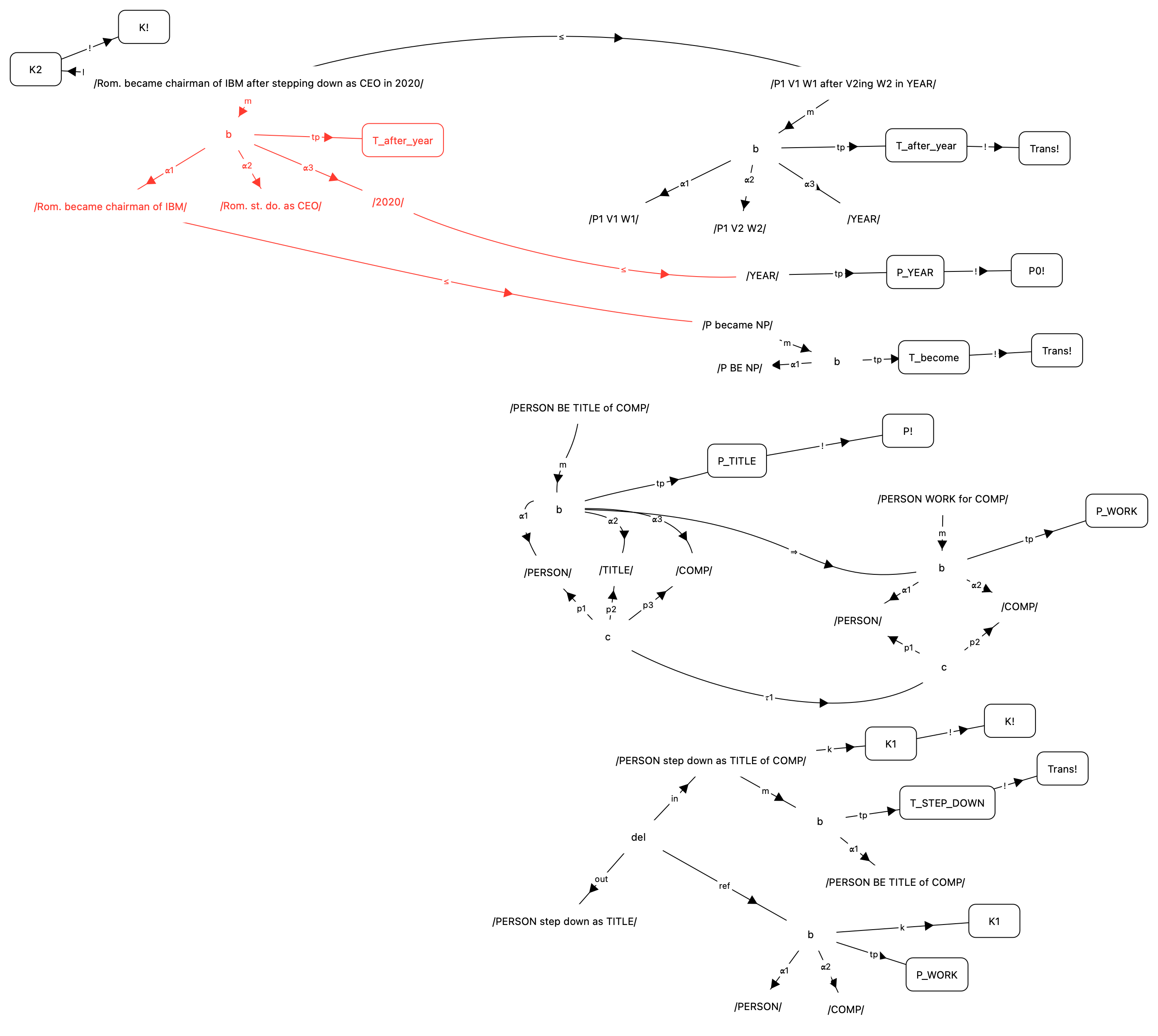}
\caption{Applying the top-level transformation.}
\label{fig:journal-L5-decomposition}
\end{figure}

\Needspace{28\baselineskip}
Figure~\ref{fig:journal-L5-decomposition} shows one successful application of the top-level transformation to the whole sentence. After componentwise postprocessing by $G.\tau_M$, its ordered output tuple consists of {\em Rometty became chairman of IBM}, {\em Rometty stepped down as CEO}, and {\em 2020}. What remains provisional is not the transformation computation but the use of this decomposition as a proof of language membership: this branch accepts the original occurrence only if all three component occurrences are accepted.

\FloatBarrier

\begin{figure}[!htbp]
\centering
\includegraphics[width=\linewidth]{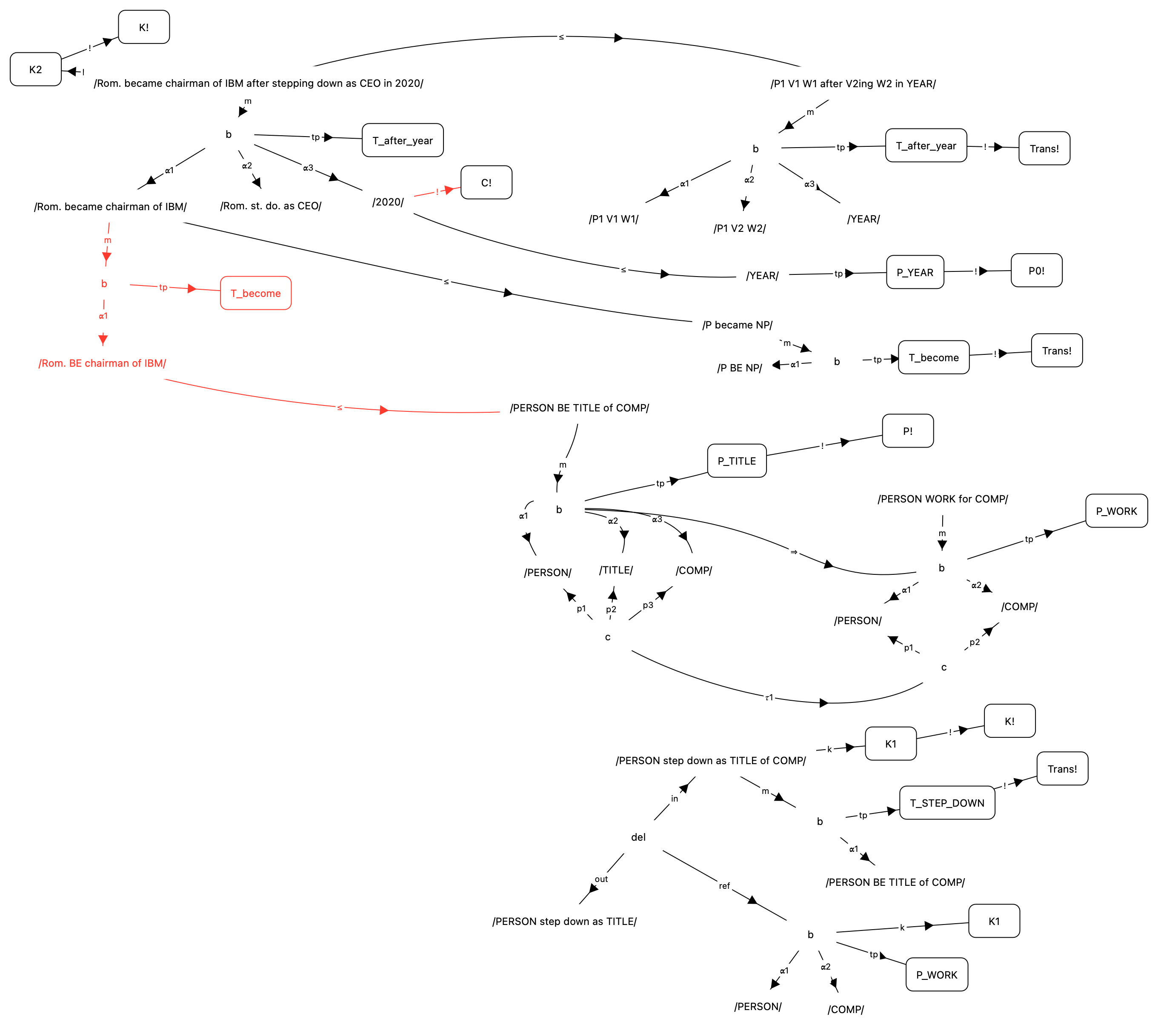}
\caption{Applying the {\em become} transformation and recognizing {\em 2020}.}
\label{fig:journal-L5-become-year}
\end{figure}

\Needspace{28\baselineskip}
\paragraph{Phase B: Analyze the first clause and derive context.}
Figure~\ref{fig:journal-L5-become-year} shows two successful rule applications. First, the {\em become} transformation produces {\em Rometty BE chairman of IBM}, which must itself be accepted before acceptance can propagate back to {\em Rometty became chairman of IBM}. Second, the inherited atomic-recognition rule $r.\!\Lgamma{4}.\mathrm{atomic}$ accepts the year component {\em 2020}, as indicated by its acceptance edge to the unique vertex labeled $C!$.

\FloatBarrier

\begin{figure}[!htbp]
\centering
\includegraphics[width=\linewidth]{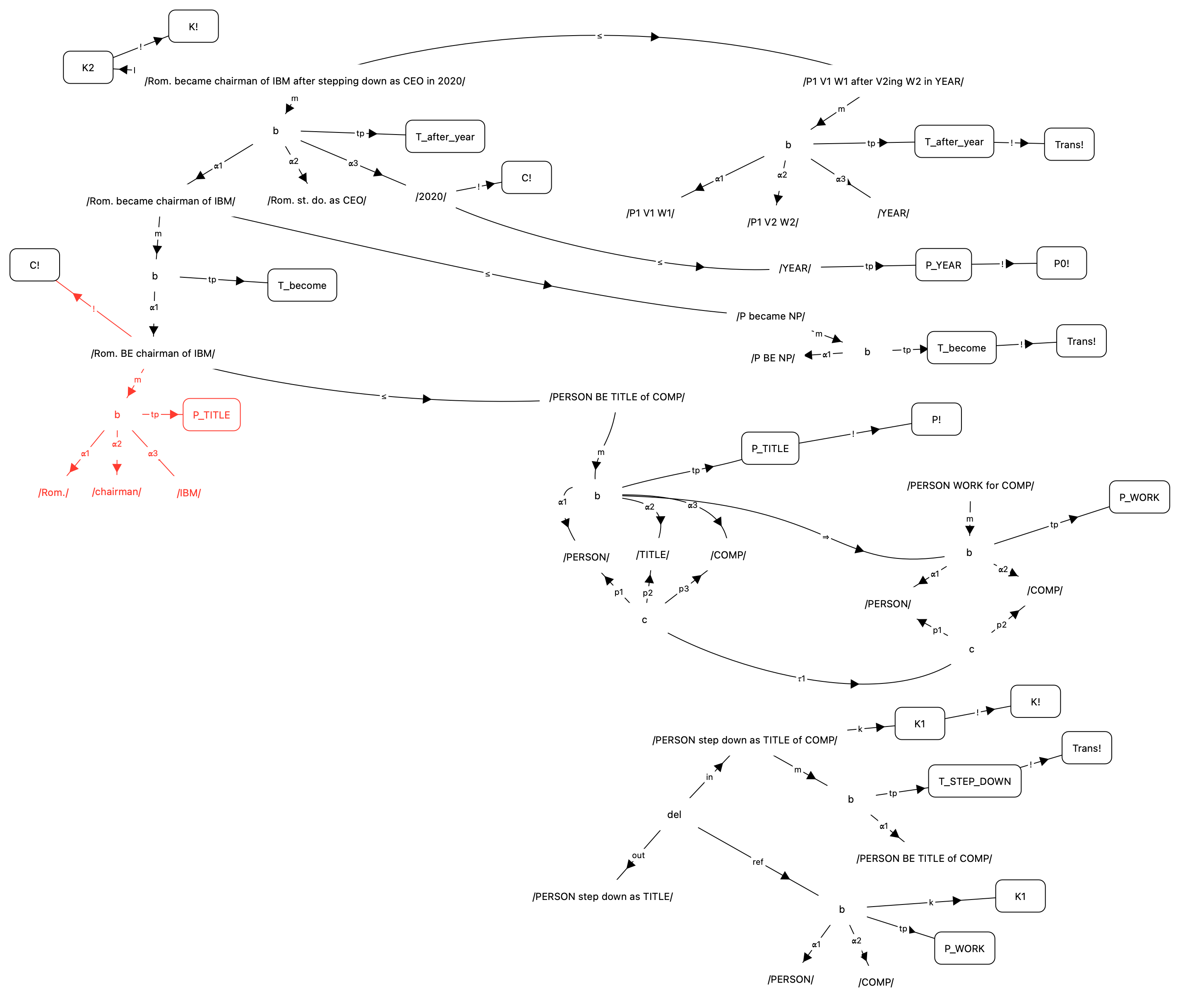}
\caption{Full analysis of {\em Rometty BE chairman of IBM}.}
\label{fig:journal-L5-chairman-analysis}
\end{figure}

\Needspace{28\baselineskip}
Figure~\ref{fig:journal-L5-chairman-analysis} shows the predicate--argument analysis of {\em Rometty BE chairman of IBM}. Its ordered arguments are {\em Rometty}, {\em chairman}, and {\em IBM}, and its type edge points to the predicate-class vertex labeled $P_{\mathrm{TITLE}}$. The frame combines two firings: $r.\!\Lgamma{2}.3$ constructs the complete analysis, and a subsequent application of $r.\!\Lgamma{2}.\mathrm{accept}$ adds the sentence occurrence's acceptance edge to the unique vertex labeled $C!$.

\FloatBarrier

\begin{figure}[!htbp]
\centering
\includegraphics[width=\linewidth]{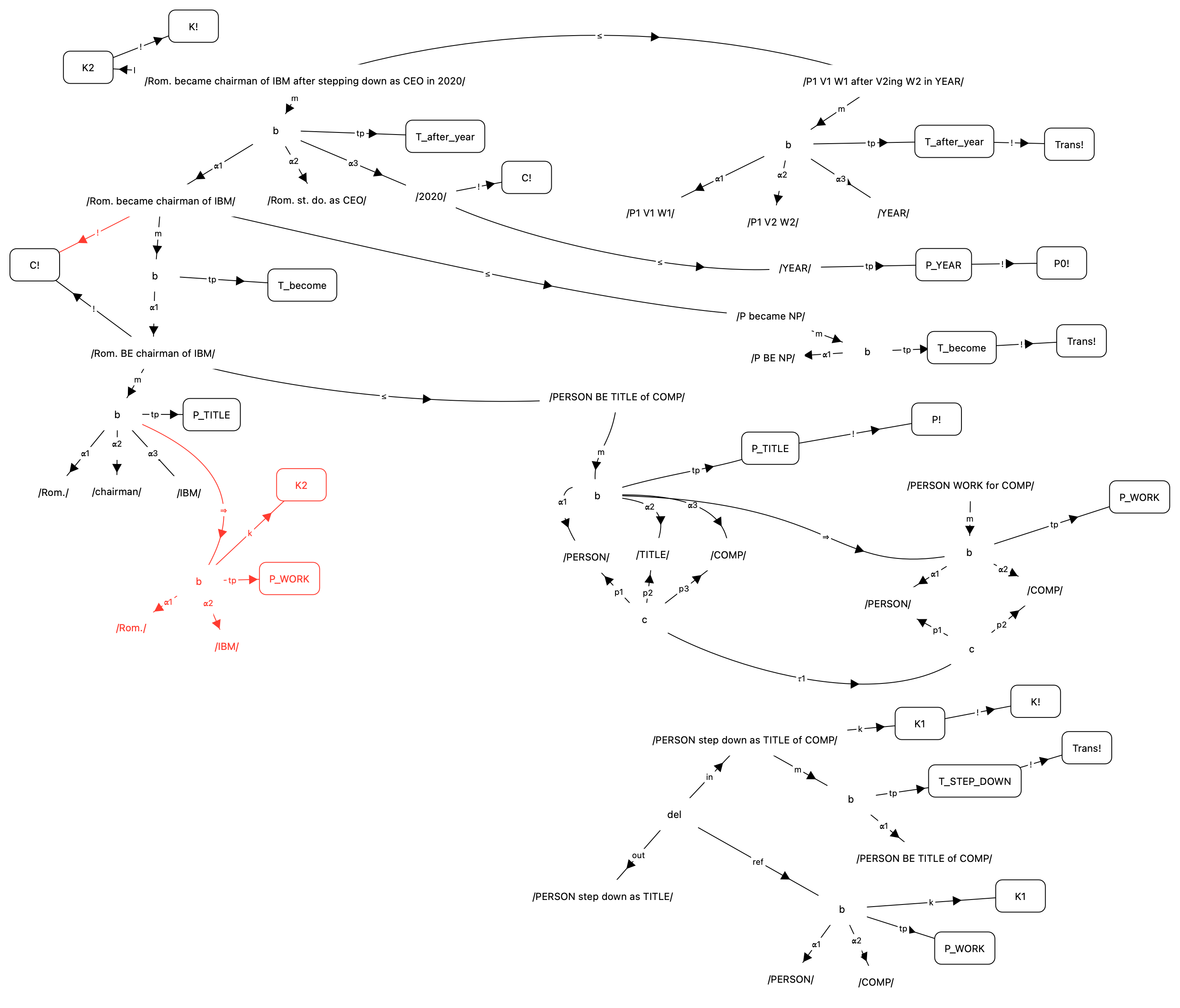}
\caption{Propagating acceptance upward and applying implication.}
\label{fig:journal-L5-implication}
\end{figure}

\Needspace{28\baselineskip}
Figure~\ref{fig:journal-L5-implication} shows two consequences of the preceding analysis. First, because {\em Rometty BE chairman of IBM} is accepted, acceptance propagates through the successful {\em become} transformation and accepts {\em Rometty became chairman of IBM}. Second, the stored implication from {\em PERSON BE TITLE of COMP} to {\em PERSON WORK for COMP} applies to the concrete predicate--argument analysis and constructs the proposition that {\em Rometty} works for {\em IBM}. Its $\mathrm{k}$-edge places this proposition in the same knowledge scope $K2$.

Implication itself uses the two stages of Section~\ref{sec:implication-rules}: $r.\!\Lgamma{5}.1(3,2)$ constructs the argument tuple, then $r.\!\Lgamma{5}.2(3,2)$ constructs the WORK proposition. Together with the upward acceptance step, the figure therefore summarizes three firings. The first clause and the year are now accepted; the compressed second clause still awaits reconstruction and analysis.

\FloatBarrier

\begin{figure}[!htbp]
\centering
\includegraphics[width=\linewidth,height=0.78\textheight,keepaspectratio]{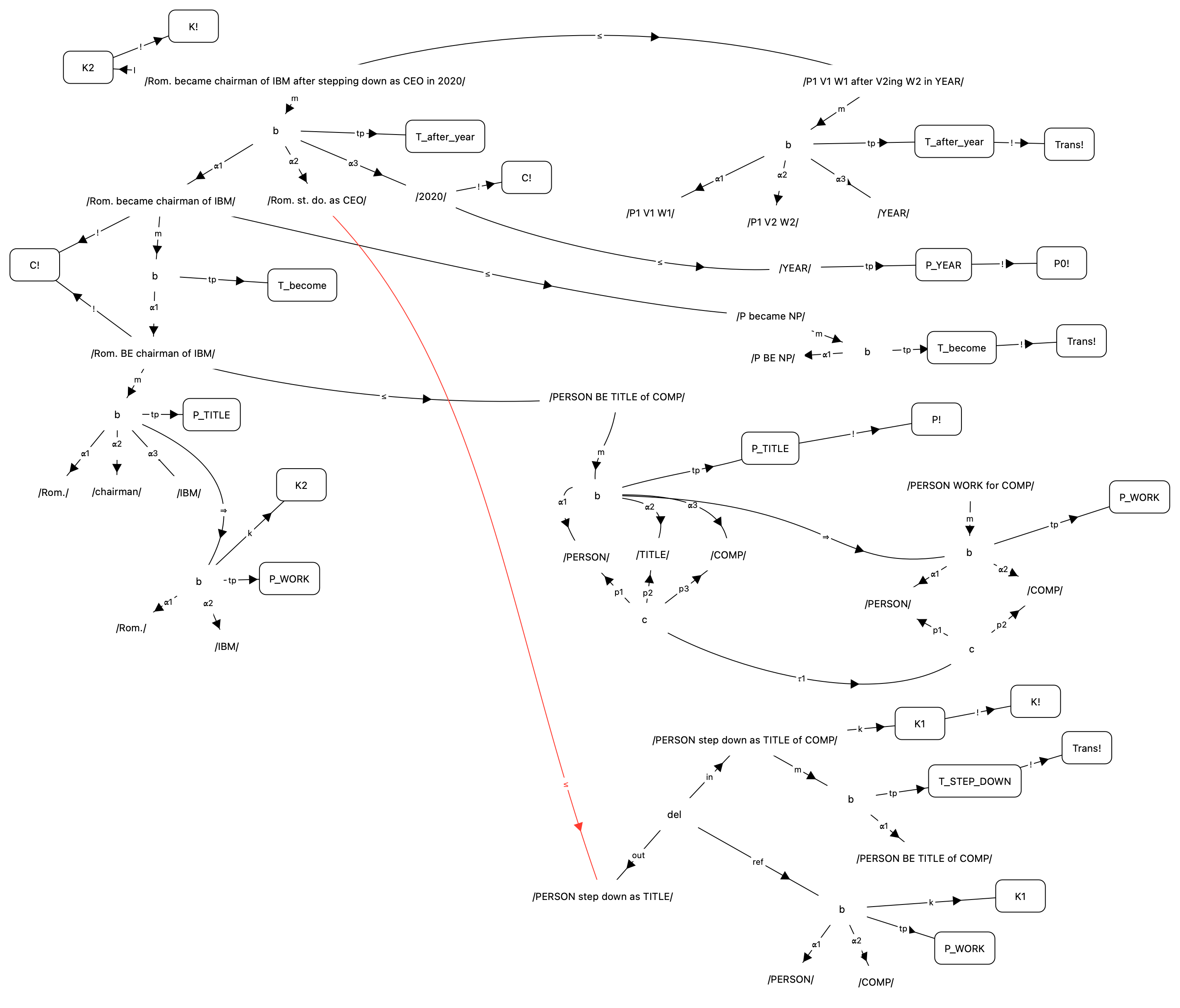}
\caption{Matching the compressed clause to a contextual deletion record.}
\label{fig:journal-L5-deletion-match}
\end{figure}

\Needspace{28\baselineskip}
\paragraph{Phase C: Match and reconstruct the second clause.}
The compressed occurrence {\em Rometty stepped down as CEO} matches the deletion output pattern {\em PERSON step down as TITLE}, identifying a compatible contextual deletion record. Figure~\ref{fig:journal-L5-deletion-match} highlights this comparison. It adds no h-edge and alone neither reconstructs nor accepts a candidate. The WORK proposition already derived from the first clause supplies the reference information needed for the next step.

\FloatBarrier

\begin{figure}[!htbp]
\centering
\includegraphics[width=\linewidth]{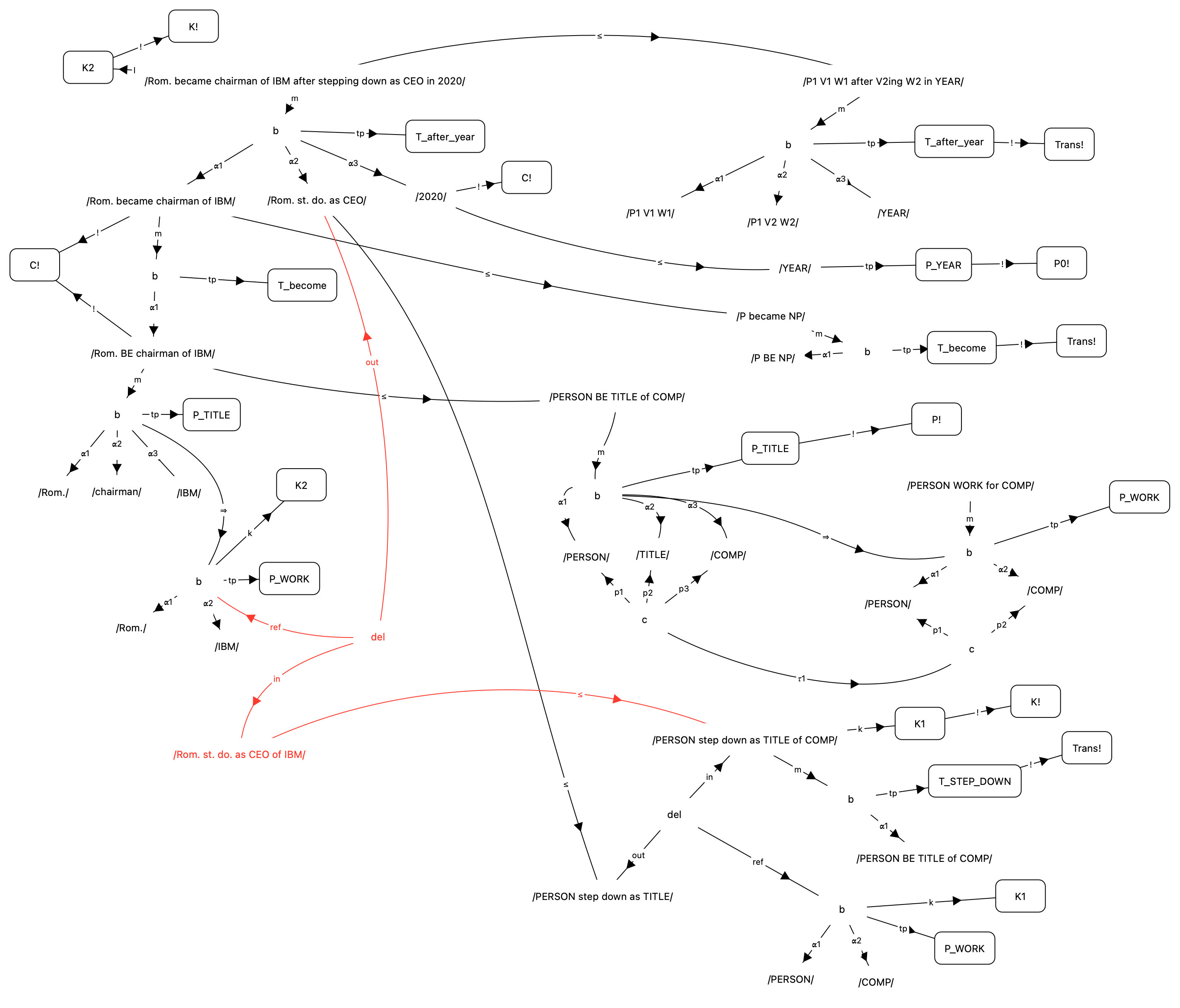}
\caption{Reconstructing the expanded clause and recording its context.}
\label{fig:journal-L5-reconstruction}
\end{figure}

\Needspace{28\baselineskip}
Figure~\ref{fig:journal-L5-reconstruction} shows a successful reconstruction together with its concrete deletion record. In the shared scope $K2$, the compressed occurrence {\em Rometty stepped down as CEO} instantiates the stored record's $\mathrm{out}$ branch, and the proposition that {\em Rometty} works for {\em IBM} instantiates its $\mathrm{ref}$ branch. Reconstruction supplies {\em Rometty stepped down as CEO of IBM} as an $\mathrm{in}$ candidate. The concrete \emph{del} record links this candidate to the compressed occurrence and the supporting proposition, combining the reconstruction and record-materialization stages distinguished in Section~\ref{sec:deletion-reconstruction}. This is one possible reconstruction, not the value of a unique inverse, and it must be accepted independently before acceptance can propagate.

\FloatBarrier

\begin{figure}[!htbp]
\centering
\includegraphics[width=\linewidth]{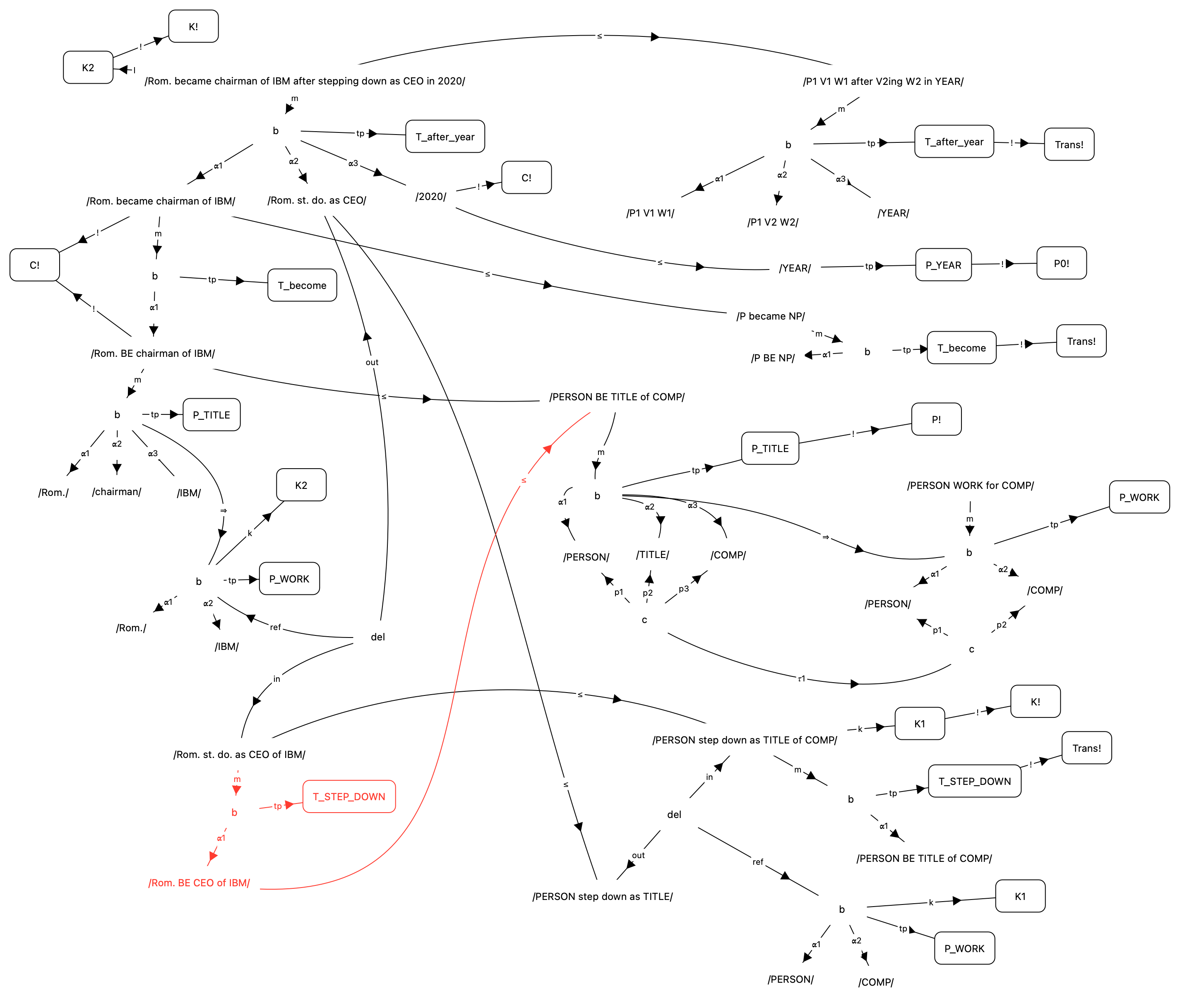}
\caption{Applying the {\em step down} transformation.}
\label{fig:journal-L5-step-down}
\end{figure}

\Needspace{28\baselineskip}
\paragraph{Phase D: Analyze the expansion and propagate acceptance.}
Figure~\ref{fig:journal-L5-step-down} shows a successful application of the {\em step down} transformation to the reconstructed occurrence {\em Rometty stepped down as CEO of IBM}. It produces {\em Rometty BE CEO of IBM} as its output occurrence. That output is not yet accepted; it must receive its own analysis, shown in the next figure.

\FloatBarrier

\begin{figure}[!htbp]
\centering
\includegraphics[width=\linewidth]{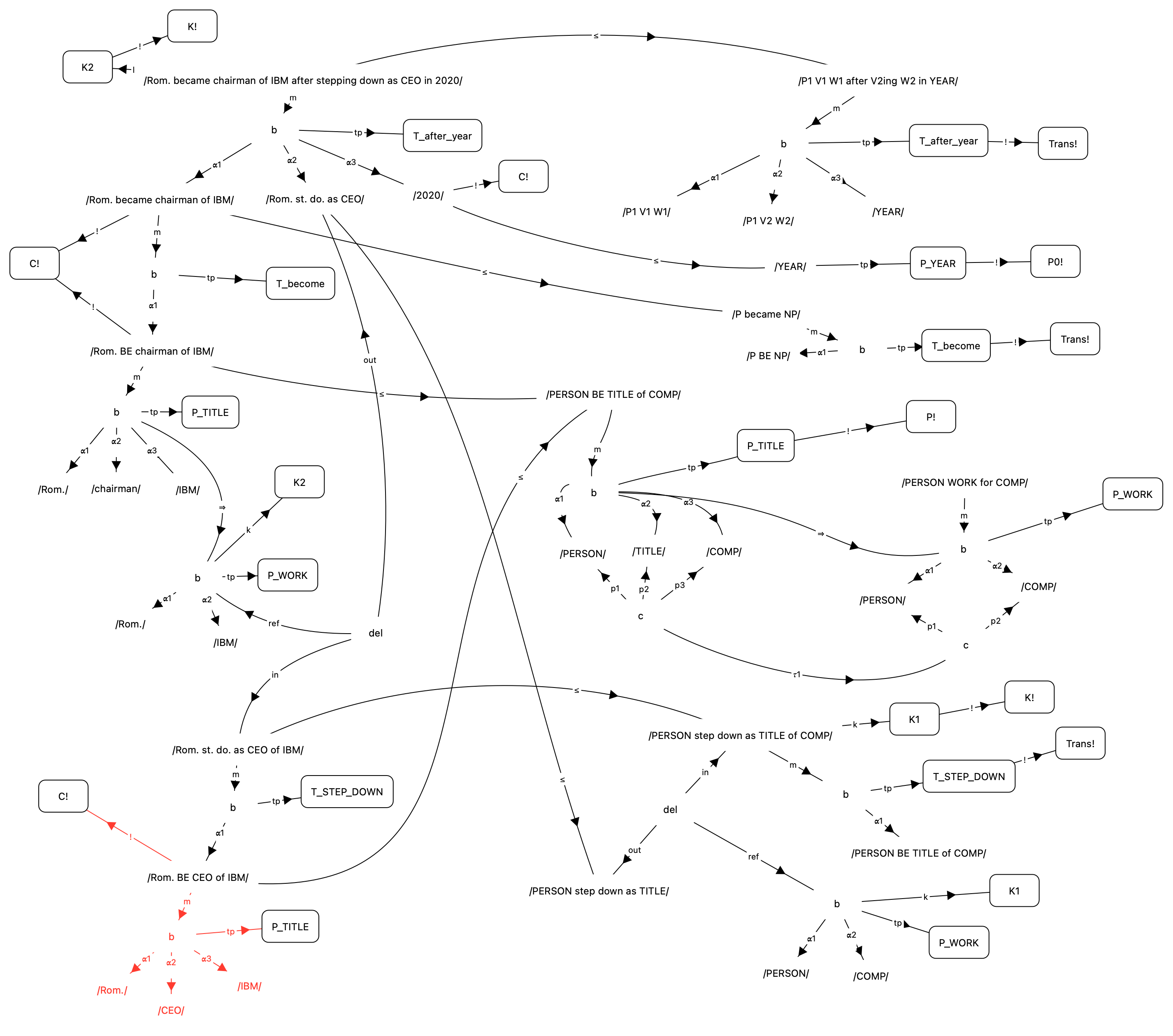}
\caption{Full analysis of {\em Rometty BE CEO of IBM}.}
\label{fig:journal-L5-ceo-analysis}
\end{figure}

\Needspace{28\baselineskip}
Figure~\ref{fig:journal-L5-ceo-analysis} shows the independent predicate--argument analysis of {\em Rometty BE CEO of IBM}. Its ordered arguments are {\em Rometty}, {\em CEO}, and {\em IBM}, and its type edge points to the predicate-class vertex labeled $P_{\mathrm{TITLE}}$. As in the chairman analysis, $r.\!\Lgamma{2}.3$ first constructs the complete analysis and $r.\!\Lgamma{2}.\mathrm{accept}$ subsequently adds the acceptance edge to the unique vertex labeled $C!$. The frame displays the result of both firings.

\FloatBarrier

\begin{figure}[!htbp]
\centering
\includegraphics[width=\linewidth]{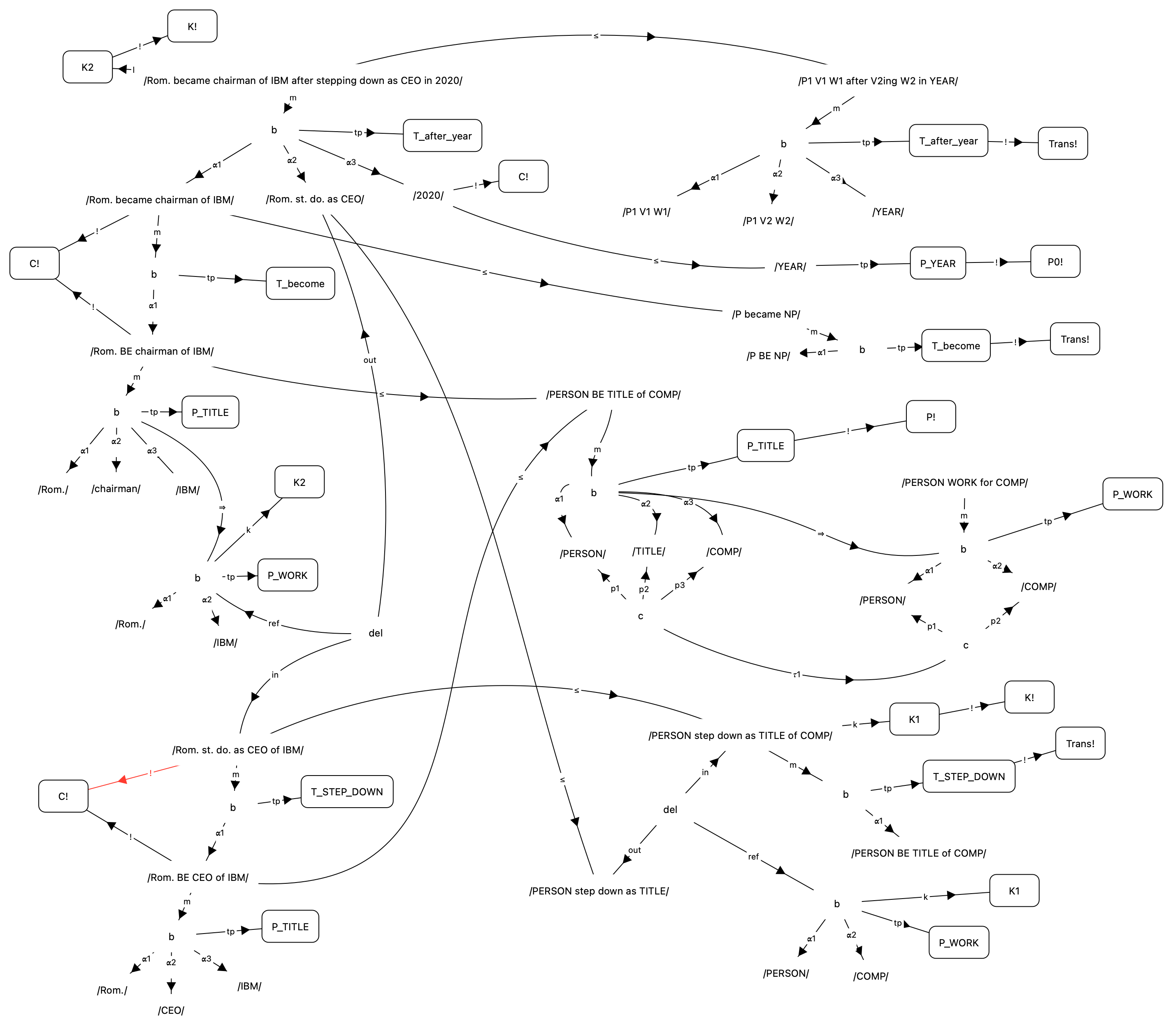}
\caption{Acceptance propagating to {\em Rometty stepped down as CEO of IBM}.}
\label{fig:journal-L5-expanded-acceptance}
\end{figure}

\Needspace{28\baselineskip}
Figure~\ref{fig:journal-L5-expanded-acceptance} shows acceptance propagating through the successful {\em step down} transformation. Because its output occurrence {\em Rometty BE CEO of IBM} is accepted, the reconstructed input occurrence {\em Rometty stepped down as CEO of IBM} now receives an acceptance edge to the unique vertex labeled $C!$.

\FloatBarrier

\begin{figure}[!htbp]
\centering
\includegraphics[width=\linewidth]{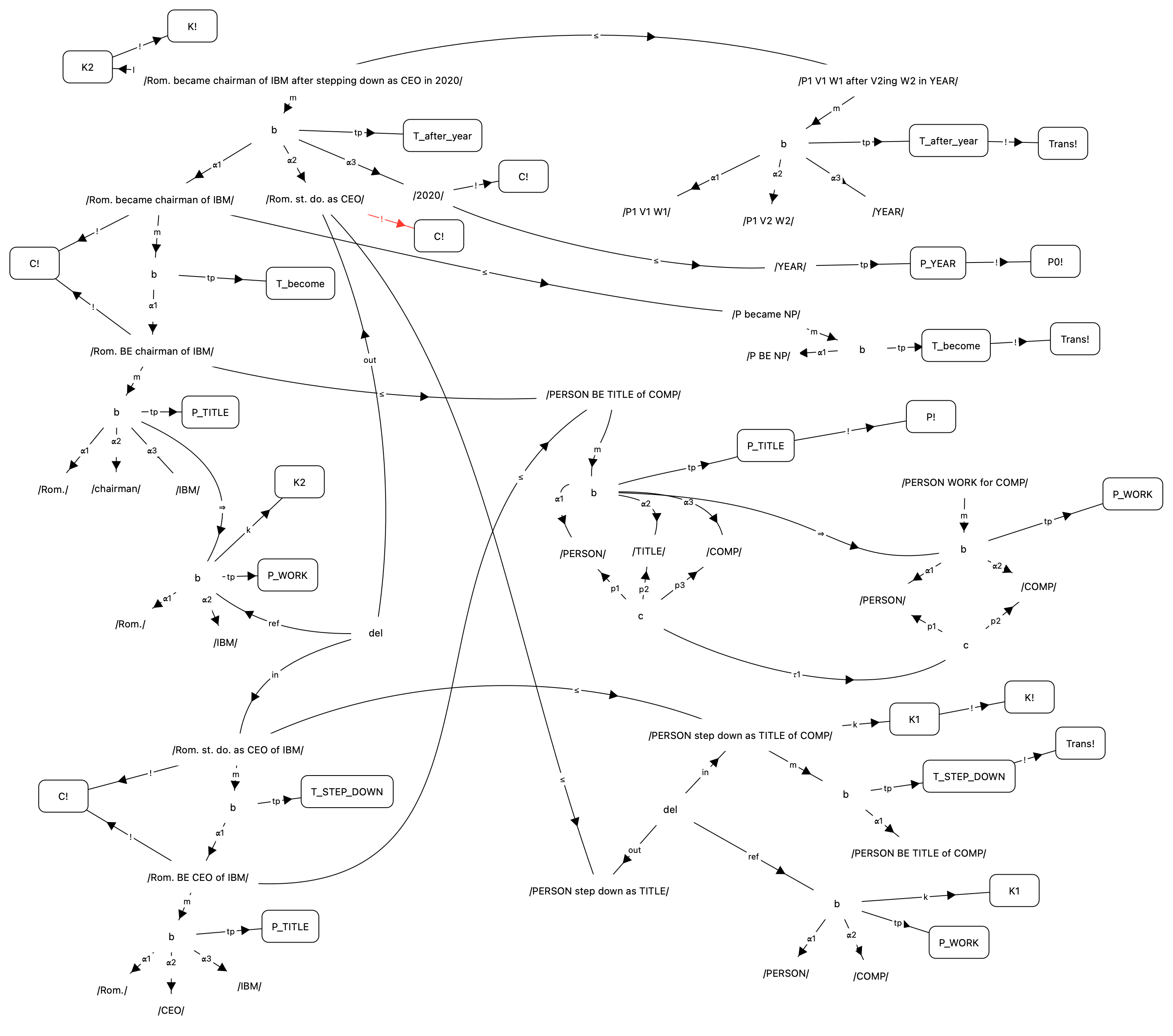}
\caption{Acceptance propagating to {\em Rometty stepped down as CEO}.}
\label{fig:journal-L5-compressed-acceptance}
\end{figure}

\Needspace{28\baselineskip}
Figure~\ref{fig:journal-L5-compressed-acceptance} shows acceptance propagating through the contextual deletion branch. Because the reconstructed $\mathrm{in}$ candidate {\em Rometty stepped down as CEO of IBM} is accepted and the supporting $\mathrm{ref}$ proposition that {\em Rometty} works for {\em IBM} belongs to the same scope $K2$, the compressed $\mathrm{out}$ occurrence {\em Rometty stepped down as CEO} receives an acceptance edge to the unique vertex labeled $C!$.

\FloatBarrier

\begin{figure}[!htbp]
\centering
\includegraphics[width=\linewidth]{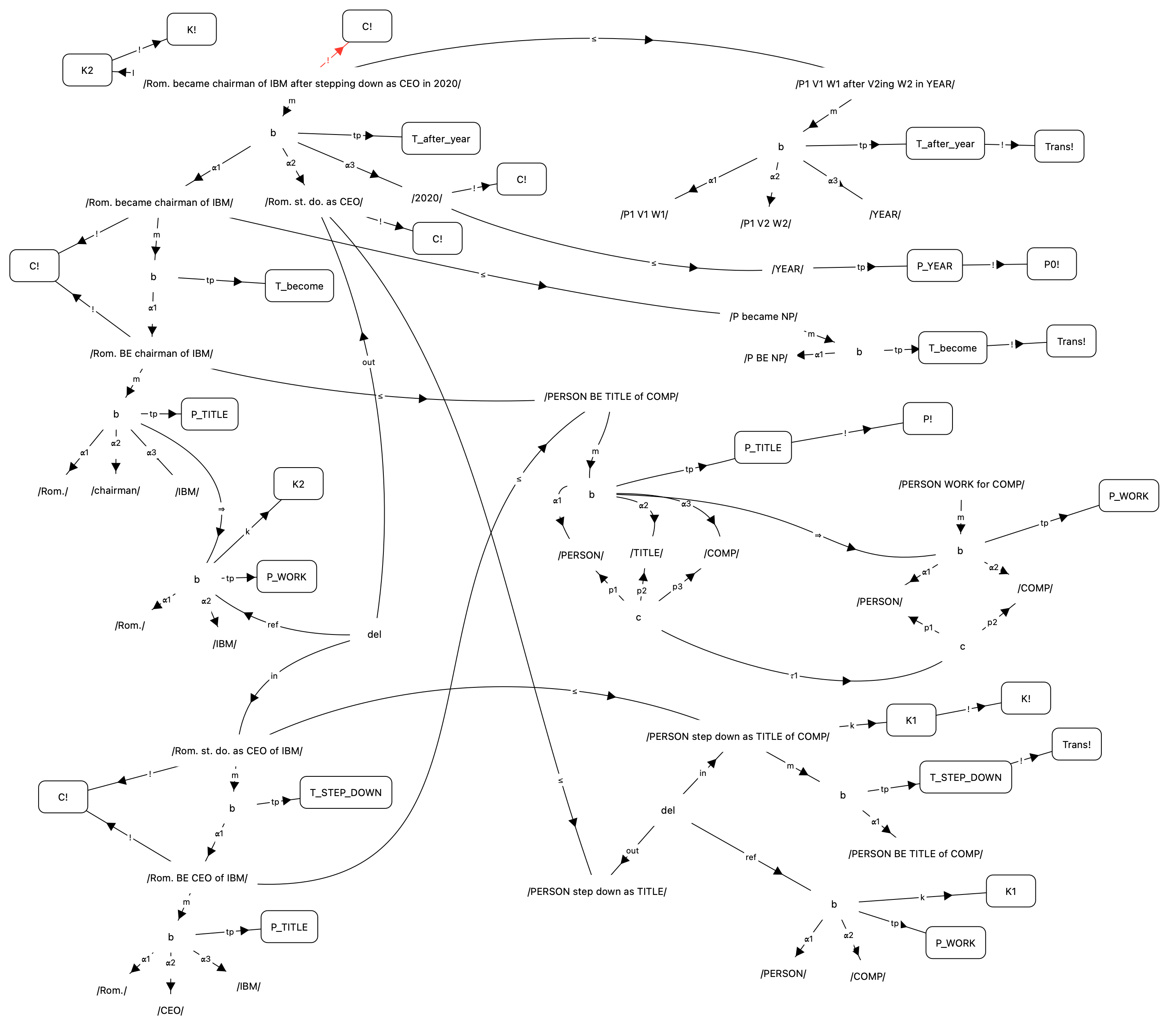}
\caption{Final propagation of acceptance.}
\label{fig:journal-L5-final-acceptance}
\end{figure}

\Needspace{28\baselineskip}
Figure~\ref{fig:journal-L5-final-acceptance} shows the final acceptance step. The three output occurrences of the top-level transformation---{\em Rometty became chairman of IBM}, {\em Rometty stepped down as CEO}, and {\em 2020}---have all been accepted. Acceptance therefore propagates through the successful top-level transformation, and the original sentence occurrence receives an acceptance edge to the unique vertex labeled $C!$. The sentence-specific analysis subgraph supporting this edge represents the meaning assigned by this branch. The figure also shows surrounding seed and proof structure; other parts of the complete seed graph remain omitted.

\FloatBarrier

%% file: sections/17_future_directions.tex
\section{Directions toward a Fuller Algebraic Account of Language}
\label{sec:future-directions}

While progressing from \(\Lgamma{0}\) to \(\Lgamma{5}\) we provided increasingly refined approximations to language; this progression, however, is not meant to complete what we called the algebraic description of the geometry of language. In fact, a fuller algebraic account remains future work.

In this section, we will briefly point to two directions that, it seems to us, are necessary to investigate to push the current description forward.

First, in Section~\ref{sec:syntactic-model-extension}, we showed that a sentence like “Rometty stepped down as CEO” can be fully analyzed if the context contains the information “Rometty worked for IBM” (which allows us to infer that the first sentence can be analyzed as “PERSON stepped down as TITLE of COMPANY” with the company being reconstructed as “IBM”). Restated differently, some constructions can erase some arguments if they can be reconstructed from context. While it is indeed the case that unambiguous knowledge (like “Rometty” working for “IBM”) allows such deletion and reconstruction, there are many cases where that knowledge is ambiguous. For instance, “Rometty” may have been mentioned in the context of another company as well. In that case, erasure and reconstruction are still possible if some ordering exists between the different hypotheses. The formal description of a more subtle deletion, while possible in principle, we hypothesize, goes beyond what we have done here.

A second direction concerns metaphor and conceptual blending. \citet{LakoffJohnson1980Metaphors} showed that metaphor, far from being peripheral, plays a central role in ordinary language and thought. \citet{FauconnierTurner1998ConceptualIntegration,FauconnierTurner2002WayWeThink} developed an explicit structural account of conceptual blending, in which selected structures from different mental spaces are integrated into a new space with emergent structure. We hypothesize that such operations could be expressed within the algebraic framework developed here; their formalization remains an important direction for future work.

%% file: sections/18_language_laws_revisited.tex
\Needspace{30\baselineskip}
\section{Language Laws Revisited}
\label{sec:language-laws-revisited}

As promised in section~\ref{sec:language-laws}, we are now ready to revisit the language laws. Recall that we seek a minimal set of language laws\footnote{Through a slight abuse of language, we call such a set “the” set of language laws even if it’s not expected to be unique} that would fully characterize language.

\begin{figure}[htbp]
  \centering
  \includegraphics[width=4.5in]{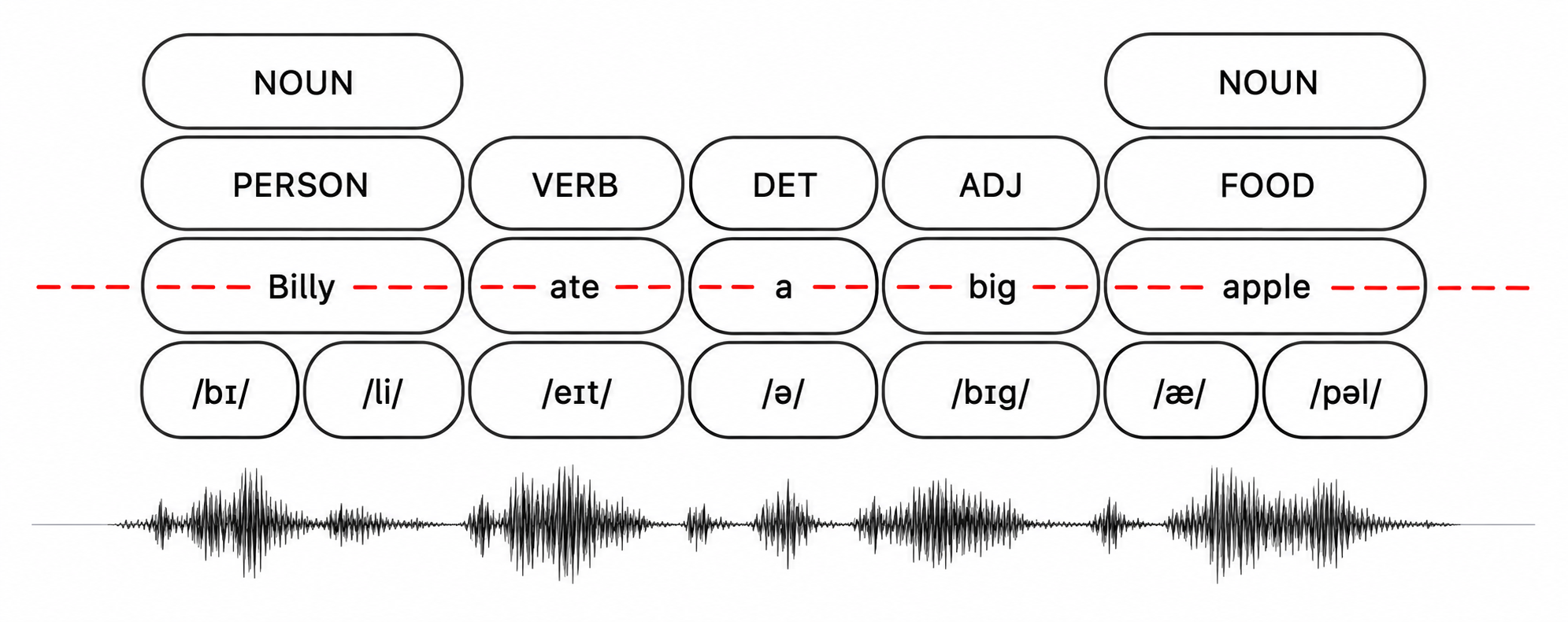}
  \caption{From the speech signal to a layered representation of \emph{Billy ate a big apple}. The red dashed line marks the word layer of conscious perception. The waveform is illustrative.}
  \label{fig:language-laws-consciousness}
\end{figure}

Figure~\ref{fig:language-laws-consciousness} presents the core object of this study and shows that $\gamma$-spaces are not only a convenient formal object but also a representation of a capability we hypothesize is fundamental to language. The fact that continuous sound waves need to be perceived as a sequence of discrete elements, as illustrated by the bottom two layers of that figure, is recognized as a basic feature of language. However, we contend here that the ability to perceive a superposition of abstract symbols (the blocks) is equally central\footnote{This also explains our preference for superposition over the Merge operation presented by \citet{BerwickChomsky2016WhyOnlyUs} as the starting point for the substrate laws. Whereas Merge recursively combines syntactic objects, superposition provides a common description of words over phonetic sequences and of further abstractions over word sequences. We therefore take this capacity for superposition as primitive in our proposed laws, without requiring a binary syntactic hierarchy as their starting point.}. Tradition tends to treat words as more concrete than abstract grammatical symbols, such as parts of speech like noun or verb, but it is not clear that words are less abstract than a part of speech. The dashed red line roughly indicates a level of consciousness: it suggests that, when asked “what did you just hear?”, the answer might be the sequence of words rather than the sequence of phonetic units, the actual sound waves, or a more abstract representation.

\FloatBarrier

\begin{figure}[htbp]
  \centering
  \includegraphics[width=6in]{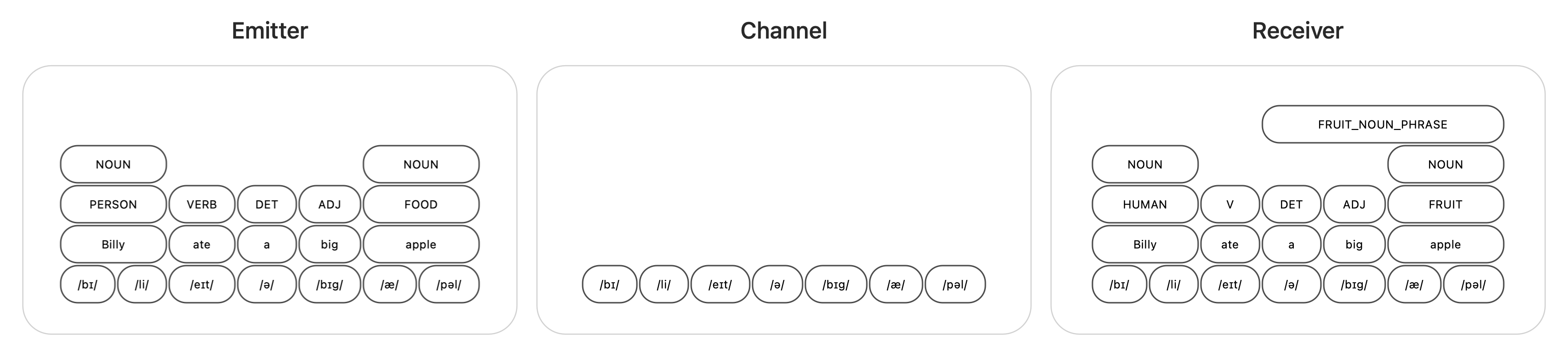}
  \caption{The emitter and receiver may construct different layered representations of the same sequence transmitted through the channel.}
  \label{fig:language-laws-communication}
\end{figure}

Figure~\ref{fig:language-laws-communication} takes us back to the laws of language. It states three fundamental properties: (1) the communication channel can be abstracted from its physical realization, the sound waves, and seen as only supporting strings of a free monoid, (2) both the emitter and the receiver can produce and perceive superpositions of symbols, represented by $\gamma$-spaces, even though the superposed abstract labels themselves are not transmitted through the channel, and (3) the abstract symbols superposed on the string transmitted through the channel do not have to be the same for the emitter and the receiver. This last point is important. Others have discussed communication without identical internal grammars or categories \citep{Dabrowska2012DifferentGrammars,SteelsKaplan1999Situated}; here, we express this possibility through potentially different $\gamma$-space representations of the same transmitted string. Communication need not require identical internal grammatical labels or representations in the emitter and receiver, although their interpretations of the transmitted string must support coherent communication.

\FloatBarrier

\begin{figure}[htbp]
  \centering
  \includegraphics[width=6in]{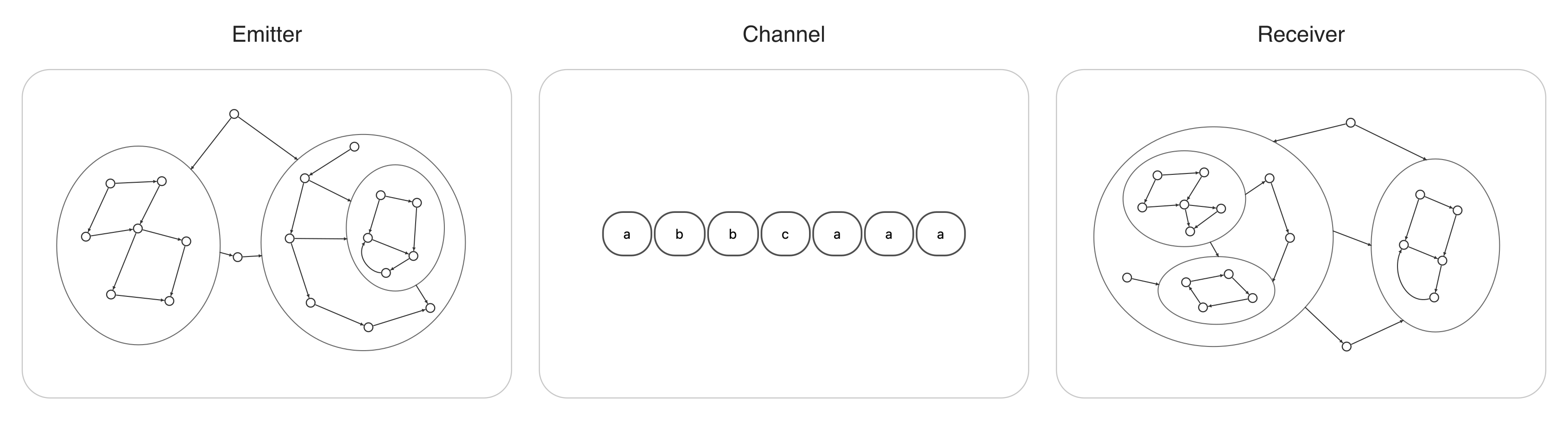}
  \caption{Schematic view of communication.}
  \label{fig:language-laws-semantic-communication}
\end{figure}

Figure~\ref{fig:language-laws-semantic-communication} illustrates that language is about communication and must be able to use a channel that supports only discrete sequences. Language must allow the emitter, with a given worldview, to coherently modify the receiver’s worldview. When introducing language laws in section~\ref{sec:language-laws}, we noted that formalizing these laws was well beyond our reach; the difficulty of fully formalizing what this figure represents is one reason for this fundamental hurdle. In that figure, the two hypergraphs represent the emitter’s and the receiver’s worldviews. The two hypergraphs need not be identical: successful communication need not reproduce the emitter’s mental representation identically in the receiver. Here, the hypergraphs are schematic representations, not an attempt at a theory of mind or a theory of cognition. For the communication requirement, we seek a characterization of the effect on the receiver’s mental representation only insofar as that characterization relates to the definition of language. We intuit that a working definition of communication, whether based on hypergraphs or otherwise, will not be unique. As with the definition of computability with Turing Machines, which is equivalent to many other definitions of computability (RAM Machines, lambda calculus, ...), a working definition of communication, in the context of defining language, will likely be equivalent to an entire class of very different formalisms. At this point, we leave entirely open what it means for language communication to modify the receiver’s worldview coherently.

\FloatBarrier

\begin{figure}[htbp]
  \centering
  \includegraphics[width=6in]{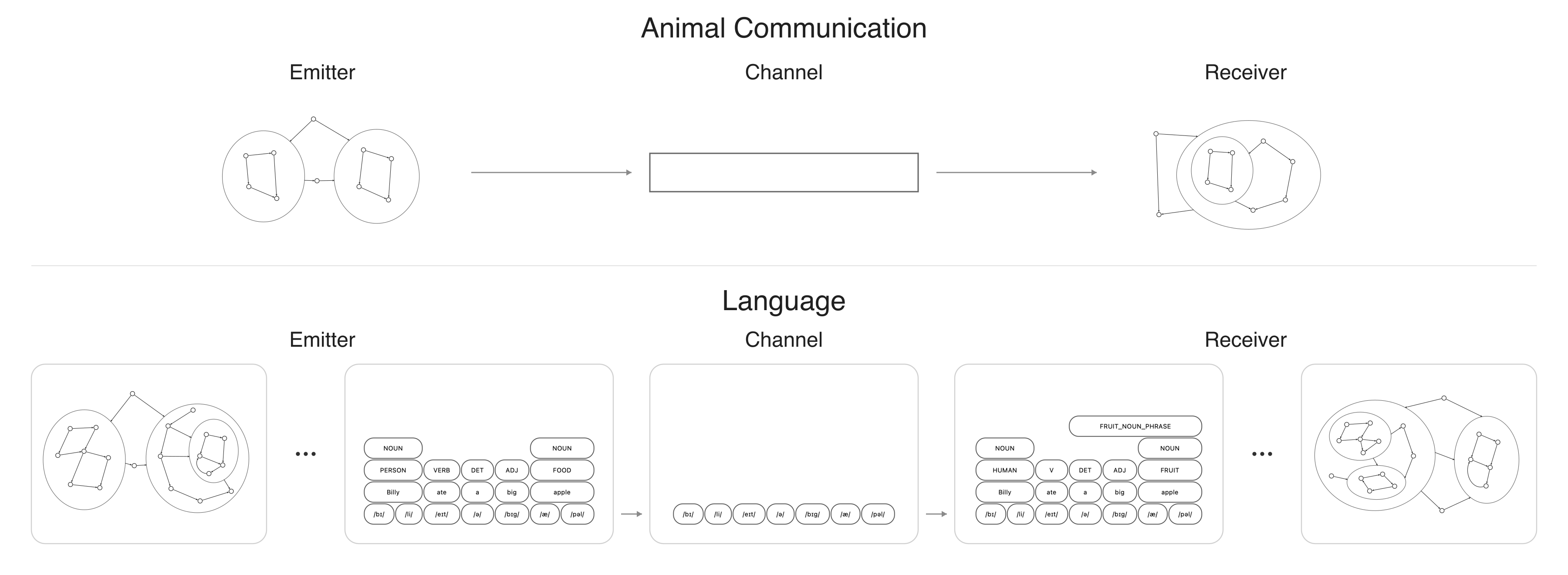}
  \caption{Animal communication and language.}
  \label{fig:language-laws-animal-communication}
\end{figure}
\FloatBarrier

Figure~\ref{fig:language-laws-animal-communication} combines the two previous figures at the bottom and contrasts them with nonlinguistic communication (including how animals communicate). The three dots between the hypergraphs and the $\gamma$-spaces are significant, however. They indicate that this part can be left undefined. In other words, when defining the minimum characteristics of language, its laws, we propose that it suffices, starting from the center and moving outwards, to state that the channel consists of sequences of discrete elements, that before emission and after reception, the emitter and the receiver have the $\gamma$-space ability, the ability to superpose abstract symbols, and that, somehow, communication involves the coherent alteration of the receiver’s worldview. This allows us to restate the language laws by combining substrate and communication. The Box Laws and the Learnability Law remain unchanged; their abbreviated formulations below retain all the qualifications of their earlier statements.

We can now identify the storage units constrained by the Bird Law: each individual \(\gamma\)-space in the seed graph's \(G.\gamma\subseteq\mathbb G(\Sigma)\), each rewriting transformation in \(G.\tau\subseteq\mathbb T_{\mathrm{rw}}(\Sigma)\) used on a seed-graph edge or in a rewrite rule, and each component transformation in a finite combination specifying \(G.\tau_M\in\mathbb T(\Sigma)\). Each of these units must have a small stored description. For a transformation, this bound applies to its stored presenting specification. The main transformation may therefore combine many small units.

\begin{figure}[!htbp]
\begin{mdframed}[roundcorner=10pt, linewidth=1pt,nobreak]  
    \textbf{Language Laws}

\begin{itemize}
    \item \textbf{Substrate Communication Laws}
    \begin{itemize}
        \item \textbf{SC.I} Language uses strings from free monoids as a communication channel (Free Monoid Law)
	\item \textbf{SC.II} The emitter before emission and the receiver after reception can superpose abstract symbols over ranges of the string, forming their respective $\gamma$-spaces (Gamma Space Law)
        \item \textbf{SC.III} Communication involves a coherent modification of worldviews (Communication Law)
    \end{itemize}
    
     \item \textbf{Box Laws}
    \begin{itemize}
        \item \textbf{B.I} Global Storage size is constrained
        \item \textbf{B.II} Unit of storage size is constrained (the “bird” law)
        \item \textbf{B.III} Output size is constrained
    \end{itemize}
        
         \item \textbf{Learning Law}
    \begin{itemize}
        \item \textbf{L.I} Language is learnable
    \end{itemize}

\end{itemize}
\end{mdframed}
\caption{Summary of the minimum characteristics of language: the language laws.}
\label{fig:language-laws-summary}
\end{figure}
\FloatBarrier

The set of language laws will seem very small to many, and in many ways it is. It appears to gloss over many attributes generally associated with language. Dividing these missing attributes, or characteristics, into two clearly separate categories helps clarify the concept of language laws as a minimum set of characteristics. The first category includes characteristics that, while not mentioned directly, can be derived from the set of laws. Such an example, we hypothesize, is the property that languages are not static and evolve; stated differently, the dynamic nature of language should be deducible from any formalization of language that verifies the laws. The second category consists of characteristics derived from the fact that language is embodied in human experience. For instance, even though the laws mention discrete sequences, they are independent of the fact that actual human language is actually grounded in sounds. That last fact, although not directly associated with the nature of language, we contend, affects our experience in many ways. For instance, variation in pitch, intensity, and rhythm helps convey a wide range of emotions. Within the view of the core set of language laws, such properties, which lie outside of what can be deduced from this core, are seen as being developed symbiotically with language rather than being core properties of language. Facial expressions fall under the same category.

%% file: sections/19_conclusions.tex
\section{Conclusion}
\label{sec:conclusion}

So, what is language? Zellig S. Harris, and many after him, have reformulated that question as a stronger one: can language be described as a mathematical object? That is, can we formally define an object that captures language's properties? In the present work, we have considered an even stronger version of that question: can language be described as a simple mathematical object derived from a very small set of properties? What we hope to have shown is that this version of the question, while not fully answered, is answerable.

The whole algebraic apparatus presented here derives from a single posited property: our ability to superpose abstract symbols over discrete sequences. This ability, which we expressed in the form of \(\gamma\)-spaces, \(\gamma\)-transformations, and their algebraic properties, allowed us to describe an increasing range of linguistic phenomena using graph-rewriting rules. These approximations, from \(\Lgamma{1}\) through \(\Lgamma{5}\), allowed us to describe the syntactic analysis of simple and complex sentences as well as some aspects generally associated with semantics and logic.

\(\gamma\)-spaces, \(\gamma\)-transformations, and graph-rewriting rules, however, do not, by themselves, provide a full formal definition of language. As stated in the introduction, they provide only the set of constraints, which we also call the geometry of language, under which language can be fully defined. This second part, which we leave largely open, is addressed only insofar as these algebraic objects allow us to define languages as solutions to machine learning-like problems (see in particular Section~\ref{sec:L1-learning}).

The central question of linguistics, the “language question”, as we see it, is not how language appeared, as is sometimes stated, but simply “what is language?”. It is the central question because, if it is answered properly, it should also provide a foundation for addressing the other questions, which we see as secondary, such as “how did it appear?”, “how is it learned?”, “how does it convey information?” etc. The very simplicity of the formalism presented here and its potential to represent large-scale linguistic descriptions point to another, more philosophical question, a question we leave open: is language a mathematical object first? A positive answer would state that language is not biological and cultural first, but rather that biology and culture are the substrate allowing the emergence of an object that, because of its simplicity, would emerge in vastly different contexts.

%% file: sections/appendix_gamma_space_monoid.tex
\section{Proofs for Section~\ref{sec:gamma-space-monoid}: Structural Equivalence
and the \texorpdfstring{\(\gamma\)}{Gamma}-Space Monoid}
\label{app:gamma-space-free-monoid}

\begin{proposition}
\label{prop:gamma-space-monoid-appendix}
The operation \(\cdot\) is associative. Consequently,
\[
\bigl(\mathbb{G}(\Sigma)/\mathcal{R}_s,\cdot,[\emptyset]_s\bigr)
\]
is a monoid.
\end{proposition}

\begin{proof}
The proof is straightforward.
\end{proof}

\begin{proposition}
\label{prop:gamma-space-free-monoid-appendix}
The monoid \(\mathbb{G}(\Sigma)/\mathcal{R}_s\) is free on the set
\(\mathcal{A}_\Sigma\). If \(\Sigma\ne\emptyset\), then
\(\mathcal{A}_\Sigma\) is infinite.
\end{proposition}

\begin{proof}
Let \(G\) be a nonempty canonical representative with \(r=\lambda(G)\). For
each internal position \(j\in\{1,\ldots,r-1\}\), set
\[
G^-_j:=\{(s,\ell,e)\in G\mid e\le j\},
\qquad
G^+_j:=\{(s,\ell,e)\in G\mid s\ge j\}.
\]
The class \([G]_s\) has a factorization into two nonidentity classes at
position \(j\) exactly when
\[
G=G^-_j\cup G^+_j
\qquad\text{and}\qquad
j\in\operatorname{pos}(G^-_j)\cap\operatorname{pos}(G^+_j).
\]
In that case no block crosses \(j\), both sides use \(j\) as their common
boundary, and
\[
[G]_s=[G^-_j]_s\cdot[\tau_{-j}(G^+_j)]_s.
\]
Conversely, every product of two nonidentity classes satisfies this condition
at the last position of its first factor. The positions satisfying the
condition are intrinsic to \(G\) and linearly ordered. Splitting \(G\) at all
of them therefore gives its unique factorization into indecomposable classes:
any factor boundary must satisfy the condition, and an indecomposable factor
can contain no further position that satisfies it. Hence multiplication
induces a bijection from \(\mathcal{A}_\Sigma^*\) to
\(\mathbb{G}(\Sigma)/\mathcal{R}_s\), and this bijection is a monoid
isomorphism.

Now suppose that \(\Sigma\ne\emptyset\), and fix \(a\in\Sigma\). For each
\(n\ge2\), let
\[
G_n
:=
\{(i-1,a,i)\mid 1\le i\le n\}
\cup
\{(0,a,n)\}.
\]
The block \((0,a,n)\) crosses every internal position, so \([G_n]_s\) is
indecomposable. These classes are pairwise distinct because
\(\lambda(G_n)=n\). Thus \(\mathcal{A}_\Sigma\) is infinite.
\end{proof}

\begin{corollary}
\label{cor:gamma-space-not-finitely-generated-appendix}
If \(\Sigma\ne\emptyset\), then
\(\mathbb{G}(\Sigma)/\mathcal{R}_s\) is not finitely generated and is not
isomorphic to \(\Delta^*\) for any finite alphabet \(\Delta\).
\end{corollary}

\begin{proof}
This follows immediately from Proposition~\ref{prop:gamma-space-free-monoid-appendix}.
\end{proof}

%% file: sections/appendix_positional_relations.tex
\section{Proofs for Section~\ref{sec:positional-relations}: Positional Relations}
\label{app:positional-relations}

\begin{proposition}[Classification of positional relations]
\label{prop:number-positional-relations-appendix}
There are exactly \(13\) primitive order types, and there is a canonical
bijection
\[
\PosRel \cong \mathcal P(\mathcal T).
\]
Consequently,
\[
\lvert\PosRel\rvert=2^{13}=8{,}192.
\]
\end{proposition}

\begin{proof}
For \(x=(s_x,e_x)\) and \(y=(s_y,e_y)\), list the distinct elements of
\(E(x,y)\) in increasing order and replace them by their ranks
\(1,\ldots,\lvert E(x,y)\rvert\). This gives a unique normalized
representative of the primitive order type of \((x,y)\).

If all four endpoints are distinct, the constraints \(s_x<e_x\) and
\(s_y<e_y\) leave the following six normalized representatives:
\[
\begin{gathered}
((1,2),(3,4)),\quad ((1,3),(2,4)),\quad ((1,4),(2,3)),\\
((2,3),(1,4)),\quad ((2,4),(1,3)),\quad ((3,4),(1,2)).
\end{gathered}
\]
If exactly one endpoint is shared, the six representatives are
\[
\begin{gathered}
((1,2),(1,3)),\quad ((1,2),(2,3)),\quad ((1,3),(1,2)),\\
((1,3),(2,3)),\quad ((2,3),(1,2)),\quad ((2,3),(1,3)).
\end{gathered}
\]
If both endpoints are shared, the ranges are equal and the sole representative
is \(((1,2),(1,2))\). These \(6+6+1=13\) cases are exactly the equivalence
classes described after Definition~\ref{def:positional-relation}.

By positional invariance, every \(\rho\in\PosRel\) is constant on each
primitive order type and is therefore the union of a unique subset of
\(\mathcal T\). Conversely, every union of primitive order types satisfies the
invariance condition. This establishes the stated bijection and the count.
\end{proof}

%% file: sections/appendix_gamma_space_relation_graphs.tex
\section{Proofs for Section~\ref{sec:gamma-space-relation-graphs}:
  \texorpdfstring{\(\gamma\)}{Gamma}-Spaces as Positional-Relation Graphs}
\label{app:gamma-space-relation-graphs}

\begin{proposition}[Structural equivalence refines graph equivalence]
\label{prop:structural-implies-graph-equivalence-appendix}
For every \(P\subseteq\PosRel\) and every
\(g,h\in\mathbb{G}(\Sigma)\),
\[
g\mathrel{\mathcal R_s}h
\quad\Longrightarrow\quad
g\cong_P h.
\]
For a restricted relation signature, the converse can fail.
\end{proposition}

\begin{proof}
Suppose that \(g\mathrel{\mathcal R_s}h\), witnessed by a strictly increasing
bijection \(f\colon\operatorname{pos}(g)\to\operatorname{pos}(h)\) such that
\(f_*(g)=h\). The map
\[
\varphi\colon g\to h,
\qquad
\varphi(b):=f_*(b),
\]
is a bijection that preserves block labels. Positional invariance of each
relation in \(P\) gives, for every \(b_1,b_2\in g\) and \(\rho\in P\),
\[
b_1\,\rho\,b_2
\quad\Longleftrightarrow\quad
\varphi(b_1)\,\rho\,\varphi(b_2).
\]
Thus \(\varphi\) is an isomorphism
\(\Gamma_P(g)\to\Gamma_P(h)\), so \(g\cong_P h\).

To see that the converse can fail, assume that \(a,b\in\Sigma\) are distinct
and let
\[
g=\{(0,a,1),(2,b,3)\},
\qquad
h=\{(0,a,2),(1,b,3)\}.
\]
For the restricted signature \(P_1\), both graphs have only the aligned loop
at each of their two vertices. The bijection matching vertices with equal
labels is therefore a graph isomorphism, so \(g\cong_{P_1}h\). However, the
\(a\)-block strictly precedes the \(b\)-block in \(g\) and crosses it in
\(h\), so the two \(\gamma\)-spaces are not structurally equivalent.
\end{proof}

%% file: sections/appendix_gamma_space_order.tex
\section{Proofs for Section~\ref{sec:gamma-space-order}: Partial Order of
  \texorpdfstring{\(\gamma\)}{Gamma}-Spaces}
\label{app:gamma-space-order}

\begin{proposition}[Preorder and quotient order]
\label{prop:gamma-space-order-appendix}
The relation \(\leq\) is a preorder on \(\mathbb{G}(\Sigma)\), is invariant
under structural equivalence in both arguments, and satisfies
\[
A\leq B\text{ and }B\leq A
\quad\Longleftrightarrow\quad
A\mathrel{\mathcal R_s}B.
\]
Consequently, the induced relation
\[
[A]_s\leq[B]_s
\quad\Longleftrightarrow\quad
A\leq B
\]
is a partial order on \(\mathbb{G}(\Sigma)/\mathcal R_s\). Its greatest
element is \([\emptyset]_s\).
\end{proposition}

\begin{proof}
The identity map on \(\operatorname{pos}(A)\) witnesses \(A\leq A\). If
\(A\leq B\) is witnessed by \(f\) and \(B\leq C\) is witnessed by \(g\),
then \(f\circ g\) is strictly increasing and
\[
(f\circ g)_*(C)
\subseteq f_*(B)
\subseteq A.
\]
Hence \(A\leq C\).

For invariance under structural equivalence, suppose that
\(A\mathrel{\mathcal R_s}A'\) is witnessed by
\(\alpha\colon\operatorname{pos}(A)\to\operatorname{pos}(A')\), and choose a
witness
\(\beta\colon\operatorname{pos}(B')\to\operatorname{pos}(B)\) for
\(B'\mathrel{\mathcal R_s}B\). If \(f\) witnesses \(A\leq B\), then
\(\alpha\circ f\circ\beta\) is a strictly increasing map from
\(\operatorname{pos}(B')\) to \(\operatorname{pos}(A')\), and
\[
(\alpha\circ f\circ\beta)_*(B')\subseteq A'.
\]
Thus \(A'\leq B'\), and symmetry of \(\mathcal R_s\) gives the converse
implication. The relation therefore descends to structural classes.

If \(A\leq B\), then the witnessing map is injective on blocks, so
\(\lvert B\rvert\leq\lvert A\rvert\). If both \(A\leq B\) and \(B\leq A\),
the two \(\gamma\)-spaces have the same number of blocks. For a witness \(f\)
of \(A\leq B\), the inclusion \(f_*(B)\subseteq A\) must then be equality.
Every endpoint of \(A\) consequently lies in the image of \(f\), so \(f\) is
a strictly increasing bijection from \(\operatorname{pos}(B)\) to
\(\operatorname{pos}(A)\). Thus \(A\mathrel{\mathcal R_s}B\). Conversely, a
structural-equivalence bijection and its inverse witness the two inequalities.
This proves antisymmetry on the quotient.

Finally, for every \(A\), the unique map
\(\operatorname{pos}(\emptyset)\to\operatorname{pos}(A)\) witnesses
\(A\leq\emptyset\). Hence every structural class lies below
\([\emptyset]_s\).
\end{proof}

%% file: sections/appendix_gamma_regex.tex
\section{Appendix to Section~\ref{sec:gamma-regex}:
  \texorpdfstring{\(\gamma\)}{Gamma}-Regex}
\label{app:gamma-regex}

This appendix gives the formal matching definitions deferred from
Section~\ref{sec:gamma-regex}.

\begin{definition}[\(r\)-tree match]
\label{def:r-tree-match}
Given a \(\gamma\)-space \(g\in\mathbb G(\Sigma)\) and an \(r\)-tree \(R\),
an \emph{\(r\)-tree match} is a pair \((\mathrm{range},B)\), where
\begin{itemize}
  \item \(\mathrm{range}=(s,e)\in\Ranges\); and
  \item \(B\subseteq g\) is the set of blocks matched by \(R\) over that
    range.
\end{itemize}
\end{definition}

\begin{definition}[Match set for \(r\)-trees]
\label{def:r-match-set}
An \emph{\(r\)-tree match set} is a finite set
\[
\mathcal S=\{m_1,m_2,\ldots,m_k\}
\]
whose elements are \(r\)-tree matches.
\end{definition}

\begin{definition}[Recursive match-set construction for \(r\)-trees]
\label{def:recursive-r-match-construction}
Given an \(r\)-tree and a \(\gamma\)-space \(g\), define the match set
\(\mathcal S(n,g)\) associated with each node \(n\) recursively by node type.

If \(n\) is a leaf, then
\[
\mathcal S(n,g)
=
\{((s,e),\{(s,\ell,e)\})
  \mid (s,\ell,e)\in g,\ \ell=n.\mathrm{label}\}.
\]

If \(n\) has type \(\mathrm{posop}\), let
\[
\mathcal S_L=\mathcal S(\operatorname{left}(n),g),
\qquad
\mathcal S_R=\mathcal S(\operatorname{right}(n),g).
\]
Then
\[
\mathcal S(n,g)
=
\left\{
\left(n.\mathrm{pop}(\mathrm{range}_L,\mathrm{range}_R),
      B_L\cup B_R\right)
\;\middle|\;
\begin{aligned}
 &(\mathrm{range}_L,B_L)\in\mathcal S_L,\\
 &(\mathrm{range}_R,B_R)\in\mathcal S_R,\\
 &n.\mathrm{pop}(\mathrm{range}_L,\mathrm{range}_R)
   \text{ is defined}
\end{aligned}
\right\}.
\]
For an \(r\)-tree \(R\) with root \(r\), define
\[
\operatorname{Match}(R,g):=\mathcal S(r,g).
\]
\end{definition}

\begin{definition}[Basic \(r\)-expression and \(\gamma\)-regex]
\label{def:gamma-regex}
A \emph{basic \(r\)-expression} is an \(r\)-tree \(R\). A
\emph{\(\gamma\)-regex} is a finite set
\[
\mathcal R=\{R_1,R_2,\ldots,R_k\},
\qquad k\geq1,
\]
of basic \(r\)-expressions. Its match set against a \(\gamma\)-space \(g\)
is
\[
\operatorname{Match}(\mathcal R,g)
:=
\bigcup_{i=1}^{k}\operatorname{Match}(R_i,g).
\]
\end{definition}

%% file: sections/appendix_simple_gamma_transformations.tex
\section{Appendix to Section~\ref{sec:simple-gamma-transformations}:
  First Simple \texorpdfstring{\(\gamma\)}{Gamma}-Transformations}
\label{app:simple-gamma-transformations}

This appendix gives the serialization and recursive matching definitions
deferred from Section~\ref{sec:simple-gamma-transformations}.

\begin{definition}[Serialization of a t-tree]
\label{def:t-tree-serialization}
For a node \(n\), define \(\operatorname{ser}_t(n)\) recursively. Write \(c\)
for the only child of a minus node and \(n_1,n_2\) for the first and second
children of a binary node. Then
\[
\operatorname{ser}_t(n)
=
\begin{cases}
n.\mathrm{label},
  & n.\mathrm{type}\in\{\mathrm{leaf},\mathrm{plusname}\},\\[2pt]
(-\;\operatorname{ser}_t(c)),
  & n.\mathrm{type}=\mathrm{minus},\\[2pt]
(+\;n_1.\mathrm{label}\;\operatorname{ser}_t(n_2)),
  & n.\mathrm{type}=\mathrm{plus},\\[2pt]
\operatorname{ser}_t(n_1)\operatorname{ser}_t(n_2),
  & n.\mathrm{type}=\mathrm{posop}\text{ and }
    n.\mathrm{pop}=\mathbin{\cdot},\\[2pt]
(n.\mathrm{pop}\;\operatorname{ser}_t(n_1)\mathbin{\vert}
  \operatorname{ser}_t(n_2)),
  & n.\mathrm{type}=\mathrm{posop}\text{ and }
    n.\mathrm{pop}\ne\mathbin{\cdot}.
\end{cases}
\]
For a t-tree \(t\) with root \(r\), define
\[
\operatorname{ser}_t(t):=\operatorname{ser}_t(r).
\]
A \emph{t-expression} is a serialized form
\(e=\operatorname{ser}_t(t)\) together with its specified underlying t-tree
\(t\). The t-tree is the formal object; the t-expression is linear notation
for it.
\end{definition}

To compute a simple \(\gamma\)-transformation, we first define the information
propagated from each node. Each possible output at a node is called a t-tree
match.

\begin{definition}[t-tree match]
\label{def:t-tree-match}
Given a \(\gamma\)-space \(g\in\mathbb G(\Sigma)\), a \emph{t-tree match
against \(g\)} is a tuple \((\mathrm{range},B,A,D)\), where:
\begin{itemize}
  \item \(\mathrm{range}=(s,e)\in\Ranges\);
  \item \(B\subseteq g\) is the set of matched blocks;
  \item \(A\subseteq\mathbb L(\Sigma)\) is a finite set of blocks to be
    added; and
  \item \(D\subseteq B\) is the set of blocks to be deleted.
\end{itemize}
For \(m=(\mathrm{range},B,A,D)\), write
\[
m.\mathrm{range}=\mathrm{range},
\qquad
m.\mathrm B=B,
\qquad
m.\mathrm A=A,
\qquad
m.\mathrm D=D
\]
for its component projections.
\end{definition}

As in \(\gamma\)-regex matching, a t-tree match records the overall range and
the matched blocks. It also records the blocks \(A\) to be added and the
blocks \(D\) to be deleted. Since multiple patterns may be detected in the
same \(\gamma\)-space, we collect matches into match sets.

\begin{definition}[Match set for t-trees]
\label{def:t-tree-match-set}
A \emph{match set} is a finite set
\(\mathcal S=\{m_1,m_2,\ldots,m_k\}\), where each \(m_i\) is a t-tree match.
\end{definition}

\begin{definition}[Recursive match-set construction]
\label{def:t-tree-recursive-match}
Given a t-tree \(t\) and a \(\gamma\)-space \(g\), define the match set
\(\mathcal S(n,g)\) for every node \(n\) of \(t\), recursively by node type.

\textbf{Case 1: Leaf nodes.} If \(n.\mathrm{type}=\mathrm{leaf}\), then
\[
\mathcal S(n,g)
=
\left\{
\left((s,e),\{(s,\ell,e)\},\emptyset,\emptyset\right)
\;\middle|\;
(s,\ell,e)\in g,\ \ell=n.\mathrm{label}
\right\}.
\]

\textbf{Case 2: Plusname nodes.} If
\(n.\mathrm{type}=\mathrm{plusname}\), then
\[
\mathcal S(n,g)=\emptyset.
\]

\Needspace{8\baselineskip}
\begin{samepage}
\textbf{Case 3: Plus nodes.} If \(n.\mathrm{type}=\mathrm{plus}\), let \(\ell\) be the label of the first child and let \(\mathcal S_1\) be the match set of the second child. For each \(m_1=(\mathrm{range}_1,B_1,A_1,D_1)\in\mathcal S_1\), include \(m_2=(\mathrm{range}_2,B_2,A_2,D_2)\) in \(\mathcal S(n,g)\), where
\begin{itemize}
  \item \(B_2=B_1\);
  \item \(\mathrm{range}_2=\mathrm{range}_1\);
  \item \(A_2=A_1\cup\{(s,\ell,e)\}\), where \((s,e)=\mathrm{range}_2\); and
  \item \(D_2=D_1\).
\end{itemize}
\end{samepage}

\textbf{Case 4: Minus nodes.} If \(n.\mathrm{type}=\mathrm{minus}\), let
\(\mathcal S_1\) be the match set of its child. For each
\(m_1=(\mathrm{range}_1,B_1,A_1,D_1)\in\mathcal S_1\), include
\(m_2=(\mathrm{range}_2,B_2,A_2,D_2)\) in \(\mathcal S(n,g)\), where
\begin{itemize}
  \item \(B_2=B_1\);
  \item \(\mathrm{range}_2=\mathrm{range}_1\);
  \item \(A_2=A_1\); and
  \item \(D_2=D_1\cup B_1\).
\end{itemize}

\textbf{Case 5: Positional-operator nodes.} If
\(n.\mathrm{type}=\mathrm{posop}\), let
\[
\mathcal S_L=\mathcal S(\operatorname{child}_1(n),g),
\qquad
\mathcal S_R=\mathcal S(\operatorname{child}_2(n),g).
\]
Then
\[
\mathcal S(n,g)
=
\left\{
\left(\rho,B_L\cup B_R,A_L\cup A_R,D_L\cup D_R\right)
\;\middle|\;
\begin{aligned}
 &(\mathrm{range}_L,B_L,A_L,D_L)\in\mathcal S_L,\\
 &(\mathrm{range}_R,B_R,A_R,D_R)\in\mathcal S_R,\\
 &\rho=n.\mathrm{pop}(\mathrm{range}_L,\mathrm{range}_R)
   \text{ is defined}
\end{aligned}
\right\}.
\]
\end{definition}

%% file: sections/appendix_fixed_point_saturation.tex
\section{Appendix to Section~\ref{sec:fixed-point-saturation}:
  Fixed-Point Saturation}
\label{app:fixed-point-saturation}

\begin{proposition}
\label{prop:regular-plus-finite-saturation-appendix}
For every \(\tau\in\mathbb T_{\mathrm{reg+}}(\Sigma)\) and every extended
state \((g_0,O_0)\in\mathbb G_{\mathrm{ext}}(\Sigma)\), the sequence defined
by
\[
(g_{i+1},O_{i+1})=\widehat{\tau}(g_i,O_i)
\]
is eventually constant. If \((g_\star,O_\star)\) denotes its eventual value,
then
\[
\widehat{\tau}(g_\star,O_\star)=(g_\star,O_\star).
\]
\end{proposition}

\begin{proof}
Let \(P\) be the finite set of endpoints occurring in \(g_0\cup O_0\), and
define
\[
U
:=
\left\{
(s,\ell,e)\in\mathbb L(\Sigma)
\;\middle|\;
s,e\in P
\right\}.
\]
The set \(U\) is finite because both \(P\) and \(\Sigma\) are finite. Every
positional operator reuses endpoints from its operand ranges, and every added
block has a label in \(\Sigma\). Deletions only move existing live blocks into
the deletion memory. It follows, by induction over the regular stages of
\(\widehat{\tau}\) and then over the iterates, that
\[
g_i\cup O_i\subseteq U
\qquad\text{for every }i\geq0.
\]

Consider one full iteration
\[
(g_{i+1},O_{i+1})=\widehat{\tau}(g_i,O_i).
\]
Every component lift updates the deletion memory by taking a union, so
\(O_i\subseteq O_{i+1}\). If this inclusion is strict, then
\(\lvert O_i\rvert<\lvert O_{i+1}\rvert\). If \(O_i=O_{i+1}\), monotonicity
of the deletion memory within the component stages implies that no stage adds
a new tombstone. For a component lift \(\widehat{\sigma}\), this means that
\(\Delta^-_\sigma(g)\) is contained in the current deletion memory \(O\).
Since \(\Delta^-_\sigma(g)\subseteq g\) and \(g\cap O=\emptyset\), it follows
that \(\Delta^-_\sigma(g)=\emptyset\). Thus that stage cannot remove a live
block. Applying this argument to every component stage gives
\(g_i\subseteq g_{i+1}\) whenever \(O_i=O_{i+1}\).

Consequently, on every iteration for which the extended state changes, either
\(\lvert O_i\rvert\) strictly increases, or \(\lvert O_i\rvert\) is unchanged
and \(\lvert g_i\rvert\) strictly increases. Hence the pair
\[
\bigl(\lvert O_i\rvert,\lvert g_i\rvert\bigr)
\]
strictly increases in lexicographic order on every nonfixed iteration. Both
coordinates are bounded by \(\lvert U\rvert\), so only finitely many such
increases are possible. The sequence is therefore eventually constant, and
its eventual value \((g_\star,O_\star)\) satisfies
\[
\widehat{\tau}(g_\star,O_\star)=(g_\star,O_\star).
\]
\end{proof}

%% file: sections/appendix_fst_application.tex
\section{Appendix to Section~\ref{sec:gamma-transformations-finite-state}:
  Applying an FST to an Input \texorpdfstring{\(\gamma\)}{Gamma}-Space}
\label{app:fst-application}

\subsection{Worked Example}
\label{app:fst-application-example}

With \(T\) ready, we can apply it to a given input \(\gamma\)-space \(S\).
The first step, described in
Subsection~\ref{app:trans-gamma-algorithm}, consists of building an output FST

\[
B=(S,C^*,Z,i_B,F_B,E_B),
\]
where:
\begin{itemize}
  \item \(S\) is the input alphabet; each input label of \(B\) is a block in
    \(S\);
  \item \(C^*\) is the output alphabet; every output label of \(B\) is a
    possibly empty sequence of bytecodes;
  \item \(Z\subseteq X\times\mathscr{F}^+\) is the set of states, where
    \(\mathscr{F}^+\) is a nonempty sequence of frames and the set of possible
    frames \(\mathscr{F}\) is defined below;
  \item \(i_B\in Z\) is the initial state;
  \item \(F_B\subseteq Z\) is the set of final states; and
  \item
    \(E_B\subseteq Z\times(S\cup\{\epsilon\})\times C^*\times Z\) is the
    set of transitions.
\end{itemize}

Each frame \(\phi\in\mathscr{F}\) is a tuple whose first element is a symbol
\(y\in Y\), as listed below, and whose second element is a possibly empty
sequence of integers. Thus
\(\mathscr{F}\subseteq Y\times\mathbb{Z}^*\). We write each frame as
\([y,n_1,n_2,\ldots,n_k]\); for example,
\([\mbox{flow},1,2]\) and \([\mbox{out}]\) are possible frames.

\begin{center}
\begin{tabular}{|l|l|}
\hline
\(Y\) (symbols) & Description \\
\hline\hline
\(\mbox{out}\) & Outside any match \\
\hline
\(\mbox{flow}\) & Within the flow of string-pattern matching \\
\hline
\(\mbox{flowrange}\) & Within the flow with a range constraint \\
\hline
\(\mbox{flowmax}\) & Within the flow with a maximum-right constraint \\
\hline
\(\mbox{smallRightAlign1}\) &
  Strictly-larger-right-aligned operator \(>\!\sim\!\vert\), first argument \\
\hline
\(\mbox{smallRightAlign2}\) &
  Strictly-larger-right-aligned operator \(>\!\sim\!\vert\), second argument \\
\hline
\(\mbox{align1}\) & Align operator \(\vert\vert\), first argument \\
\hline
\(\mbox{align2}\) & Align operator \(\vert\vert\), second argument \\
\hline
\end{tabular}
\end{center}

The names \(\mbox{smallRightAlign1}\) and
\(\mbox{smallRightAlign2}\) are retained as internal frame identifiers; both
belong to the implementation of the \(>\!\sim\!\vert\) operator.

To make the Trans-\(\gamma\) algorithm concrete, we follow one example
step-by-step. We take \(T_1\) from Figure~\ref{fig:fst1-1}, its code segments
from Figure~\ref{fig:fst1-bytecode}, and \(g_1\) from
Figure~\ref{fig:trans1} as inputs.

The trace is given below. For compactness, the index \(i\) names the state
\(z_i\) displayed in the second column; transitions of \(B\) write \(i\) in
place of \(z_i\).

\begin{center}
\begin{scriptsize}
\newcolumntype{Y}{>{\raggedright\arraybackslash}p{0.34\textwidth}}
\newcolumntype{S}{>{\raggedright\arraybackslash}p{0.16\textwidth}}
\begin{tabular}{|p{1.2em}|Y|S|S|S|}
\hline
\textbf{i} & \textbf{\(z\in Z\subset X\times\mathscr{F}^+\)} &
  \textbf{Transition of \(T\)} & \textbf{Block of \(S\)} &
  \textbf{Transition of \(B\)} \\
\hline
0 & \((0,[\mbox{out}])\) & \((0,a,\epsilon,1)\) & \((0,a,2)\) &
  \((0,(0,a,2),\epsilon,1)\) \\
1 & \((1,[\mbox{flow},0,2])\) & \((1,(\!>\!\sim\!\!\vert,\epsilon,2)\) &
  & \((1,\epsilon,\epsilon,2)\) \\
2 & \((2,[\mbox{flow},2,2]\allowbreak[\mbox{smallRightAlign1}]\allowbreak
  [\mbox{flow},0,2])\) & \((2,b,c_1,3)\) & \((2,b,4)\) &
  \((2,(2,b,4),c_1,3)\) \\
3 & \((3,[\mbox{flow},2,4]\allowbreak[\mbox{smallRightAlign1}]\allowbreak
  [\mbox{flow},0,2])\) & \((3,\vert,\epsilon,4)\) & &
  \((3,\epsilon,\epsilon,4)\) \\
4 & \((4,[\mbox{flowrange},3,4]\allowbreak[\mbox{smallRightAlign2},2,4]
  \allowbreak[\mbox{flow},0,2])\) & \((4,(\vert\vert,\epsilon,5)\) & &
  \((4,\epsilon,\epsilon,5)\) \\
5 & \((5,[\mbox{flowrange},3,4]\allowbreak[\mbox{align1}]\allowbreak
  [\mbox{flowrange},3,4]\allowbreak[\mbox{smallRightAlign2},2,4]\allowbreak
  [\mbox{flow},0,2])\) & \((5,f,\epsilon,6)\) & \((3,f,4)\) &
  \((5,(3,f,4),\epsilon,6)\) \\
6 & \((6,[\mbox{flowmax},3,4,4]\allowbreak[\mbox{align1}]\allowbreak
  [\mbox{flowrange},3,4]\allowbreak[\mbox{smallRightAlign2},2,4]\allowbreak
  [\mbox{flow},0,2])\) & \((6,\vert,\epsilon,7)\) & &
  \((6,\epsilon,\epsilon,7)\) \\
7 & \((7,[\mbox{flowmax},3,3,4]\allowbreak[\mbox{align2},3,4]\allowbreak
  [\mbox{flowrange},3,4]\allowbreak[\mbox{smallRightAlign2},2,4]\allowbreak
  [\mbox{flow},0,2])\) & \((7,h,c_2,8)\) & \((3,h,4)\) &
  \((7,(3,h,4),c_2,8)\) \\
8 & \((8,[\mbox{flowmax},3,4,4]\allowbreak[\mbox{align2},3,4]\allowbreak
  [\mbox{flowrange},3,4]\allowbreak[\mbox{smallRightAlign2},2,4]\allowbreak
  [\mbox{flow},0,2])\) & \((8,\mathtt{)},\epsilon,9)\) & &
  \((8,\epsilon,\epsilon,9)\) \\
9 & \((9,[\mbox{flowmax},3,4,4]\allowbreak
  [\mbox{smallRightAlign2},2,4]\allowbreak[\mbox{flow},0,2])\) &
  \((9,\mathtt{)},\epsilon,10)\) & & \((9,\epsilon,\epsilon,10)\) \\
10 & \((10,[\mbox{flow},0,4])\) & \((10,c,c_3,11)\) & \((4,c,5)\) &
  \((10,(4,c,5),c_3,11)\) \\
11 & \((11,[\mbox{flow},0,5])\) & & & \\
\hline
\end{tabular}
\end{scriptsize}
\end{center}

The steps are as follows:

\begin{enumerate}[start=0]
  \item We initialize the process with the initial state of \(B\),
    \((0,[\mbox{out}])\), where \(0\) refers to the initial state of \(T\).
    The frame \([\mbox{out}]\) indicates that no matching has yet occurred.
    Running through \texttt{HandleOut}, after matching the block \((0,a,2)\),
    the new computational frame \([\mbox{flow},0,2]\) indicates that the
    default pattern-matching phase began at position \(0\) and has reached
    position \(2\).

  \item The symbol \((\!>\!\sim\!\!\vert\) from the transition starting at
    state \(1\) of \(T_1\) begins the first argument of the
    \(>\!\sim\!\vert\), or strictly-larger-right-aligned, operator. The
    deepest frame \([\mbox{flow},0,2]\) stores what has already been matched;
    \([\mbox{smallRightAlign1}]\) identifies the first argument; and
    \([\mbox{flow},2,2]\) begins a new regular match at position \(2\).

  \item After reading \(b\) in \(T_1\) and the block \((2,b,4)\) from
    \(g_1\), \([\mbox{flow},2,2]\) becomes \([\mbox{flow},2,4]\), indicating
    that the current match, which began at \(2\), has reached position \(4\).

  \item After reading the separator \(\vert\), we transition to the second
    argument. The \(\mbox{smallRightAlign2}\) frame records this phase and
    stores \(2\) and \(4\), the endpoints of the first argument. The top frame
    \([\mbox{flowrange},3,4]\) requires the new regular match to occur between
    \(3\) and \(4\): it must end at \(4\) because the arguments are
    right-aligned and start strictly after \(2\) because the first argument is
    strictly larger.

  \item Reading \((\vert\vert\) from \(T_1\) prepares the first argument of
    the alignment operator. The frame \([\mbox{align1}]\) records this fact,
    and the top \([\mbox{flowrange},3,4]\) retains the current range
    constraint.

  \item Reading \((3,f,4)\) transforms the top flowrange into
    \([\mbox{flowmax},3,4,4]\), whose entries give the start and end of the
    current match and its maximum allowed end. All other frames are unchanged.

  \item Reading \(\vert\) transitions to the second argument of the alignment
    operator. The frame \([\mbox{align1}]\) is replaced by
    \([\mbox{align2},3,4]\), where \(3\) and \(4\) give the required range of
    the second argument.

  \item Consuming \((3,h,4)\) changes the top frame to
    \([\mbox{flowmax},3,4,4]\). At the same time, a transition labeled with
    that block and code segment \(c_2\) is created in \(B\).

  \item Reading the closing parenthesis \(\mathtt{)}\) verifies and closes the
    alignment operator. The top two frames are removed and the flowrange frame
    is replaced by \([\mbox{flowmax},3,4,4]\).

  \item Reading the second closing parenthesis verifies and closes the
    \(>\!\sim\!\vert\) operator and updates the flow frame to the full range
    already matched: \([\mbox{flow},0,4]\).

  \item Reading \((4,c,5)\) extends the flow frame's range. A transition with
    that block and code segment \(c_3\) is added to \(B\). Because state \(11\)
    of \(T_1\) is final, state \(11\) of \(B\) is also final.

  \item At this point \(B\) is final and has only one valid path:
    \[
    \begin{split}
    &((0,a,2),\epsilon)(\epsilon,\epsilon)((2,b,4),c_1)
      (\epsilon,\epsilon)(\epsilon,\epsilon)((3,f,4),\epsilon)\\
    &\qquad(\epsilon,\epsilon)((3,h,4),c_2)(\epsilon,\epsilon)
      (\epsilon,\epsilon)((4,c,5),c_3).
    \end{split}
    \]

  \item To extract its program, retain in path order only those
    matched-block/code-segment pairs whose code segment is nonempty. This
    yields
    \[
    ((2,b,4),c_1)((3,h,4),c_2)((4,c,5),c_3).
    \]

  \item This ordered sequence is the program \(P_1\):
    \begin{center}
    \begin{tabular}{|l|l|l|}
    \hline
    Block of \(g_1\) & Code index & Code segment \\
    \hline
    \((2,b,4)\) & \(c_1\) &
      \((\mbox{START\_CREATE\_BLOCK},j,1)\) \\
    \((3,h,4)\) & \(c_2\) &
      \((\mbox{DELETE\_BLOCK},\epsilon,\epsilon)\) \\
    \((4,c,5)\) & \(c_3\) &
      \((\mbox{END\_CREATE\_BLOCK},1,\epsilon)\) \\
    \hline
    \end{tabular}
    \end{center}

  \item Executing \(P_1\) against the original \(g_1\) produces
    \(A=\{(2,j,5)\}\) and \(D=\{(3,h,4)\}\).

  \item Consequently,
    \[
    g_2=(g_1\cup A)\setminus D.
    \]
\end{enumerate}

The full procedure is specified in
Subsection~\ref{app:trans-gamma-algorithm}.

\subsection[The Trans-gamma Algorithm]{The Trans-\(\gamma\) Algorithm}
\label{app:trans-gamma-algorithm}

The algorithms below state the two phases described above explicitly:
\texttt{MatchPhase} constructs the matching FST \(B\), while
\texttt{ApplyPrograms} executes the programs extracted from its accepting
paths against the original \(\gamma\)-space \(S\).

\texttt{MatchPhase} dispatches each reachable state according to its top
frame. Its four handlers share the read-only inputs \(T\) and \(S\) and update
the work queue \(Q\) and the components \(Z\), \(F_B\), and \(E_B\) of \(B\).
The arguments displayed in the dispatcher provide the current state and
case-specific frame data. The longer cases are split into separate algorithms
to keep their numbered lines legible.

The matcher gives explicit cases for the positional operators used in the
running example: implicit concatenation, the strictly-greater-right-aligned
operator \(>\!\sim\!\vert\), and the alignment operator \(\vert\vert\). For
any fixed finite collection of transformations, the remaining selected
positional operators can be handled by analogous finite cases for operator
entry, argument transition, range constraints, and operator closure. We omit
those routine cases because the purpose here is to demonstrate
implementability, not to provide a complete operator library.

\SetKwProg{Fn}{Function}{}{}
\SetKwInput{Input}{Inputs}
\SetKwInput{Output}{Output}
\SetKwFunction{Head}{Head}
\SetKwFunction{Tail}{Tail}
\SetKwFunction{PushIfNew}{PushIfNew}
\SetKwFunction{MatchPhase}{MatchPhase}
\SetKwFunction{ApplyPrograms}{ApplyPrograms}
\SetKwFunction{HandleOut}{HandleOut}
\SetKwFunction{HandleFlow}{HandleFlow}
\SetKwFunction{HandleFlowRange}{HandleFlowRange}
\SetKwFunction{HandleFlowMax}{HandleFlowMax}
\SetKwFunction{ProgramsFromPath}{ProgramsFromPath}

\begin{algorithm}[htbp]
\caption{Trans-gamma: compute transformed space}
\label{alg:journal-trans-gamma}
\Input{FST \(T=(X,\Omega_T,C,E,i,F)\); \(\gamma\)-space
  \(S\in\mathbb{G}(\Sigma)\)}
\Output{\(S'=\widetilde{T}(S)\)}
\(B\gets\MatchPhase(T,S)\)\;
\(S'\gets\ApplyPrograms(B,S)\)\;
\end{algorithm}

\begin{algorithm}[htbp]
\caption{MatchPhase: build \(B\) via intersection-style matching}
\label{alg:journal-match-phase}
\Input{\(T=(X,\Omega_T,C,E,i,F)\); \(S\in\mathbb{G}(\Sigma)\)}
\Output{\(B=(S,C^*,Z,i_B,F_B,E_B)\)}
\Fn{\PushIfNew{\(z,x''\)}}{
  \If{\(z\notin Z\)}{
    \(Z\gets Z\cup\{z\}\); push\((Q,z)\)\;
    \If{\(x''\in F\)}{\(F_B\gets F_B\cup\{z\}\)}
  }
}
\(Q\gets\) empty FIFO\;
\(i_B\gets(i,[\mbox{out}])\); \(Z\gets\{i_B\}\);
\(F_B\gets\emptyset\); \(E_B\gets\emptyset\)\;
push\((Q,i_B)\)\;
\While{\(Q\neq\emptyset\)}{
  \(z_1=(x',\phi)\gets\) pop\((Q)\)\;
  \(f_1\gets\Head(\phi)\); \(\phi_{\mathrm{tail}}\gets\Tail(\phi)\)\;
  \uIf{\(f_1=[\mbox{out}]\)}{\HandleOut{\(z_1\)}}
  \uElseIf{\(f_1=[\mbox{flow},s_1,e_1]\)}{
    \HandleFlow{\(z_1,s_1,e_1,\phi_{\mathrm{tail}}\)}}
  \uElseIf{\(f_1=[\mbox{flowrange},s_1,e_1]\)}{
    \HandleFlowRange{\(z_1,s_1,e_1,\phi_{\mathrm{tail}}\)}}
  \ElseIf{\(f_1=[\mbox{flowmax},s_1,e_1,m]\)}{
    \HandleFlowMax{\(z_1,s_1,e_1,m,\phi_{\mathrm{tail}}\)}}
}
\Return \((S,C^*,Z,i_B,F_B,E_B)\)
\end{algorithm}

\begin{algorithm}[htbp]
\caption{HandleOut: start matching from the outside state}
\label{alg:journal-handle-out}
\Input{\(z_1=(x',\phi)\) with \(\Head(\phi)=[\mbox{out}]\)}
\ForEach{\((x',a,c,x'')\in E\)}{
  \ForEach{\((s,a,e)\in S\)}{
    \(z\gets(x'',[\mbox{flow},s,e])\)\;
    \PushIfNew{\(z,x''\)}\;
    \(E_B\gets E_B\cup\{(z_1,(s,a,e),c,z)\}\)\;
  }
}
\ForEach{\((x',(\!>\!\sim\!\!\vert,\epsilon,x'')\in E\)}{
  \ForEach{\((s,a,e)\in S\)}{
    \(z\gets(x'',[\mbox{flow},s,s]
      [\mbox{smallRightAlign1}][\mbox{flow},s,s])\)\;
    \PushIfNew{\(z,x''\)}\;
    \(E_B\gets E_B\cup\{(z_1,\epsilon,\epsilon,z)\}\)\;
  }
}
\ForEach{\((x',(\vert\vert,\epsilon,x'')\in E\)}{
  \ForEach{\((s,a,e)\in S\)}{
    \(z\gets(x'',[\mbox{flow},s,s]
      [\mbox{align1}][\mbox{flow},s,s])\)\;
    \PushIfNew{\(z,x''\)}\;
    \(E_B\gets E_B\cup\{(z_1,\epsilon,\epsilon,z)\}\)\;
  }
}
\end{algorithm}

\begin{algorithm}[htbp]
\caption{HandleFlow: advance a flow frame}
\label{alg:journal-handle-flow}
\ForEach{\((x',a,c,x'')\in E\)}{
  \ForEach{\((e_1,a,e_2)\in S\)}{
    \(f_2\gets[\mbox{flow},s_1,e_2]\)\tcp*[r]{grow span}
    \(z\gets(x'',f_2\cdot\phi_{\mathrm{tail}})\)\;
    \PushIfNew{\(z,x''\)}\;
    \(E_B\gets E_B\cup\{(z_1,(e_1,a,e_2),c,z)\}\)\;
  }
}
\ForEach{\((x',(\!>\!\sim\!\!\vert,\epsilon,x'')\in E\)}{
  \(z\gets(x'',[\mbox{flow},e_1,e_1][\mbox{smallRightAlign1}]
    [\mbox{flow},s_1,e_1]\cdot\phi_{\mathrm{tail}})\)
    \tcp*[r]{start \(>\!\sim\!\vert\)}
  \PushIfNew{\(z,x''\)}\;
  \(E_B\gets E_B\cup\{(z_1,\epsilon,\epsilon,z)\}\)\;
}
\ForEach{\((x',(\vert\vert,\epsilon,x'')\in E\)}{
  \(z\gets(x'',[\mbox{flow},e_1,e_1][\mbox{align1}]
    [\mbox{flow},s_1,e_1]\cdot\phi_{\mathrm{tail}})\)
    \tcp*[r]{start align}
  \PushIfNew{\(z,x''\)}\;
  \(E_B\gets E_B\cup\{(z_1,\epsilon,\epsilon,z)\}\)\;
}
\ForEach{\((x',\vert,\epsilon,x'')\in E\)}{
  \If{\(\phi_{\mathrm{tail}}=[\mbox{smallRightAlign1}]\cdot\phi_2\)}{
    \(z\gets(x'',[\mbox{flowrange},s_1+1,e_1]
      [\mbox{smallRightAlign2},s_1,e_1]\cdot\phi_2)\)\;
    \PushIfNew{\(z,x''\)}\;
    \(E_B\gets E_B\cup\{(z_1,\epsilon,\epsilon,z)\}\)\;
  }
  \If{\(\phi_{\mathrm{tail}}=[\mbox{align1}]\cdot\phi_2\)}{
    \(z\gets(x'',[\mbox{flowmax},s_1,s_1,e_1]
      [\mbox{align2},s_1,e_1]\cdot\phi_2)\)\;
    \PushIfNew{\(z,x''\)}\;
    \(E_B\gets E_B\cup\{(z_1,\epsilon,\epsilon,z)\}\)\;
  }
}
\end{algorithm}

\begin{algorithm}[htbp]
\caption{HandleFlowRange: constrained flow}
\label{alg:journal-handle-flowrange}
\ForEach{\((x',a,c,x'')\in E\)}{
  \ForEach{\((s_2,a,e_2)\in S\) with \(s_2\geq s_1\) and \(e_2\leq e_1\)}{
    \(f_2\gets[\mbox{flowmax},s_2,e_2,e_1]\)\tcp*[r]{respect bounds}
    \(z\gets(x'',f_2\cdot\phi_{\mathrm{tail}})\)\;
    \PushIfNew{\(z,x''\)}\;
    \(E_B\gets E_B\cup\{(z_1,(s_2,a,e_2),c,z)\}\)\;
  }
}
\ForEach{\((x',(\vert\vert,\epsilon,x'')\in E\)}{
  \(z\gets(x'',[\mbox{flowrange},s_1,e_1][\mbox{align1}]
    [\mbox{flowrange},s_1,e_1]\cdot\phi_{\mathrm{tail}})\)\;
  \PushIfNew{\(z,x''\)}\;
  \(E_B\gets E_B\cup\{(z_1,\epsilon,\epsilon,z)\}\)\;
}
\ForEach{\((x',(\!>\!\sim\!\!\vert,\epsilon,x'')\in E\)}{
  \(z\gets(x'',[\mbox{flowrange},s_1,e_1]
    [\mbox{smallRightAlign1}][\mbox{flowrange},s_1,e_1]
    \cdot\phi_{\mathrm{tail}})\)\;
  \PushIfNew{\(z,x''\)}\;
  \(E_B\gets E_B\cup\{(z_1,\epsilon,\epsilon,z)\}\)\;
}
\end{algorithm}

\begin{algorithm}[htbp]
\caption{HandleFlowMax: bounded flow with operator closure}
\label{alg:journal-handle-flowmax}
\ForEach{\((x',a,c,x'')\in E\)}{
  \ForEach{\((e_1,a,e_2)\in S\) with \(e_2\leq m\)}{
    \(f_2\gets[\mbox{flowmax},s_1,e_2,m]\)\;
    \(z\gets(x'',f_2\cdot\phi_{\mathrm{tail}})\)\;
    \PushIfNew{\(z,x''\)}\;
    \(E_B\gets E_B\cup\{(z_1,(e_1,a,e_2),c,z)\}\)\;
  }
}
\ForEach{\((x',(\!>\!\sim\!\!\vert,\epsilon,x'')\in E\)}{
  \(z\gets(x'',[\mbox{flowmax},e_1,e_1,m]
    [\mbox{smallRightAlign1}]
    [\mbox{flowmax},s_1,e_1,m]\cdot\phi_{\mathrm{tail}})\)\;
  \PushIfNew{\(z,x''\)}\;
  \(E_B\gets E_B\cup\{(z_1,\epsilon,\epsilon,z)\}\)\;
}
\ForEach{\((x',(\vert\vert,\epsilon,x'')\in E\)}{
  \(z\gets(x'',[\mbox{flowmax},e_1,e_1,m]
    [\mbox{align1}]
    [\mbox{flowmax},s_1,e_1,m]\cdot\phi_{\mathrm{tail}})\)\;
  \PushIfNew{\(z,x''\)}\;
  \(E_B\gets E_B\cup\{(z_1,\epsilon,\epsilon,z)\}\)\;
}
\ForEach{\((x',\vert,\epsilon,x'')\in E\)}{
  \(z\gets\emptyset\)\;
  \If{\(\phi_{\mathrm{tail}}=[\mbox{align1}]\cdot\phi_2\)}{
    \(z\gets(x'',[\mbox{flowmax},s_1,s_1,e_1]
      [\mbox{align2},s_1,e_1]\cdot\phi_2)\)\;
  }
  \ElseIf{\(\phi_{\mathrm{tail}}=[\mbox{smallRightAlign1}]\cdot\phi_2\)}{
    \(z\gets(x'',[\mbox{flowrange},s_1+1,e_1]
      [\mbox{smallRightAlign2},s_1,e_1]\cdot\phi_2)\)\;
  }
  \If{\(z\neq\emptyset\)}{
    \PushIfNew{\(z,x''\)}\;
    \(E_B\gets E_B\cup\{(z_1,\epsilon,\epsilon,z)\}\)\;
  }
}
\ForEach{\((x',\mathtt{)},\epsilon,x'')\in E\)}{
  \(z\gets\emptyset\)\tcp*[r]{close current operator}
  \uIf{\(\phi_{\mathrm{tail}}=[\mbox{align2},s_3,e_3]
      [\mbox{flowrange},s_4,e_4]\cdot\phi_2\) and
      \(s_1=s_3\) and \(e_1=e_3\)}{
    \(z\gets(x'',[\mbox{flowmax},s_3,e_3,e_4]\cdot\phi_2)\)
  }
  \uElseIf{\(\phi_{\mathrm{tail}}=[\mbox{align2},s_3,e_3]
      [\mbox{flow},s_4,e_4]\cdot\phi_2\) and
      \(s_1=s_3\) and \(e_1=e_3\)}{
    \(z\gets(x'',[\mbox{flow},s_4,e_3]\cdot\phi_2)\)
  }
  \uElseIf{\(\phi_{\mathrm{tail}}=[\mbox{align2},s_3,e_3]
      [\mbox{flowmax},s_4,e_4,e_5]\cdot\phi_2\) and
      \(s_1=s_3\), \(e_1=e_3\), and \(e_3\leq e_5\)}{
    \(z\gets(x'',[\mbox{flowmax},s_4,e_3,e_5]\cdot\phi_2)\)
  }
  \uElseIf{\(\phi_{\mathrm{tail}}=[\mbox{smallRightAlign2},s_3,e_3]
      [\mbox{flowrange},s_4,e_4]\cdot\phi_2\) and
      \(e_1=e_3\) and \(e_3\leq e_4\)}{
    \(z\gets(x'',[\mbox{flowmax},s_3,e_3,e_4]\cdot\phi_2)\)
  }
  \uElseIf{\(\phi_{\mathrm{tail}}=[\mbox{smallRightAlign2},s_3,e_3]
      [\mbox{flow},s_4,e_4]\cdot\phi_2\) and \(e_1=e_3\)}{
    \(z\gets(x'',[\mbox{flow},s_4,e_3]\cdot\phi_2)\)
  }
  \uElseIf{\(\phi_{\mathrm{tail}}=[\mbox{smallRightAlign2},s_3,e_3]
      [\mbox{flowmax},s_4,e_4,e_5]\cdot\phi_2\) and
      \(e_1=e_3\) and \(e_3\leq e_5\)}{
    \(z\gets(x'',[\mbox{flowmax},s_4,e_3,e_5]\cdot\phi_2)\)
  }
  \If{\(z\neq\emptyset\)}{
    \PushIfNew{\(z,x''\)}\;
    \(E_B\gets E_B\cup\{(z_1,\epsilon,\epsilon,z)\}\)\;
  }
}
\end{algorithm}

\begin{algorithm}[htbp]
\caption{ApplyPrograms: execute bytecode paths}
\label{alg:journal-apply-programs}
\Input{\(B=(S,C^*,Z,i_B,F_B,E_B)\); original \(\gamma\)-space \(S\)}
\Output{\(S'\)}
\(A\gets\emptyset\); \(D\gets\emptyset\)\;
\ForEach{accepting path \(p\) of \(B\)}{
  \(P\gets\) ordered pairs \(((s,\ell,e),c)\) on \(p\) with
    \(c\neq\epsilon\)\tcp*[r]{\ProgramsFromPath}
  \(\mathsf{pending}\gets\emptyset\)\;
  \ForEach{\(((s,\ell,e),c)\in P\) in order}{
    \ForEach{\((\mbox{op},u,v)\in c\) in order}{
      \uIf{\(\mbox{op}=\mbox{START\_CREATE\_BLOCK}\)}{
        \If{\(v\in\operatorname{dom}(\mathsf{pending})\)}{
          reject malformed program\;}
        \(\mathsf{pending}[v]\gets(u,s)\)\;
      }
      \uElseIf{\(\mbox{op}=\mbox{END\_CREATE\_BLOCK}\)}{
        \If{\(u\notin\operatorname{dom}(\mathsf{pending})\)}{
          reject malformed program\;}
        \((a,s_0)\gets\mathsf{pending}[u]\)\;
        \(A\gets A\cup\{(s_0,a,e)\}\)\;
        remove \(u\) from \(\mathsf{pending}\)\;
      }
      \ElseIf{\(\mbox{op}=\mbox{DELETE\_BLOCK}\)}{
        \(D\gets D\cup\{(s,\ell,e)\}\)\;
      }
    }
  }
  \If{\(\mathsf{pending}\neq\emptyset\)}{reject malformed program\;}
}
\Return \((S\cup A)-D\)\;
\end{algorithm}

%% file: sections/appendix_polymagmas_multidimensional_gamma_spaces.tex
\section{Appendix to Section~\ref{sec:polymagma-gamma-spaces}:
  Examples and Verification Details}
\label{app:polymagma-multidimensional}

\subsection{A Finite Polymagma Example}
\label{app:toy-polymagma-example}

Let
\[
R_{\mathrm{toy}}:=\{a,b,c,d,e,f\}.
\]
Figure~\ref{fig:polymagma-example} specifies two partial binary operations \(\circ_1\) and \(\circ_2\) on \(R_{\mathrm{toy}}\). In each table, the row gives the first operand, the column gives the second operand, and the corresponding entry gives the value of the operation; a blank entry means that the operation is undefined on that pair. We use the distinct symbols \(\circ_1\) and \(\circ_2\) for these two operations.

\begin{figure}[htbp]
\centering
\begin{minipage}{0.48\linewidth}
\centering
\begin{tabular}{c|cccccc}
\(\circ_1\) & a & b & c & d & e & f \\ \hline
a &   &   & c &   &   &   \\
b & f &   &   &   &   &   \\
c &   & e &   &   &   &   \\
d &   &   &   &   & b &   \\
e &   &   &   &   &   & a \\
f &   &   &   & d &   &   \\
\end{tabular}
\end{minipage}
\hfill
\begin{minipage}{0.48\linewidth}
\centering
\begin{tabular}{c|cccccc}
\(\circ_2\) & a & b & c & d & e & f \\ \hline
a &   & d &   &   &   &   \\
b &   &   & f &   &   &   \\
c &   &   &   & a &   &   \\
d &   &   &   &   &   & c \\
e & b &   &   &   &   &   \\
f &   &   &   & e &   &   \\
\end{tabular}
\end{minipage}
\caption{Toy polymagma with two partial operations on \(R_{\mathrm{toy}}=\{a,b,c,d,e,f\}\).}
\label{fig:polymagma-example}
\end{figure}

Let
\[
\mathscr M_{\mathrm{toy}}
:=
(R_{\mathrm{toy}},\{\circ_1,\circ_2\})
\]
denote this polymagma. For \(\Sigma_{\mathrm{toy}}:=\{A,B,C,D\}\), the finite set
\[
\begin{aligned}
g_{\mathrm{toy}}:=\{\,
  &(A,a),(A,e),(A,f),(B,a),(B,b),\\
  &(C,e),(C,f),(C,d),(D,a)
\,\}
\end{aligned}
\]
is an element of the carrier-valued data space \(\mathbb{G}_{R_{\mathrm{toy}}}(\Sigma_{\mathrm{toy}})\). The operations of \(\mathscr M_{\mathrm{toy}}\) specify how trees and transformations may combine elements of \(R_{\mathrm{toy}}\).

\subsection{Saturation and Dimension-One Recovery}
\label{app:carrier-valued-saturation}
\label{app:dimension-one-and-local-finiteness}

Deletion-aware iteration uses the extended state space
\[
\mathbb G_{\mathrm{ext},R}(\Sigma)
=\{(g,D)\in\mathbb G_R(\Sigma)\times\mathcal P_{\mathrm{fin}}(\Sigma\times R)
       \mid g\cap D=\varnothing\},
\]
where \(D\) is the retained deletion memory. For finite \(\Sigma\), a locally finite polymagma \(\mathscr M=(R,O)\), and an initial state \((g_0,D_0)\), put
\[
\begin{aligned}
F&=\{r\in R\mid(\ell,r)\in g_0\cup D_0\text{ for some }\ell\in\Sigma\},\\
U&=\Sigma\times\operatorname{cl}_{\mathscr M}(F).
\end{aligned}
\]
For the iterates \((g_i,D_i)\) of any fixed \(\tau\in\mathbb T_{\mu,\mathrm{reg+}}(\Sigma,\mathscr M)\), one has \(g_i\cup D_i\subseteq U\). The deletion memory increases by inclusion; if it stays unchanged over a full iteration, the live set can only grow. As in Appendix~\ref{app:fixed-point-saturation}, the pair \((|D_i|,|g_i|)\) therefore increases lexicographically whenever the extended state changes. Both coordinates are bounded by \(|U|\), so iteration becomes constant and defines the saturation used in Subsection~\ref{sec:carrier-valued-gamma-spaces}.

The positional polymagma \(\mathscr M_{\mathrm{pos}}\) is locally finite because its operations reuse input endpoints. Under \(\Phi_\Sigma\), each ordinary transformation \(\tau\) corresponds to \(\Phi_\Sigma\circ\tau\circ\Phi_\Sigma^{-1}\), identifying all four carrier-valued families with their ordinary counterparts.

For \(n=1\), the canonical bijection \(\iota_1:\Ranges\to\mathcal R_1\), \(\iota_1(r)=\{0\mapsto r\}\), extends elementwise to a bijection \(\mathbb G_{\Ranges}(\Sigma)\to\mathbb G^1(\Sigma)\). For \(\mu\in\PosOp\), the lifted operation is defined exactly when \(\mu(r,s)\) is defined, and then
\[
\mu^{(1)}(\iota_1(r),\iota_1(s))=\iota_1(\mu(r,s)).
\]
Together with \(\Phi_\Sigma\), this recovers ordinary gamma spaces and their positional operations. For every \(n\geq1\), the coordinatewise lifts preserve the supports present in their inputs and reuse endpoints in each coordinate. Finitely many initial profiles therefore generate only finitely many profiles, proving local finiteness of \(\mathscr M_{\mathrm{pos}}^{(n)}\) and applicability of all four transformation families.

\subsection{A Complete Two-Dimensional Encoding}
\label{app:multidimensional-encoding}

Writing profiles as graphs of partial functions, the example in Subsection~\ref{sec:multidimensional-gamma-spaces} is
\[
\begin{aligned}
g=\{\,&(a,\{(0,(0,1))\}),\ (b,\{(0,(1,2))\}),\\
     &(A,\{(0,(0,1)),(1,(0,1))\}),\\
     &(aa,\{(1,(0,1))\}),\ (c,\{(1,(1,2))\}),\ (d,\{(1,(2,3))\})\,\}
       \in\mathbb G^2(\Sigma).
\end{aligned}
\]
The block labeled \(A\) has range \((0,1)\) in both dimensions, while the block labeled \(a\) has that range only in dimension \(0\).

\FloatBarrier

%% file: sections/appendix_complete_small_natural_language_example.tex
\section{Complete Derivation of the Small Natural-Language Example}
\label{app:complete-small-natural-language-example}

This appendix completes the derivation summarized in
Subsection~\ref{sec:small-natural-language-example}. It supplies the omitted
states \(S_2\), \(S_4\), and \(S_6\), and records separately the effect of
each transformation \(t_1,\ldots,t_7\).

The transformation \(t_1\) matches the words \emph{a} and \emph{big}, a
following \(\mathrm{N}\)-block, and the end-of-sentence marker. In \(S_1\),
it promotes the candidate noun analysis of \emph{book} to \(\mathrm{N}!\):
\[
S_2=\widetilde{t_1}(S_1)=
\includegraphics[width=4in]{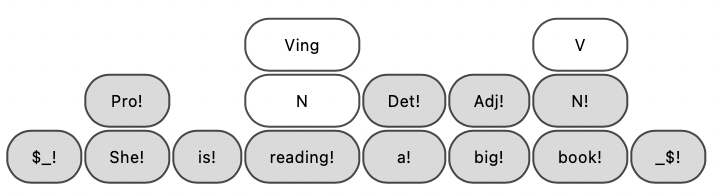}
\]

The transformation \(t_2\) matches the certain \(\mathrm{N}!\)-block aligned
with the candidate \(\mathrm{V}\)-block over \emph{book} and deletes the
latter. This yields \(S_3=\widetilde{t_2}(S_2)\), displayed in the main text.

The transformation \(t_3\) then matches a \(\mathrm{Ving}\)-block followed
by \emph{a}, an \(\mathrm{Adj}!\)-block, an \(\mathrm{N}!\)-block, and the
end marker. It adds a certain \(\mathrm{NP}!\)-block over \emph{a big book};
the preceding \(\mathrm{Ving}\)-block and following boundary provide context
but do not belong to the new block's span:
\[
S_4=\widetilde{t_3}(S_3)=
\includegraphics[width=4in]{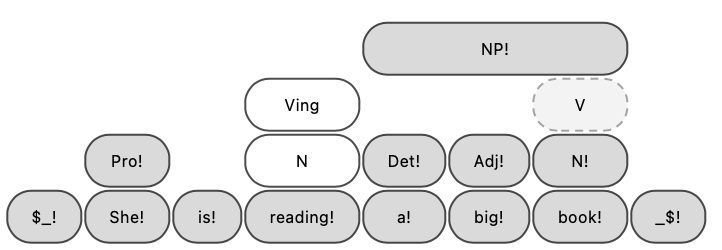}
\]

In \(S_4\), the candidate \(\mathrm{Ving}\)-analysis of \emph{reading} lies
between \emph{is} and the certain noun phrase. The transformation \(t_4\)
promotes that existing block, producing
\(S_5=\widetilde{t_4}(S_4)\), displayed in the main text.

The transformation \(t_5\) uses the certain pronoun, the words \emph{is
reading}, and the certain noun phrase to add a \(\mathrm{VG}!\)-block over
\emph{is reading}. The transformation \(t_6\) then deletes the candidate
\(\mathrm{N}\)-block aligned with the now-certain \(\mathrm{Ving}!\)-block:
\[
S_6=\widetilde{t_6}\bigl(\widetilde{t_5}(S_5)\bigr)=
\includegraphics[width=4in]{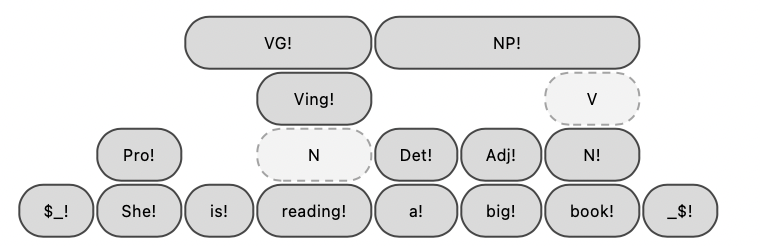}
\]

Finally, \(t_7\) matches the sentence boundaries together with the certain
pronoun, verb group, and noun phrase. It adds an \(\mathrm{S}!\)-block over
the three constituent blocks, yielding the final state
\(S_7=\widetilde{t_7}(S_6)\) displayed in the main text. Every remaining
analysis block is then certain.

\FloatBarrier

%% file: sections/appendix_complete_formal_language_example.tex
\section{Complete Propagation Paths for the Formal-Language Example}
\label{app:complete-formal-language-example}

This appendix gives the complete state sequences summarized in
Subsection~\ref{sec:formal-language-example}. Gray blocks are certain, white
blocks are candidates, and dashed blocks are historical traces of deletions;
dashed blocks are not members of the displayed \(\gamma\)-space. The second
path performs locally valid decisions in a different order from the first, but
the terminal states \(G^B_7\) and \(H_8\) contain the same blocks. Once their
different historical traces are omitted, both are the terminal analysis
\(G_A\) displayed in Figure~\ref{fig:formal-common-terminal-analysis}.

The first path begins with the certain input and boundary blocks in \(G^B_0\).
Dictionary lookup produces \(G^B_1\), with four candidate labels for each
input symbol. Subsequent local decisions yield \(G^B_2,\ldots,G^B_7\).

\begin{figure}[htbp]
  \centering
  \includegraphics[width=4in]{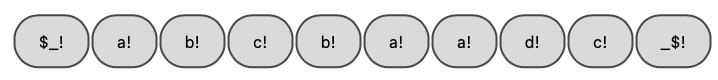}

  \includegraphics[width=4in]{sample2_B1_t1}

  \includegraphics[width=4in]{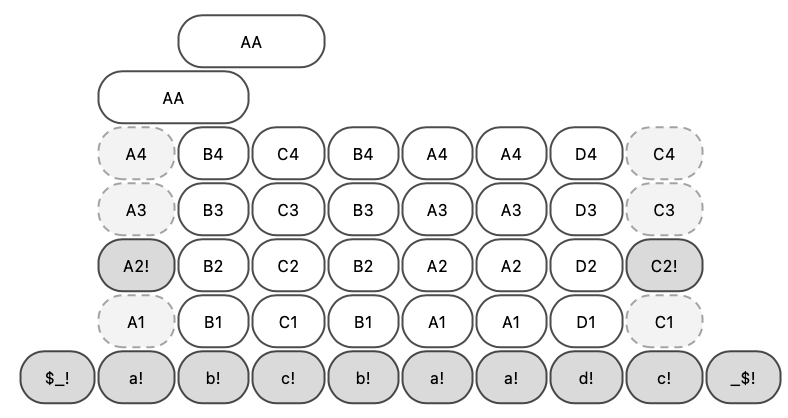}

  \includegraphics[width=4in]{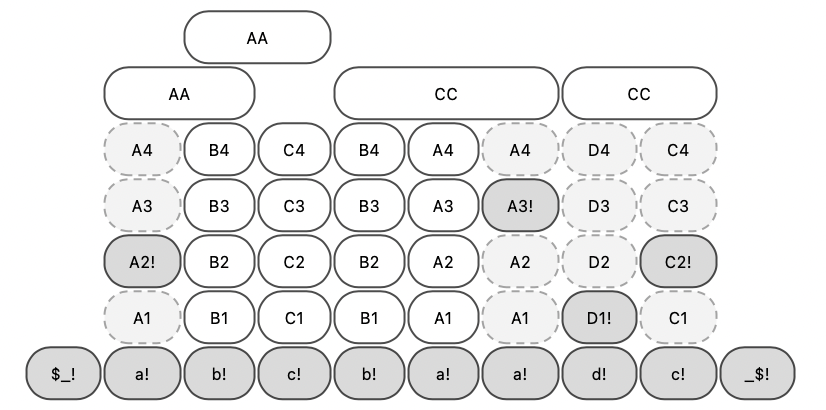}
  \caption{Complete first propagation path: \(G^B_0\) through \(G^B_3\).}
  \label{fig:appendix-formal-first-path-a}
\end{figure}

\begin{figure}[htbp]
  \centering
  \includegraphics[width=3.7in]{sample2_B1_t4}

  \includegraphics[width=3.7in]{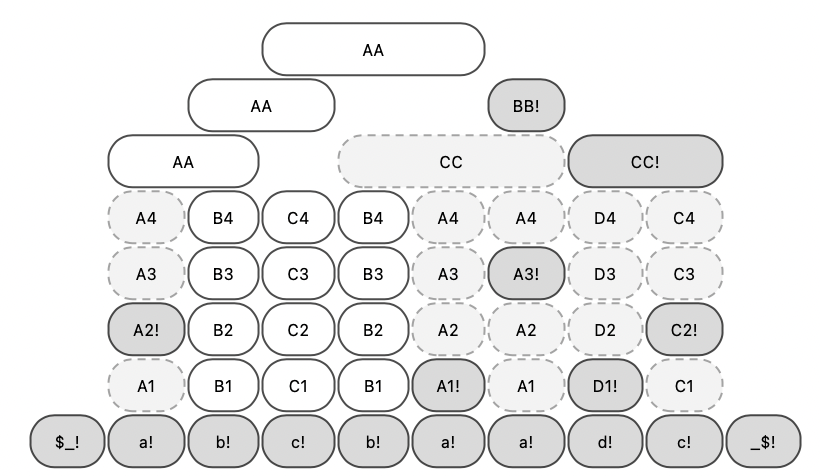}

  \includegraphics[width=3.7in]{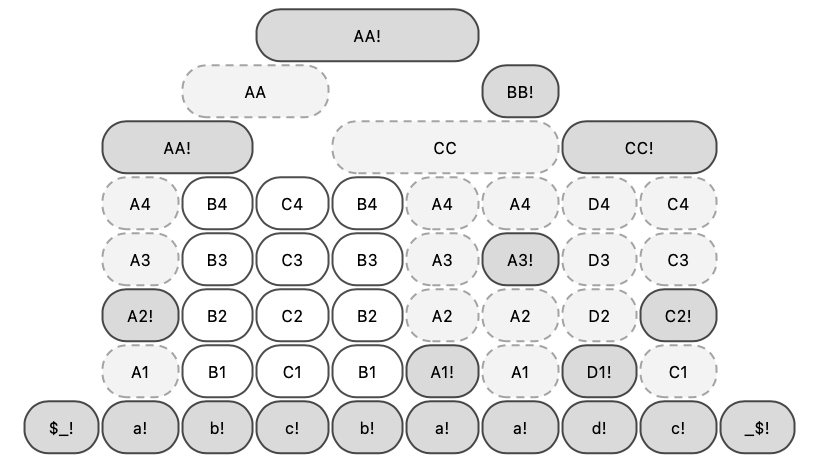}

  \includegraphics[width=3.7in]{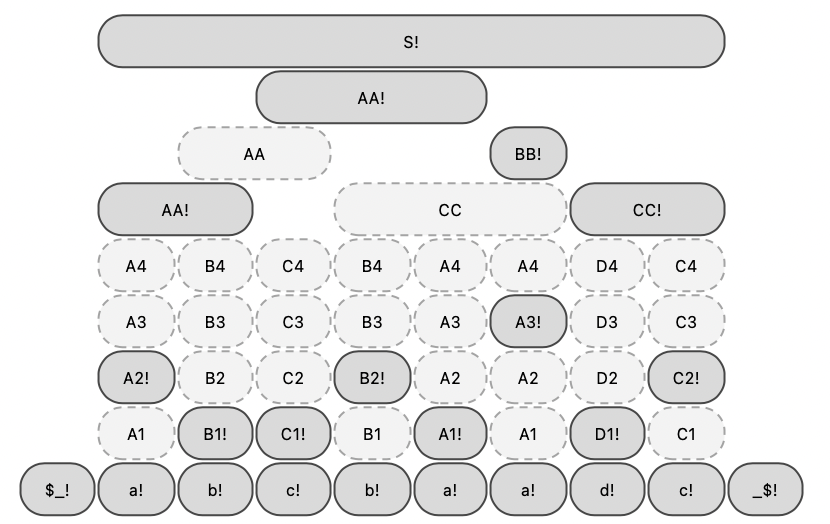}
  \caption{Complete first propagation path: \(G^B_4\) through \(G^B_7\).}
  \label{fig:appendix-formal-first-path-b}
\end{figure}

\FloatBarrier

\begin{figure}[htbp]
  \centering
  \includegraphics[width=3.7in]{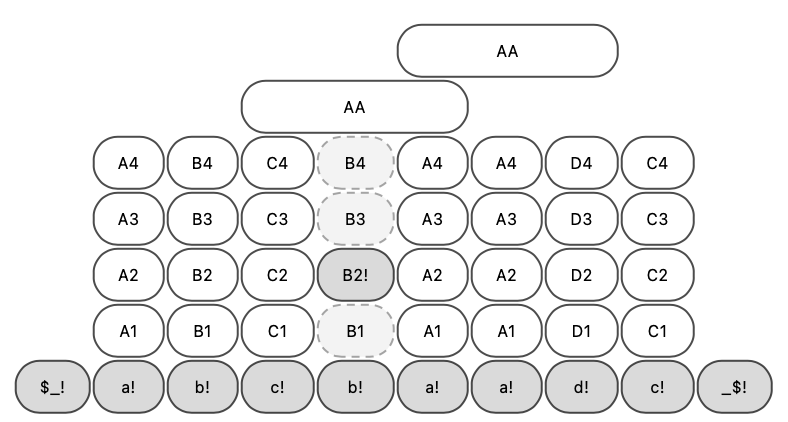}

  \includegraphics[width=3.7in]{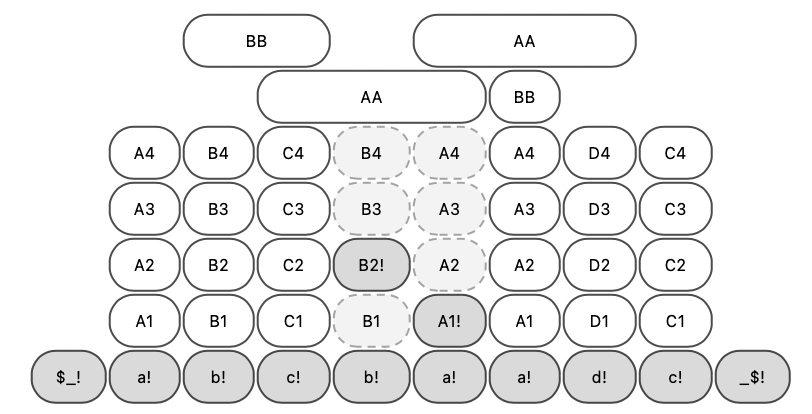}

  \includegraphics[width=3.7in]{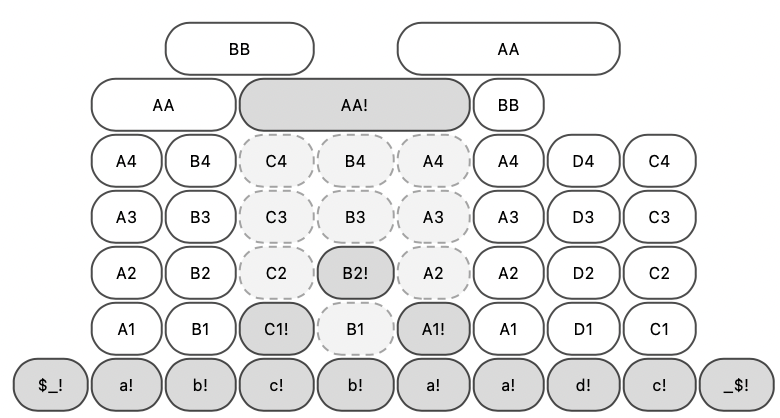}

  \includegraphics[width=3.7in]{sample2_B2_t5}
  \caption{Complete second propagation path: \(H_2\) through \(H_5\).}
  \label{fig:appendix-formal-second-path-a}
\end{figure}

\begin{figure}[htbp]
  \centering
  \includegraphics[width=3.7in]{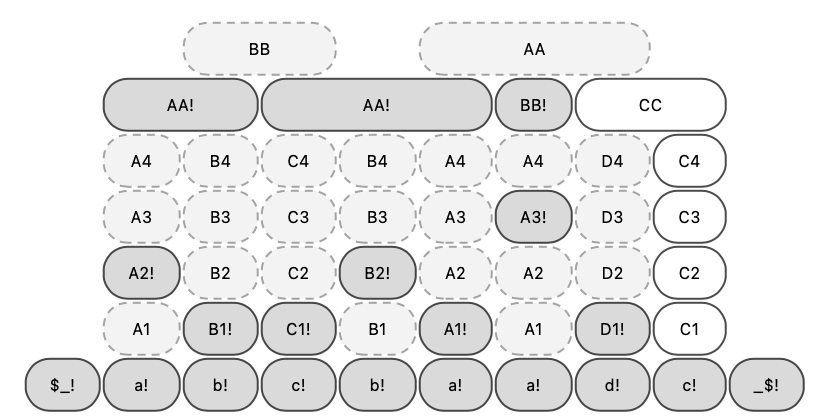}

  \includegraphics[width=3.7in]{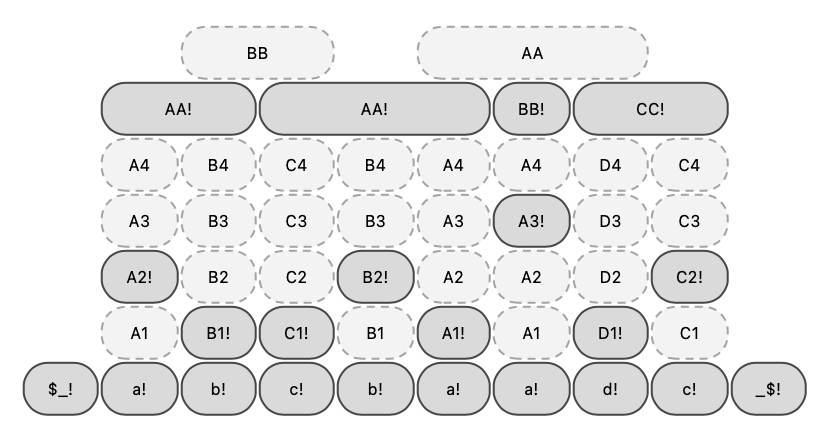}

  \includegraphics[width=3.7in]{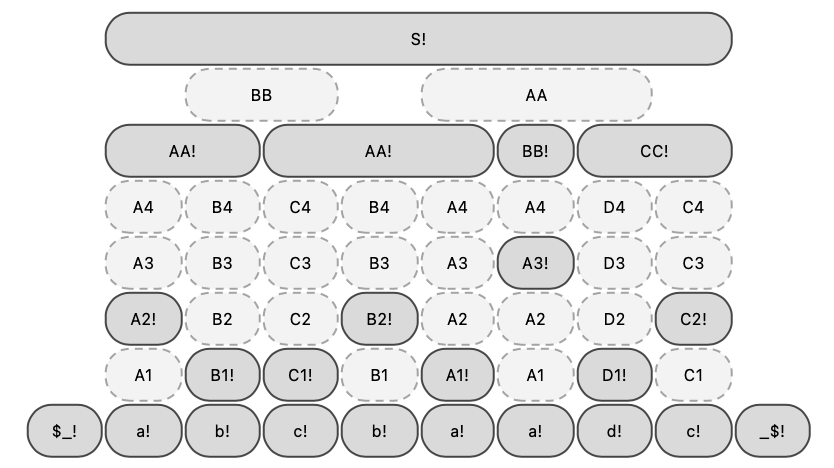}
  \caption{Complete second propagation path: \(H_6\) through \(H_8\).}
  \label{fig:appendix-formal-second-path-b}
\end{figure}

\FloatBarrier

%% file: sections/appendix_certainty_aware_transformations.tex
\section{Formal Definition of Certainty-Aware \texorpdfstring{\(\gamma\)}{Gamma}-Transformations}
\label{app:certainty-aware-transformations}

This appendix specifies the extensions to ordinary t-trees needed by Section~\ref{sec:certainty-formal-definitions}. The ordinary syntax and matching clauses remain those of Definitions~\ref{def:t-node}--\ref{def:t-tree} and Appendix~\ref{app:simple-gamma-transformations}, except for the clauses below.

\begin{definition}[Augmented alphabet]
\label{def:augmented-alphabet}
An \emph{augmented alphabet} is a finite alphabet with a disjoint decomposition and a bijection
\[
\Sigma=\Sigma_?\sqcup\Sigma_!,\qquad
!:\Sigma_?\overset{\sim}{\longrightarrow}\Sigma_!,\qquad a!:=!(a).
\]
The elements of \(\Sigma_?\) and \(\Sigma_!\) are respectively \emph{candidate} and \emph{certain} labels. States remain ordinary \(\gamma\)-spaces in \(\mathbb G(\Sigma)\); certainty adds no block coordinate.
\end{definition}

\begin{definition}[t!-node]
\label{def:certainty-t-node}
A \emph{t!-node} has the fields of Definition~\ref{def:t-node}, with one additional type \(\mathrm{forsure}\), called a \emph{promotion node}. The conditions for the label and positional-operator fields are unchanged, so neither field is defined on a promotion node.
\end{definition}

\begin{definition}[t!-tree]
\label{def:certainty-t-tree}
A \emph{t!-tree} satisfies the structure and ordinary-node constraints of Definition~\ref{def:t-tree}, using t!-nodes. A promotion node has exactly one child, \(\operatorname{child}_1(n)\), which is a leaf labeled in \(\Sigma_?\). Every ordinary t-tree over \(\Sigma\) is consequently a t!-tree.
\end{definition}

\begin{definition}[Serialization of a t!-tree]
\label{def:certainty-t-tree-serialization}
Use Definition~\ref{def:t-tree-serialization} with recursive calls to \(\operatorname{ser}_!\) in place of \(\operatorname{ser}_t\). For a promotion node \(n\) whose child has label \(a\), add the clause
\[
\operatorname{ser}_!(n)=a\mathord{:}!,\qquad
\operatorname{ser}_!(t)=\operatorname{ser}_!(t.\mathrm{root}).
\]
A t!-expression is this serialization together with its specified underlying t!-tree.
\end{definition}

\begin{definition}[Recursive match-set construction for t!-trees]
\label{def:certainty-recursive-match-construction}
For a t!-tree \(t\) and \(g\in\mathbb G(\Sigma)\), use the match tuples \((\mathrm{range},B,A,D)\) of Definition~\ref{def:t-tree-match}. The finite sets \(\mathcal S(n,g)\) are defined recursively as follows.

\textbf{Leaves.} If \(n.\mathrm{label}=a\in\Sigma_?\), then
\[
\mathcal S(n,g)=
\left\{\left((s,e),\{(s,\ell,e)\},\emptyset,\emptyset\right)
\;\middle|\;(s,\ell,e)\in g,\ \ell\in\{a,a!\}\right\}.
\]
If \(n.\mathrm{label}=a!\in\Sigma_!\), then
\[
\mathcal S(n,g)=
\left\{\left((s,e),\{(s,a!,e)\},\emptyset,\emptyset\right)
\;\middle|\;(s,a!,e)\in g\right\}.
\]
Thus candidate patterns match either form, whereas certain patterns match only the certain form.

\textbf{Ordinary non-leaf nodes.} Use the clauses of Definition~\ref{def:t-tree-recursive-match}, interpreting every recursive call as the certainty-aware match set. In particular, a positional-operator match requires a defined output range.

\textbf{Promotion nodes.} For \(c=\operatorname{child}_1(n)\), define
\[
\begin{aligned}
\mathcal S(n,g)=\bigl\{\,
&(\mathrm{range}_1,B_1,A_1\cup C_1^{!},D_1\cup C_1)
\;\bigm|\;\\
&(\mathrm{range}_1,B_1,A_1,D_1)\in\mathcal S(c,g),\\
&C_1=\{(s,a,e)\in B_1\mid a\in\Sigma_?\},\\
&C_1^{!}=\{(s,a!,e)\mid(s,a,e)\in C_1\}
\,\bigr\}.
\end{aligned}
\]
Promotion replaces a matched candidate block by its certain counterpart and leaves an already certain block unchanged. Blocks carrying competing labels are removed only by explicit deletion operations.
\end{definition}

\begin{definition}[Simple certainty-aware \(\gamma\)-transformation]
\label{def:simple-certainty-gamma-transformation}
For a t!-tree \(t\), put \(\mathcal S_t(g)=\mathcal S(t.\mathrm{root},g)\) and define
\[
\begin{aligned}
\tau_t:\mathbb G(\Sigma)&\longrightarrow\mathbb G(\Sigma),\\
\tau_t(g)&=\left(g\cup\bigcup_{m\in\mathcal S_t(g)}m.\mathrm A\right)
             \setminus\bigcup_{m\in\mathcal S_t(g)}m.\mathrm D,\\
\mathbb T_{\mathrm{reg0}!}(\Sigma)&=\{\tau_t\mid t\text{ is a t!-tree over }\Sigma\}.
\end{aligned}
\]
All matches are computed against the original input, and all updates occur simultaneously, with deletion taking precedence. An empty match set leaves the input unchanged. For an expression \(e\) with underlying tree \(t\), write \(\tau_e=\tau_t\).
\end{definition}

\begin{definition}[Certainty-aware transformation hierarchy]
\label{def:certainty-transformation-hierarchy}
Use Definitions~\ref{def:gamma-regular-transformations}, \ref{def:gamma-regular-plus-transformations}, and \ref{def:T1-transformations} with the simple certainty-aware family as the base. Nonempty finite parallel addition gives \(\mathbb T_{\mathrm{reg}!}(\Sigma)\); nonempty finite deletion-aware composition on retained extended states gives \(\mathbb T_{\mathrm{reg+}!}(\Sigma)\); adjoining visible fixed-point saturations gives \(\mathbb T_{1!}(\Sigma)\). In each construction, replace the ordinary families by their certainty-aware counterparts. Thus
\[
\mathbb T_{\mathrm{reg0}!}(\Sigma)
\subseteq\mathbb T_{\mathrm{reg}!}(\Sigma)
\subseteq\mathbb T_{\mathrm{reg+}!}(\Sigma)
\subseteq\mathbb T_{1!}(\Sigma).
\]
The finite-saturation proof of Appendix~\ref{app:fixed-point-saturation} applies unchanged: the augmented alphabet is finite, and promotion introduces no new endpoints.
\end{definition}

For the natural inclusion \(\jmath:\mathbb G(\Sigma_?)\hookrightarrow\mathbb G(\Sigma)\), an ordinary t-tree \(t\) over \(\Sigma_?\) has no promotion nodes and satisfies
\[
\tau_t^{!}(\jmath(g))=\jmath(\tau_t(g))
\qquad(g\in\mathbb G(\Sigma_?)).
\]
Here \(\tau_t\) denotes the ordinary transformation associated with \(t\), and \(\tau_t^{!}\) its certainty-aware counterpart. Indeed, the recursive matches and updates agree on candidate-only states. This compatibility extends through parallel addition, deletion-aware composition, and saturation. It identifies the ordinary hierarchy with the candidate-only behavior of the certainty-aware hierarchy; it asserts no equality on states already containing certain labels.

%% file: sections/appendix_tplus_transformations.tex
\section{Formal Definition of Transformations on
  \texorpdfstring{\(\gamma\)}{Gamma}-Space Sequences}
\label{app:tplus-transformations}

This appendix gives the construction summarized in
Section~\ref{sec:tplus-transformations}. Fix a finite label alphabet
\(\Sigma\), its word-label subset \(\Sigma_w\), and a variable-name alphabet
\(\mathcal X\) disjoint from \(\Sigma\). Ordinary t-tree serialization and
matching are those of Appendix~\ref{app:simple-gamma-transformations}.

\subsection{Tree Syntax and Serialization}

\begin{definition}[\(t_+\)-trees and their expressions]
\label{def:tplus-tree}
Input-pattern trees \(P\) and output fragments \(F\) are generated by the
finite tree constructors
\[
\begin{aligned}
P&::=\ell\mid(+\;\ell\;P)\mid(-\;P)
       \mid\operatorname{pos}_o(P,P)\mid(x\;P),\\
F&::=\ell\mid(x),
\qquad \ell\in\Sigma,\quad x\in\mathcal X,\quad o\in\PosOp.
\end{aligned}
\]
Here \(\ell\) alone denotes a leaf, \(\operatorname{pos}_o\) is an ordered
binary positional node, and \((x\;P)\) is a variable node with pattern
child \(P\). Label and variable-name parameters abbreviate the corresponding
name-leaf children; thus plus and input-variable nodes have a name leaf
followed by their pattern child, whereas an output-variable node has only
its name leaf. Ordinary constructors retain their earlier node types and
fields; variable and variable-name nodes have types \(\mathrm{var}\) and
\(\mathrm{varname}\), respectively.

A \(t_+\)-tree has a root of type \(\mathrm{s}\) whose children form a
finite ordered list of the following component trees:
\[
\mathrm{gopEqual}(P),\qquad
\mathrm{gopMinus}(P),\qquad
\mathrm{gopPlus}(F_1,\ldots,F_k)\quad(k\geq1).
\]
These constructors are exhaustive: the component nodes occur only at the
root, and the root type occurs only once. Let \(n\) count the
\(\mathrm{gopEqual}/\mathrm{gopMinus}\) children and \(p\) count the
\(\mathrm{gopEqual}/\mathrm{gopPlus}\) children. Require \(n,p\geq1\);
then the tree has fixed arity \((n,p)\). Its \(n\) input components are
paired with input-consuming children in their relative root-child order.

Serialization uses Definition~\ref{def:t-tree-serialization} for the ordinary
constructors, recursively applying the extended serialization. Variables
serialize as \((x\;P)\) in inputs and \((x)\) in outputs, with \(P\)
replaced by its serialization. The three component forms serialize as
\texttt{/= P/}, \texttt{/- P/}, and \texttt{/+ F1 ... Fk/}, respectively;
the root concatenates these forms in child order. A \(t_+\)-expression is
this serialization together with its specified underlying tree. In
particular, adjacent input patterns use the ordinary next-to positional
operator; other positional operators retain their earlier explicit notation.
\end{definition}

\subsection{Bindings, Local Matches, and Complete Witnesses}

\begin{definition}[Word projection and variable bindings]
\label{def:tplus-bindings}
For \(g\in\mathbb G(\Sigma)\) and \(\rho=(a,b)\in\Ranges\), let
\[
\operatorname{Word}_g(\rho)
=\{(s,w,e)\in g\mid w\in\Sigma_w,\ a\leq s,\ e\leq b\}.
\]
If this set has a unique enumeration
\((s_1,w_1,e_1),\ldots,(s_k,w_k,e_k)\) satisfying
\[
a\leq s_1<e_1\leq s_2<e_2\leq\cdots\leq s_k<e_k\leq b,
\]
set \(\operatorname{wproj}_g(\rho)=w_1\cdots w_k\in\Sigma_w^*\).
The empty enumeration gives \(\epsilon\). If no such unique enumeration
exists, the projection is undefined.

For an input tuple \(\mathbf g=(g_1,\ldots,g_n)\), a binding is
\((x,w,\rho,j)\), where \(x\in\mathcal X\), \(w\in\Sigma_w^*\),
\(\rho\in\Ranges\), and \(1\leq j\leq n\). A binding map \(\mathcal V\)
is a finite set of bindings with distinct variable names, including the
empty map. Write \(\mathcal V(x)=(w,\rho,j)\) for its value at \(x\).
The word sequence is used for equality tests; the range and input index
identify a copy source. In particular, \(w=\epsilon\) is a binding to a
nonempty range containing no word-labeled blocks.

Two maps \(\mathcal V_1,\mathcal V_2\) are compatible when their values at
every shared variable have equal word sequences. Their ordered merge is
\[
\mathcal V_1\oplus\mathcal V_2
=\mathcal V_1\cup
\{(x,w,\rho,j)\in\mathcal V_2\mid x\notin\operatorname{dom}(\mathcal V_1)\},
\]
and is undefined if compatibility fails. Thus the first map supplies the
copy source for shared variables. Iterated merges are evaluated from left to
right. Occurrences are ordered first by input-consuming root children and
then by depth-first left-to-right preorder within each input pattern.
\end{definition}

\begin{definition}[Local match sets]
\label{def:tplus-local-matches}
A local match in input \(j\) is \(m=(\rho,B,A,D,\mathcal V)\), where
\((\rho,B,A,D)\) is an ordinary t-tree match against \(g_j\) and every
binding in \(\mathcal V\) has input index \(j\). Use the projections
\(m.\mathrm{range},m.\mathrm B,m.\mathrm A,m.\mathrm D,m.\mathcal V\).
For each input-pattern node \(u\), define its finite local match set
\(\mathcal S(u,g_j,j)\) by the clauses of
Definition~\ref{def:t-tree-recursive-match}, with every recursive call using
the extended match sets and with these extensions. We write
\(\mathcal S(P,g_j,j)\) for the match set at the root of pattern \(P\).
\begin{enumerate}
\item Each ordinary leaf match acquires an empty binding map. Name leaves
      have empty match sets. Plus and minus nodes preserve the binding map
      of their pattern-child match.
\item A positional node combines its left and right matches by the ordinary
      range and block-set clauses only when
      \(\mathcal V_L\oplus\mathcal V_R\) is defined, and carries that merged
      map. The positional operator must also be defined.
\item At a variable node \((x\;P)\), set
\[
\begin{aligned}
\mathcal S((x\;P),g_j,j)=\bigl\{
 &(\rho,B,A,D,\{(x,w,\rho,j)\}\oplus\mathcal V)\;\bigm|\\
 &(\rho,B,A,D,\mathcal V)\in\mathcal S(P,g_j,j),\quad
   w=\operatorname{wproj}_{g_j}(\rho)\text{ is defined},\\
 &\{(x,w,\rho,j)\}\oplus\mathcal V\text{ is defined}
\bigr\}.
\end{aligned}
\]
\end{enumerate}
The singleton map precedes its child map, implementing preorder even for
nested variables. Undefined projections give no variable match; a defined
empty projection participates in compatibility tests normally. An input
wrapper has the same local matches as its pattern child. The root and
\(\mathrm{gopPlus}\) nodes are not locally matched against an input.
\end{definition}

\begin{definition}[Complete witnesses]
\label{def:tplus-complete-witnesses}
Let \(d_1,\ldots,d_n\) be the input-consuming root children of \(t\), in
their relative order. Define
\[
\mathcal Q_t(\mathbf g)
=\left\{
(m_1,\ldots,m_n,\mathcal V)\;\middle|\;
\begin{aligned}
 &m_i\in\mathcal S(d_i,g_i,i)\quad(1\leq i\leq n),\\
 &\mathcal V=m_1.\mathcal V\oplus\cdots\oplus m_n.\mathcal V
   \text{ is defined}
\end{aligned}
\right\}.
\]
Its members are the complete witnesses. For
\(q=(m_1,\ldots,m_n,\mathcal V)\), write
\(q.\mathrm{match}_i=m_i\) and \(q.\mathcal V=\mathcal V\).
\end{definition}

\subsection{Output Construction and Applicability}

\begin{definition}[Candidate output of a witness]
\label{def:tplus-candidate-output}
Fix \(q\in\mathcal Q_t(\mathbf g)\). An input-consuming child paired with
\(g_i\) contributes the one-component tuple \((R_i(q))\) if its type is
\(\mathrm{gopEqual}\), where
\[
R_i(q)=(g_i\cup q.\mathrm{match}_i.\mathrm A)
        \setminus q.\mathrm{match}_i.\mathrm D.
\]
These edits are simultaneous, with deletion taking precedence. A
\(\mathrm{gopMinus}\) child contributes the empty tuple \(()\).

For an output-fragment child \(c\), define
\[
F_c(q)=
\begin{cases}
\{(0,\ell,1)\},&c\text{ is a literal leaf }\ell,\\[2pt]
\{(s-a,\ell,e-a)\mid(s,\ell,e)\in g_j,\ a\leq s,\ e\leq b\},
  &c=(x),\ q.\mathcal V(x)=(w,(a,b),j).
\end{cases}
\]
If \(c=(x)\) and \(x\) is unbound, the fragment is undefined. Copying uses
the original input, includes every block fully contained in the canonical
source range, and excludes crossing blocks without truncating them.

If \(u=\mathrm{gopPlus}(c_1,\ldots,c_k)\) and all its fragments are
defined, its contribution is the one-component tuple \((G_u(q))\), where
\[
G_u(q)=\operatorname{rep}_s
  \bigl([F_{c_1}(q)]_s\cdot\ldots\cdot[F_{c_k}(q)]_s\bigr).
\]
Here \(\operatorname{rep}_s\) selects the canonical representative from
Definition~\ref{def:canonical-representative}, and \(\cdot\) is the
stacking-free monoid operation of Definition~\ref{def:gamma-space-concatenation}.
If a fragment is undefined, this contribution is undefined. Boundary blocks
are supplied by explicit boundary-labeled output leaves, not inserted
automatically; examples may abbreviate these leaves when unambiguous.

Let \(C_1(q),\ldots,C_m(q)\) be the contributions of all root children in
their original order. If all are defined, set
\[
\operatorname{cand}_t(q)=C_1(q)\mathbin{\|}\cdots\mathbin{\|}C_m(q)
\in\mathbb G(\Sigma)^p,
\]
where \(\|\) denotes tuple concatenation. Otherwise the candidate is
undefined. An empty \(\gamma\)-space in a retained or generated contribution
still counts as one output component; the empty tuple contributes none.
\end{definition}

\begin{definition}[Applicability and the partial transformation]
\label{def:tplus-partial-transformation}
For \(\Delta\supseteq\Sigma\), define
\(\operatorname{vis}_\Sigma(h)=\{(s,\ell,e)\in h\mid\ell\in\Sigma\}\)
on \(\mathbb G(\Delta)\), and apply it componentwise to tuples. In the
unenriched construction, this restriction is the identity. Define
\[
\begin{aligned}
D_t=\bigl\{\mathbf g\in\mathbb G(\Sigma)^n\;\bigm|\;&
 \mathcal Q_t(\mathbf g)\ne\emptyset,\\
 &\operatorname{cand}_t(q)\text{ is defined for all }q\in\mathcal Q_t(\mathbf g),\\
 &\bigl|\{\operatorname{vis}_\Sigma(\operatorname{cand}_t(q))
       \mid q\in\mathcal Q_t(\mathbf g)\}\bigr|=1\bigr\}.
\end{aligned}
\]
For \(\mathbf g\in D_t\), let \(\tau_t(\mathbf g)\) be that unique visible
candidate tuple. This defines the partial function
\(\tau_t:D_t\to\mathbb G(\Sigma)^p\).
\end{definition}

Agreement concerns complete output tuples, after visible restriction. Matches
and edits from different witnesses are never pooled, and agreement does not
require the witness itself to be unique.

\begin{definition}[Auxiliary single-word enrichment]
\label{def:tplus-word-enrichment}
Choose \(W\notin\Sigma\), set \(\Sigma^W=\Sigma\cup\{W\}\), and retain
\(\Sigma_w\) as the word-label alphabet. Define, componentwise on tuples,
\[
\operatorname{aug}_W(g)
=g\cup\{(s,W,e)\mid(s,w,e)\in g,\ w\in\Sigma_w\}.
\]
For a \(t_+\)-tree \(t\) over \(\Sigma^W\), compute its matches, witnesses,
and candidates on \(\operatorname{aug}_W(\mathbf g)\) over that enlarged
alphabet. Apply Definition~\ref{def:tplus-partial-transformation} to these
witnesses and candidates, keeping \(\Sigma\) as the visible alphabet. The
resulting domain and partial map are denoted
\(D_t^W\subseteq\mathbb G(\Sigma)^n\) and
\(\tau_t^W:D_t^W\to\mathbb G(\Sigma)^p\).
Thus auxiliary blocks may be matched, retained, or copied internally, but
are removed before output agreement is tested. A pattern \texttt{(x W)}
matches one augmented word range and binds its actual word projection;
\(W\) is not itself a word label.
\end{definition}

\subsection{Transformation Families}

\begin{definition}[Base families and componentwise unary extension]
\label{def:tplus-transformation-families}
For \(n,p\geq1\), set
\[
\mathbb T_{0+}^{n,p}(\Sigma)
=\{\tau_t\mid t\text{ is a }t_+\text{-tree over }\Sigma
                   \text{ of arity }(n,p)\},
\qquad
\mathbb T_{0+}(\Sigma)=\bigcup_{n,p\geq1}\mathbb T_{0+}^{n,p}(\Sigma).
\]
Let \(\mathbb U(\Sigma)=\mathbb T_1(\Sigma)\cup\mathbb T_{1!}(\Sigma)\)
and \(\mathbb U^{\mathrm{id}}(\Sigma)=\mathbb U(\Sigma)
\cup\{\operatorname{id}_{\mathbb G(\Sigma)}\}\).
For \(\boldsymbol\sigma=(\sigma_1,\ldots,\sigma_n)
\in(\mathbb U^{\mathrm{id}}(\Sigma))^n\), use the componentwise total map
\(\boldsymbol\sigma(\mathbf g)=(\sigma_1(g_1),\ldots,\sigma_n(g_n))\);
define \(\boldsymbol\rho\) similarly on \(p\) output components. Then
\[
\mathbb T_+^{n,p}(\Sigma)
=\left\{\boldsymbol\rho\circ\tau\circ\boldsymbol\sigma
\;\middle|\;
\begin{aligned}
 &\tau\in\mathbb T_{0+}^{n,p}(\Sigma),\\
 &\boldsymbol\sigma\in(\mathbb U^{\mathrm{id}}(\Sigma))^n,
 \quad\boldsymbol\rho\in(\mathbb U^{\mathrm{id}}(\Sigma))^p
\end{aligned}\right\},
\]
where the composite has domain
\(\{\mathbf g\in\mathbb G(\Sigma)^n\mid
\boldsymbol\sigma(\mathbf g)\in D_\tau\}\) and value
\(\boldsymbol\rho(\tau(\boldsymbol\sigma(\mathbf g)))\). Finally, set
\[
\mathbb T_+(\Sigma)=\bigcup_{n,p\geq1}\mathbb T_+^{n,p}(\Sigma),
\qquad
\mathbb T(\Sigma)=\mathbb U(\Sigma)\cup\mathbb T_+(\Sigma).
\]
\end{definition}

Only visible \(\gamma\)-spaces cross these component interfaces; deletion
history internal to a unary map is not passed on. The same componentwise
construction applies to \(\tau_t^W\) using its enriched domain. This
extension adds no unrestricted composition, parallel pooling, or new
fixed-point operation on sequence maps, including those of arity \((1,1)\).
Every member of \(\mathbb T(\Sigma)\) has a definite function type.

%% file: sections/appendix_equations.tex
\section{Formal Definitions for Equations and Dictionary Generation}
\label{app:equations}

Use the word labels \(\Sigma_w\), variable names \(\mathcal X\), and complete witnesses of Appendix~\ref{app:tplus-transformations}. The following definitions make the constructions of Section~\ref{sec:equations} precise.

\subsection{Corpora, Equations, and Solutions}

\begin{definition}[Corpora and equations]
\label{def:equation-corpus}
Write \(\mathbb C(\Sigma)\) for the finite subsets of \(\mathbb G(\Sigma)\). An equation \(e\in\mathbb E(\Sigma)\) is a \(t_+\)-tree with \(N\geq2\) root children, all of type \(\mathrm{gopEqual}\), and no \(\mathrm{plus}\) or \(\mathrm{minus}\) nodes. Its arity is \((N,N)\); equation notation \texttt{/ P1 / ... / PN /} abbreviates \texttt{/= P1/ ... /= PN/}. Every witness leaves the input unchanged, so \(D_e=\{\mathbf g\in\mathbb G(\Sigma)^N\mid\mathcal Q_e(\mathbf g)\ne\varnothing\}\) and \(\tau_e(\mathbf g)=\mathbf g\) on \(D_e\).
\end{definition}

\begin{definition}[Equation solutions]
\label{def:equation-solutions}
For a binding map \(\mathcal V\) and a corpus \(c\), define
\[
\begin{aligned}
\pi_w(\mathcal V)
&=\{(x,w)\mid (x,w,\rho,j)\in\mathcal V
                   \text{ for some }\rho,j\},\\
\operatorname{Sol}(e,c)
&=\{\pi_w(q.\mathcal V)\mid
       \mathbf g\in c^N,\ q\in\mathcal Q_e(\mathbf g)\}.
\end{aligned}
\]
A solution retains only the variable assignments in \(\Sigma_w^*\), discarding source ranges and input indices. Repeated input components are allowed.
\end{definition}

\begin{definition}[Labeled equations and induced dictionaries]
\label{def:equation-dictionary}
A labeled equation is \((e,\lambda)\), where \(\varnothing\ne\operatorname{dom}(\lambda)\subseteq\operatorname{Var}(e)\), the variables occurring in \(e\), and \(\lambda:\operatorname{dom}(\lambda)\to\Sigma\setminus\Sigma_w\). For a finite set \(E\) of labeled equations, define
\[
\begin{aligned}
\operatorname{Sol}((e,\lambda),c)
&=\{(w,\lambda(x))\mid S\in\operatorname{Sol}(e,c),\
       x\in\operatorname{dom}(\lambda),\ (x,w)\in S\},\\
\operatorname{Dic}(E,c)
&=\bigcup_{(e,\lambda)\in E}
  \{(w,l)\in\operatorname{Sol}((e,\lambda),c)\mid w\ne\epsilon\}.
\end{aligned}
\]
A dictionary is a finite subset of \(\Sigma_w^+\times(\Sigma\setminus\Sigma_w)\). The finite corpus, equation set, and local match sets ensure that \(\operatorname{Dic}(E,c)\) is a dictionary. Solutions may bind the empty word; dictionary entries exclude it.
\end{definition}

\subsection{Dictionary Annotation and Generation}

\begin{definition}[Dictionary transformation and corpus action]
\label{def:equation-dictionary-action}
For \((w,l)\in D\), write \(w=w_1\cdots w_k\), \(k\geq1\), and let \(e_{w,l}=(+\;l\;w_1\cdots w_k)\) use next-to concatenation. Set
\[
\tau_D=
\begin{cases}
\operatorname{id}_{\mathbb G(\Sigma)},&D=\varnothing,\\[2pt]
\displaystyle\bigoplus_{(w,l)\in D}\tau_{e_{w,l}},&D\ne\varnothing.
\end{cases}
\]
Parallel addition evaluates all occurrences against the original input and adds only nonword labels, independently of the entry order. Thus \(\tau_D\in\mathbb U^{\mathrm{id}}(\Sigma)\), and \(\tau_D\in\mathbb T_{\mathrm{reg}}(\Sigma)\) when \(D\ne\varnothing\). For any \(\sigma\in\mathbb U^{\mathrm{id}}(\Sigma)\), define its corpus action by \(\sigma[c]=\{\sigma(g)\mid g\in c\}\).
\end{definition}

\begin{definition}[Raw corpora and staged dictionary generation]
\label{def:equation-staged-generation}
A raw corpus uses only labels in \(\Sigma_w\cup\Sigma_\partial\), where \(\Sigma_\partial=\{\mathtt{\$\_},\mathtt{\_\$}\}\subseteq\Sigma\setminus\Sigma_w\) consists of reserved boundary labels. For a raw corpus \(c\) and finite sets of labeled equations \(E_1,\ldots,E_n\), \(n\geq1\), define
\[
D_0=\varnothing,\qquad
D_i=D_{i-1}\cup\operatorname{Dic}(E_i,\tau_{D_{i-1}}[c])
\quad(1\leq i\leq n).
\]
The generated dictionary is \(D_n\). Each stage annotates the original corpus with the accumulated dictionary. Repeating one fixed set \(E\) gives the same recurrence with \(E_i=E\) for all \(i\geq1\).
\end{definition}

\begin{proposition}[Finite stabilization]
\label{prop:equation-dictionary-stabilization}
For a fixed raw corpus \(c\) and finite labeled equation set \(E\), repeated generation has a least \(N\geq0\) with \(D_{N+1}=D_N\), after which \(D_i=D_N\). Call \(D_N\) the dictionary induced by iteration of \(E\) in \(c\).
\end{proposition}
\begin{proof}
The proof is straightforward.
\end{proof}

The bound depends on the corpus and equations; stabilization imposes no uniform bound as these vary.

\subsection{Equations with Auxiliary Word Matching}

\begin{definition}[\(W\)-equations and their solutions]
\label{def:equation-word-enrichment}
A \(W\)-equation is an equation over \(\Sigma^W=\Sigma\cup\{W\}\), \(W\notin\Sigma\), evaluated through the augmentation of Definition~\ref{def:tplus-word-enrichment}. Define
\[
\begin{aligned}
\mathcal Q_e^W(\mathbf g)&=\mathcal Q_e(\operatorname{aug}_W(\mathbf g)),\\
\operatorname{Sol}^W(e,c)&=
\{\pi_w(q.\mathcal V)\mid\mathbf g\in c^N,\ q\in\mathcal Q_e^W(\mathbf g)\}.
\end{aligned}
\]
Use Definition~\ref{def:equation-dictionary} with \(\operatorname{Sol}^W\) to obtain labeled solutions and \(\operatorname{Dic}^W\), keeping \(\lambda\) valued in \(\Sigma\setminus\Sigma_w\). Staged and repeated generation substitute \(\operatorname{Dic}^W\) for \(\operatorname{Dic}\); the visible annotation map remains \(\tau_D\). Thus \(W\) is internal to matching, never a dictionary category, and the stabilization proof still applies.
\end{definition}

For displayed solutions, \(S\mathbin{\upharpoonright}_Y=\{(x,w)\in S\mid x\in Y\}\) selects the variables shown. These definitions evaluate chosen equations; the schematic refinements in Section~\ref{sec:equation-progression} introduce no additional equation-generation operation or formally defined dictionary class.

%% file: sections/appendix_rewriting_transformations.tex
\section{Formal Interface for Rewriting Transformations}
\label{app:rewriting-transformations}

Use the alphabets, \(t_+\)-trees, bindings, and output construction of Appendix~\ref{app:tplus-transformations}. Input components are interpreted with their designated boundary blocks. The bounded-variable convention below extends input patterns for the rewriting specifications of this appendix.

\subsection{Anchoring and Bounded Variables}

\begin{definition}[Anchored matches]
\label{def:rw-anchored-matches}
For an input component \(g_j\) with designated boundary blocks \((a_j,\mathtt{\$\_},b_j)\) and \((c_j,\mathtt{\_\$},d_j)\), a local match \(m_j\) is anchored when
\[
m_j.\mathrm{range}=(a_j,d_j),\qquad
\{(a_j,\mathtt{\$\_},b_j),(c_j,\mathtt{\_\$},d_j)\}
\subseteq m_j.\mathrm B.
\]
Let \(\mathcal Q_t^{\mathrm{anch}}(\mathbf g)\) consist of the complete witnesses from Definition~\ref{def:tplus-complete-witnesses} whose selected local matches are anchored in every input component. If a required boundary block is absent, there are no anchored witnesses.
\end{definition}

\begin{definition}[Bounded wildcard variables]
\label{def:rw-bounded-wildcard}
In an anchored input pattern, \texttt{(x .*)} binds a finite range \(\rho=(a,b)\), with integer endpoints \(a<b\), delimited on both sides by matched neighboring fixed pattern material or designated input boundaries. Its interior has no prescribed label pattern. In input component \(g_j\), the binding is
\[
(x,w,\rho,j),\qquad w=\operatorname{wproj}_{g_j}(\rho).
\]
Its local match record is \( (\rho,\varnothing,\varnothing,\varnothing,\{(x,w,\rho,j)\}) \): the wildcard itself requires no blocks and prescribes no edits; the surrounding matched material supplies its bounds. An undefined projection gives no match. These bindings use the same ordered merge and repeated-variable compatibility as Definition~\ref{def:tplus-bindings}; output occurrences use the resulting canonical copy source. The notation \texttt{.*} is this bounded semantic abbreviation, not a general regular-expression extension of \(t_+\)-syntax.
\end{definition}

All compatible choices of delimiting matches participate in witness formation. A bound range is nonempty even when its word projection is \(\epsilon\). Fixed finite inputs and bounded integer ranges give finitely many local choices.

\subsection{Rewriting Specifications and Their Candidates}

\begin{definition}[Rewriting specifications]
\label{def:rw-specification}
For \(n,p\geq1\), a rewriting specification of arity \((n,p)\) is a \(t_+\)-tree, allowing the bounded-variable abbreviation above, such that:
\begin{enumerate}
\item Its root has exactly \(n\) children of type \(\mathrm{gopMinus}\) and \(p\) children of type \(\mathrm{gopPlus}\), with no other root-child types. Their relative orders determine the input and output component orders.
\item Every output variable has at least one input occurrence.
\item Matching uses anchored complete witnesses, the bindings of Appendix~\ref{app:tplus-transformations}, and their ordered merge.
\item Every wildcard variable is bounded as in Definition~\ref{def:rw-bounded-wildcard}.
\end{enumerate}
\end{definition}

Repeated input variables are permitted. All input occurrences participate in word-equality tests; their first occurrence in the established order supplies the range and component used for copying.

\begin{samepage}
\begin{definition}[Witness outputs and candidate semantics]
\label{def:rw-candidate-semantics}
Let \(t\) be a rewriting specification of arity \((n,p)\), let \(\mathbf g\in\mathbb G(\Sigma)^n\), and let \(q\in\mathcal Q_t^{\mathrm{anch}}(\mathbf g)\) be a complete anchored witness of the \(t_+\)-tree \(t\) on \(\mathbf g\). List the output root children as \(u_1,\ldots,u_p\) in their relative order. Using \(G_u(q)\) from Definition~\ref{def:tplus-candidate-output}, set
\[
\operatorname{out}_t(\mathbf g,q)
=\bigl(G_{u_1}(q),\ldots,G_{u_p}(q)\bigr)
\]
when every component is defined; otherwise this output is undefined. Define
\[
\begin{aligned}
\operatorname{Cand}_t(\mathbf g)
&=\{\operatorname{out}_t(\mathbf g,q)\mid
q\in\mathcal Q_t^{\mathrm{anch}}(\mathbf g),\;
\operatorname{out}_t(\mathbf g,q)\text{ is defined}\},\\
D_t^{\mathrm{rw}}
&=\{\mathbf g\in\mathbb G(\Sigma)^n\mid
                   \operatorname{Cand}_t(\mathbf g)\ne\varnothing\}.
\end{aligned}
\]
Thus \(\operatorname{Cand}_t\) is set-valued, and its restriction to \(D_t^{\mathrm{rw}}\) takes values in \(\mathcal P(\mathbb G(\Sigma)^p)\setminus\{\varnothing\}\).
\end{definition}
\end{samepage}

\begin{definition}[Rewriting transformations and their families]
\label{def:rw-transformation-family}
For a rewriting specification \(t\) of arity \((n,p)\), define its rewriting transformation by
\[
\tau_t^{\mathrm{rw}}:\mathbb G(\Sigma)^n\longrightarrow\mathcal P(\mathbb G(\Sigma)^p),
\qquad
\tau_t^{\mathrm{rw}}(\mathbf g)=\operatorname{Cand}_t(\mathbf g).
\]
The transformation families are
\[
\begin{aligned}
\mathbb T_{\mathrm{rw}}^{n,p}(\Sigma)
&=\left\{\tau_t^{\mathrm{rw}}\;\middle|\;
\begin{array}{l}
t\text{ is a rewriting specification over }\Sigma\\
\text{of arity }(n,p)
\end{array}
\right\},\\
\mathbb T_{\mathrm{rw}}(\Sigma)
&=\bigcup_{n,p\geq1}\mathbb T_{\mathrm{rw}}^{n,p}(\Sigma).
\end{aligned}
\]
Arity is part of the transformation's type. For specifications \(t,u\) of the same arity \((n,p)\), equality is extensional:
\[
\tau_t^{\mathrm{rw}}=\tau_u^{\mathrm{rw}}
\quad\Longleftrightarrow\quad
\forall\mathbf g\in\mathbb G(\Sigma)^n,\quad
\operatorname{Cand}_t(\mathbf g)=\operatorname{Cand}_u(\mathbf g).
\]
The map is defined on every input tuple; an empty value denotes inapplicability. Its effective applicability domain is \(D_t^{\mathrm{rw}}\). A presenting specification supplies witnesses and copying instructions but is not itself an element of \(\mathbb T_{\mathrm{rw}}(\Sigma)\).
\end{definition}

The set \(\operatorname{Cand}_t(\mathbf g)\) collects all distinct output tuples obtained from complete anchored witnesses with defined outputs. We call them candidates because they represent possible transformation results, which remain subject to the applicability and acceptance conditions of the graph rules.

Each component is freshly constructed from fragments of the original inputs and explicit output leaves. Copying retains all fully contained blocks, including nonword annotations in ranges whose word projection is empty, and excludes crossing blocks without truncation. Output boundaries require explicit boundary-labeled leaves. Input components are neither modified nor implicitly emitted by this construction.

Different witnesses may yield different candidates; coincident tuples occur only once. A witness with undefined output contributes no candidate and does not invalidate outputs from other witnesses. An empty \(\gamma\)-space still counts as a component of a raw candidate tuple. The additional nonemptiness and postprocessing conditions used by graph rules leave this raw semantics unchanged.

\subsection{Contextual Generalization}

For the following definition, a specification is \emph{input-linear} when each variable occurs at most once among its input patterns. Output variables may still be used repeatedly. This condition is local to the generalization definition and is not a restriction on the rewriting family.

\begin{definition}[Copy-and-edit-preserving contextual generalization]
\label{def:rw-contextual-generalization}
Let \(t,u\) be input-linear rewriting specifications of the same arity \((n,p)\). The specification \(u\) is a contextual generalization of \(t\) when:
\begin{enumerate}
\item Their ordered input patterns agree after the child pattern beneath every input variable is replaced by a common placeholder; variable names and fixed material outside those patterns are unchanged.
\item Their ordered output subtrees are identical.
\item For every \(\mathbf g\in\mathbb G(\Sigma)^n\), \(\operatorname{Cand}_t(\mathbf g) \subseteq\operatorname{Cand}_u(\mathbf g)\).
\end{enumerate}
\end{definition}

The last condition also implies \(D_t^{\mathrm{rw}}\subseteq D_u^{\mathrm{rw}}\). Thus contextual constraints may be weakened, for example from \texttt{(x PERSON)} to \texttt{(x .*)}, while the copy-and-edit structure and all previously available candidate tuples are preserved. The syntactic conditions concern the specified presentations \(t,u\); they are not asserted for every pair of presentations of the same two maps. A transformation constructor using this generalization returns the induced map \(\tau_u^{\mathrm{rw}}\), with \(t,u\) as explicit presentation certificates for its premises. Different certificates defining the same map give the same transformation candidate.

\subsection{Composition of Candidate Maps}
\label{app:rw-map-composition}

For \(\tau\in\mathbb T_{\mathrm{rw}}^{n,p}(\Sigma)\) and \(\sigma\in\mathbb T_{\mathrm{rw}}^{p,r}(\Sigma)\), composition has its relational, or set-valued, meaning:
\[
(\sigma\circ\tau)(\mathbf g)
=\bigcup_{\mathbf h\in\tau(\mathbf g)}\sigma(\mathbf h).
\]
In componentwise compositions, an identity is understood as the singleton-valued identity. For example, for a unary transformation \(\tau_4\), the notation used in Section~\ref{sec:deletion-propagation} means
\[
(\tau_4,\operatorname{id},\operatorname{id})(h_1,h_2,h_3)
=\{(k,h_2,h_3)\mid(k)\in\tau_4((h_1))\}.
\]
This defines a candidate map, without asserting that every such composition has a rewriting specification. A constructor proposing it as a member of \(\mathbb T_{\mathrm{rw}}^{n,r}(\Sigma)\) must supply a rewriting specification \(u\) of that arity and certify \(\tau_u^{\mathrm{rw}}=\sigma\circ\tau\). These compositions concern raw candidate maps; graph-rule postprocessing is applied separately as in Definition~\ref{def:graph-rule-application}. Applying the certified composite through one \texttt{tau} action postprocesses only its final outputs. Two successive \texttt{tau} actions also filter and postprocess the intermediate outputs before applying the second transformation, so their result need not equal that of the single composite action.

%% file: sections/appendix_graph_rewriting.tex
\section{Action Reference and the Virtual Supergraph}
\label{app:graph-rewriting}

This appendix completes the notation of Section~\ref{sec:graph-rewriting}. All constructions use its atomic firing, identity, tuple, and certification conditions. The initial graph and alphabet family are fixed throughout a derivation.

For sentence membership, the initial graph is the distinguished insertion \(H_s=G\boxplus g_s\), where \(g_s=G.\tau_M(\operatorname{Flat}(s))\). This requires \(G.\tau_M\) to be defined on \(\operatorname{Flat}(s)\). The membership schema is understood on that input domain; the later language-family seed definitions require \(G.\tau_M\) to be defined on \(\operatorname{Flat}(s)\) for every \(s\in\Sigma_w^+\).

\subsection{Typed Assignments and Action Resolution}

Let \(\mathrm{Var}\) be disjoint from the alphabets. A variable assignment is a finite partial map
\[
M:\mathrm{Var}\rightharpoonup
G.V\sqcup G.\gamma\sqcup\Sigma_V\sqcup G.\tau\sqcup\Sigma_E,
\]
where tags distinguish value types. This displayed codomain describes values from the input graph; within a provisional branch, the available sets also include explicit rule-parameter values, computed values, and requested vertices. An accessor \texttt{x.g} or \texttt{x.l} is defined only for a bound vertex carrying the corresponding kind of label. All expressions must have the type required by their action. A set of assignments at any fixed action position has a common variable domain; each member is continued independently.

For an action \(a\), let \(\operatorname{Req}(a)\) and \(\operatorname{New}(a)\) be its read and newly bound variables. A rule \((a_1,\ldots,a_k)\) satisfies
\[
\operatorname{Req}(a_i)\subseteq\bigcup_{j<i}\operatorname{New}(a_j),
\qquad
\operatorname{New}(a_i)\cap\bigcup_{j<i}\operatorname{New}(a_j)
=\varnothing.
\]
Constants and explicit parameters are not read variables. Storage variables introduced by a single action are pairwise distinct.

\paragraph{Edge matching.}
In \texttt{\textasciitilde e/start label end/}, an endpoint condition matches \(v\in G.V\) when it is \texttt{\_G} and \(v\) has a \(\gamma\)-space label, \texttt{\_S} and \(v\) has a symbolic label, a constant \(l\in\Sigma_V\) with \(v.l=l\), or a bound variable \(x\) with \(M(x)=v\). Thus repeated vertex variables constrain identity, whereas repeated label constants need not select the same vertex.

An edge-label condition matches \(\lambda\) when it is \texttt{\_S} and \(\lambda\in\Sigma_E\), \texttt{\_Tau} and \(\lambda\in G.\tau\), \texttt{\_} with any typed label, a constant \(l\in\Sigma_E\) equal to \(\lambda\), or a bound variable containing \(\lambda\) with the same type. Each condition may have a fresh storage variable after a colon. Every qualifying \((s,\lambda,t)\in G.E\) extends the assignment by the requested bindings to \(s,\lambda,t\). No match means failure. Witnesses retain the matched edge even when no new variable stores it; all matching inspects the input graph.

\paragraph{Order and transformation actions.}
Order matching is exactly Definition~\ref{def:graph-rule-order} and binds a vertex. Transformation application reads an available transformation and an ordered tuple of available \(\gamma\)-spaces, supplied through bound variables, explicit rule parameters, or vertex accessors where appropriate. It selects and binds a complete ordered output tuple from \(\operatorname{SuccCand}_{G,\tau}(\mathbf g)\) as in Definition~\ref{def:graph-rule-application}; outputs are values, not vertices. The operator is defined for every \(\tau\in\mathbb T_{\mathrm{rw}}^{n,p}(\Sigma)\) and \(\mathbf g\in\mathbb G(\Sigma)^n\), using only \(G.\tau_M\) for postprocessing. An action's operands must come from the input graph, explicit rule parameters, or earlier computations in its branch; they need not already belong to \(G.\tau\) or \(G.\gamma\). Construction follows Definition~\ref{def:graph-rule-construction} and binds a transformation map. Both computations may use results already bound in the same branch, without committing them early or making them available to matching. Construction premises concern the supplied operands and parameters, not absence of unrelated graph objects.

When a constructor inspects syntax, its declared premises must specify which presenting specifications are admissible. More explicitly, let \(\tau_1,\ldots,\tau_k\) be its transformation operands, let \(\theta\) collect its other operands and fixed parameters, and let \(P_c(t_1,\ldots,t_k,u;\theta)\) express its presentation-level premises. With \(t_1,\ldots,t_k,u\) ranging over rewriting specifications of the declared arities, its transformation candidates are
\[
\left\{\tau_u^{\mathrm{rw}}\;\middle|\;
\begin{array}{l}
\exists t_1,\ldots,t_k,\quad
\tau_{t_i}^{\mathrm{rw}}=\tau_i\ (1\leq i\leq k),\\
P_c(t_1,\ldots,t_k,u;\theta)
\end{array}
\right\}.
\]
Specified input presentations can be included among the parameters in \(\theta\). The presenting trees certify the construction premises; they are not additional transformation labels. A computation branch selects a resulting map, so distinct certificates for that same map do not distinguish complete matching witnesses or generated vertex identities. Certification establishes the required semantic equalities; no general decision procedure for equality of transformations is assumed.

\paragraph{Vertex and edge additions.}
In \texttt{+v/source:x/}, the source resolves to an available \(\gamma\)-space, a symbolic vertex label, or a vertex supplying its label. For a unique symbolic label, reuse its vertex if already present, including one requested earlier in this branch; otherwise request its unique vertex. Other labels use the generated identity indexed by rule, witness, and action position. Bind the resulting vertex to the fresh variable \texttt{x}.

In \texttt{+e/start label end/}, endpoints resolve to bound vertices or direct labels in \(\Sigma_{V!}\) whose vertices exist provisionally. The label resolves to a symbolic constant, a bound symbolic edge label, or a bound rewriting transformation. Add the resulting triple if absent. Transformation edges require certification in the whole provisional graph. Resolving additions never allows a subsequent matching phase in that firing.

For certification, a vertex may represent a singleton through its own \(\gamma\)-space label or an ordered tuple through its complete projection set. If both representations are available, certification is existential over the represented tuples of the required arities. When a requested edge records an explicit application action, its transformation, represented ordered input tuple, and represented ordered output tuple must agree with that action's transformation, inputs, and selected postprocessed output. Availability for computation alone does not make a value a graph label: the committed extension must still satisfy the model-graph conditions, including membership of every vertex label in \(H.\gamma\sqcup\Sigma_V\) and every edge label in \(\Sigma_E\sqcup H.\tau\).

\subsection{Compatible Unions and Rule Mappings}

Fix the generated identities consistently across all derivations from the initial graph. Generated identities are disjoint from its vertex identities; for each unique label already present, use its existing vertex, and reserve one identity for each unique label not yet present. The identity of an ordinary generated vertex records the rule, full witness, and action position, including all selected computation results even if they are already available. It does not record the surrounding graph or whether a proposed object is currently absent. Compatibility with this convention requires that every generated identity present in an extension have its prescribed label and tuple-container status, including its complete prescribed projection set when it is a container. No reserved generated identity may be used for another object. These conventions permit the same witness to be reused after other firings.

\begin{definition}[Compatible family and union]
\label{def:graph-compatible-union}
A family \((H_i)_{i\in I}\) is compatible when its members share their alphabet family and main transformation, unique symbolic labels identify the same vertices across members, and every nonempty subfamily has a componentwise union that is an admissible extension of each member. For nonempty \(J\subseteq I\), that union \(U_J\) has the common alphabet family and main transformation, and
\[
U_J.\gamma=\bigcup_{j\in J}H_j.\gamma,\quad
U_J.\tau=\bigcup_{j\in J}H_j.\tau,\quad
U_J.V=\bigcup_{j\in J}H_j.V,\quad
U_J.E=\bigcup_{j\in J}H_j.E.
\]
\end{definition}

Extensions produced by complete firings with the fixed identity convention are compatible. Equal generated identities have the same labels and, for containers, the same complete projections. No firing adds projections to an old non-container or changes an existing container. Hence combining firings creates neither a unique-label conflict nor a new tuple from partial projections contributed by different branches.

Let \(\mathcal F_r(H)\) be all complete certified firings of \(r\) on \(H\), and let \(\operatorname{Mat}(H,f)\) be the extension produced by one firing. Define
\[
/r/(H)=H\cup\bigcup_{f\in\mathcal F_r(H)}\operatorname{Mat}(H,f).
\]
This operator collects every firing enabled on its input. It is inflationary and, by Proposition~\ref{prop:graph-rule-persistence}, monotone on admissible extensions compatible with the fixed identity convention, including agreement on generated labels, tuple-container status, and complete projection sets. For a finite rule set \(R\), put
\[
F_R(H)=H\cup\bigcup_{r\in R}/r/(H),\qquad
H^{(0)}=H,\qquad H^{(k+1)}=F_R(H^{(k)}),\qquad
[R](H)=\bigcup_{k\geq0}H^{(k)}.
\]
The initial term handles \(R=\varnothing\). Notation \([r_1\cdots r_n](H)\) abbreviates \([\{r_1,\ldots,r_n\}](H)\); it specifies a rule set, not a firing order.

\begin{proposition}[Virtual supergraph and finite witnesses]
\label{prop:graph-virtual-supergraph}
The graph \([R](H)\) is the least admissible extension of \(H\) closed under \(R\) and compatible with the fixed identity convention. It is also the componentwise union of graphs reachable from \(H\) by finite complete firings under that convention. In particular, an edge belongs to \([R](H).E\) exactly when it belongs to some graph \(K\) with \(H\Rightarrow_R^*K\).
\end{proposition}
\begin{proof}
The stages are compatible and increasing. A firing on their union depends on finitely many matched objects and operands supplied by the graph, all of which appear at some stage. Explicit rule parameters are fixed, and the same selected computation results can then be reproduced in action order from those operands, including results used by later computations in the same branch. The algebraic tests are unchanged, tuple projections are immutable, and identity compatibility preserves any generated objects already present. The same represented input and selected output tuples certify the requested transformation edges. The firing is therefore enabled at that stage and materialized at the next. The union is closed. Monotonicity implies by induction that every admissible closed extension compatible with the fixed identity convention contains every stage, hence their union.

Conversely, each object added at stage \(k+1\) comes from a firing with finitely many dependencies in stage \(k\). Induction supplies finite derivations of those dependencies. They can be concatenated because enabled firings persist, and then followed by the producing firing. This gives a finite derivation of the object. Every finite derivation is contained in the union because it is closed. The edge assertion follows.
\end{proof}

These simultaneous stages are a mathematical construction. A stage may already contain infinitely many objects, and no finite stage need be closed. The finite-witness statement concerns a particular derived fact and makes no claim of a terminating procedure for deciding membership or nonmembership.

%% file: sections/appendix_L2.tex
\section{Predicate Records, Rules, and Analyses for \texorpdfstring{\(\Lgamma{2}\)}{L-gamma-2}}
\label{app:L2}

\subsection{Record Structure}
\label{app:L2-records}

Use the vertices, labels, class assignment \(c\), and successful tuples of Definition~\ref{def:journal-L2-seed}. To make the complete record structure explicit, set
\[
\begin{aligned}
V_j={}&\{u_j,a_j,b_j,w_{j,1},\ldots,w_{j,k_j}\},\\
E_j={}&\{(u_j,\tau_j,a_j),(u_j,\mathrm m,b_j),
             (b_j,\mathrm{tp},q_{c(j)}),\\
     &\hspace{1.2em}(a_j,p_{k_j+1},d_{\$}),
             (b_j,\alpha_{k_j+1},d_{\$})\}\\
     &{}\cup\{(a_j,p_i,w_{j,i}),(b_j,\alpha_i,w_{j,i}):
                                  1\leq i\leq k_j\}.
\end{aligned}
\]
Then the seed has exactly
\[
\begin{aligned}
G.V&=\{\mathrm{pp},\mathrm{cc},d_{\$},q_1,\ldots,q_r\}
       \cup\bigcup_{j=1}^{m}V_j,\\
G.E&=\{(q_i,!,\mathrm{pp}):1\leq i\leq r\}
       \cup\bigcup_{j=1}^{m}E_j.
\end{aligned}
\]
The two record nodes share the same argument occurrences, with terminal edges fixing \(k_j\leq A\). The seed definition requires distinct record vertices, distinct reserved symbols of each type, fixed arity for each class, and certification of \((h_{j,1},\ldots,h_{j,k_j})\) as a successful output of \(\tau_j\) on \(g_j\). Equal gamma-space labels may occur on distinct vertices. Unused elements of \(G.\gamma\) or \(G.\tau\) introduce no additional vertices or edges.

\Needspace{48\baselineskip}
\subsection{Explicit Extraction Rule}
\label{app:L2-rule}

For \(1\leq n\leq A\), the main-text schema \(r.\!\Lgamma{2}.n\) expands as follows. Indexed lines separated by ellipses are repeated for \(1,\ldots,n\), with fresh names at each index. In particular, \texttt{alpha\_n+1} and \texttt{p\_n+1} denote \(\alpha_{n+1}\) and \(p_{n+1}\).

\begin{quote}\small
\begin{verbatim}
# Match a predicate analysis and its transformation tuple
~e/_S:p ! P!/
~e/_S:xb tp p/
~e/_G:g1 m xb/
~e/xb alpha_1 _G:gg_1/
...
~e/xb alpha_n _G:gg_n/
~e/xb alpha_n+1 $/
~e/g1 _Tau:tau1 _S:xa/
~e/xa p_1 gg_1/
...
~e/xa p_n gg_n/
~e/xa p_n+1 $/

# Select an occurrence and a successful output tuple
<=/:g2 g1/
tau/tau1 g2.g return gh_1 ... gh_n/

# Add the tuple and its certified transformation edge
+v/xa.l:xa2/
+e/g2 tau1 xa2/
+v/gh_1:xgh1/
+e/xa2 p_1 xgh1/
...
+v/gh_n:xghn/
+e/xa2 p_n xghn/
+e/xa2 p_n+1 $/

# Add the analysis, sharing those argument occurrences
+v/xb.l:xb2/
+e/g2 m xb2/
+e/xb2 alpha_1 xgh1/
...
+e/xb2 alpha_n xghn/
+e/xb2 alpha_n+1 $/
+e/xb2 tp p/
\end{verbatim}
\end{quote}

Only the displayed positive premises are matched. On graphs derived from an \(\Lgamma{2}\) seed, the record invariant below supplies the completeness of the matched argument structure. The transformation action requires arity \((1,n)\) and branches over all successful postprocessed outputs. All additions commit together, including the complete immutable output tuple. The order of the addition lines does not constitute a sequence of partially committed records.

\Needspace{13\baselineskip}
\subsection{Graph-Recorded Analyses and Their Verification}

Fix an \(\Lgamma{2}\) seed \(G\), write \(R=R_2\), and let \(H_s=G\boxplus G.\tau_M(\operatorname{Flat}(s))\) with distinguished occurrence \(v_s\). For every \(s\in\Sigma_w^+\), the expanded analysis-set definition is
\[
\begin{split}
\mathcal A_G(s)=\bigl\{\,
&(P_i;h_1,\ldots,h_n)\ \bigm|\
1\leq i\leq r,\ 1\leq n\leq A,\\
&\exists H,b,v_1,\ldots,v_n\quad
 H_s\Rightarrow_R^* H,\quad b,v_1,\ldots,v_n\in H.V,\\
&v_\ell.g=h_\ell\quad(1\leq\ell\leq n),\\
&(v_s,\mathrm m,b),(b,\mathrm{tp},q_i),
 (q_i,!,\mathrm{pp}),(b,\alpha_{n+1},d_{\$})\in H.E,\\
&(b,\alpha_\ell,v_\ell)\in H.E
                   \quad(1\leq\ell\leq n)
\,\bigr\}.
\end{split}
\]
Its elements depend on predicate and argument labels, not on the identities of the vertices witnessing them. Unrecognized sentences have the empty analysis set by the result below.

\begin{proposition}[Complete records and fixed predicate arity]
\label{prop:journal-L2-invariant}
In every finite \(R_2\)-derivation from an \(\Lgamma{2}\) seed with inserted gamma-space occurrences, every path
\[
u\xrightarrow{\mathrm m}b
 \xrightarrow{\mathrm{tp}}q_i
 \xrightarrow{!}\mathrm{pp}
\]
belongs to a complete predicate record. Its analysis node has one predicate class and exactly its ordered argument edges and terminal argument edge. It is paired with an immutable output tuple containing the same argument occurrences, certified for the record's source and transformation. Its arity equals \(k_j\) for a seed record with \(c(j)=i\).
\end{proposition}
\begin{proof}
The proof is a straightforward induction on the derivation length.
\end{proof}

\begin{proposition}[Membership and coherence]
\label{prop:journal-L2-analyses}
For every \(s\in\Sigma_w^+\),
\[
s\in \Lgamma{2}(G)
\quad\Longleftrightarrow\quad
\mathcal A_G(s)\ne\varnothing
\quad\Longleftrightarrow\quad
\mathcal P_G(s)\ne\varnothing.
\]
Analysis coherence implies meaning coherence. Under meaning coherence, the shared predicate-class relation is an equivalence relation on \(\Lgamma{2}(G)\).
\end{proposition}
\begin{proof}
The result follows directly from the acceptance rule, Proposition~\ref{prop:journal-L2-invariant}, and the definitions of the analysis and predicate-class sets.
\end{proof}

%% file: sections/appendix_L3.tex
\section{Transformation Records and Finite Analyses for \texorpdfstring{\(\Lgamma{3}\)}{L-gamma-3}}
\label{app:L3}

\subsection{Record Structure}

For the core \(G_2\) and additional records of Definition~\ref{def:journal-L3-seed}, use the sets \(V_j,E_j\) of Appendix~\ref{app:L2-records} with the new records' local indices and data. Replace the class endpoint \(q_{c(j)}\) in \(E_j\) by \(t_{c_3(j)}\), and call the resulting edge set \(F_j\). The extension is exactly
\[
\begin{aligned}
G.V&=G_2.V\cup\{\mathrm{tr},t_1,\ldots,t_r\}
               \cup\bigcup_{j=1}^{m}V_j,\\
G.E&=G_2.E\cup\{(t_i,!,\mathrm{tr}):1\leq i\leq r\}
               \cup\bigcup_{j=1}^{m}F_j.
\end{aligned}
\]
The seed definition supplies the new unique class labels, distinct record vertices, fixed class arities \(1\leq k_j\leq A\), and successful output tuples. The core's \(\mathrm a,\mathrm b,d_{\$},p_i,\alpha_i\) are reused. The alphabet family and main transformation are unchanged; \(G.\gamma,G.\tau\) contain their core counterparts and may include unused elements. Empty new class and record families are allowed. All new projections have new source vertices, so existing core tuples remain immutable.

\subsection{Action Specifications}
\label{app:L3-actions}

For \(1\leq n\leq A\), the explicit action sequence of \(r.\!\Lgamma{3}.1.n\) is exactly the listing in Appendix~\ref{app:L2-rule}, with its first matching action replaced by
\begin{quote}\small
\begin{verbatim}
~e/_S:p ! Trans!/
\end{verbatim}
\end{quote}
The remaining actions are unchanged: \texttt{p} binds a transformation class, the order and candidate tests precede the additions, and the two new record nodes share their components and retain both terminal edges. Figure~\ref{fig:journal-L3-rule-decompose} shows \(n=2\).

\Needspace{18\baselineskip}
The acceptance rule \(r.\!\Lgamma{3}.2.n\) is
\begin{quote}\small
\begin{verbatim}
~e/_S:p ! Trans!/
~e/_S:b tp p/
~e/_G:g m b/
~e/b alpha_1 _G:g1/
...
~e/b alpha_n _G:gn/
~e/b alpha_n+1 $/
~e/g1 ! C!/
...
~e/gn ! C!/
+e/g ! C!/
\end{verbatim}
\end{quote}
The indexed component and acceptance matches are repeated for every index \(1,\ldots,n\). They bind the components of the same node \texttt{b}; acceptance edges belonging to components of different records cannot be combined. Only positive premises are tested. The record invariant below supplies completeness on the graphs reachable from an \(\Lgamma{3}\) seed.

\FloatBarrier

\subsection{Finite Recorded Analyses}
\label{app:L3-analyses}

\begin{proposition}[Record preservation]
\label{prop:journal-L3-records}
Every predicate or transformation analysis reachable by \(R_3\) from an \(\Lgamma{3}\) seed with inserted gamma-space occurrences belongs to a complete record. Its class, ordered argument or component edges, and terminal edge are fixed when the record is created. Its paired output tuple is immutable and certified for its source and transformation. Every record of a given predicate or transformation class has that class's fixed arity.
\end{proposition}
\begin{proof}
The proof is the same induction as for Proposition~\ref{prop:journal-L2-invariant}, applied also to transformation records.
\end{proof}

Let \(H\) be a graph reached by a finite derivation from \(H_s=G\boxplus G.\tau_M(\operatorname{Flat}(s))\). For every gamma-space occurrence \(v\in H.V\), define \(\mathcal B_H(v)\) inductively by the following two clauses:
\begin{enumerate}
\item A complete predicate record at \(v\), with class \(P_i\) and ordered argument labels \(h_1,\ldots,h_k\), contributes \(P_i(h_1,\ldots,h_k)\in\mathcal B_H(v)\).
\item A complete transformation record at \(v\), with class \(T_i\) and ordered component occurrences \(v_1,\ldots,v_n\), contributes \(T_i(A_1,\ldots,A_n)\in\mathcal B_H(v)\) whenever \(A_j\in\mathcal B_H(v_j)\) for every \(j=1,\ldots,n\).
\end{enumerate}
Only finite terms obtained by these clauses are included. A predicate term is a leaf of the sentence-decomposition analysis; its argument labels are not recursively analyzed as sentences. Transformation terms record the component order and transformation class. Coincident terms obtained from different vertex occurrences are one element of the set. For the distinguished inserted occurrence \(v_s\), put
\[
\mathcal A_G^{(3)}(s)
=\bigcup_{H_s\Rightarrow_{R_3}^*H}\mathcal B_H(v_s),
\]
where the union ranges over finite derivations.

\begin{proposition}[Finite-analysis characterization]
\label{prop:journal-L3-finite-analysis}
For every \(s\in\Sigma_w^+\),
\[
s\in \Lgamma{3}(G)\quad\Longleftrightarrow\quad
\mathcal A_G^{(3)}(s)\ne\varnothing.
\]
\end{proposition}
\begin{proof}
The seed and inserted occurrence have no acceptance edges initially. In a finite derivation, consider the first appearance of each acceptance edge. If it is added by \(r.\!\Lgamma{2}.\mathrm{accept}\), the complete predicate record supplies a leaf term. If it is added by \(r.\!\Lgamma{3}.2.n\), all component acceptance edges appeared earlier. Their already constructed terms supply the children of a transformation term. Induction on these first-appearance times gives a finite term for every accepted occurrence, in particular for \(v_s\).

Conversely, a term in \(\mathcal B_H(v_s)\) has finitely many record witnesses in a reachable \(H\). Apply \(r.\!\Lgamma{2}.\mathrm{accept}\) at its predicate leaves, then \(r.\!\Lgamma{3}.2.n\) upward through its transformation nodes. By Proposition~\ref{prop:journal-L3-records}, each transformation node has the arity of its matched class, so \(1\leq n\leq A\) and the corresponding rule belongs to \(R_3\). All premises persist, so these finitely many firings accept \(v_s\).
\end{proof}

This is an existence characterization. It requires neither an exhaustive search nor a terminating schedule. A cyclic dependency without a finite supporting analysis cannot by itself create an acceptance edge. If \(\mathcal A_G^{(3)}(s)\) is a singleton for every recognized \(s\), its unique member can be written \(m_G^{(3)}(s)\); the language definition imposes no such coherence condition.

\subsection{Checking the Relative-Clause Witness}
\label{app:L3-example}

Use the annotations and specification of Section~\ref{sec:L3-example}. Take the bounded seed source
\[
g_0=\texttt{/\$\_ PERSON BE PHRASE who V PHRASE \_\$/},
\]
with consecutive adjacent pattern positions. Its anchored match yields the bounded patterns \texttt{/PERSON BE PHRASE/} and \texttt{/PERSON V PHRASE/}; here and below, slash notation suppresses the boundary blocks. Category fragments can have empty word projections while still supplying nonempty copied gamma spaces. Choose \(G.\tau_M\) to fix these schematic outputs as well as the concrete component and argument outputs.

For the inserted sentence, the subject and two phrase spans specified in the main text, separated by \emph{who} and the matched \texttt{V} block, witness both the anchored match and \(v.g\leq g_0\). Copying the bound fragments retains all contained annotations, including those needed for the predicate extractions.

\Needspace{7\baselineskip}
The occupation extractor can be specified by
\begin{quote}\small
\begin{verbatim}
/- $_ (x PERSON) BE (y OCCUPATION) _$/
/+ $_ (x) _$/
/+ $_ (y) _$/
\end{verbatim}
\end{quote}
On the bounded seed \texttt{/PERSON BE OCCUPATION/}, it yields bounded \texttt{PERSON} and \texttt{OCCUPATION} patterns. On the first concrete component, \texttt{OCCUPATION} spans \emph{a business executive}. The second component retains \texttt{PERSON}, \texttt{BE}, \texttt{TITLE}, \texttt{COMP}, and \emph{of}, so the title extractor of Section~\ref{sec:languages-L2} applies. Choose the main transformation to fix the schematic argument outputs too. All three transformations therefore have successful candidates on their seed sources and on the concrete occurrences.

The six-firing witness in the main text consequently has the required order matches and certified tuples. Its two predicate-acceptance edges concern precisely the components of the original decomposition record, enabling the final component-acceptance firing.

%% file: sections/appendix_L4.tex
\section{Records, Rule Actions, and Answer Witnesses for \texorpdfstring{\(\Lgamma{4}\)}{L-gamma-4}}
\label{app:L4}

\subsection{Record Structure and Scope}

Use the core, markers, class vertices, and finite record families of Definition~\ref{def:journal-L4-seed}. Each QA record vertex has the same ordinary label \(c_j.l=\mathrm c\), distinct from the inherited tuple label \(\mathrm a\). Its two abbreviated unary applications expand to
\[
\begin{gathered}
q_j\xrightarrow{\rho_j}b_j^\rho,\qquad
b_j^\rho\xrightarrow{p_1}u_j,\qquad
b_j^\rho\xrightarrow{p_2}d_{\$},\\
u_j\xrightarrow{\epsilon_j}b_j^\epsilon,\qquad
b_j^\epsilon\xrightarrow{p_1}a_j,\qquad
b_j^\epsilon\xrightarrow{p_2}d_{\$},\\
(b_j^\rho).l=(b_j^\epsilon).l=\mathrm a,\qquad
(u_j.g)\in\operatorname{SuccCand}_{G,\rho_j}(q_j.g),\qquad
(a_j.g)\in\operatorname{SuccCand}_{G,\epsilon_j}(u_j.g).
\end{gathered}
\]
Both transformations belong to \(G.\tau\cap\mathbb T_{\mathrm{rw}}^{1,1}(\Sigma)\). These containers are complete and immutable; the \(\mathrm{que},\mathrm{qa},\mathrm{ans},\mathrm{tp}\) and class-marker edges are exactly those in the seed definition. That definition also fixes vertex distinctness and unique class labels, permits equal gamma-space labels on distinct occurrences, and excludes additional seed vertices and edges. The optional \(K!\) marker is isolated, and no scope or acceptance edge is added to the core. The alphabet family and main transformation agree with the core; \(G.\gamma,G.\tau\) contain their core counterparts and may include unused elements.

Scoped insertion is Definition~\ref{def:journal-L4-insertion}. An existing scope is symbolic and marked by \(K!\). A fresh scope is distinct from existing vertices and carries an available ordinary or unique symbolic label from the fixed alphabet family. Repeated boxed drawings of a uniquely named scope, such as \(K1\), denote one vertex.

\subsection{Explicit Actions and Scope Additions}
\label{app:L4-actions}

All indexed seed-record choices below range over the specified finite families in \(G\). On graphs generated by these rules, the typing paths distinguish them from inherited records and from the new answer witnesses. The atomic rule is
\begin{quote}\small
\begin{verbatim}
~e/_G:z tp _S:e/
~e/e ! P0!/
<=/:v z/
+e/v ! C!/
\end{verbatim}
\end{quote}

Both QA rules start with this complete seed match:
\begin{quote}\small
\begin{verbatim}
~e/_S:c tp _S:d/
~e/d ! QA!/
~e/c que _G:q0/
~e/c qa _G:u0/
~e/c ans _G:a0/
~e/q0 _Tau:rho _S:qr/
~e/qr p_1 u0/
~e/qr p_2 $/
~e/u0 _Tau:eps _S:ur/
~e/ur p_1 a0/
~e/ur p_2 $/
<=/:q q0/
\end{verbatim}
\end{quote}
The seed invariant supplies unary arity and exact projections. Here \texttt{q} binds the actual question occurrence; the remaining names bind the selected seed data and containers.

\Needspace{10\baselineskip}
For \(r.\!\Lgamma{4}.1\), append
\begin{quote}\small
\begin{verbatim}
tau/rho q.g return ht/
+v/ht:t/
+v/a:qt/
+e/q rho qt/
+e/qt p_1 t/
+e/qt p_2 $/
\end{verbatim}
\end{quote}
\Needspace{23\baselineskip}
The constant \texttt{a} is the ordinary tuple label. For \(r.\!\Lgamma{4}.2\), instead append the following actions to the common seed match:
\begin{quote}\small
\begin{verbatim}
~e/q rho _S:qt/
~e/qt p_1 _G:t/
~e/qt p_2 $/
<=/:s t/
~e/q k _S:kappa/
~e/s k kappa/
~e/kappa ! K!/
tau/eps s.g return ha/
+v/ha:a1/
+v/a:sa/
+e/s eps sa/
+e/sa p_1 a1/
+e/sa p_2 $/
+v/c.l:w/
+e/w que q/
+e/w qa s/
+e/w ans a1/
\end{verbatim}
\end{quote}
Each transformation action selects a successful postprocessed candidate; all additions in its branch commit atomically. The answer occurrence \texttt{a1}, container \texttt{sa}, and witness \texttt{w} are fresh, even when an existing occurrence has the same gamma-space label. Neither QA rule adds acceptance or scope edges. Source acceptance is required only when the witness is counted by Definition~\ref{def:journal-L4-answers}, so extraction and source analysis may occur in either order.

\Needspace{10\baselineskip}
For \(1\leq n\leq\min\{2,A\}\), use the decomposition actions of \(r.\!\Lgamma{3}.1.n\) in Appendix~\ref{app:L3-actions}, including the match \texttt{\textasciitilde e/\_S:p ! Trans!/} for any transformation class of arity \(n\). As in Figure~\ref{fig:journal-L4-rule-scope}, after selecting the source \texttt{g2} and before evaluating the transformation, also match
\begin{quote}\small
\begin{verbatim}
~e/g2 k _S:kappa/
~e/kappa ! K!/
\end{verbatim}
\end{quote}
and include the addition
\begin{quote}\small
\begin{verbatim}
+e/xgh1 k kappa/
\end{verbatim}
\end{quote}
in that firing. Here \texttt{xgh1} is the first output occurrence. The binary rule creates both outputs but adds no scope edge for the second. The unscoped inherited rules remain available.

\subsection{Verification of the Temporal Example}
\label{app:L4-example}

Use the normalization and annotations of Section~\ref{sec:L4-example}: \texttt{N} and \texttt{PERSON} span \emph{Rometty}, \texttt{V} spans \emph{step}, \texttt{PHRASE} spans \emph{down as CEO of IBM}, and \texttt{TITLE}, \texttt{COMP}, and \texttt{YEAR} span \emph{CEO}, \emph{IBM}, and \emph{2020}, respectively. Remove assertion-final punctuation but retain the question mark as a token. All patterns below have leading \texttt{\$\_} and trailing \texttt{\_\$} blocks, suppressed in slash notation, with consecutive adjacent pattern positions. Choose \(G.\tau_M\) to fix the bounded schematic patterns and the component, template, and argument outputs.

\Needspace{7\baselineskip}
The temporal specification is
\begin{quote}\small
\begin{verbatim}
/- $_ (x N V PHRASE) in (y YEAR) _$/
/+ $_ (x) _$/
/+ $_ (y) _$/
\end{verbatim}
\end{quote}
Its seed source \texttt{/N V PHRASE in YEAR/} yields \texttt{/N V PHRASE/} and \texttt{/YEAR/}. On the assertion, the sentence component retains \texttt{PERSON}, \texttt{TITLE}, and \texttt{COMP}, enabling the step-down specification on the pattern \texttt{/PERSON step down as TITLE of COMP/}. That specification yields \texttt{/PERSON BE TITLE of COMP/} on its seed and \texttt{/Rometty BE CEO of IBM/} on the concrete component, with \texttt{BE} a category block. The inherited title extractor then has successful ternary outputs. The year component satisfies the atomic \texttt{/YEAR/} pattern.

For the QA seed, take
\[
q_0=\texttt{/When did N V PHRASE ?/},\qquad
u_0=\texttt{/N V PHRASE in YEAR/},\qquad
a_0=\texttt{/YEAR/}.
\]
The main-text specifications for \(\rho,\epsilon\) supply the successful tuples \((u_0)\) on \(q_0\) and \((a_0)\) on \(u_0\). Empty word projections of schematic category bindings cause no problem: the copied gamma spaces are nonempty. On the concrete question, \(\rho\) copies the subject and verb phrase with their contained annotations and appends \texttt{in YEAR}. The concrete source contains every block of that template and the additional word \emph{2020}; the identity positional map therefore witnesses the required order comparison. Applying \(\epsilon\) to that source copies the annotated year, and postprocessing fixes it.

Table~\ref{tab:journal-L4-firings} supplies the nine-firing witness. Scoped insertion supplies both scope premises for extraction, and step 7 supplies source acceptance for the answer set. The extracted answer and decomposition year have equal labels but distinct occurrences, \(v_a.g=v_y.g\) and \(v_a\ne v_y\).

For the empty-scope claim, take exactly this example's seed records and insert only the question into a fresh scope. Its initial \emph{When did} prevents either scoped decomposition from matching it. The QA rules give their outputs no scope edge, so only the question remains available as a scoped source. It cannot satisfy the comparison with a generated temporal template, since it has no \emph{in} or \texttt{YEAR} block. Thus no answer-extraction witness exists in that scope. Adding the assertion enables the nine-firing witness, placing this question in the information set.